\documentclass[10pt,twocolumn,letterpaper]{article}

\usepackage[pagenumbers]{cvpr}
\usepackage{float}

\providecommand{\cmark}{\ensuremath{\checkmark}}
\providecommand{\xmark}{\ensuremath{\times}}

\usepackage[T1]{fontenc}
\usepackage[most]{tcolorbox}
\usepackage{colortbl}
\newtcbinputlisting{\promptfile}[2]{%
  listing file={#2}, listing only, breakable,
  title={#1}, fonttitle=\bfseries\small,
  colback=gray!4, colframe=gray!60, boxrule=0.5pt, arc=2pt,
  left=4pt, right=4pt, top=3pt, bottom=3pt,
  listing options={basicstyle=\ttfamily\scriptsize, breaklines=true,
    breakatwhitespace=true, breakindent=0pt, columns=fullflexible,
    keepspaces=true, showstringspaces=false, upquote=true,
    literate={⟨}{{\ensuremath{\langle}}}1 {⟩}{{\ensuremath{\rangle}}}1}
}

\usetikzlibrary{positioning,arrows.meta}
\usepackage{placeins}

\definecolor{cvprblue}{rgb}{0.21,0.49,0.74}
\usepackage[pagebackref,breaklinks,colorlinks,allcolors=cvprblue,hypertexnames=false]{hyperref}
\usepackage{etoc}

\def\confName{CVPR}
\def\confYear{2027}

\title{Quorum: A Multi-Reference Benchmark for Egocentric Video Captioning}
\author{XDOF.AI Research}
\begin{document}
\twocolumn[{%
\renewcommand\twocolumn[1][]{#1}%
\maketitle
}]
\etocdepthtag.toc{mtmain}

\begin{abstract}
Captioned egocentric video has become a major source of training data for robot policies and world models. These captions are now produced by models at scale, so measuring their quality is essential. There is no single correct way to segment or caption a video since event boundaries can be ambiguous, and descriptions can vary in detail. Existing benchmarks typically score against one reference annotation, treating legitimate variation as error. We introduce Quorum, 25 hours of in-the-wild egocentric video from 19 different environments. Ten annotators independently segment and caption each clip from scratch, at two levels of granularity: higher-order goals over all 25 hours, and the hand-object actions that achieve them, over a 10-hour subset. In total, we provide 250 and 100 respective hours of reference annotation from about 7,700 hours of annotation effort. While annotators vary widely over how finely to segment, where to segment, and what content to mention, an audit against the video finds their captions wrong far less often than they differ, so most of this diversity is due to legitimate annotator choice. We introduce segmentation and caption metrics that credit each boundary and each described event by how many annotators agree with it. With a single reference, the choice of annotator changes which of two captions scores higher in a third of cases under our metric. The best models segment goals as well as annotators but fall short in what they describe, misidentifying the action or object two to three times as often. Different models also tend to miss the same events, so scoring models against model-drafted references would likely hide these omissions. To let models be scored against a wide range of human annotation rather than a single or model-drafted reference, we release the multi-reference egocentric video annotations, the evaluation metric, and a leaderboard.

\end{abstract}

\newcommand{\teaserlines}{12}

\definecolor{roleverb}{HTML}{C0392B}
\definecolor{roledobj}{HTML}{3888D4}
\definecolor{rolegerund}{HTML}{B8860B}
\definecolor{rolegerobj}{HTML}{14876F}
\definecolor{rolepobj}{HTML}{7840CC}

\newcommand{\teasercaption}{\textbf{One clip, ten independent annotations, two levels.}
T1 captions goal-level phases; T2 captions lower-level hand-object actions within one of them.
Word colors mark grammatical roles (imperative verbs: \textcolor{roleverb}{red}; their direct objects: \textcolor{roledobj}{blue}; gerunds: \textcolor{rolegerund}{gold}; their direct objects: \textcolor{rolegerobj}{teal}; prepositional objects: \textcolor{rolepobj}{purple}).
Same-colored words occupy the same role; comparing them between rows shows how differently annotators describe the same video.}
\newsavebox{\teasercapbox}
\makeatletter
\begin{figure}[!t]
  \centering
  \sbox{\teasercapbox}{\parbox{\linewidth}{\small Figure 1.~\teasercaption}}%
  \includegraphics[width=\linewidth,keepaspectratio,
    height=\dimexpr\@colht-\ht\teasercapbox-\dp\teasercapbox-\abovecaptionskip-\belowcaptionskip-\textfloatsep-\teaserlines\baselineskip\relax
  ]{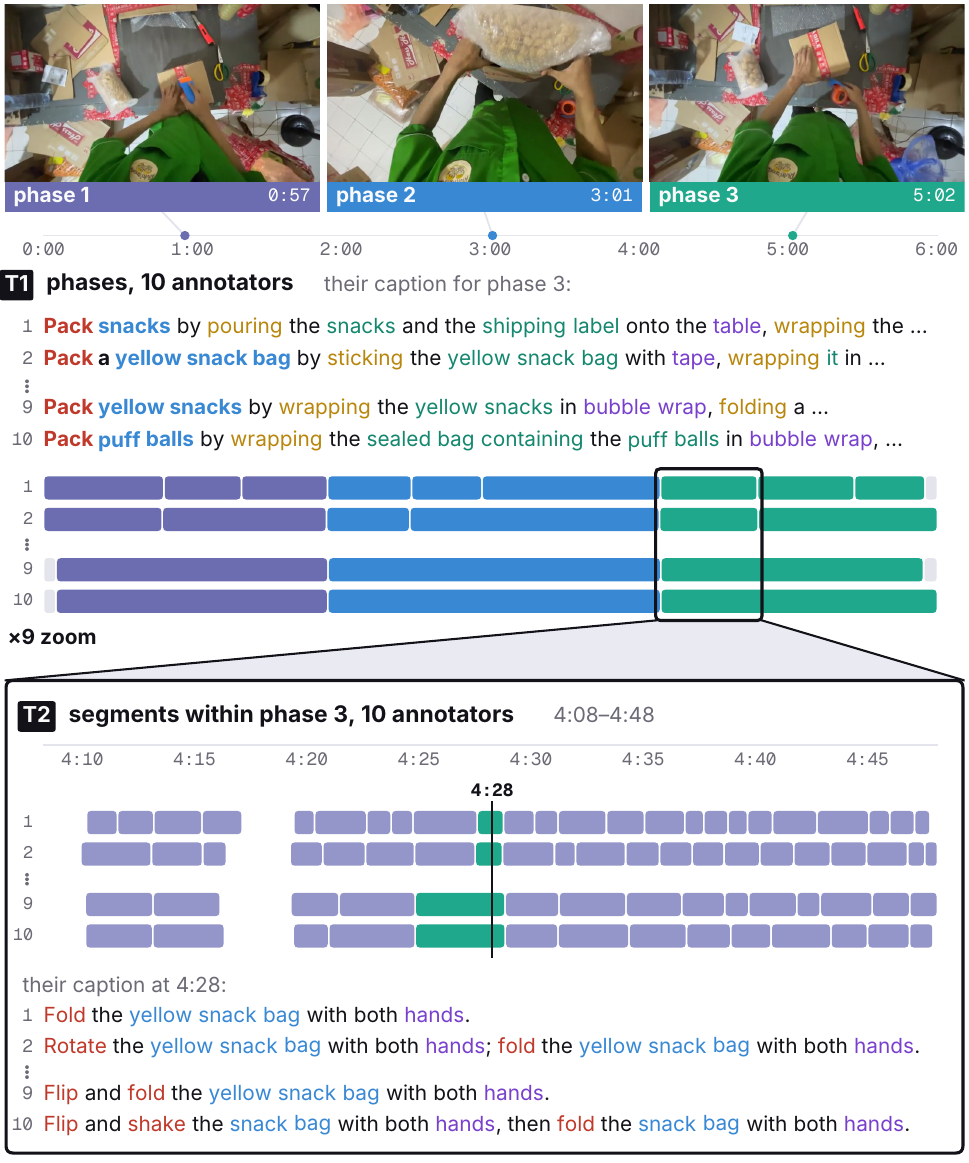}
  \caption{\teasercaption}
  \label{fig:teaser}
\end{figure}
\makeatother

\section{Introduction}
\label{sec:intro}

Egocentric human video is rapidly emerging as large-scale training data for robot policies, world models, and planners~\cite{pi07,egoscale,dreamdojo,cosmos3,ma2026humanscaleegocentrichumanvideo}.
Converting video into effective training data requires temporal annotation. Recordings are divided into segments, and captioned with a description of the actions~\cite{pi07,egolive,arete10k}.
These annotations can be produced by models~\cite{egolive,arete10k,cosmos3,leng2026flora}, by hand~\cite{egoexo4d,perrett2025hdepic}, or by human correction of model outputs~\cite{chai}.
However, model-produced captions omit and misstate events~\cite{wang2024tarsier,chai2024auroracap,videohallucer,vidhalluc,yin2026}, and manual annotation does not scale; for example, the 1,286 hours of Ego-Exo4D took over 200,000 annotator-hours~\cite{egoexo4d}. Models will therefore write most of these annotations, and how well they do so needs to be measured.

There are many ways to segment and caption video~\cite{jas2015specificity,nenkova2004evaluating}.
We characterize the variation between annotators in terms of four decisions, each of which has been studied separately in prior work; we consider them jointly, and measure the extent to which annotators differ in their choices in Sec.~\ref{sec:dataset_findings}.
\begin{itemize}\setlength\itemsep{0pt}
    \item \emph{Granularity}: which intervals become segments~\cite{newtson1973attribution,zacks2001perceiving,shou2021generic}, such as whether fetching the tape is part of sealing a box or a step of its own.
    \item \emph{Placement}: where a segment starts and ends~\cite{moltisanti2017trespassing,sigurdsson2017actions,alwassel2018diagnosing}, such as whether sealing the box ends when the tape is cut or when the box is pushed aside.
    \item \emph{Coverage}: which actions and objects in a segment are worth mentioning~\cite{nenkova2004evaluating,berg2012importance, spain2011importance}.
    \item \emph{Semantics}: how to name actions and objects, and at what level of detail~\cite{rosch1976basic,ordonez2013entry}.
\end{itemize}
Captioning a whole video with a single caption involves only the latter two choices. Temporal captioning, on the other hand, requires all four at once, as the segment determines what its caption can say. Trained annotators following the same guideline have different answers for each choice. For example, two annotators' segmentation boundaries agree at a mean $F_1$ of only 0.46 at goal-level and 0.69 at hand-object-level, with boundaries matched within 5\,s and 1\,s, respectively (App.~\ref{app:seg_reliability}, Fig.~\ref{fig:seg_reliability}). When two annotators' segments cover nearly the same span (temporal IoU $> 0.9$), their captions agree at a median $F$-score of only 0.67 at goal-level and 0.79 at hand-object level (App.~\ref{app:hlv-event-vs-bge}). Therefore, a single annotation is an insufficient reference.

However, existing temporal captioning benchmarks compare models with a single human annotation and treat differences as error ~\cite{zhou2018youcook2,perrett2025hdepic,cho2025plm,wgobench,huang2020vitt,perceptron2026egohome}, even though the choice of a single reference can change the order of up to 27\% of model pairs and 25--36\% of caption pairs within a clip (\cref{sec:stability}).
Some also compare captions only for segments that overlap above a temporal-IoU threshold~\cite{krishna2017dense,wgobench}: on the data we introduce below, this leaves 37\%--49\% of annotators' segments unmatched, so their captions are never compared (App.~\ref{app:judge_matching}). Currently, there is no dataset that features more than two independent segmentations with captions for all video clips (Sec.~\ref{sec:related_works}, App.~\ref{app:datasets_comparison}).

We introduce \textbf{Quorum}: 25 hours of in-the-wild egocentric video, 87 clips from 19 distinct environments, each segmented and captioned from scratch by ten annotators. Annotators never see model output, so the references are \emph{model-blind}; references drafted by a model and corrected by people inherit the model's phrasing~\cite{toral2019postediting} and segmentation. Because the same activity can be described at different levels of abstraction, we annotate all 25 hours at the level of higher-order goals \textit{(Tier~1, T1)}, and 10 hours at the level of discrete hand-object actions \textit{(Tier~2, T2)}, giving 250 and 100 reference-hours respectively, from about 7,700 annotator-hours. Ten references per clip also let us measure how much annotators vary on each decision, which we call the \emph{human range}.
Our contributions are as follows:

\begin{itemize}\setlength\itemsep{0pt}
    \item \textbf{Quorum}, the first benchmark with ten independent, \emph{model-blind} segmentations and captions of every clip: 25 hours at the goal level (T1) and 10 hours at the action level (T2). Each boundary and caption event is scored by how many annotators agree with it, and the score is validated in a human study.

    \item The \emph{human range}: the first systematic study of how much trained annotators vary on each of the four decisions, and of how many references a stable score requires.
    
    \item An evaluation of eight frontier VLMs at both tiers, scored against the same references as the annotators. The best models score within the annotators' interval on segmentation at the goal level, but fall behind on captioning. Models also make more verb and object errors, and omit the same content as one another, which a single reference cannot reveal. 

    \item A public multi-annotator release: dev-set videos with all ten annotations at both tiers, the evaluation code, and a leaderboard for the evaluation set (videos and annotations withheld).
\end{itemize}

\section{Related Work}
\label{sec:related_works}

\textbf{Video captioning and segmentation datasets.}
Egocentric datasets feature people performing tasks from a first-person perspective, and are typically accompanied by timestamped segments with action labels or descriptions~\cite{grauman2022ego4d,egoexo4d,damen2022epic100}.
The level of detail of the caption varies from goal-level steps that span tens of seconds to minutes ~\cite{song2023goalstep,sener2022assembly101,bansal2022viewbestviewprocedure} to fine-grained actions of a few seconds~\cite{damen2022epic100,perrett2025hdepic}, with some datasets covering both~\cite{sener2022assembly101,perrett2025hdepic}.
Nearly all provide a single reference per segment.
When several annotators label the same video, their results are usually merged into one ground truth~\cite{damen2022epic100,perrett2025hdepic,nakamura2021mmac,hu2025fiova}.
The datasets that keep annotators separate have at most two references~\cite{krishna2017dense}, have more than two on only a subset of videos~\cite{huang2020vitt}, or have annotators only write captions~\cite{grauman2022ego4d,egoexo4d,regneri2013grounding} or only segment~\cite{shou2021generic,song2015tvsum}.
None contain more than two separate annotations with full captioning and segmentation of each clip (App.~\ref{app:datasets_comparison}, Tab.~\ref{tab:datasets_comparison}).

\textbf{Multiple references.}
Because an image or video can be described correctly in many ways, captioning datasets often collect several independent references per item, for images~\cite{hodosh2013framing,young2014flickr30k,chen2015coco,agrawal2019nocaps} and for video~\cite{chen2011msvd,xu2016msrvtt,wang2019vatex,hu2025fiova}.
The practice is older in machine translation and summarization research. BLEU credits an $n$-gram if it exists in any of the ground truths~\cite{papineni2002bleu}. Other methods quantify the variation and consensus among references~\cite{nenkova2004evaluating,nenkova2007pyramid,dreyer2012hyter}: Pyramid treats content variation across human summaries as the quantity to measure~\cite{nenkova2004evaluating,nenkova2007pyramid}, and CIDEr scores image captions by their consensus with the references~\cite{vedantam2015cider}.
It has been shown in these fields that using only one reference does not give complete ground truth ~\cite{freitag2020bleu,fomicheva2016reference,goyal2022news,zhang2024benchmarking,toral2019postediting}, and additional references in the same style do not help~\cite{freitag2020bleu}.

\textbf{Annotator disagreement.}
Research on human label variation argues that annotator disagreements provide valuable information about true ambiguity, not only noise, and models should be evaluated against the distribution of annotations rather than aggregate labels ~\cite{aroyo2015truth,plank2022problem,leonardelli2023semeval}. Captioning benchmarks score human captions alongside models under the same metric~\cite{chen2015coco,anderson2016spice,agrawal2019nocaps}. However, if annotators disagree, then a model can outperform all individuals by producing the consensus. This idea has not yet been applied to temporal video captioning, although it is a natural fit. Annotation of robot and egocentric video is increasingly automated~\cite{scale2026dense,twelvelabs2026pegasus,macrodata2026refiner,encord,appen}, and judging how well a model annotates relative to people requires knowing how much people vary among themselves. To our knowledge, Quorum is the first temporal captioning benchmark to measure how much independent annotators vary on each of the four decisions, and to score models against that population with a matched human baseline.

\textbf{Scoring segmentation.}
Annotations frequently disagree on the timing and existence of segments~\cite{moltisanti2017trespassing,sigurdsson2017actions}. 
Metrics for segmentation similarity typically credit a predicted boundary if it falls within a threshold of a ground-truth boundary~\cite{shou2021generic,microagi2026mab}, and handle multiple annotator references by scoring against the best-matching one~\cite{shou2021generic}. This ignores information that is shared across the entire population. Recent benchmarks use IoU thresholds to score segmentation and to decide which caption pairs are compared~\cite{krishna2017dense,fujita2020soda,macrodata2026wgo,microagi2026mab,perceptron2026egohome}. Under strict thresholds, most reference segments go unmatched, so most segments and captions are never scored at all~\cite{yin2026} (Fig. \ref{fig:tiou_compared}).

\textbf{Claim-level evaluation.}
Decomposing a description into atomic claims and checking each one is widely used for image captions, generated text, and text-to-image generation~\cite{anderson2016spice,min2023factscore,hu2023tifa,cho2024dsg}, and recent work extends it to video~\cite{wang2024tarsier,chai2024auroracap,wang2026capquiz,yu2025mctsvcb,hu2025fiova}.
These metrics use a single reference or none, and most leave the scoring policy to an LLM judge that decides both correctness and credit.
Such judgments change with the order and length of the answers, and favor the judge's own outputs~\cite{zheng2023judging,wang2024fair,shi2025judging,dubois2024length,panickssery2024llm,ye2025justice}.
OmniCapBench~\cite{yang2026omnicapbench} addresses this by scoring atomic units with deterministic checks and constraining the LLM to compare the units sequentially. We take a similar approach for egocentric video, where each claim is an \emph{event}: an action and the things in its semantic roles, such as the object handled and the tool used.  
The LLM assigns the relation between two words in the same role, such as synonym or part and whole, and a fixed rule assigns the credit.

\section{Dataset}
\label{sec:dataset}

\begin{figure}[t]
    \centering
    \includegraphics[width=.85\linewidth]{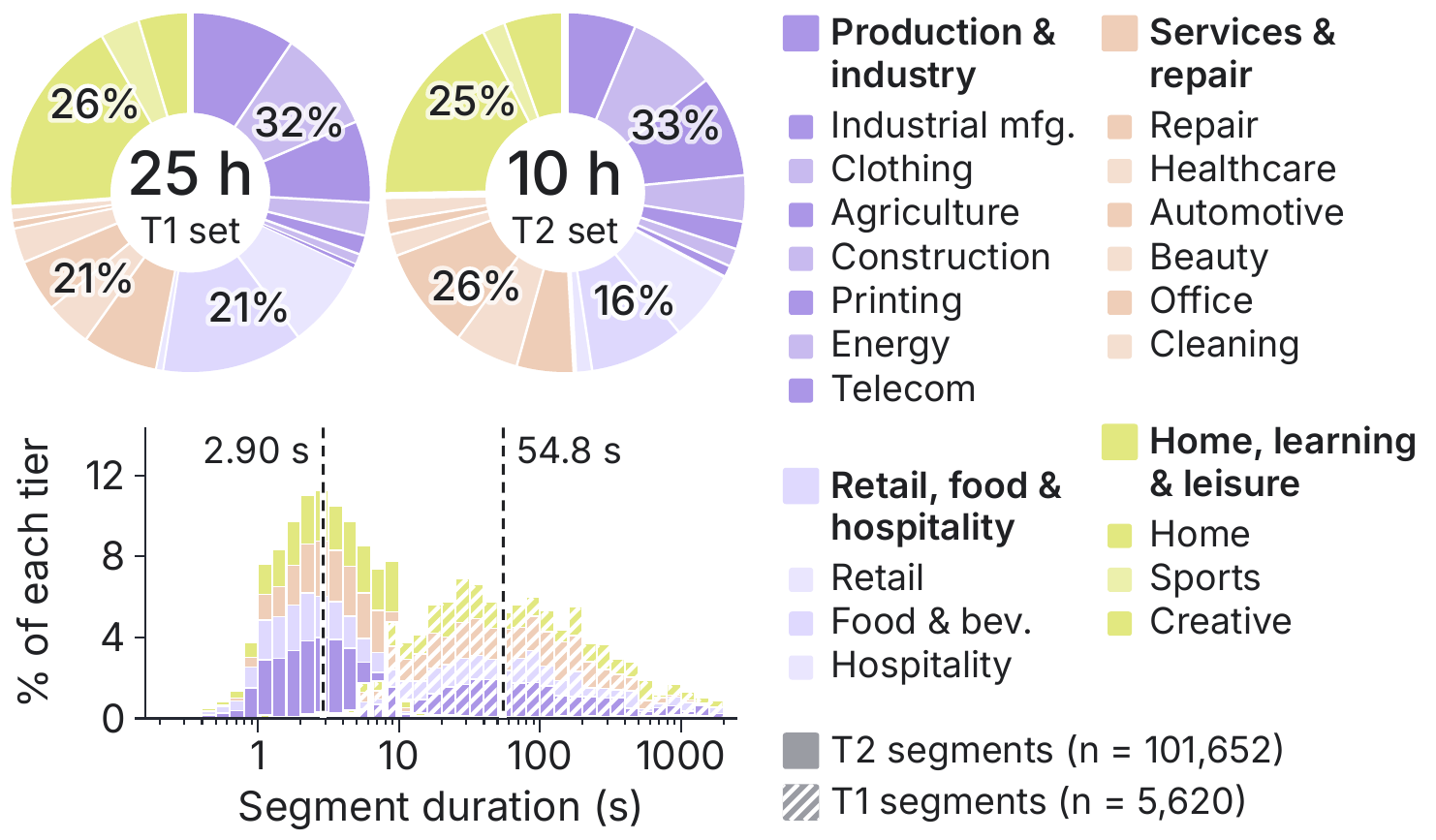}
    \caption{\textbf{Dataset composition and segment durations.} \emph{Top:} share of video hours by environment in the T1 set (25\,h) and the T2 set (10\,h). Each wedge is one of 19 environments, colored by category and listed in the key in clockwise order. \emph{Bottom:} segment durations on a log axis, each tier as a share of its own segments and stacked by the same categories (T2 solid, T1 striped; dashed lines mark medians).}
    \label{fig:dataset}
\end{figure}

Quorum contains 87 in-the-wild egocentric clips (25 hours) spanning a diverse set of 19 environments in four categories, annotated by ten annotators per clip at two tiers: T1 on all 25 hours and T2 on 10 (Fig.~\ref{fig:dataset}). T1 segments have a median duration of 54.8\,s and T2 segments 2.9\,s.

\subsection{Dataset curation}
\label{sec:dataset_curation}

We select clips with a six-stage pipeline (Fig.~\ref{fig:data_overview}, App.~\ref{app:data_curation}).
The source pool spans a large egocentric video corpus covering diverse recording locations, venues, and everyday tasks.
Every clip in the pool has an initial draft caption generated by an earlier VLM (not among the evaluated models) and corrected by an annotator.
We keep clips with usable goal-level annotations (Stage 1) whose VLM draft the annotator edited heavily (Stage 2).
This favors clips that are hard to annotate automatically, so our results describe this harder subset.
We then balance hours across environments using environment and venue metadata (Stage 3), and remove largely static clips and near-duplicates using visual embedding similarity (Stages 4--5).
Because the automatic criteria do not capture whether a task is clear and visible, a final manual review removes clips with ambiguous goals and/or poor viewpoints (Stage 6).
The result is 87 clips totaling 25 hours, all annotated at T1.
For T2, we manually select 10 hours of non-redundant T1 content from these clips as annotation targets.

\subsection{Annotation Procedure}
\label{sec:annot_collection}
Our dataset was annotated by a team of over 200 annotators and reviewers (App.~\ref{app:ann_sop}) through a rigorous multi-step process, with human review and automatic quality control. 
Annotators trained on the same guideline were randomly assigned clips, and each clip was annotated independently by ten annotators at each tier. All annotations were written and reviewed in Mandarin Chinese and translated into English.

T1 annotators receive an empty timeline and, following the guideline (App.~\ref{app:annotation_sop}), mark the boundaries of goal-level phases and caption each one. For each clip, the T1 annotation that agrees best with the other nine is chosen as the reference segmentation (App.~\ref{app:data_curation}). T2 annotators work inside the segments of this reference. Within each phase they start from an empty timeline, then segment and caption the individual hand-object actions. The ten T2 annotations of a clip are therefore independent of one another but share the same T1 phase boundaries. Each annotation must undergo two rounds of human review before acceptance.

\textbf{Human subjects.}
Videos were recorded by paid contractors, and reference captions and human judgments were provided by paid annotators and raters. Collection and release follow the relevant countries' personal-information regulations. All participants consented to research use, and all released data is de-identified (App.~\ref{app:ethics}).

\textbf{Automated quality control.}
After each round of review, automated checks enforce the annotation format and test that annotations of the same clip are independent (App.~\ref{app:data_qc}). For captions, we flag pairs of annotators whose normalized text is highly similar by edit distance, $n$-gram Jaccard similarity, or embedding cosine similarity. For segmentation, we flag pairs that share at least five consecutive boundaries within 2\,s (T1) or 1\,s (T2). Flagged pairs are returned to human review until reviewers find no quality issues.

\subsection{The Human Range}
\label{sec:dataset_findings}
With ten independent annotations per clip, the human range for each decision in Sec.~\ref{sec:intro} can be characterized.

\textbf{Granularity.}
Annotators differ in how finely they segment a clip, especially on T1. Relative to a clip's typical annotator (the geometric mean of annotators' segment counts), an annotator on T1 cuts 0.53$\times$ as many segments at the 10th percentile versus 1.76$\times$ at the 90th percentile. On T2 the range is narrower, 0.80--1.21$\times$. Part of this is individual style: annotator identity explains about 17\% (T1) and 20\% (T2) of the variance in segmentation rate (App.~\ref{app:seg_metric:limits}, \ref{app:hlv-granularity}).

\textbf{Placement.}
Some cuts are made by a single annotator, but widely shared cuts are placed consistently. On T1, most cuts have at least one other annotator within 5\,s, far more than by chance (App.~\ref{app:seg_reliability}, Fig.~\ref{fig:seg_reliability}); at a sub-second tolerance, 18\% of T1 cuts and 34\% of T2 cuts are shared by a majority ($\geq$5 of the other 9 annotators), against almost none by chance (App.~\ref{app:hlv-support}). Where a majority agrees, each cut lies a median of $< 0.5$\,s from the shared boundary, the median of the agreeing cuts (App.~\ref{app:hlv-support}); cut offsets are larger where the hands move slowly (on T1 shared boundaries and T2 nearest cuts), at gradual transitions between actions where exact boundaries are hard to place (App.~\ref{app:hlv-hands}).

\textbf{Coverage and semantics.}
Annotators who agree on a span still describe it differently. When two annotators mark nearly the same span (temporal IoU $> 0.9$), their captions agree at an event $F$ of only 0.67 on T1 and 0.79 on T2 under our metric (Sec.~\ref{sec:methodology}), against 0.38 and 0.59 for other overlapping pairs (App.~\ref{app:hlv-event-vs-bge}). Little of this disagreement is error: every annotation passed two rounds of review (Sec.~\ref{sec:annot_collection}), and in a blind audit against the video, raters found the wrong action or object in only 2.6\% (T1) and 7.1\% (T2) of annotator events (Sec.~\ref{sec:analysis}, Tab.~\ref{tab:main},~\ref{tab:audit_full}). The variation has a typical shape: on a given span, most annotators share one description while a minority name a different goal, object or step (App.~\ref{app:hlv-zoom}). Together, ten annotators of a clip produce 2.1$\times$ (T1) and 2.7$\times$ (T2) as many distinct descriptions per minute as one annotator (App.~\ref{app:hlv-cut}).

\textbf{Across environments.}
We find no evidence that annotators agree more in some environments than in others: grouping clips by the four categories or the 19 environments of Fig.~\ref{fig:dataset} explains about as much of the variation in agreement between clips as random groupings do (App.~\ref{app:hlv-env}). On T2, agreement does differ between actions: among the 12 most frequent, annotators agree least on ``pull'' and most on ``wipe'' (Tab.~\ref{tab:hlv-verbs}).

A single annotation therefore covers only part of what trained annotators consider correct, which motivates scoring against all ten references (Sec.~\ref{sec:methodology}).

\section{Evaluation Methodology}
\label{sec:methodology}

We score a model by how well it agrees with the reference annotators on two tasks:
\begin{itemize}
    \item \textbf{Segmentation.} A cut earns credit according to how many reference annotators place a boundary near it and how close it lies to their median. A cut that few or no annotators make incurs a small penalty.
    \item \textbf{Temporal Captioning.} A caption earns credit for each event it describes that reference annotators also describe over the same time period, with partial credit for less specific wording.
\end{itemize}
We call any source of annotations, model or human, a \emph{system}, and score every system the same way, against nine references. Each annotator is scored against the other nine. Each model is scored against every subset of nine annotators and the results are averaged, so that models and annotators are compared with the same number of references. A system's \emph{agreement score}, one for segmentation and one for captions, measures how much of its output the annotators support and how much of theirs it reproduces.

\subsection{Segmentation}
\label{sec:seg_method}
Transitions in a video differ in how salient they are. In a clip of a baking task, for example, every T1 annotator cuts between shaping the loaves and washing the bowls, but only a minority split preparing the dough into mixing, kneading and resting. A segmentation score should tolerate differences in granularity, score boundaries a system draws, and reward agreement with the annotator population.

\begin{figure}
    \centering
    \includegraphics[width=.95\linewidth]{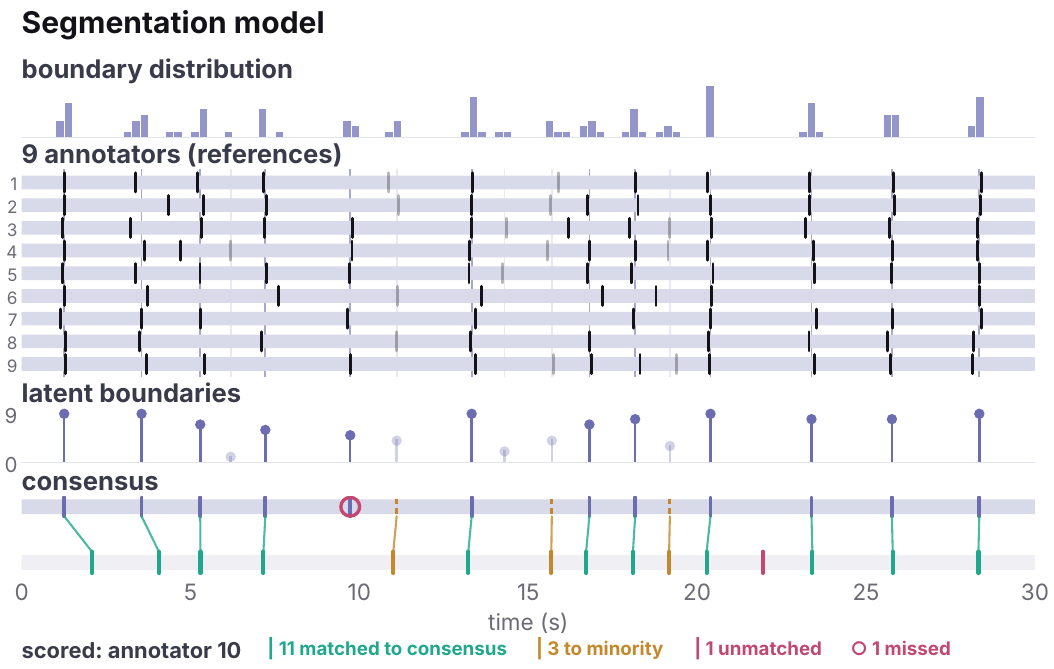}
    \caption{\textbf{Segmentation scoring.} Top to bottom: the distribution of nine annotators' cuts, the cut placements, the latent boundaries fitted to them (stem height is the number of annotators who drew each), and the tenth annotator's cuts scored against those boundaries. A cut earns credit when matched to a consensus boundary (green), less the further it falls from it, and incurs a cost when matched to a minority boundary (orange) or to none (red). The circle marks a consensus boundary the annotator missed.}    
    \label{fig:segmentation}
\end{figure}

\textbf{Latent boundary model.}
We model annotators' cuts as noisy, partial observations of a set of latent boundaries. Latent boundary $k$ has a location $\tau_k$ and a detection probability $q_k$: each annotator independently draws it with probability $q_k$, at $\tau_k + \epsilon$ with $\epsilon \sim \mathrm{Laplace}(0, b)$. Annotators also make idiosyncratic cuts that belong to no latent boundary; these follow a Poisson process with rate $\beta$ per second. For each clip, we fit the model to the $A$ reference annotations by assigning their cuts to boundaries so as to maximize the likelihood. If the cuts of $n_k$ annotators are assigned to boundary $k$, then $q_k = n_k / A$ and $\tau_k$ is the median of those cuts. The parameters $b$ and $\beta$ are fitted per tier by leave-one-annotator-out likelihood ($b = 0.96$\,s on T1, $0.21$\,s on T2). App.~\ref{app:seg_metric:principles} gives the motivation for the model.

\textbf{Scoring.}
With the model fitted, each cut $c$ of a system is matched to at most one latent boundary, and each boundary to at most one cut (Fig.~\ref{fig:segmentation}). We choose the matching that maximizes the model's likelihood, so a cut is matched to boundary $k$ only when $k$ explains it better than an idiosyncratic cut would. A cut matched to boundary $k$ at offset $\Delta_c = |c - \tau_k|$ earns
\begin{equation}
s(c) =
\begin{cases}
\tfrac{q_k - p^*}{1 - p^*}\, e^{-\Delta_c/b} & q_k \ge p^*, \\[6pt]
-w\, \tfrac{p^* - q_k}{p^*} & q_k < p^*,
\end{cases}
\label{eq:seg_cut}
\end{equation}
where $p^*$ is the consensus threshold (a boundary with $q_k \ge p^*$ is a \emph{consensus} boundary, otherwise a \emph{minority} boundary) and $w$ the cost of an idiosyncratic cut, both set below. An unmatched cut is treated as idiosyncratic: it has $q_k = 0$ and costs $w$. The \emph{segmentation score} $S = \sum_c s(c) / O$ divides the summed credit by $O$, the expected credit of an oracle that cuts exactly at every $\tau_k$ with $q_k \ge t$, where $t$ is chosen to maximize $O$ (App.~\ref{app:seg_oracle}). A system with no cuts therefore scores 0 and the oracle 1.

\textbf{Parameters.}
A cut raises the score only if more than a fraction $p^*$ of annotators draw that boundary, so $p^*$ sets how finely the best-scoring segmentation divides the task. We set $p^* = 0.4$, at which the best-scoring segmentation has about as many cuts as the median annotator (0.93$\times$ on T1, 1.03$\times$ on T2). The penalty for a different granularity is mild: with 1.5$\times$ the median annotator's cuts, the best attainable score is 95\% of the maximum on T1 and 91\% on T2; with 0.5$\times$, it is 74\% and 72\%. The cost $w$ of an idiosyncratic cut is fitted per tier from the annotators so that the score cannot be gamed by padding, hedging, or omitting boundaries ($w = 0.11$ on T1, $0.34$ on T2; App.~\ref{app:seg_metric:w}).

\subsection{Temporal Captioning}
\label{sec:temporal_captioning}

\begin{figure}
    \centering
    \includegraphics[width=.9\linewidth]{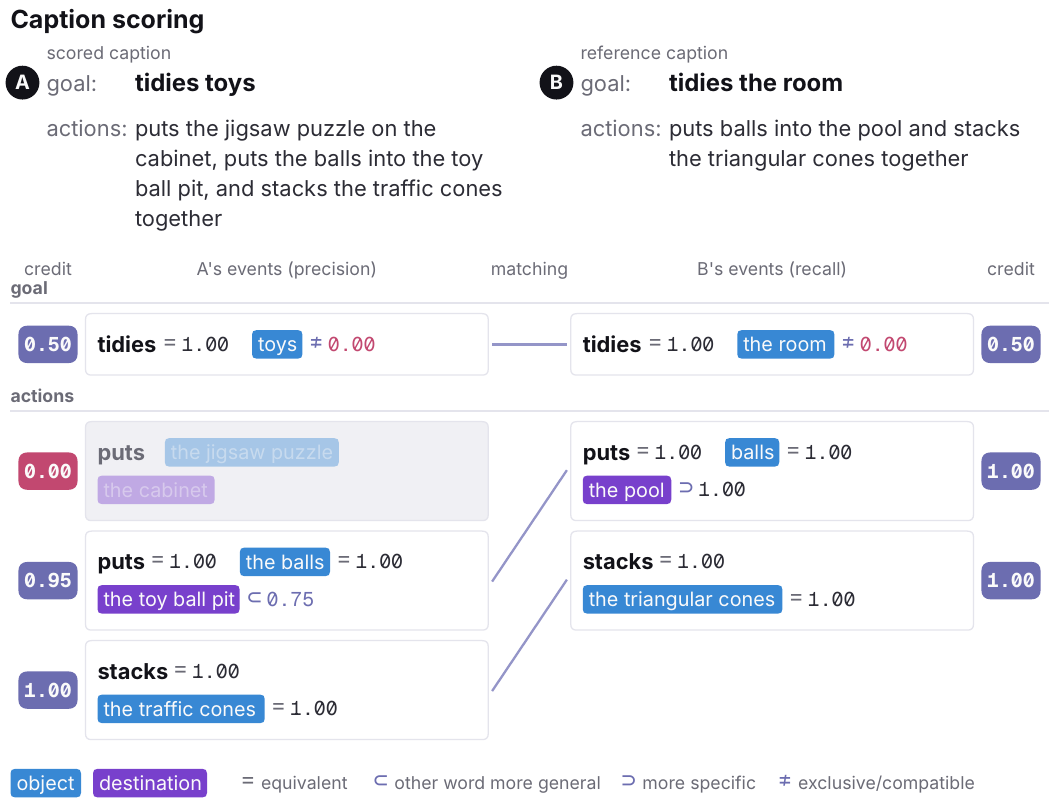}
    \caption{\textbf{Caption scoring.} Captions are split into events with roles and paired; three LLM judges assign each pair of phrases a relation (\cref{tab:relations}). Each event earns credit for the share of its content the other caption supports (\cref{eq:credit}): A's events give precision, B's recall.}
    \label{fig:captions}
\end{figure}

The temporal caption score measures how well a system's captions match the annotators' over the same time periods, on actions and the core objects being manipulated, while tolerating differences in granularity.

\textbf{Events and Pairing.}
An LLM decomposes each caption into \emph{events}, one per action, following event semantics~\cite{davidson1967logical,parsons1990events} and semantic role labeling~\cite{palmer2005proposition,kipper2008verbnet}. Each participant in an event is assigned a role: object, product, material, instrument, source, destination, or hand (example in App.~\ref{app:caption_supp}). To score one caption against another, we first find which of their events describe the same action. Events can match only if their segments overlap by more than half of the shorter one. For each such pair of segments, three LLM judges\footnote{A classifier decides confident cases before the panel votes (App.~\ref{app:judge_matching}).} link each event to the event on the other side that describes the same action, or to none. A link from either side forms a candidate pair.

\textbf{Relations.}
For each role in a candidate pair, each judge chooses one relation from \cref{tab:relations}, and the majority vote gives the label. The relations are inspired by natural logic~\cite{maccartney2009extended}, and the approach follows structured semantic matching~\cite{anderson2016spice} and event entailment~\cite{wang2024tarsier}.

\begin{table}[t]
\centering
\fontsize{7.4}{8.5}\selectfont\selectfont
\setlength{\tabcolsep}{0pt}
\begin{tabular*}{\linewidth}{@{\extracolsep{\fill}}llll@{}}
\toprule
$B$ relative to $A$ & Things & Actions & Credit \\
\midrule
Equivalent    & rag / cloth         & bore / puncture  & 1 \\
More specific & bowl / ceramic bowl & cleans / scrubs  & 1 \\
More general  & bowl / container    & wipes / cleans   & $k$ \\
Exclusive     & towel / dress       & cuts / folds     & 0\smash{$^\dagger$} \\
Opposite      & --                  & opens / closes   & 0\smash{$^\dagger$} \\
Compatible    & bottle / cleaner    & tighten / rotate & 0 \\
\bottomrule
\end{tabular*}
\caption{\textbf{Relations between paired phrases.} Examples are $A$\,/\,$B$. $^\dagger$On the action, the whole event scores 0. On a thing, only that role scores 0, unless two things swap roles (``cup on plate''\,/\,``plate on cup''), which zeroes the event.}
\label{tab:relations}
\end{table}

\textbf{Event credit.}
The credit event $A$ earns from event $B$, $c(A \mid B) \in [0,1]$, is the share of $A$'s content that $B$ supports (\cref{fig:captions}). Each role scores $k = 1$ if $B$'s phrase is equivalent or more specific, $k = \frac{\min(l_B,\, l_A - 1) + 1}{l_A + 1}$ if it is more general ($l_B > 0$), where $l$ is a phrase's specificity level (e.g.\ ``cut'' for ``dice'' keeps $0.8$; App.~\ref{app:levels}), and $0$ otherwise. Role scores combine as
\begin{equation}
c(A \mid B) = \frac{k_{\text{action}} + \bar{k}_{\text{core}} + \tfrac12\,\bar{k}_{\text{peripheral}}}{1 + [\text{core}] + \tfrac12\,[\text{peripheral}]},
\label{eq:credit}
\end{equation}
with $\bar{k}$ the mean over roles of each kind and $[\cdot]$ indicating that $A$ has one. The event scores 0 if the actions are exclusive or opposite, if two things swap roles, or if $B$ is too generic to identify the step.

\textbf{Precision, recall and $F$.}
A system $X$ is compared with each reference annotation $r \in \mathcal{R}$ separately, matching events one to one (except when a more general action credits multiple specific events; App.~\ref{app:judge_matching}). Precision averages each of $X$'s events over the references that overlap it, so an event earns credit in proportion to how many annotators state it:
\begin{equation}
P = \frac{1}{|E_X|}\sum_{e \in E_X} \frac{1}{|\mathcal{R}_e|}\sum_{r \in \mathcal{R}_e} c(e \mid r).
\end{equation}
Recall pools the events of all references and asks how many $X$ states, so a step described by many annotators counts many times:
\begin{equation}
R = \frac{\sum_{r \in \mathcal{R}} \sum_{f \in E_r} c(f \mid X)}{\sum_{r \in \mathcal{R}} |E_r|}.
\end{equation}
Here $E_X$ and $E_r$ are the events of $X$ and $r$, and $\mathcal{R}_e$ is the set of references whose segments overlap $e$. $P$ and $R$ are each averaged equally over clips, and $F$ is the harmonic mean of the two averages; on T1, goals and their respective actions are scored separately and averaged: $F = \tfrac12 F_{\text{goal}} + \tfrac12 F_{\text{actions}}$. Because the references disagree, no output can reach $F = 1$, so the \emph{temporal caption score} divides $F$ by a constructed ceiling annotation (App.~\ref{app:cap_ceiling}; scaled on T1 for the single-to-panel setting difference, leaving within-tier comparisons unchanged). Both agreement scores are thus scaled so that an empty output scores 0 and the reference ceiling or segmentation oracle scores 1.

\section{Experiments and Results}
\label{sec:experiments_results}

\providecommand{\ci}[1]{{\tiny$\pm$#1}}
\begin{table*}[t]
\centering
\setlength{\tabcolsep}{3pt}
\renewcommand{\arraystretch}{1.1}
\resizebox{0.75\textwidth}{!}{%
\begin{tabular}{@{}l*{10}{r}@{}}
\toprule
 & \multicolumn{4}{c}{Agreement score $\uparrow$}
 & \multicolumn{2}{c}{Controlled Experiments}
 & \multicolumn{2}{c}{Audited wrong (\%)$^\ddagger$ $\downarrow$}
 & \multicolumn{2}{c}{Shared omissions} \\
\cmidrule(lr){2-5}\cmidrule(lr){6-7}\cmidrule(lr){8-9}\cmidrule(l){10-11}
 & \multicolumn{1}{c}{Caption} & \multicolumn{1}{c}{P} & \multicolumn{1}{c}{R} & \multicolumn{1}{c}{Segm.} & \multicolumn{1}{c}{Given segment $\uparrow$} & \multicolumn{1}{c}{Loc. err (\%) $\downarrow$} & \multicolumn{1}{c}{Action} & \multicolumn{1}{c}{Object} & \multicolumn{1}{c}{w/ models} & \multicolumn{1}{c}{w/ annot.} \\
\midrule
\multicolumn{11}{@{}l}{\textit{T1: 87 clips, 25\,h, 10 annotators per clip.}} \\
\rowcolor{gray!12}
Annotators (held out) & 0.86\ci{.01} & 0.80\ci{.02} & 0.83\ci{.02} & 0.40\ci{.06} & 0.84$^\dagger$\ci{.02} & 2.2$^\dagger$\ci{.8} & 1.5\ci{1.1} & 1.1\ci{.8} & 0.07\ci{.00} & 0.11\ci{.00} \\
Gemini 4 Argon   & \textbf{0.72}\ci{.03} & 0.51\ci{.04} & 0.96\ci{.05} & 0.34\ci{.07} & \textbf{0.79}\ci{.03} & \textbf{5.5}\ci{2.5} & \textbf{4.7}\ci{2.0} & 3.3\ci{2.7} & 0.26\ci{.02} & 0.08\ci{.01} \\
GPT-6 Astra      & 0.71\ci{.03} & \textbf{0.56}\ci{.04} & 0.83\ci{.05} & 0.37\ci{.08} & 0.75\ci{.03} & 7.8\ci{3.0} & 6.6\ci{2.5} & \textbf{1.9}\ci{1.2} & 0.28\ci{.02} & 0.08\ci{.01} \\
GPT-6.1 Sol      & 0.70\ci{.03} & 0.54\ci{.04} & 0.84\ci{.05} & \textbf{0.39}\ci{.09} & 0.75\ci{.03} & 8.1\ci{2.5} & 6.3\ci{2.8} & \textbf{1.9}\ci{1.4} & 0.30\ci{.02} & 0.08\ci{.01} \\
Muse Wonder 1.0  & 0.69\ci{.03} & 0.50\ci{.04} & 0.89\ci{.05} & 0.37\ci{.09} & 0.70\ci{.03} & 10.2\ci{4.1} & 8.5\ci{3.5} & 3.0\ci{2.7} & 0.31\ci{.02} & 0.07\ci{.01} \\
Claude Fable 5.2 & 0.68\ci{.03} & 0.46\ci{.03} & \textbf{0.99}\ci{.04} & 0.29\ci{.09} & 0.72\ci{.04} & 9.7\ci{4.8} & 6.6\ci{2.8} & 3.8\ci{2.1} & 0.28\ci{.02} & 0.07\ci{.01} \\
Claude Opus 5.5  & 0.62\ci{.03} & 0.41\ci{.03} & 0.94\ci{.05} & 0.19\ci{.09} & 0.69\ci{.03} & 15.5\ci{5.2} & 11.7\ci{3.6} & 3.7\ci{1.9} & 0.28\ci{.02} & 0.07\ci{.01} \\
GPT-6 Luna       & 0.65\ci{.03} & 0.49\ci{.04} & 0.79\ci{.04} & 0.18\ci{.08} & 0.64\ci{.04} & 18.7\ci{12.5} & 9.0\ci{3.7} & 4.4\ci{2.4} & 0.24\ci{.02} & 0.07\ci{.01} \\
Grok 4.7         & 0.57\ci{.03} & 0.40\ci{.04} & 0.79\ci{.05} & $-$0.19\ci{.09} & 0.62\ci{.05} & 17.2\ci{10.5} & 16.0\ci{5.2} & 5.4\ci{3.3} & 0.23\ci{.02} & 0.06\ci{.01} \\
\addlinespace[4pt]
\multicolumn{11}{@{}l}{\textit{T2: 79 clips, 10\,h, 10 annotators per clip.}} \\
\rowcolor{gray!12}
Annotators (held out) & 0.87\ci{.01} & 0.83\ci{.01} & 0.92\ci{.02} & 0.50\ci{.03} & 0.84$^\dagger$\ci{.02} & 15.9$^\dagger$\ci{3.5} & 6.2\ci{2.0} & 3.0\ci{1.4} & 0.06\ci{.00} & 0.11\ci{.00} \\
Gemini 4 Argon   & 0.65\ci{.03} & \textbf{0.80}\ci{.03} & 0.55\ci{.04} & 0.32\ci{.03} & 0.63\ci{.03} & \textbf{17.7}\ci{3.3} & \textbf{8.7}\ci{2.9} & 6.2\ci{3.1} & 0.27\ci{.01} & 0.07\ci{.00} \\
GPT-6 Astra      & \textbf{0.66}\ci{.03} & 0.70\ci{.03} & \textbf{0.63}\ci{.04} & \textbf{0.41}\ci{.03} & 0.61\ci{.03} & 22.2\ci{5.0} & 10.4\ci{3.0} & \textbf{4.7}\ci{2.1} & 0.28\ci{.01} & 0.07\ci{.00} \\
GPT-6.1 Sol      & 0.64\ci{.03} & 0.67\ci{.03} & 0.60\ci{.04} & 0.38\ci{.03} & 0.58\ci{.03} & 22.6\ci{5.9} & 12.0\ci{3.6} & 6.7\ci{2.9} & 0.29\ci{.01} & 0.07\ci{.00} \\
Muse Wonder 1.0  & 0.45\ci{.04} & 0.75\ci{.03} & 0.33\ci{.04} & 0.19\ci{.03} & 0.49\ci{.03} & 46.1\ci{13.2} & 12.7\ci{3.3} & 6.9\ci{3.1} & 0.28\ci{.01} & 0.05\ci{.00} \\
Claude Fable 5.2 & 0.56\ci{.03} & 0.75\ci{.03} & 0.46\ci{.04} & 0.22\ci{.02} & 0.58\ci{.03} & 33.4\ci{10.9} & 11.3\ci{2.7} & 6.2\ci{2.4} & 0.29\ci{.01} & 0.06\ci{.00} \\
Claude Opus 5.5  & 0.46\ci{.03} & 0.60\ci{.04} & 0.38\ci{.04} & 0.18\ci{.02} & 0.51\ci{.03} & 46.7\ci{15.0} & 14.9\ci{3.9} & 5.7\ci{2.8} & 0.28\ci{.01} & 0.05\ci{.00} \\
GPT-6 Luna       & 0.39\ci{.03} & 0.60\ci{.03} & 0.30\ci{.03} & 0.17\ci{.02} & 0.40\ci{.03} & 96.2\ci{46.7} & 22.1\ci{4.5} & 14.5\ci{4.5} & 0.25\ci{.01} & 0.04\ci{.00} \\
Grok 4.7         & 0.31\ci{.03} & 0.35\ci{.03} & 0.28\ci{.03} & $-$0.10\ci{.04} & 0.42\ci{.03} & 100.2\ci{39.8} & 39.2\ci{6.2} & 23.5\ci{5.8} & 0.13\ci{.01} & 0.03\ci{.00} \\
NVIDIA Flora     & 0.58\ci{.03} & 0.55\ci{.03} & 0.62\ci{.04} & 0.21\ci{.04} & \textbf{0.64}\ci{.03} & -- & 15.2\ci{3.6} & 14.1\ci{4.1} & 0.14\ci{.01} & 0.06\ci{.00} \\
\bottomrule
\end{tabular}}
\caption{\textbf{Main results (high reasoning effort).} Shaded: annotators, scored against the other nine and averaged. Bold: best model. $\pm$: 95\% clip-bootstrap half-width (item-bootstrap for Audit). \textbf{Agreement score}: 0 = an empty output, 1 = the constructed ceiling or segmentation oracle (App.~\ref{app:seg_oracle},~\ref{app:cap_ceiling}); P and R divide by the ceiling's P and R without T1's setting factor ($\times1.06$); a negative segmentation score is worse than drawing no boundaries. \textbf{Controlled Experiments}: \emph{Given segment}: caption score for a given consensus segment (span-level scale, not directly comparable with Caption; App.~\ref{app:given}); \emph{Loc.}: median distance between the start and end of a segment located from one annotator's caption and those of the consensus segment, as \% of the median length of the queried segments (T1 145\,s, T2 3.4\,s). \textbf{Audit}: \% of events whose action, or whose object, raters judged wrong; an event can be both. \textbf{Shared omissions}: correlation of include\,/\,miss patterns, controlled for mention rate. T2 pools both hands. $^\dagger$: annotators were not prompted; their captions are scored the same way. $^\ddagger$: human audit covers low-effort outputs (App.~\ref{app:audit}). --: not applicable.}
\label{tab:main}
\end{table*}

\providecommand{\TBD}[1]{\textbf{[TBD#1]}}

\textbf{Setup.}
We evaluate eight VLMs from five vendors on T1 and T2, plus NVIDIA Flora on T2. Each model receives 640 px frames at 2 Hz (T1) and 3 Hz (T2); frame rate and effort are ablated in App.~\ref{app:pipeline}. We report main results\footnote{Main results are reported at high reasoning effort for all eight VLMs (NVIDIA Flora has a single setting; the human audit covers low-effort outputs). Varying effort changes the leading models' caption scores by at most .01 and does not close the gap to the annotators.} in \cref{tab:main} and the rest in App.~\ref{app:extended_results}.

\subsection{Agreement Scores}
\label{sec:main_results}
We score each annotator against the other nine, and each model against the same nine-annotator reference sets, so every system is evaluated under the same protocol.

\textbf{Temporal captioning.}
No model matches the average annotator on captioning. On T1, Gemini 4 Argon scored the highest (0.72), reaching 84\% of annotators' score (0.86). On T2 the gap widens: the best model, GPT-6 Astra, reaches 76\%, and two of the eight fall below 50\%. T2 asks for individual hand-object actions lasting a few seconds, which may demand finer perception than naming a higher-order goal. Model rankings also change between tiers: Muse Wonder 1.0 is near the best model on T1 but trails by .21 on T2. Caption and segmentation scores are only loosely related. Claude Fable 5.2 and Claude Opus 5.5 are within .10 of the best caption score on T1, yet far below the best models on segmentation.

\textbf{Segmentation.}
On T1, GPT-6.1 Sol (.39), Muse Wonder 1.0 (.37), GPT-6 Astra (.37), and Gemini 4 Argon (.34) fall within the annotators' 95\% confidence interval (.40), and paired tests cannot separate any of the four from annotators (App.~\ref{app:pipelines:winedge_control}). Across T1, the models produce 0.92--1.38$\times$ as many segments as the average annotator. The annotator score is itself only 40\% of the oracle score (App. \ref{app:seg_oracle}), and varies widely between annotators (\cref{sec:dataset_findings}). On T2, no model reaches the annotators.

\subsection{Error Analysis}
\label{sec:analysis}
We examine why model agreement trails annotators and use human studies to compare model and annotator behavior.

\textbf{Human correctness audit.} Trained raters separate from the annotators check around 5,800 T1 and 7,500 T2 low-effort caption events against the video for correctness, blind to the caption's source (App.~\ref{app:audit}). We find models make action or core object errors 2.9--7.6$\times$ more often than humans on T1 and 1.8--6.8$\times$ more often on T2 (Tab.~\ref{tab:main},~\ref{tab:audit_full}).

\textbf{Models misidentify verbs and omit relevant events.} On T1, models are verbose, achieving lower precision but often higher recall than annotators. Models state goals that no annotator describes: 10--27\% of their goals earn no credit from any reference, against 7\% of an annotator's (App.~\ref{app:zero_reference_credit}), and make 5.6$\times$ errors on verbs and 3$\times$ on objects compared to humans. On T2, models miss actions humans describe, achieving lower recall than annotators with high variance between models. Five models describe only half to three quarters as many actions as an annotator; across all models, error rates are 2.6$\times$ higher on verbs and 3.4$\times$ higher on objects than for humans. Even the best models (GPT-6 Astra, GPT-6.1 Sol) describe as many actions as annotators, but match far fewer of the annotators' actions.  Muse Wonder 1.0, for example, is more precise than Astra, the best model, but describes half as many actions and recalls half as much.

\begin{figure}
    \centering
    \includegraphics[width=1.0\linewidth]{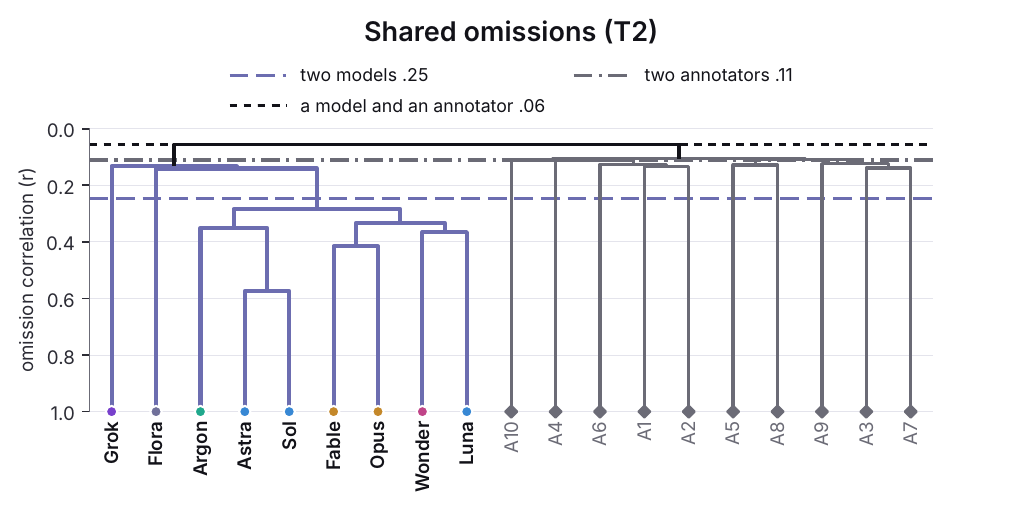}
\caption{\textbf{Models omit what other models omit (T2).} Two systems, or groups of systems, are joined at their average omission correlation: the lower the join, the more omissions they share. Models (indigo) join one another well below where annotators (grey) do, and the two groups meet only near 0. Horizontal lines: mean for each kind of pair.}
\label{fig:agree_tree_t2}
\end{figure}

\textbf{Shared omissions.} Do models overlook the same events? For each pair of systems, we correlate which of the annotators' events each one includes or misses, controlling for how often annotators mention the event \cite{geirhos2020beyond}. Models share far more misses with each other than with annotators (.27 vs.\ .07 on T1, .25 vs.\ .06 on T2), or than annotators share among themselves (.11), and models from the same vendor share more still (Fig.~\ref{fig:agree_tree_t2}). This holds for every model and is not fully explained by the shared pipeline (App.~\ref{app:omission_clusters}). Models therefore have common blind spots. On T2, 12\% of the actions most annotators describe are omitted by all nine models, so captions produced by models without human review would systematically miss them.

\textbf{Content given the segment.}
To separate content from segmentation, we give each model the boundaries of \emph{consensus segments}, segments which are agreed upon by a majority of annotators, and ask for its caption. In the low-effort paired comparison, giving the segment boundaries improves every model on T1, while on T2 it helps the weaker segmenters and slightly lowers the three best (App.~\ref{app:given}), and no model reaches the human level at either effort. The gap is thus in what models describe and not only in where they cut, consistent with the human audit findings.

\textbf{Timing.}
Conversely, we give each model an annotator's caption of a consensus segment and ask when it occurs (App.~\ref{app:loc}); a held-out annotator's own segment is scored the same way. All models are behind annotators
on both tiers (Table~\ref{tab:main}, Loc.), especially on T2, where segments are seconds long. The best model's boundaries are off by about a fifth of a typical action, and the weakest by more than a full action. This agrees with reports that precise localization remains hard for VLMs~\cite{liu2024etbench,yin2026,macrodata2026wgo}.

\textbf{Across environments.}
After controlling for annotator agreement on each clip, we find no reliable environment effect on model difficulty (T1 $p = .06$, T2 $p = .39$), and no model is a specialist: among the eight general-purpose models, Argon, Astra, and Sol rank in the top three in eight of nine T2 environments with at least four clips (Fig.~\ref{fig:t2_caption_environments}, App.~\ref{app:caption_environments}).

\subsection{Validation of the Agreement Scores}
\label{sec:validation}

\textbf{Captions.}
A robust caption metric should ignore meaning-preserving rewording and penalize wrong content. We edit T1 and T2 annotations in 20 ways whose expected effect on the score is known, and score the results with our metric and nine existing metrics (App.~\ref{app:judge_perturb}). Only our score responds correctly to all 20 edits. Rewording leaves it unchanged but lowers $n$-gram metrics by 24--63\%, a wrong action lowers it by 61\% but embedding metrics by at most 4\%, and a more vague description lowers its recall but not its precision. Our metric also does not significantly favor the vendors of its judge models (at most 0.8\% of the annotator score
on T1 with a single judge in place of the vote, App.~\ref{app:judge_dependence}).

The strongest alternative is an LLM that rates a caption against the references in a single call. We find that such judges are less sensitive to wrong content, change with the order of the references, and depend on the
judge model, favoring the models of the judge's own vendor. This is consistent with the biases reported for LLM
judges~\cite{zheng2023judging,wang2024fair,panickssery2024llm,yang2026omnicapbench}. Our score is substantially less affected in each respect (App.~\ref{app:judge_perturb}).

\textbf{Human judgments.}
The caption score never sees the video, yet events that receive more credit are more often judged correct in the
audit of Sec.~\ref{sec:analysis} (AUC 0.73 on T1 and 0.72 on T2). On pairs of events where our score and an embedding metric disagree strongly, raters who label how the actions and objects relate side with our score on 71--81\% of cases. Against a holistic LLM judge the split is closer to even (58--62\%; App.~\ref{app:disagreement_study}).

\textbf{Segmentation.}
A segmentation metric should not reward drawing more boundaries. Under our score, adding the boundaries that only a minority of annotators draw removes 86\% of an annotation's advantage over random boundaries. Under boundary $F_1$, in contrast, the highest score on the clips where annotators agree least is obtained with 1.38$\times$ as many
boundaries as the annotators draw (App.~\ref{app:seg_metric:precedents}).

\subsection{Value of Multiple References}
\label{sec:stability}
\begin{figure}[t]
  \centering
  \includegraphics[width=\linewidth]{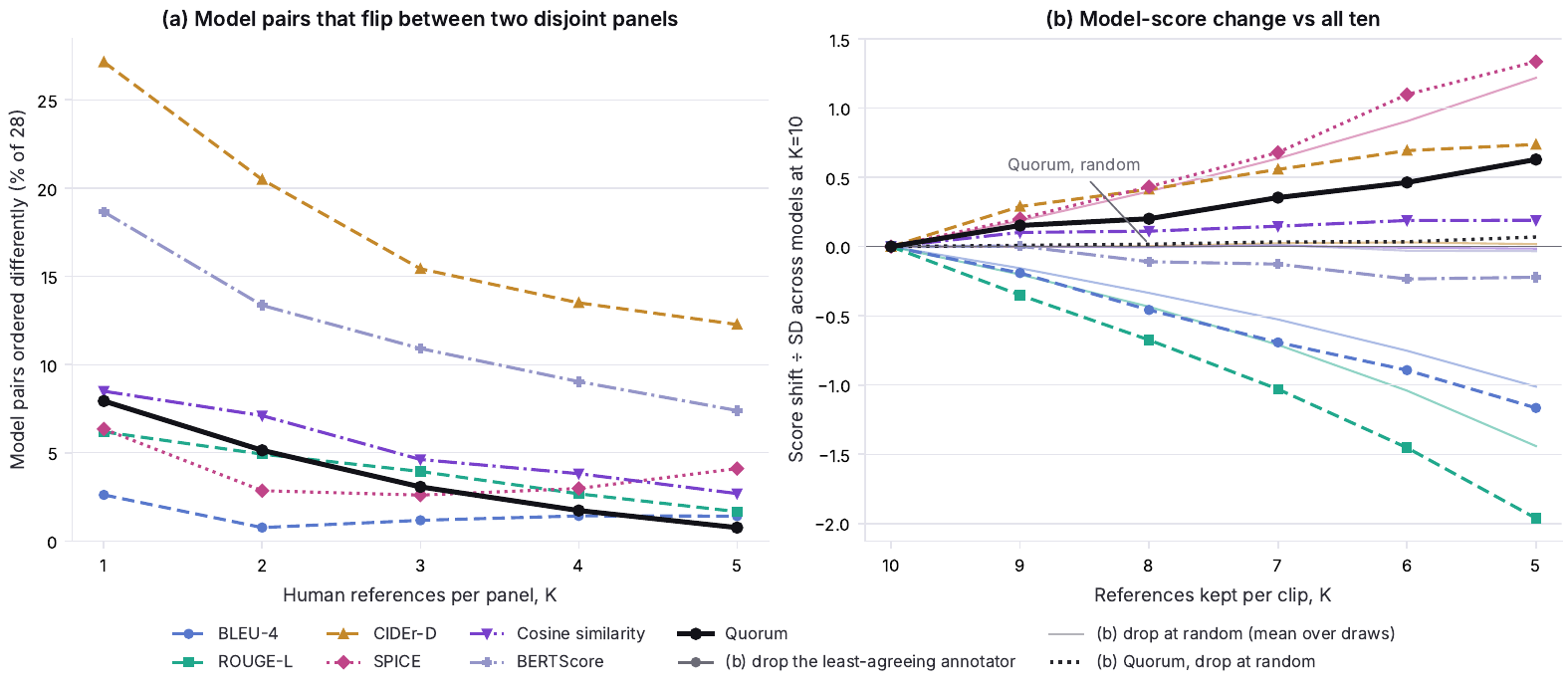}
  \caption{\textbf{Ranking stability and consensus sensitivity (T1).} (a) Pairwise model ranking flip rate between two disjoint $K$-annotator panels; lower is better. (b) Mean model-score shift from $K{=}10$ (in between-model SDs) when removing the least-agreeing annotator (markers) vs.\ a random annotator (thin lines; dotted: Quorum). Consensus sensitivity appears as the vertical gap between the two curves (App.~\ref{app:topk}).}
  \label{fig:stability} 
\end{figure}

\textbf{Ranking stability.} We split ten annotators into two disjoint panels of $K$ references and count the pairs of systems that the two panels order differently (Fig.~\ref{fig:stability}a). With a single reference, which annotator is drawn changes the order of up to 27\% of model pairs and 25--36\% of caption pairs within a clip, depending on
the metric. Adding references reduces both. Every metric flips fewer model pairs at $K=5$ than at $K=1$ on T1, while four of seven do on T2. Flip rates from ranking captions still improve at $K=5$, so judging individual captions needs more references than ranking models. Not all metrics benefit from more references. BLEU-4 and SPICE stop improving after $K=2$, whereas the agreement score falls to 3.0\% of model pairs on T1 at $K = 3$ and 0.8\% at $K = 5$, and to none on T2 from $K = 3$ (App.~\ref{app:ranking_exp}).

\textbf{Consensus.} Several references show which content the annotators agree on, which a single reference cannot. We remove from each clip either the annotator who agrees least with the others, chosen by an independent LLM judge, or a random annotator. Removing the least-agreeing annotator yields higher model scores under the agreement score and CIDEr-D than removing a random annotator (Fig.~\ref{fig:stability}b), while other metrics change little or decrease (ROUGE-L); on T2 the gap is small for all metrics. Two metrics that weight content by how many references contain it are thus sensitive to what annotators agree on, not only to how many references there are.

\section{Conclusion}
\label{sec:conclusion}

We introduce Quorum, a benchmark for temporal video captioning with ten independent annotations per clip at two levels of granularity. Quorum's ten references show how wide the human range is, and that a single reference is not enough for reliable evaluations. We find that models more often name the wrong action or object and include content that annotators do not describe. They often omit the same events as one another, so captions drafted or verified by a model are likely to inherit these omissions. We release a multi-reference benchmark with the annotations, metric, and leaderboard to measure progress on temporal captioning and motivate multi-reference evaluation wherever the ground truth may be ambiguous.

\textbf{Limitations.}
Quorum measures agreement with annotators following a guideline, not correctness. Annotators can make errors as well, which may penalize a correct caption. We selected clips whose model-drafted annotation was heavily edited to find footage that is hard to annotate automatically. GPT-6.1 Sol and Gemini 4 Argon, which were used to judge captions, are also evaluated; we find self-preference is small (App.~\ref{app:judge_limits}).

\newpage
\section*{Acknowledgments}
We used Claude and ChatGPT to review the text for clarity, help implement experiment and plotting code, and check citations. All LLM-generated text, code, and citations were verified by the authors, who take full responsibility for the paper's content. LLMs were not used for idea generation.

LLMs were also used within the benchmark curation and evaluation pipeline: an earlier VLM outside the evaluated models was used to draft initial captions for difficulty-based clip selection (App.~\ref{app:data_curation}); translation of annotations from Chinese to English used Claude Sonnet 5.5 and GPT-6.1 Sol with human review (App.~\ref{app:translation}); and our temporal caption metric uses Claude Sonnet 5.5 for event extraction and Jev (\texttt{jev-1.14}, TypeSafe) backed by a three-model vote of Claude Sonnet 5.5, GPT-6.1 Sol, and Gemini 4 Argon for event matching and relation judging (App.~\ref{app:caption_supp}).

{
    \small
    \bibliographystyle{ieeenat_fullname}
    \bibliography{main}
}

\onecolumn
\setcounter{page}{1}
\begin{center}
    \Large
    \textbf{\thetitle}\\
    \vspace{0.5em}Supplementary Material\\
    \vspace{1.0em}
\end{center}
\suppressfloats[t]
\appendix

\etocdepthtag.toc{mtappendix}
\etocsettagdepth{mtmain}{none}
\etocsettagdepth{mtappendix}{subsection}
\etocsettocstyle{\subsection*{Contents}}{}
{\renewcommand*\numberline[1]{#1\hskip 1em}\tableofcontents}
\section{Related Works Comparison}
\label{app:related_works}

\subsection{Datasets with timed or multi-annotator references}
\label{app:datasets_comparison}

\begin{table}[H]
\centering
\footnotesize
\setlength{\tabcolsep}{5pt}
\renewcommand{\arraystretch}{1.05}
\resizebox{\linewidth}{!}{%
\begin{tabular}{@{}llrcclc@{}}
\toprule
Dataset & Domain & Hours & Segments & Captions & Independent annotations / clip & Granularities \\
\midrule
\multicolumn{7}{@{}l}{\emph{Annotator segments and captions}} \\
YouCook2~\cite{zhou2018youcook2} & cooking, web & 176 & \cmark & free text & 1$^{a}$ & 1 \\
ActivityNet Captions~\cite{krishna2017dense} & open, web & 849 & \cmark & free text & 2 (val/test), pooled$^{g}$ & 1 \\
DiDeMo~\cite{hendricks2017didemo} & open, web & -- & \cmark & free text & 1 description, 4 localizations$^{n}$ & 1 \\
EPIC-KITCHENS-100~\cite{damen2022epic100} & kitchens, ego & 100 & \cmark & free text & 1$^{b}$ & 1 \\
HD-EPIC~\cite{perrett2025hdepic} & kitchens, ego & 41 & \cmark & free text & $\geq$3 $\rightarrow$ 2, merged$^{d}$ & 2 \\
PLM-VideoBench~\cite{cho2025plm} & mixed & -- & \cmark & free text & 1$^{a}$ & 1 \\
WGO-Bench~\cite{wgobench} & manipulation, ego+robot & 1.2 & \cmark & free text & 1$^{f}$ & 1 \\
ViTT~\cite{huang2020vitt} & instructional, web & -- & \cmark$^{m}$ & 3-word tags & 1; 3 on 1,368 videos; up to 6 on 276; separate & 1 \\
Ego-Exo4D keysteps~\cite{egoexo4d} & skilled, ego+exo & 1,286$^{k}$ & \cmark & label + free text & 1$^{f}$ & 1 \\
Goal-Step~\cite{song2023goalstep} & procedural, ego & 368$^{h}$ & \cmark & label + free text & 1$^{f}$ & 3 \\
IndEgo~\cite{indego2025} & industrial, ego & 197 & \cmark & label + free text & 1$^{e}$ & 2 \\
EgoHome~\cite{perceptron2026egohome} & household, ego & 2.0 & \cmark & label + free text & 1$^{s}$ & 2 \\
COIN~\cite{tang2019coin} & instructional, web & 476 & \cmark & closed vocabulary & 1$^{a}$ & 1 \\
CrossTask~\cite{zhukov2019crosstask} & instructional, web & 212 & \cmark & closed vocabulary & 1$^{f}$ & 1 \\
Hier.\ Breakfast~\cite{morais2020hierbreakfast} & cooking, exo & 77 & \cmark & closed vocabulary & 1$^{a}$ & 2 \\
Assembly101~\cite{sener2022assembly101} & assembly, ego+exo & 513 (12 views) & \cmark & closed vocabulary & 1$^{f}$ & 2 \\
FineGym~\cite{shao2020finegym} & gymnastics, web & 708 & \cmark & closed vocabulary & 1$^{a}$ & 2 \\
\midrule
\multicolumn{7}{@{}l}{\emph{Annotator captions but does not segment}} \\
Ego4D narrations~\cite{grauman2022ego4d} & daily life, ego & 3,670 & \xmark$^{p}$ & free text & 2, separate & 1 \\
Ego-Exo4D descriptions~\cite{egoexo4d} & skilled, ego+exo & 1,286 & \xmark$^{p}$ & free text & 2$^{c}$, separate & 1 \\
TACoS~\cite{regneri2013grounding} & cooking, lab & $\approx$10 & \xmark$^{p,j}$ & free text & 20, separate & 1 \\
Video ReCap summaries~\cite{islam2024videorecap} & daily life, ego & -- & \xmark$^{i}$ & free text & multiple$^{i}$ & 3 \\
TACoS Multi-Level~\cite{senina2014tacosml} & cooking, lab & $\approx$10 & \xmark$^{l}$ & free text & $\approx$20, separate & 3 \\
FIOVA~\cite{hu2025fiova} & open, web & $\approx$28 & \xmark & free text & 5, GPT-fused & 1 \\
\midrule
\multicolumn{7}{@{}l}{\emph{Annotator segments but does not caption}} \\
Kinetics-GEBD~\cite{shou2021generic} & open, web & $\approx$152 & \cmark$^{q}$ & \xmark & 3--5, best match & 1 \\
TVSum~\cite{song2015tvsum} & open, web & 3.5 & \cmark$^{r}$ & \xmark & 20, averaged & 1 \\
\midrule
\textbf{Quorum} (ours) & in-the-wild, ego & 25 (T1), 10 (T2) & \cmark & free text & \textbf{10, separate} & 2 \\
\bottomrule
\end{tabular}}
\caption{\textbf{Datasets with timed or multi-annotator references.}
\emph{Segments}: the annotator chooses where segments start and end (granularity and placement).
\emph{Captions}: the annotator writes text for each segment (coverage and semantics), as free text, labels from a closed vocabulary, or both; a closed vocabulary fixes what can be said, so those rows exercise granularity and placement only. Rows within the first group are ordered free text, label with free text, closed vocabulary.
\emph{Independent annotations / clip}: annotations of the same video that are released, and how they are combined for evaluation where more than one exists.
\emph{Granularities}: temporal levels annotated.
Hours marked $\approx$ are derived from published clip counts and lengths; ``--'' means not stated.
$^{a}$Additional annotators verified, refined or reconciled the record into one.
$^{b}$Five workers per segment; the best-agreeing annotator's segment is kept, merged by union with its closest partner when their IoU exceeds 0.5.
$^{c}$Many videos, not all.
$^{d}$Segments primed by the participant's narration; a best-pair union rule similar to that of EPIC-KITCHENS.
$^{e}$Up to three annotators on a 3\,h subset.
$^{f}$One annotation released; annotators per video not stated.
$^{g}$The official evaluation pools matches against both reference sets per video.
$^{h}$Videos with step labels; step and substep segments total 430\,h, and goal labels alone cover 2,807\,h.
$^{i}$The summaries describe whole videos and were written from model-generated captions; the paper says a video typically has multiple summaries but gives no count. The timed clip and segment captions underneath come from Ego4D.
$^{j}$Pause times were later snapped to a fixed low-level segmentation.
$^{k}$Whole dataset; keysteps are annotated on the procedural subset.
$^{l}$Three levels of detail, written without aligning sentences to the video.
$^{m}$Start times only, with transcript sentence starts shown as suggestions; a segment ends where the next begins.
$^{n}$Three validators localize each description in addition to its author; a prediction is scored against each and the best three-of-four average is taken.
$^{p}$The annotator pauses to write each sentence and the pause time is recorded; the annotator marks no start or end.
$^{q}$Event boundaries only; videos with at least three of the five assigned annotations are kept.
$^{r}$Uniform 2\,s shots scored for importance.
$^{s}$Labels drafted by a model, then corrected by annotators and reviewed by the authors; one annotation released.}
\label{tab:datasets_comparison}
\end{table}

Table~\ref{tab:datasets_comparison} groups prior datasets by whether the annotator chooses the segments, writes the captions, or both.
Where the annotator does both, no dataset releases more than two annotations of a clip over the full dataset.
Where several annotators worked on a clip, their work was verified, refined or merged into a single record~\cite{zhou2018youcook2,tang2019coin,perrett2025hdepic,morais2020hierbreakfast}.
ActivityNet Captions~\cite{krishna2017dense} provides two on its validation and test splits, and DiDeMo~\cite{hendricks2017didemo} provides four placements of a single description.
The exception is ViTT~\cite{huang2020vitt}, discussed below.
Larger populations exist only where the annotator does one of the two: twenty pause-timed descriptions per video in TACoS~\cite{regneri2013grounding}, several whole-video descriptions per video in FIOVA and TACoS Multi-Level~\cite{hu2025fiova,senina2014tacosml}, and three to twenty timelines without text in Kinetics-GEBD and TVSum~\cite{shou2021generic,song2015tvsum}.
Quorum provides ten independent annotations of every clip that both segment and caption, at two granularities.

\paragraph{ViTT.}
ViTT~\cite{huang2020vitt} is the only prior dataset that releases more than two independent segmentations with captions of a video; IndEgo reports agreement among up to three annotators on a 3\,h subset~\cite{indego2025}.
Of its 8,169 instructional web videos, 5,840 were annotated once and 2,329 two or more times, among them 1,368 three times and 276 more than three, and 12,461 annotation sets are released.
The repeated annotations were collected to study variation among annotators, and three aspects of the protocol limit what they can show.
Annotators marked only the start time of each step, with the sentence boundaries of an automatic transcript shown as suggested starts, so selection was primed and segment ends were never placed.
Captions average 2.97 words, and a fifth are a single word.
Agreement was estimated only on segments whose start two annotators had chosen identically, by scoring one tag against the other with n-gram metrics.
The authors note that agreement over whole timelines is not straightforward to compute.
Models are evaluated against one reference caption per segment.
ViTT thus records that annotators disagree; it does not measure the disagreement per decision or score models against it.

\subsection{Multi-reference and claim-level evaluation}
\label{app:eval_comparison}

\paragraph{Multi-reference metrics.}
BLEU~\cite{papineni2002bleu} clips the count of each candidate n-gram at its maximum count in any one reference, so a match with any reference earns full credit.
HyTER~\cite{dreyer2012hyter} encodes the space of equivalent translations as networks and scores a system by its distance to the nearest one.
Pyramid~\cite{nenkova2004evaluating,nenkova2007pyramid} instead weights each content unit by the number of human summaries that express it.

\paragraph{Limits of a single reference.}
Work in machine translation and summarization documents three limits of a single reference.
It carries one style of writing and biases judges toward its wording~\cite{freitag2020bleu,fomicheva2016reference}.
It can be worse than the systems it evaluates~\cite{zhang2024benchmarking}, and metrics computed against it can rank lowest the system that readers prefer~\cite{goyal2022news}.
When it is produced by correcting a machine draft, it is simpler and more uniform than a translation written from scratch~\cite{toral2019postediting}.
Adding references in the same style does not improve agreement with human judgment; a reference in a different style does~\cite{freitag2020bleu}.

\paragraph{Claim-level video metrics and LLM judges.}
Claim-level evaluation has been extended to video through event entailment, question answering and key-point matching~\cite{wang2024tarsier,chai2024auroracap,wang2026capquiz,yu2025mctsvcb,hu2025fiova}.
Most of these metrics leave the scoring policy to an LLM judge.
LLM judgments shift with the order~\cite{zheng2023judging,wang2024fair,shi2025judging} and length~\cite{dubois2024length} of the answers and favor the judge's own outputs~\cite{panickssery2024llm}, which makes them unreliable for holistic scoring~\cite{ye2025justice,yang2026omnicapbench}.

\newpage

\section{Detailed data curation pipeline}
\label{app:data_curation}
\begin{figure*}[ht]
    \centering
    \includegraphics[width=\textwidth]{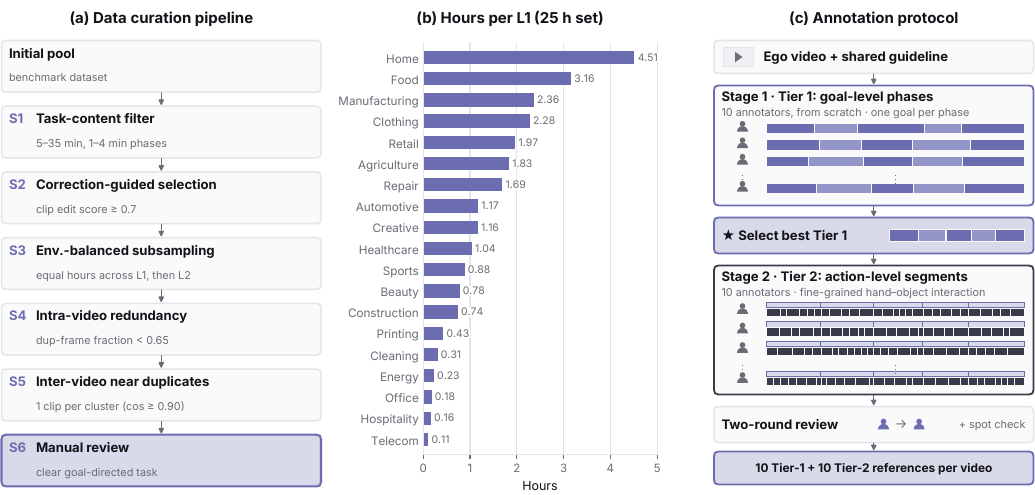}
    \caption{\textbf{Dataset construction.}
\textbf{(a)}~Six-stage curation. \textbf{(b)}~Hours per L1 environment.
\textbf{(c)}~Two-stage annotation: ten independent T1 annotations, then ten T2
annotations within the selected best T1, each followed by two-round review.}
    \label{fig:data_overview}
\end{figure*}
The source pool follows a hierarchical environment taxonomy, where L1 represents broad environment types and L2 represents finer-grained venue types. The final dataset spans 19 L1 environments grouped into four broader categories. We construct a 25 hour golden dataset with a six-stage pipeline shown in Fig. \ref{fig:data_overview}. 

\textbf{Stage 1: Task-content and usable-coverage filtering.} We choose clips with durations of 5--35 minutes, more than 2 annotated T1 phases, an average phase duration of 1--4 minutes, and more than 70$\%$ of the clip duration covered by task-directed (non-Idle) T1 phases. These constraints help prevent highly fragmented or prolonged activities and reduce the proportion of videos dominated by irrelevant content.

\textbf{Stage 2: Correction-guided selection.} To enrich the benchmark with challenging examples, we measure the clip edit score between an initial draft caption produced by a VLM (which is not among the models evaluated on this benchmark) and their human-corrected counterparts. For each clip, we average character-level edit distance and content-word Jaccard distance of each T1 pair as the edit distance and then aggregate the distance across phases with duration-based weights as the clip edit score, $E$. Clips with $E$ over 0.7 are kept. The captions generated during this stage are never used outside of dataset selection.

\textbf{Stage 3: Environment-balanced subsampling.} We target approximately equal hours across L1 environment types and then water-fill across L2 venue types within each L1, prioritizing clips with higher edit scores. Sampling stops once a fixed hour budget is reached. The final distribution shown in Fig. \ref{fig:data_overview} reflects additional redundancy filtering and manual review in Stages 4--6, which may alter the balance achieved during subsampling.

\textbf{Stage 4: Intra-video redundancy.} To reduce visually repetitive content while preserving meaningful task variations, we sample frames at 0.5 Hz and extract embeddings using SigLIP2-Large \cite{tschannen2025siglip}. The sampling rate balances computational efficiency and temporal coverage. 
We compute each clip's duplicate-frame fraction as the proportion of frame pairs with cosine similarity above 0.90, using a high similarity threshold to identify near-identical visual content. 
We discard clips with a duplicate fraction exceeding 0.65, allowing moderate visual repetition that naturally occurs during goal-directed activities while filtering clips dominated by redundant content.

\textbf{Stage 5: Inter-video near duplicates.} 
Although Stage 3 balances the dataset across L1 and L2 categories, clips within the same category may still exhibit substantial visual redundancy. 
For example, multiple clips recorded in similar kitchen environments may capture nearly identical activities from similar viewpoints. 
To further improve visual diversity, we average frame embeddings to obtain a clip-level representation and apply average-linkage agglomerative clustering with a cosine similarity threshold of 0.90. We retain only the most central clip from each cluster.

\textbf{Stage 6: Manual review.} The automatic filters cannot judge whether a video actually shows a clear, goal-directed task. Reviewers manually inspected all remaining candidates and removed clips with ambiguous task goals or poor egocentric viewpoints.

\textbf{T2 subset.} We select 10.5 hours for T2 annotation from 79 of the 87 T1 clips, which contain 22.7 hours of video in total. For each selected clip, we annotate one continuous interval bounded by the phase boundaries of the T1 annotation whose average segmentation and caption score is the highest, scored against the other 9. T2 annotators receive these T1 phases as fixed context. The intervals are manually selected to maximize task diversity within a fixed annotation budget, with each phase contributing at most 180 seconds to the selection criterion and repeated goals receiving lower weights. The remaining eight T1 clips are not included in the T2 subset.

\section{Annotation workflow}
\label{app:ann_sop}

Every video passes through four stages during our annotation workflow---annotation, two rounds of review plus an independent spot check, automated quality control, and back-translation.

In total around 7,700 annotation hours (including review hours) went into creating T1 and T2 data, involving over 200 annotators and reviewers across both tiers. We set up strict guidelines to ensure review integrity: reviewers were never allowed to review their own annotations, and every annotation was reviewed by at least two people other than the original annotator.

\subsection{Annotation Procedure}
\label{app:annotation}
\label{app:annotation_sop}

All annotators and reviewers were trained on a single fixed written annotation guideline, frozen before benchmark annotation began. Each annotation was written from an empty timeline by an annotator who saw neither a model draft nor another annotation of the same tier (\cref{app:data_curation}). Differences between annotations therefore reflect annotator judgment rather than differences in instructions. The annotation guideline is summarized here.

\paragraph{Annotation guideline.}
The annotation guideline is organized in two tiers that correspond to the two annotation layers
of the dataset.
\begin{itemize}
  \item \textbf{T1 (goal-level phases).} Each video is partitioned into
  contiguous phases, each corresponding to a single visible goal, and each
  phase receives a short goal-oriented summary written in a fixed template
  that states the goal and only the actions, tools, and objects necessary to
  achieve it.
  \item \textbf{T2 (hand-object-interaction segments).} Each video is partitioned into
  short segments, and each segment receives a description of the form
  \emph{hand + action + object}, naming the tool when one is used.
\end{itemize}

\paragraph{Governing principles.}
Both tiers share the same core principles. (i)~\emph{Visibility}: only what
is observable in the frame is annotated; goals must be verifiable on screen,
and speculation about purpose, intent, or off-screen events is prohibited.
(ii)~\emph{Specificity}: objects are named concretely; generic category words
are disallowed when the object is identifiable, and a fixed fallback
convention is used when it is not. (iii)~\emph{Necessity}: descriptions
include only the elements required to characterize the T1 goal or the
T2 action, and omit incidental motions. (iv)~\emph{Completeness}:
segments cover the entire annotated interval with no gaps or overlaps, and intervals
without task-directed activity are explicitly labeled as idle according to
tier-specific minimum-duration thresholds. (v)~\emph{Consistency}: The annotation guideline specifies the approximate segmentation granularity of each tier, the handling of repeated and interleaved actions, and the treatment of non-task behavior, other people in frame, and failed actions. These rules establish consistent annotation criteria while allowing legitimate differences in annotator judgment.

\paragraph{Annotator training and versioning.}
Annotators completed structured training on the tier-specific rules before starting, and the final guideline was frozen and unchanged across all 25 hours of T1 and 10 hours of T2. The condensed guidelines supplied as verbatim model prompts are in \cref{app:prompts}.

\begin{table}
  \caption{Structure of the shared annotation guideline.}
  \label{tab:sop_params}
  \centering
  \begin{tabular}{@{}lll@{}}
    \toprule
     & Tier~1 & Tier~2 \\
    \midrule
    Unit & goal & hand action \\
    Subject & wearer & hand(s) \\
    Text & goal + actions & hand + verb + object \\
    Granularity & coarse & fine \\
    Intent & no speculation & prohibited \\
    \bottomrule
  \end{tabular}
\end{table}

\subsection{Human Review}
\label{app:human_review}
Every benchmark annotation passed two rounds of human review before acceptance. Reviewers were prohibited from reviewing their own annotations and could either return an annotation for revision when it contained substantial guideline errors or correct minor deviations directly.

\paragraph{Reviewer overlap.} Every annotation was written independently (\cref{app:annotation}), but review was carried out by a smaller pool than annotation (on T1, 18.5\% of pairs of annotations of the same clip shared a first reviewer and 24.5\% shared a second reviewer; on T2, the ten annotations of every clip had ten distinct annotators and ten distinct first reviewers). We measure whether shared review makes annotations more alike. On T1, two annotations of a clip with the same first reviewer agree at a raw caption $F$ of 0.52 and a boundary F1 of 0.53 (5\,s tolerance), compared to 0.47 and 0.46 for pairs with different first reviewers. Within clips the differences are 0.04 and 0.06 ($p < 0.001$, permuting first-reviewer IDs over the ten annotations of each clip), and pairs that share a second reviewer show the same difference in caption $F$ (0.53 and 0.47). Because reviewers were not assigned at random, this observational difference may reflect reviewer edits or shared style, and it is small relative to overall disagreement (0.47 for different-reviewer pairs). Shared review would be expected to make annotations more alike, so the variation reported in \cref{sec:dataset_findings} is, if anything, underestimated. The effect on the annotator baseline of \cref{tab:main} is also small: scoring each annotator against only references with a different first reviewer changes raw caption $F$ from 0.502 to 0.498, and to 0.494 when references sharing a second reviewer are excluded (0.86 and 0.85 on the scale of \cref{tab:main}, with the ceiling unchanged).

\section{Quality control}
\label{app:data_qc}
\begin{figure}
    \centering
    \includegraphics[width=1\linewidth]{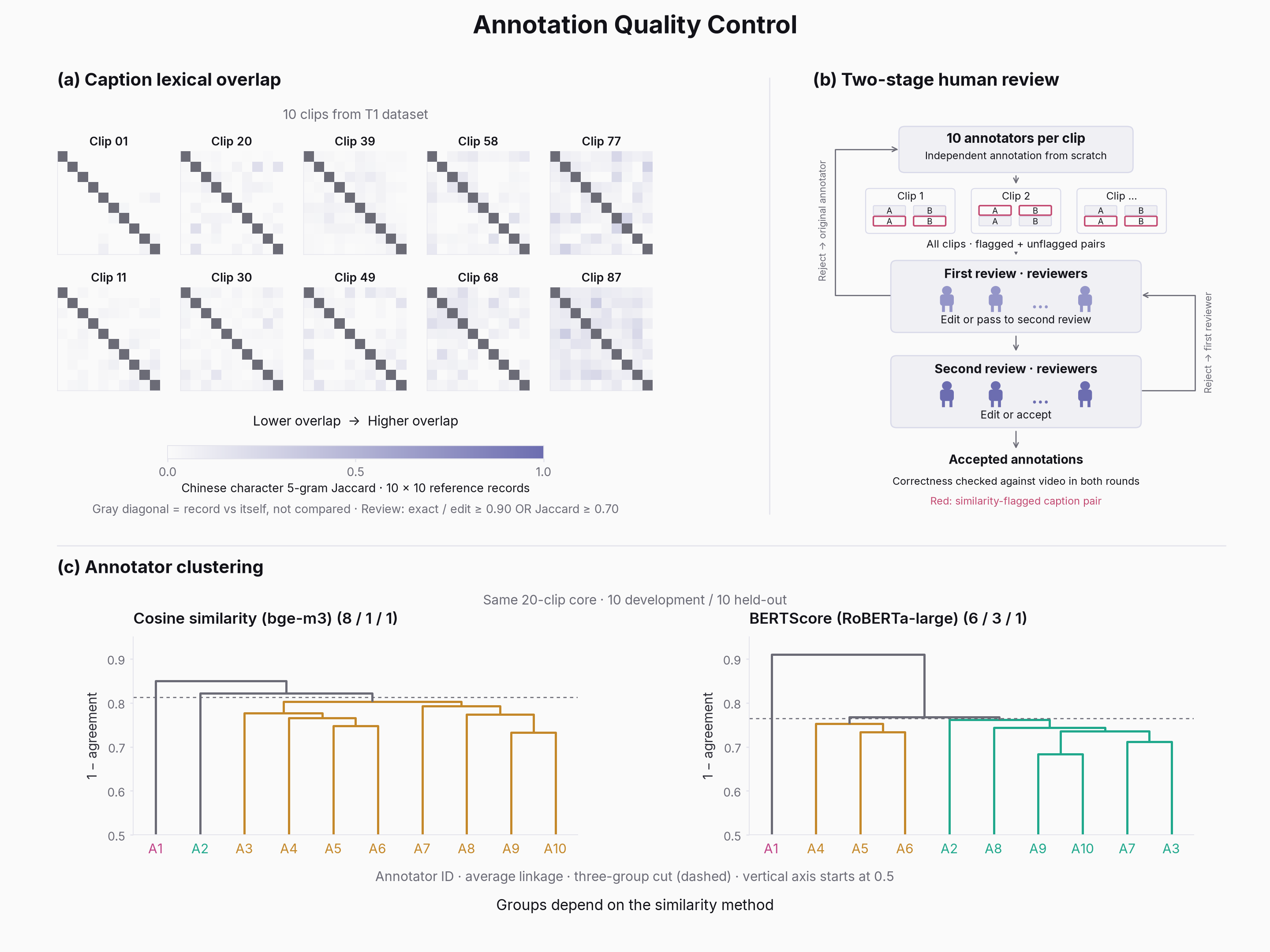}
    \caption{Steps in our automatic quality control. (a) Each clip displays a heatmap of similar human captions using 5-gram Jaccard similarity in the annotators' original Chinese. (b) Two-stage human review repeated when flagged. (c) Clustering analysis of annotators' captions based on cosine similarity and BERTScore of final data (pseudonymous annotator IDs A1--A10). We flag consistent clustering across cosine similarity and BERTScore and return flagged items to human review.}
    \label{fig:e0_reference_integrity}
\end{figure}

Reviewers correct guideline violations and factual errors. Because these corrections could make annotations of the same clip more alike than the video warrants (measured in \cref{app:human_review}), we flag near-identical captions and segmentations across annotators, after each round of human review has completed, and return them to the reviewer. The checks look for reused work: annotations that agree are not removed for agreeing.

\paragraph{Quality control.}

Our automated quality checks follow 4 steps and use the original Chinese text (\cref{fig:e0_reference_integrity}).

Both T1 and T2 shared three automated checks for high caption and segmentation similarity, while T1 additionally screened for clip-level caption n-gram similarity. Within each clip, every pair of non-idle captions from different annotators is compared without temporal overlap, since reused wording may be shifted across segments. A pair is flagged if the normalized texts are identical or their normalized edit distance similarity is $\geq$ 0.90.  Next, we cluster annotators by pairwise agreement on captions in temporally overlapping segments with BERTScore and embedding cosine similarity. To detect segmentation boundary reuse we perform consecutive boundary matching  with 2 second tolerance for T1 and 1 second tolerance for T2, and flag clip pairs with at least 5 consecutive matched boundaries. Furthermore, any caption which does not follow the format specified in App.~\ref{app:annotation} is also flagged. For T1 captions we run an additional check on the full clip caption sequence to detect shared phrases across non-overlapping segments. We compute the Jaccard similarity of each clip's character 5-gram sets (from the union of captions' 5-grams) and flag sequences with similarity $\geq$ 0.70. This full-clip flag is not used for T2: its short, templated captions (left hand..., right hand...) for repeated actions make identical wording common. 0.09\% (T1) and 0.29\% (T2) of cross-annotator caption pairs were near-identical (normalized edit similarity $\geq$ 0.90), and almost no annotation pairs shared long phrasing (5-gram Jaccard $\geq$ 0.70: 0 of 3,915 T1 pairs, 1 of 3,555 T2 pairs). Segmentations nearly coincided (boundary F1 $\geq$ 0.9 with at least five consecutive matched boundaries) in 0.56\% of T1 annotation pairs at a ±2 s tolerance and 1.72\% of T2 pairs at ±1 s, a tighter tolerance used for T2's shorter hand-action segments.

1. Format: automated template checks verify adherence to the T1 and T2 caption formats (\cref{app:annotation_sop}).

The following checks normalize the text with Unicode NFKC, case-folding, and removal of punctuation and white space.

2. Normalized edit similarity --- individual caption pairs

For normalized captions \(s,t\):
\[
S_{\mathrm{edit}}(s,t)
=1-\frac{d_{\mathrm{Lev}}(s,t)}{\max(|s|,|t|)},
\]
where \(d_{\mathrm{Lev}}\) is the minimum number of character insertions, deletions, and substitutions needed to transform \(s\) into \(t\), each costing 1.

Identical captions score \(1\). One substitution between two 10-character captions gives \(1-1/10=0.90\). Our review threshold is \(S_{\mathrm{edit}}\geq0.90\).

3. Character 5-gram Jaccard --- full-clip annotation pairs

Let the distinct contiguous character 5-grams of caption \(s\) be
\[
G_5(s)=\{s_i s_{i+1}\cdots s_{i+4}:1\leq i\leq |s|-4\}.
\]
For an annotation \(A\) containing multiple captions, take their union:
\[
G_5(A)=\bigcup_{s\in A}G_5(s).
\]
Then
\[
J_5(A,B)
=\frac{|G_5(A)\cap G_5(B)|}
{|G_5(A)\cup G_5(B)|}.
\]
This measures shared distinct passages, ignoring their frequency and caption ordering. Grams never cross caption boundaries. Our review threshold is \(J_5\geq0.70\); the heatmaps display this score.

Both comparisons are within the same clip and require no temporal overlap. Thresholds trigger review; they do not establish copying.

4. Clustering: we also cluster annotators by chance-corrected pairwise cosine similarity and BERTScore over overlapping non-idle captions to screen for consistent cross-clip grouping.

\subsection{Translation}
\label{app:translation}
Every component of the annotations is written by the annotator in their native language, which is Mandarin Chinese, and then translated to English with Claude Sonnet~5.5 and GPT-6.1 Sol. Translation can lead to silent modifications or even omission of action-level content; hence, we consider it to be an error validation process instead of a one-way transformation. Each translated caption is passed through a back-translation and consistency-checking procedure that compares it against the original annotation and flags semantic drift, such as missing or altered actions and objects. Flagged items are returned to human reviewers for correction, and only captions that pass this check are included in the final dataset. We find this guardrail important for keeping the published English captions as reliable as the original human annotations. 

\section{Dataset analysis}

\subsection{Segmentation reliability}
\label{app:seg_reliability}
\begin{figure}
    \centering
    \includegraphics[width=1\linewidth]{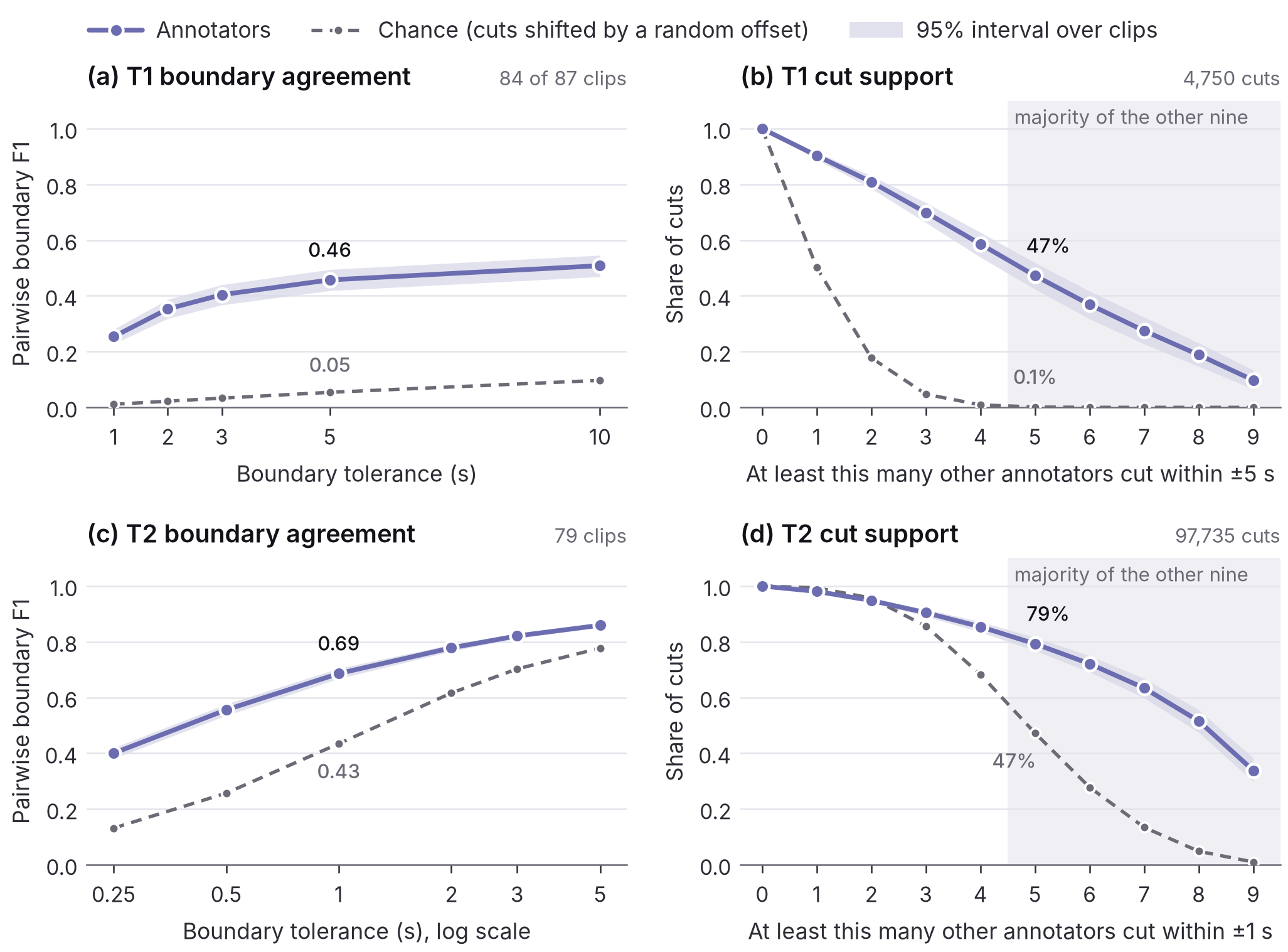}
    \caption{Left (a, c): pairwise boundary F1 between annotations across boundary tolerances. Boundaries are matched between annotators within a clip, with F1 computed per clip then averaged across clips. The dashed line represents boundary F1 by random chance using a random circular-shift on boundaries in each clip. Right (b, d): how often an annotator's cut is supported by other annotators within $\pm$5\,s (T1) and $\pm$1\,s (T2). On T1, 90\% of cuts are matched by at least one other annotator and 47\% by a majority (shaded region), versus 50\% and 0.1\% for chance; on T2, 79\% are matched by a majority, versus 47\% for chance.}
    \label{fig:seg_reliability}
\end{figure}

We measure human variance in segmentation boundaries to ask how reliable segmentation boundaries are across different human annotators on the same clip. We compute pairwise boundary F1 across pairs of annotations at boundary tolerances from 1 to 10\,s on T1 and 0.25 to 5\,s on T2 to assess how much segmentation boundaries tend to agree across annotators, and whether agreement increases as boundary tolerance increases (\cref{fig:seg_reliability} Left). How many other annotators agree with a segmentation boundary is also measured via a segmentation cut support study (\cref{fig:seg_reliability} Right). 

For both experiments, the boundary set of annotation $r$ is the set of distinct interior phase start and end times (excluding clip start at time 0 and end at time $T_c$),
\begin{equation}
\mathcal{B}_r = \left\{ t \in \{t^{\mathrm{start}}_p, t^{\mathrm{end}}_p\}_{p}
\;\middle|\; 0 < t < T_c \right\},
\end{equation}

\paragraph{Pairwise boundary F1.}
For two annotations with boundary sets $\mathcal{A}$ and $\mathcal{B}$
and a tolerance $\delta$, let $M_\delta(\mathcal{A},\mathcal{B})$ be a
maximum-cardinality one-to-one matching between $\mathcal{A}$ and
$\mathcal{B}$ in which matched boundaries satisfy $|a - b| \leq \delta$.
The one-to-one constraint prevents a
single boundary from matching several boundaries in the other
annotation. The pairwise boundary F1 is:
\begin{equation}
F_\delta(\mathcal{A},\mathcal{B})
= \frac{2\,|M_\delta(\mathcal{A},\mathcal{B})|}{|\mathcal{A}| + |\mathcal{B}|}.
\end{equation}
The measure is symmetric, so neither
annotation is treated as the reference. A pair in which exactly one
annotation has boundaries scores $0$; a pair in which neither has
boundaries is undefined and excluded. The reported boundary F1 score averages over all defined annotator pairs, then averages over all clips equally. 

\paragraph{Cut support.}

To describe agreement for individual boundaries, we compute the support of each boundary $t$ of annotation $r$ as the number of other annotations of the clip with a boundary within the tolerance,

\begin{equation}
s(t) = \bigl|\{\, j \neq r : \exists\, t' \in \mathcal{B}_j,\ |t - t'| \leq \delta \,\}\bigr|,
\qquad 0 \leq s(t) \leq 9.
\end{equation}
Each other annotation counts at most once, and boundaries are not matched
one-to-one, so a single boundary in annotation $j$ can support several
nearby boundaries in annotation $r$.

We pool every boundary of every annotation and clip
and report, for $k = 0, \ldots, 9$, the share supported by at least $k$
other annotations,
\begin{equation}
S(k) = \frac{\#\{\, t : s(t) \geq k \,\}}{\#\{\, t \,\}},
\end{equation}
at $\delta = 5$\,s on T1 and $\delta = 1$\,s on T2. 

$S(k)$ describes how often an individual
annotator's boundary is corroborated by others, not the fraction of
distinct boundaries on which annotators agree. 

\paragraph{Chance level.}
Agreement can arise by chance, more so when annotations contain many
boundaries. To estimate this, we shift every annotation's boundaries by
its own random offset $u_i \sim \mathrm{Uniform}[0, T)$, where $T$ is the
clip length, wrapping times past $T$ to the start:
$b \mapsto (b + u_i) \bmod T$. On T2, cut-support analysis (Fig.~\ref{fig:seg_reliability}d) excludes cuts within 0.5\,s of the kept-window and T1-phase edges and wraps random shifts over the kept-window duration (App.~\ref{app:hlv-support}). The shift keeps each annotation's number
of boundaries and the gaps between them, and removes only their alignment
with the other annotations. The chance curve is the same F1, averaged over
200 random shifts per clip.

\subsection{Caption Reliability}
\label{caption_diversity}
\label{app:caption_diversity}
\begin{figure}
    \centering
    \includegraphics[width=0.6\linewidth]{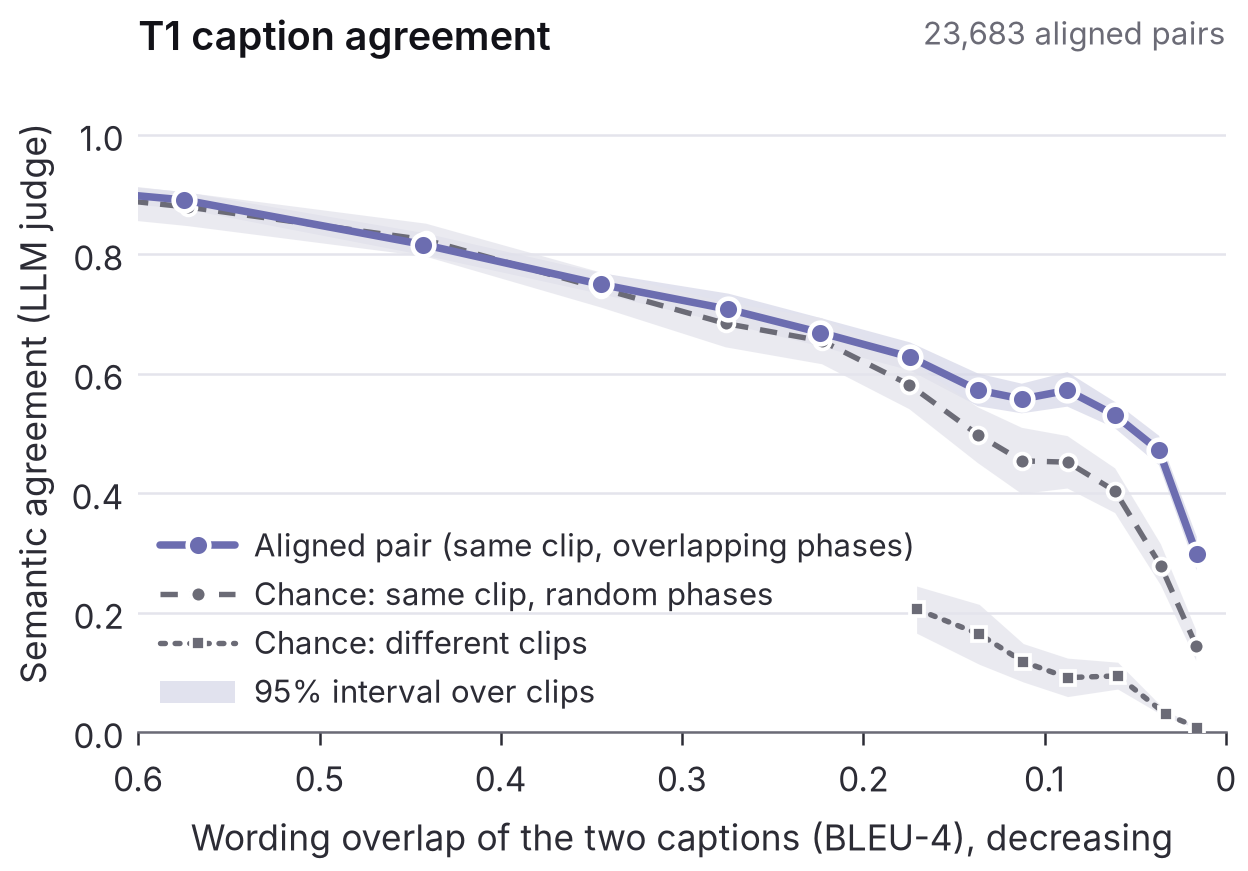}
    \caption{T1 caption semantic agreement vs.\ lexical diversity (measured via BLEU-4 score). On temporally aligned caption pairs, even at low n-gram overlap, captions share higher semantic agreement than random pairs from the same clip and different clip.}
    \label{fig:caption_reliability}
\end{figure}

To measure caption reliability from annotators, we ask whether annotators describe the same phase with different words but similar meaning. On T1 clips, for pairs of captions written by different annotators, we measure the lexical overlap and compare to the shared meaning measured by an LLM Judge. Within each clip, an aligned pair is two phases from different annotators whose temporal overlap exceeds half the duration of the shorter phase. This gives 23,683 pairs on 87 clips. The aligned caption pairs share higher semantic agreement compared to two chance baselines: same-clip random pairs, and different-clip random pairs.   

Lexical overlap is measured by symmetric sentence BLEU-4: the mean of the two directions with smoothing for zero higher-order n-gram matches. Semantic agreement is measured by Gemini 4 Argon judging each text pair once on a 0--5 scale, at temperature 0. Caption order within a pair is fixed alphabetically and identical captions score 5 without a call. There are two chance baselines:
- Same-clip chance: for each annotator pair, draw two phases at random from each record, ignoring time (7,818 pairs). This keeps the task and objects but breaks temporal alignment.
- Different-clip chance: pair a random phase from the clip with a random phase from another clip, by a different annotator (7,830 pairs).

Pairs are pooled across clips and binned by BLEU-4. In each bin, the curves show the mean judge score (divided by 5) of aligned pairs and of each chance group, with 95\% bootstrap intervals. Bins with fewer than 20 pairs in either group are omitted.

\subsection{Variance decomposition of caption scores}
\label{sec:supp_variance}

Under every metric, which of two captions of a model scores higher often depends on which annotator supplies the
single reference (\cref{app:ranking_exp}). To locate the source of this instability, we decompose the variance of caption scores
computed against one reference at a time. We use the runs of the ranking experiment, the eight models at high
reasoning effort. For each run and each clip with at least three generated captions (552 pairs of a run and a clip, on
83 clips, with 4{,}333 captions), let $x_{ca}$ be the score of generated caption $c$ against annotator $a$ alone
($a = 1,\dots,10$):
\begin{itemize}
  \item \textbf{Quorum:} the credit that the caption's events receive from annotator $a$ after the one-to-one
        assignment, averaged over the events of a slot and then over the goal and actions slots with equal weight.
  \item \textbf{Cosine similarity and BERTScore:} the similarity to annotator $a$'s most similar temporally aligned
        caption (bge-m3 embeddings; roberta-large, layer 17), or $0$ when $a$ has no aligned caption. A caption is
        aligned when its phase overlaps the generated phase by more than half of the shorter one.
  \item \textbf{BLEU-4:} sentence BLEU-4 against annotator $a$'s aligned captions as joint references.
\end{itemize}
We fit a two-way random-effects model without replication,
\begin{equation}
  x_{ca} = \mu + \alpha_c + \beta_a + \varepsilon_{ca},
\end{equation}
where $\alpha_c$ is the caption effect, $\beta_a$ the annotator effect, and $\varepsilon_{ca}$ the caption $\times$
annotator interaction (confounded with noise, as each cell has one observation). We estimate the variance components from
the mean squares, $\hat\sigma^2_\alpha = (\mathrm{MS}_c - \mathrm{MS}_\varepsilon)/n_a$,
$\hat\sigma^2_\beta = (\mathrm{MS}_a - \mathrm{MS}_\varepsilon)/n_c$ and $\hat\sigma^2_\varepsilon = \mathrm{MS}_\varepsilon$,
truncating negative estimates at zero. We sum the components over clips, average them over the eight runs, and report
each as a share of the total, with 95\% intervals from 2{,}000 resamples of the clips.

The three components affect caption rankings differently. The caption component is the signal that a ranking should
recover. The annotator component captures annotators who are more or less generous to every caption; it shifts all
captions of a clip alike and leaves the within-clip ranking unchanged. The caption $\times$ annotator component captures
annotators who disagree about \emph{which} captions deserve credit, and is the component that reorders captions when the
reference changes. We therefore also report the reliability of a single reference for ranking,
$\hat\sigma^2_\alpha / (\hat\sigma^2_\alpha + \hat\sigma^2_\varepsilon)$, the share of the variance that orders the
captions of a clip which is common to all annotators.

\begin{table}[t]
  \centering
  \small
  \setlength{\tabcolsep}{4pt}
  \begin{tabular}{@{}lcccccc@{}}
    \toprule
    & \multicolumn{3}{c}{Variance share} & & \multicolumn{2}{c}{Zero scores} \\
    \cmidrule(lr){2-4} \cmidrule(l){6-7}
    Metric & Caption & Annotator & Caption$\times$annotator & Reliability & All & Aligned \\
    \midrule
    BLEU-4$^\dagger$  & 0.47 & 0.11 & 0.42 & 0.53 & 4\%  & 0\%  \\
    Cosine similarity & 0.57 & 0.06 & 0.37 & 0.61 & 4\%  & 0\%  \\
    BERTScore         & 0.52 & 0.04 & 0.44 & 0.54 & 4\%  & 0\%  \\
    Quorum            & 0.45 & 0.09 & 0.45 & 0.50 & 24\% & 21\% \\
    \bottomrule
  \end{tabular}
  \caption{\textbf{Variance decomposition of caption scores against a single reference} (T1, the eight models at high
  reasoning effort). Shares of within-clip variance from the caption, the annotator, and their interaction.
  Reliability: caption variance divided by the sum of the caption and interaction variances. Zero scores: share of
  caption--annotator pairs scored $0$, over all pairs and over pairs where the annotator has a temporally aligned
  caption. $^\dagger$Single-reference BLEU-4.}
  \label{tab:supp_variance}
\end{table}

The annotator component is small for every metric (4--11\% of the variance). The caption $\times$ annotator
interaction is large for every metric: 37\% of the variance for cosine similarity, 42\% for BLEU-4, 44\% for
BERTScore and 45\% for our metric. The reliability of a single reference is accordingly between 0.50 and 0.61 for all
four metrics (\cref{tab:supp_variance}): 39--50\% of the variance that orders a model's captions under one reference is specific to that
reference, whichever metric is used. With the low-effort runs, no share changes by more than 3 points.

\subsection{Cut support at the annotators' timing scale}
\label{app:hlv-support}

\paragraph{Cuts.}
On T1, the cuts of an annotation are its distinct interior phase start and end times, as in App.~\ref{app:seg_reliability}.
On T2, the ten annotations of a clip all cover the same continuous interval of it, bounded by phase boundaries of the
clip's highest-scoring T1 annotation (App.~\ref{app:data_curation}); we call this interval the clip's kept window.
T2 annotators segment inside the phases of a fixed T1 annotation of the clip (App.~\ref{app:pipelines:t2}), so the
kept window's edges and the edges of those T1 phases are cut positions that all T2 annotators share by construction. We
exclude T2 cuts that lie within 0.5\,s of such an edge.
This leaves 4,750 T1 cuts in 87 clips and 97,735 T2 cuts in 79 clips.

\paragraph{Support.}
Annotator $j$ supports a cut $c$ of annotator $i \neq j$ if $j$ has at least one cut $c'$ with
$|c' - c| \le \delta$, i.e.\ a cut within $\pm\delta$ of $c$. For every cut we count the other annotators who support it,
from 0 to 9, and partition the cuts into unsupported (0), supported by one to four, and supported by a majority (five to
nine); support by at least one other annotator is the complement of unsupported. We set $\delta$ to the annotators'
timing scale $b$ (Sec.~\ref{sec:seg_method}), which App.~\ref{app:seg_metric:precedents} gives as
0.96\,s on T1 and 0.21\,s on T2. ``Other annotators'' are the other nine annotations of the clip.
Each clip's ten annotations count as ten annotators (\cref{app:human_review}).

\paragraph{Chance.}
Following App.~\ref{app:seg_reliability}, we shift all cuts of an annotation by one offset drawn uniformly from $[0, T)$, where $T$ is the
clip duration on T1 and the kept-window duration on T2 (our choice, since T2 annotations exist only inside the kept
window), and wrap times past the end of the interval to its start. The shift preserves each annotation's number of cuts and the gaps between them and removes
their alignment with the other annotations. We draw 200 independent shifts per clip and compute the same
partition on the shifted cuts, pooled over all draws.

\paragraph{Results.}
At $\delta = b$, no other annotator cuts within $\pm\delta$ of 26.9\% of T1 cuts (chance 86.7\%), one to
four others do for 55.5\% (chance 13.3\%), and a majority does for 17.6\%; no shifted T1 cut reached
majority support (0 of 950,000 shifted cuts). On T2 the three shares are 14.9\%
(chance 34.1\%), 51.3\% (chance 65.4\%) and 33.8\% (chance 0.45\%).
Support by at least one other annotator separates T2 cuts from chance only weakly (85.1\% of T2 cuts against
65.9\% of shifted cuts): the median gap between consecutive cuts of one T2 annotation is 2.89\,s (interquartile
range 1.69--5.07\,s; 96,945 gaps), so 65.9\% of shifted cuts already lie within
$\pm$0.21\,s of a cut of at least one of the nine other annotators. Tab.~\ref{tab:hlv-support} gives the
partition at larger tolerances as well. On T2, the chance value of majority support rises from 0.45\% at
$\delta = $ 0.21\,s to 47.28\% at 1\,s, against observed values of 33.8\% and
79.3\%.

\begin{table*}[t]
\centering\small
\begin{tabular}{@{}lrrrrrrr@{}}
\toprule
 & & \multicolumn{2}{c}{0 others (unsupported)} & \multicolumn{2}{c}{1--4 others} & \multicolumn{2}{c}{5--9 others (majority)} \\
\cmidrule(lr){3-4}\cmidrule(lr){5-6}\cmidrule(l){7-8}
Tier & $\delta$ (s) & cuts & chance & cuts & chance & cuts & chance \\
\midrule
T1 & 0.96 & 26.9\% & 86.7\% & 55.5\% & 13.3\% & 17.6\% & 0.00\% \\
T1 & 1 & 26.1\% & 86.1\% & 55.6\% & 13.9\% & 18.3\% & 0.00\% \\
T1 & 2 & 16.8\% & 74.6\% & 51.1\% & 25.4\% & 32.1\% & 0.00\% \\
T1 & 5 & 9.7\% & 49.8\% & 43.1\% & 50.0\% & 47.2\% & 0.13\% \\
\midrule
T2 & 0.21 & 14.9\% & 34.1\% & 51.3\% & 65.4\% & 33.8\% & 0.45\% \\
T2 & 0.25 & 12.6\% & 27.8\% & 47.6\% & 71.3\% & 39.8\% & 0.92\% \\
T2 & 0.5 & 5.8\% & 7.7\% & 33.1\% & 81.7\% & 61.2\% & 10.60\% \\
T2 & 1 & 1.9\% & 0.6\% & 18.8\% & 52.1\% & 79.3\% & 47.28\% \\
\bottomrule
\end{tabular}
\caption{Partition of cuts by the number of the other nine annotators who cut within $\pm\delta$, with the same
partition for cuts shifted by a uniform random offset per annotation (chance; 200 shifts per clip). Each
row's three observed shares, and its three chance shares, sum to 100\%. The first row of each tier is $\delta = b$
(App.~\ref{app:seg_metric:precedents}). T1: 4,750 cuts; T2: 97,735 cuts, excluding cuts within 0.5\,s of a kept-window or reference T1
phase edge.}
\label{tab:hlv-support}
\end{table*}

\paragraph{Offsets from latent boundaries.}
On every clip, we group the ten annotators' cuts into the latent boundaries of Sec.~\ref{sec:seg_method}, with the same
implementation as the segmentation scores. A
latent boundary $k$ takes at most one cut from each annotator; its location $\tau_k$ is the median of its $n_k$ cuts,
and a cut joins it only if it lies within the matching cap of $\tau_k$. The timing scale and the cap are those of
the final segmentation runs (T1: $b = $ 0.96\,s, cap
3.58\,s; T2: $b = $ 0.21\,s, cap 2.0\,s). The cut sets follow those runs, not the cut sets above: consecutive
phases or segments with identical captions are merged (on T2, compared on the Chinese text), a T1 cut needs valid phases
on both sides, and a T2 cut must lie more than 0.05\,s inside a valid T1 phase of the kept window. Re-deriving the T1
matching cap from these cut sets (99th percentile of 3,467 leave-one-out offsets on boundaries of at least
three cuts) reproduces the value used in those runs. On T2, 780 of the 790 annotations have exactly the cut count of
the final run; we leave out the one clip whose ten annotations do not. We call a latent boundary a majority boundary when $n_k \ge 6$: a cut and at least five other
annotators, as for majority support above. Over the cuts of majority boundaries, the median distance $|c - \tau_k|$ is
0.41\,s on T1 (95\% clip-bootstrap interval [0.35, 0.46]; interquartile range
0.15--0.95\,s; 254 boundaries and 1,951 cuts in
84 clips) and 0.094\,s on T2 ([0.090, 0.098]; 0.032--0.214\,s;
7,352 boundaries and 61,632 cuts in 78 clips). Over the cuts of all boundaries
with $n_k \ge 2$ it is 0.31\,s on T1 and 0.084\,s on T2.

\subsection{Granularity and annotator style}
\label{app:hlv-granularity}

\paragraph{Relative segmentation rate.}
The segmentation rate of an annotation is its number of segments that are neither idle nor marked invalid, divided by
the annotated duration in minutes: the clip duration on T1 and the kept-window duration on T2. The relative rate of an
annotation is its rate divided by the geometric mean of the rates of the ten annotations of the same clip, which
removes differences in rate between clips. Over all 870 T1 annotations, the 10th and 90th percentiles of the relative
rate are 0.53 and 1.76; over all 790 T2 annotations they are 0.80 and
1.21. Within a clip, the ratio of the highest to the lowest rate has a median over clips of 4.00
on T1 (interquartile range 2.50--6.00, 87 clips) and 1.72 on T2
(1.47--1.98, 79 clips). The coefficient of variation of the ten rates of a
clip (sample standard deviation over mean), averaged over clips, is 0.47 on T1 and 0.17 on T2.

\paragraph{Phases per clip.}
Counting the phases of a T1 annotation that are neither idle nor marked invalid (as annotated; consecutive phases with
identical captions are not merged), the annotation with the most phases in a clip has a median of 4.00 times as
many as the annotation with the fewest (interquartile range 2.50--6.00 over 87 clips;
at least twice as many in 76 clips). The ten annotations of a clip cover the same video, so this ratio does
not depend on clip duration. Over clips, the per-clip fewest phases has first quartile 1, median
2 and third quartile 3; the per-clip most phases has 5, 8 and
12. These are two separate distributions over clips, not the counts of one clip. As an example, among the 11 clips whose ratio equals the median ratio, the clip closest to the median duration (968\,s) lasts 993\,s and its ten annotations have between 1 and 4 phases.

\paragraph{Annotator style.}
We test whether an annotator who segments more finely or more coarsely than the other annotators of one clip does so
on other clips as well. For every annotation, the within-clip deviation is its log rate minus the mean log rate of its
clip; within-clip deviations account for 31\% of the variance of the log rate on T1 and 24\% on
T2, the rest being differences between clips. We keep annotators with at least three annotated clips
(T1: 31 annotators, 869 annotations; T2: 62 annotators, 788
annotations). The statistic $\eta^2$ is the variance of the annotators' mean deviations, each assigned to that
annotator's annotations, divided by the variance of the deviations. The null distribution permutes annotator labels
among the annotations of each clip, which keeps every clip's deviations and every annotator's number of annotations;
we draw $N = $ 10,000 permutations and compute $p = (1 + k)/(1 + N)$, where $k$ is the number of
permutations with $\eta^2$ at least the observed value. Because $\eta^2$ is biased upward when an annotator's mean rests
on few clips, we report its excess over the mean of the null.
On T1, $\eta^2 = $ 0.201 against a null mean of 0.034 (95th percentile 0.048), an excess of
0.168; on T2, $\eta^2 = $ 0.275 against 0.075 (0.098), an excess of
0.200. On both tiers none of the 10,000 permutations reached the observed value, so
$p = $ $1/10{,}001$.
Annotator identity thus explains 16.8\% (T1) and 20.0\% (T2) of the variance of the log relative rate, i.e.\ of an
annotation's rate relative to its clip's typical annotator, beyond the 3.4\% and 7.5\% it explains under the
permutation null.
This quantifies the finding of App.~\ref{app:seg_metric:limits} that annotators keep a fine or coarse style across clips. Annotators were assigned to videos at random (Sec.~\ref{sec:annot_collection}). Because reviewers may edit segments directly (App.~\ref{app:human_review}), an annotation's final segmentation can include reviewer edits, which this attribution assigns to the original annotator.

\paragraph{Segments at the T2 duration limit.}
The condensed T2 guideline (App.~\ref{app:prompts}) limits a segment that contains several actions to 10\,s, turns a repeated action
longer than 10\,s into segments of ``about 8--10\,s'', and lets a single action run longer. Of the 96,025 T2
segments that are neither idle nor invalid and lie entirely inside a kept window, the median duration is 2.84\,s and the 90th percentile
7.56\,s; 3.3\% last 8--9\,s, 1.5\% last 9--9.5\,s, 3.2\% last 9.5--10.05\,s and 0.2\%
last longer than 10.05\,s. Per annotation, the share of segments lasting 9.0--10.05\,s has a median of
3.5\% and a 90th percentile of 14.9\%; its Spearman correlation with the annotation's relative rate
is $-0.42$. Tab.~\ref{tab:hlv-saturation} sorts the clips by the geometric mean rate of their ten annotations and
splits them into three disjoint groups of 26, 27 and 26 consecutive clips.
Segments at the limit concentrate in clips with low rates, where the within-clip coefficient of variation is lowest.
The association is between clips and does not establish that the limit causes the lower variation; in every group the
coefficient of variation stays below T1's 0.47.

\begin{table}[t]
\centering\small
\begin{tabular}{@{}lrrrr@{}}
\toprule
Clip rate group & segments/min & clips & CV of rates & segments 9.0--10.05\,s \\
\midrule
Lowest & 7.99--12.77 & 26 & 0.15 & 11.6\% \\
Middle & 12.82--16.89 & 27 & 0.17 & 5.2\% \\
Highest & 17.13--39.27 & 26 & 0.19 & 1.8\% \\
\bottomrule
\end{tabular}
\caption{The 79 T2 clips sorted by the geometric mean segmentation rate of their ten annotations and
split into three disjoint groups of consecutive clips; the group sizes are $\lfloor n/3 \rfloor$ with the remainder
added to the middle group. Segments/min: lowest and highest geometric mean rate among the clips of the group. CV of
rates: within-clip coefficient of variation of the ten rates, averaged over the clips of the group. Last column: share
of an annotation's segments lasting 9.0--10.05\,s, averaged over the annotations of the group.}
\label{tab:hlv-saturation}
\end{table}

\subsection{Cut agreement and hand motion}
\label{app:hlv-hands}

\paragraph{Hand tracks.}
Per-frame 3D hand poses exist for all 87 T1 clips (24.99\,h), including all 79 T2 clips. We detect and track the hands, estimate each hand's 3D pose
with WiLoR (Potamias et al., CVPR 2025) and fit MANO (Romero et al., SIGGRAPH Asia 2017) per frame. Over 96\% of frames have at least one detected 3D hand pose, and over 92\% pass the pose validity mask.

\paragraph{Hand speed.}
For each hand, we differentiate the 3D position of the wrist joint in the camera frame over detections that pass the
validity mask, using a central difference when both neighboring detections lie within 0.1\,s and a one-sided
difference otherwise, and apply a running median over 5 samples within each run of consecutive detections using the video frame timestamps. The speed of a frame
is that of the faster hand. The speed of a caption is the median frame speed over its span; the speed of a cut is the
median frame speed within $\pm 1$\,s of it. A caption or cut is kept if at least 50\% of its frames, and at
least 10 frames, have a speed. We use the camera frame because it is the motion that annotators
see.

\paragraph{Measures.}
Cuts follow App.~\ref{app:hlv-support}. The offset of a cut is the median, over the other annotators who have at least
one cut, of the distance from the cut to that annotator's nearest cut. Because annotators cut
more densely during fast motion, which shortens offsets mechanically, we also divide each annotator's distance by
$L/4$, where $L$ is the length of that annotator's segment containing the cut and $L/4$ is the expected distance from a
uniformly random time in that segment to the nearer of its two ends, and take the median of these ratios
(offset relative to chance). The boundary offset of a cut is its distance $|c - \tau_k|$ from the latent boundary $k$
to which it is assigned, with the cut sets and latent boundaries of App.~\ref{app:hlv-support} (``Offsets from latent
boundaries''), over the cuts of majority boundaries ($n_k \ge 6$); App.~\ref{app:hlv-support} reports its median,
0.41\,s on T1 and 0.094\,s on T2. The caption distance of a human caption is $1 - \cos$ of bge-m3 embeddings
(App.~\ref{app:hlv-metrics}), averaged over the captions of each other annotator whose segment overlaps it by more than
half of the shorter segment (the rule of Sec.~\ref{sec:temporal_captioning}), then over those annotators.

\paragraph{Statistics.}
For each tier, we rank hand speed and the measure over all units, subtract
each clip's mean rank, and report the Pearson correlation of the demeaned ranks, a within-clip Spearman correlation
$\rho$. The duration control takes the partial correlation given the demeaned rank of log duration (a caption's
duration; for a cut, the mean duration of its two adjacent segments, which for the boundary offset are those of the
annotator's cut set in App.~\ref{app:hlv-support}, bounded by the annotated span of the clip on T1 and by the reference
T1 phase on T2). 95\% intervals come from 2,000 resamples of clips with replacement. Decile medians are the median
measure among the units in the lowest and in the highest decile of hand speed.

\paragraph{Annotators.}
On T2, the within-clip, duration-controlled correlation between hand speed and cut offset is $-0.14$
[$-0.17$, $-0.10$], and $-0.09$ [$-0.11$, $-0.06$] for the offset relative to chance. The median offset is
0.68\,s in the lowest decile of hand speed and 0.25\,s in the highest
(95,147 cuts in 79 clips). On T1, the correlations are $-0.05$ [$-0.12$, 0.02] and
$-0.06$ [$-0.13$, 0.02] (4,349 cuts in 84 clips); both intervals include 0, and the
median offset is 8.26\,s in the lowest decile of hand speed and 6.04\,s in the highest.
For caption distance between annotators, the correlation is $-0.04$ [$-0.12$, 0.04] on T1 and
0.05 [0.00, 0.09] on T2.

\paragraph{Boundary offsets.}
On T1, the within-clip, duration-controlled correlation between hand speed and boundary offset is $-0.116$
[$-0.181$, $-0.051$], and the median boundary offset is 0.81\,s in the lowest decile of hand speed and 0.27\,s in the
highest (1,738 of the 1,951 cuts of majority boundaries, in 76 clips, have a hand speed); over the cuts of all
boundaries with $n_k \ge 2$ the correlation is $-0.090$ [$-0.123$, $-0.056$] (3,549 cuts in 84 clips). On T2 the
correlation is 0.015 [$-0.001$, 0.032], with medians of 0.095\,s and 0.087\,s in the lowest and highest deciles
(60,018 of 61,632 cuts in 78 clips), and 0.029 [0.017, 0.041] over all boundaries with $n_k \ge 2$ (82,324 cuts).
On T1, majority cuts thus lie farther from their shared boundary where the hands move slowly, although the offset to
the other annotators' nearest cuts shows no such association; on T2 the boundary offset shows none, and the offset to
the nearest cuts does.

\subsection{Caption agreement under text-similarity metrics}
\label{app:hlv-metrics}

\paragraph{Caption pairs.}
For T1, we use the English ``goal by actions'' captions that GPT-6.1 Sol wrote from the scorer's extracted events. For T2, we use the English captions described in App.~\ref{app:translation}. We exclude idle and invalid segments. A pair consists of two captions of the same tier written by different annotators. We use four groups: aligned pairs, from the same clip with segments overlapping by more than half
of the shorter segment (Sec.~\ref{sec:temporal_captioning}); pairs from the same clip with temporal IoU above 0.9; pairs from the same clip
whose segments do not overlap; and pairs from different clips. No pair has an IoU of exactly 0.9 (0 on T1,
0 on T2), so the pairs with IoU at least 0.9 and those with IoU above 0.9 are the same 6,198 pairs on
T1 and 59,052 pairs on T2.

\paragraph{Metrics.}
BLEU: sacreBLEU 2.4.3 sentence BLEU with the 13a tokenizer, exponential smoothing, effective $n$-gram order and
case-sensitive matching, divided by 100 and averaged over both directions.
BERTScore: F1 of \texttt{bert-score} 0.3.13 with \texttt{roberta-large}, layer 17, no baseline rescaling,
without and with IDF weights computed from all distinct English captions of the tier.
bge-m3: cosine similarity of L2-normalized \texttt{BAAI/bge-m3} embeddings computed with \texttt{sentence-transformers}
at a maximum sequence length of 512 tokens.

\paragraph{Krippendorff's $\alpha$.}
With $d = 1 - s$ for similarity $s$, $\alpha = 1 - D_o / D_e$. $D_o$ is the mean of $d$ over 20,000 aligned
T1 pairs sampled from 23,683 and 20,000 aligned T2 pairs sampled from 517,858. $D_e$ is the mean
of $d$ over 20,000 sampled pairs of one of three reference groups: all pairs from the same clip, pairs from the same
clip without time overlap, or pairs from different clips. 95\% intervals come from 2,000 clip-bootstrap resamples
(a same-clip pair weighs its clip's count; a different-clip pair the product of its two clips' counts).
Tab.~\ref{tab:hlv-alpha} gives the results. For every reference group and tier, $\alpha$ is lowest under BLEU and
highest under bge-m3: annotators share meaning more than wording.

\begin{table*}[t]
\centering\small
\begin{tabular}{@{}llll@{}}
\toprule
Metric & $D_e$: same clip, all pairs & $D_e$: same clip, no overlap & $D_e$: different clips \\
\midrule
\multicolumn{4}{@{}l}{T1} \\
BLEU & 0.072 [0.064, 0.081] & 0.088 [0.078, 0.098] & 0.133 [0.121, 0.146] \\
BERTScore, no IDF & 0.187 [0.170, 0.202] & 0.221 [0.203, 0.240] & 0.359 [0.344, 0.375] \\
BERTScore, IDF & 0.201 [0.184, 0.217] & 0.237 [0.216, 0.257] & 0.380 [0.364, 0.397] \\
bge-m3 & 0.306 [0.280, 0.330] & 0.355 [0.328, 0.381] & 0.550 [0.533, 0.567] \\
\midrule
\multicolumn{4}{@{}l}{T2} \\
BLEU & 0.210 [0.195, 0.224] & 0.210 [0.194, 0.224] & 0.260 [0.245, 0.275] \\
BERTScore, no IDF & 0.337 [0.317, 0.354] & 0.338 [0.318, 0.355] & 0.434 [0.418, 0.451] \\
BERTScore, IDF & 0.369 [0.347, 0.390] & 0.370 [0.348, 0.391] & 0.490 [0.470, 0.510] \\
bge-m3 & 0.470 [0.445, 0.494] & 0.471 [0.446, 0.494] & 0.624 [0.604, 0.643] \\
\bottomrule
\end{tabular}
\caption{Krippendorff's $\alpha$ with $d = 1 - s$ and 95\% clip-bootstrap interval, for three choices of the expected
disagreement $D_e$.}
\label{tab:hlv-alpha}
\end{table*}

\paragraph{Similarity by pair group.}
Under bge-m3, the median similarity of pairs with IoU above 0.9 is 0.845 on T1 (6,198 pairs,
all such pairs), against 0.665 for pairs from the same clip without overlap and 0.523 for pairs from
different clips; on T2 the values are 0.902 (20,000 pairs sampled from 59,052),
0.735 and 0.635. Identical text accounts for 0.7\% of the T1 pairs with IoU above 0.9
and 5.9\% of the T2 pairs. Pairs that the caption metric scores 0, i.e.\ with no shared event, keep a
median bge-m3 similarity of 0.642 on T1 (App.~\ref{app:hlv-event-vs-bge}), so a high embedding similarity does
not show that two captions state the same events.

\paragraph{Rewording reference.}
As a reference for two wordings of the same content, we compare each T1 caption in the ``by'' form with the
back-translated caption it was written from (4,182 captions); both state the same extracted events. Under
bge-m3 their median similarity is 0.902 and their 5th percentile 0.866. The median
similarity of T1 pairs with IoU above 0.9 (0.845) lies below that 5th percentile, so at least half of
these pairs are less similar than 95\% of the reference pairs. T2 has a single wording per caption.

\paragraph{Separation of matched spans from unrelated captions.}
For each metric, we define the separation as the median similarity of pairs with IoU above 0.9 minus the median
similarity of pairs from different clips, divided by the standard deviation of the similarity between the two wordings
of the rewording reference (the T1 reference is used for both tiers). Tab.~\ref{tab:hlv-snr} lists it.
BLEU has the smallest separation on both tiers and bge-m3 the largest.

\begin{table}[t]
\centering\small
\begin{tabular}{@{}lrrrr@{}}
\toprule
Metric & T1 difference & T1 separation & T2 difference & T2 separation \\
\midrule
BLEU & 0.157 & 1.2 & 0.309 & 2.3 \\
BERTScore, no IDF & 0.064 & 5.5 & 0.062 & 5.3 \\
BERTScore, IDF & 0.084 & 5.4 & 0.097 & 6.2 \\
bge-m3 & 0.322 & 15.6 & 0.267 & 13.0 \\
\bottomrule
\end{tabular}
\caption{Difference: median similarity of pairs with IoU above 0.9 minus that of pairs from different clips.
Separation: the difference divided by the standard deviation of the rewording reference under the same metric.}
\label{tab:hlv-snr}
\end{table}

\subsection{The caption metric and bge-m3 on the same pairs}
\label{app:hlv-event-vs-bge}

\paragraph{Per-pair scores.}
We recomputed the caption metric of Sec.~\ref{sec:temporal_captioning} for every pair of captions that the metric compares between two
annotators, from the cached judgments of the final scoring runs (with the credit rule under which a compatible action
zeroes only the action; matching and relation gates at probability 0.7), without new LLM calls. The recomputation reproduces exactly all 3,480 per-clip precision and recall values
of the T1 annotators in the published T1 results, and all 9,480 per-clip values of the T2 annotators in each
hand's published T2 results.
For a pair $(A, B)$, per slot (goal, actions) and direction, precision is the mean credit of $A$'s events under the
optimal one-to-one matching to $B$'s events, recall the same from $B$'s side, and $F$ their harmonic mean. The pair's
score is $\tfrac{1}{2} F_\text{goal} + \tfrac{1}{2} F_\text{actions}$ (Sec.~\ref{sec:temporal_captioning}), averaged over both directions;
the final T1 results combine the two slots with equal weights.
The scorer compares the back-translated English, so we compute bge-m3 similarity on both that English and the ``by''
form. On T2 the metric has one slot and is scored per hand: per direction, the two hands' credit numerators and
denominators are pooled, $P = (P^n_\text{left} + P^n_\text{right}) / (P^d_\text{left} + P^d_\text{right})$, $R$
likewise and $F$ their harmonic mean, then $F$ is averaged over both directions. T2 pairs join the scorer's merged
references, in which consecutive identical captions of an annotation are one caption.

\paragraph{Results.}
23,757 pairs in 87 clips; identical texts (67 pairs) all score $F = 1$ (including 74 pairs excluded by the stricter annotator filter of App.~\ref{app:hlv-metrics}, accounting for 6,221 pairs with IoU above 0.9 here against 6,198 in App.~\ref{app:hlv-cut}).
Tab.~\ref{tab:hlv-event-vs-bge} gives the Spearman correlation between the pair score and bge-m3 similarity within
each IoU group. For separating pairs with IoU above 0.9 from the other aligned pairs, the area under the ROC curve is
0.711 for the pair score, 0.682 for bge-m3 on the ``by'' form and 0.697 on the
back-translated form. Their distributions differ: 15.1\% of aligned pairs score $F = 0$
(4.0\% of pairs with IoU above 0.9 and 24.2\% of pairs with IoU at most 0.5). The median bge-m3
similarity on the ``by'' form is 0.642 for the 3,591 aligned pairs with $F = 0$ and 0.816 for the
20,166 with $F > 0$ (back-translated form: 0.713 and 0.847); among pairs with IoU above
0.9 it is 0.708 for the 246 pairs with $F = 0$ and 0.850 for the 5,975 with
$F > 0$. The median pair score is 0.67 for pairs with IoU above 0.9,
0.55 for IoU in $(0.5, 0.9]$ and 0.31 for IoU at most 0.5. With 95\% clip-bootstrap intervals
(2,000 resamples), pairs with IoU above 0.9 have a median pair score of 0.67 [0.63, 0.69] and a mean of
0.61 [0.58, 0.64] (6,221 pairs); all other aligned pairs (IoU at most 0.9) have a median of
0.38 [0.34, 0.43] and a mean of 0.39 [0.37, 0.41] (17,536 pairs).
Krippendorff's $\alpha$ under the caption metric requires $D_e$ over pairs that the metric never compares (pairs without
overlap, pairs from different clips), so we report only $D_o = $ 0.552 (bge-m3 on the same pairs:
0.213).

\paragraph{T2.}
488,847 pairs in 79 clips. Pairs with IoU above 0.9 have a median pair score of 0.79
[0.76, 0.80] (54,894 pairs) and all other aligned pairs a median of 0.59 [0.56, 0.62]
(433,953 pairs); 3.4\% and 8.1\% of them score $F = 0$. Over the aligned pairs for which
both captions have a bge-m3 embedding (all but 5,534), the median similarity of the English captions is
0.777 for the 36,406 pairs with $F = 0$ and 0.874 for the 446,907 with
$F > 0$. Tab.~\ref{tab:hlv-event-vs-bge} and the areas under the ROC curve are T1 only.

\begin{table}[t]
\centering\small
\begin{tabular}{@{}lrll@{}}
\toprule
Aligned pairs & $n$ & bge-m3, ``by'' form & bge-m3, back-translation \\
\midrule
IoU $> 0.9$ & 6,221 & 0.53 [0.47, 0.58] & 0.51 [0.46, 0.56] \\
IoU in $(0.5, 0.9]$ & 5,095 & 0.56 [0.51, 0.61] & 0.54 [0.49, 0.59] \\
IoU $\le 0.5$ & 12,441 & 0.69 [0.64, 0.73] & 0.68 [0.64, 0.72] \\
All & 23,757 & 0.66 [0.62, 0.70] & 0.66 [0.62, 0.69] \\
\bottomrule
\end{tabular}
\caption{Spearman correlation between the caption metric's pair score and bge-m3 similarity on T1 aligned pairs (segments
overlapping by more than half of the shorter one), with 95\% clip-bootstrap intervals.}
\label{tab:hlv-event-vs-bge}
\end{table}

\subsection{Choosing the clustering cut}
\label{app:hlv-cut}

\paragraph{Clustering.}
For each tier we build one average-linkage tree over all captions (4,182 T1 captions, 96,387 T2
captions) with cosine distance between bge-m3 embeddings, and cut it at cosine similarity $s$ (distance $1 - s$),
giving flat clusters. We evaluate three criteria for $s$: two contrasts between groups of caption pairs, and clusters
per minute against a baseline.

\paragraph{Same-span pairs.}
Over the pairs of App.~\ref{app:hlv-metrics} (two different annotators), we form three groups:
(a) all pairs from the same clip with temporal IoU above 0.9 (6,198 on T1, 59,052 on T2); (b)
20,000 sampled pairs from different clips per tier; (c) 20,000 sampled pairs from the same clip without time
overlap per tier. For each cut we
compute the share of pairs whose two captions fall in the same cluster. The cut maximizing (a) minus (b) is
0.643 on T1 (difference 0.89; 95\% clip-bootstrap interval of the cut [0.580, 0.654]) and
0.691 on T2 (0.85; [0.683, 0.705]). The cut maximizing (a) minus (c) is 0.728 on T1
(0.55; cuts within 5\% of the maximum: 0.701--0.758) and 0.804 on T2 (0.49;
0.770--0.830). The 95\% clip-bootstrap interval of the (a) minus (c) cut (2,000 resamples) is
[0.701, 0.745] on T1 and [0.775, 0.804] on T2.
At $s = 0.99$, 1.4\% of T1 and 8.1\% of T2 pairs of group (a) still share a cluster; 0.7\% and
5.9\% of them have identical text.

\paragraph{Clusters per minute on equal windows.}
We crop annotations to windows of equal length $D$, the shortest annotated duration of the tier
(5.56\,min on T1, the shortest clip; 1.37\,min on T2, the shortest kept window), starting at the clip
start on T1 and at the kept-window start on T2. A caption belongs to a window if its segment overlaps it. For ten
annotations, the number of distinct clusters among their captions in the window, divided by $D$, gives clusters per
minute. We compare ten annotations of the same clip with ten annotations of ten different clips. Variant A uses the
first window of every clip; variant B tiles every clip into consecutive windows (230 on T1,
423 on T2) and averages over windows. The baseline draws 5 random sets of ten annotations from ten
different clips per clip (A) or per window (B). Equal windows give both sides the same expected caption density
(measured, in captions per minute over ten annotations: 3.87 for the same clip and 3.86
for the baseline on T1, 158.73 and 160.15 on T2, variant B). The cut maximizing the
baseline minus the same-clip value is 0.737 (A) and 0.729 (B) on T1, and 0.898 and
0.898 on T2. At $s = 0.99$ the two sides differ by 0.10 (T1) and 14.60 (T2) clusters per
minute (variant B); identical caption strings within a clip account for 56\% and 77\% of that
difference.

\begin{table}[t]
\centering\small
\begin{tabular}{@{}llrrrr@{}}
\toprule
Tier & Criterion & cut & difference & within 5\% & within 10\% \\
\midrule
T1 & (a) $-$ (b) & 0.643 & 0.89 & 0.570--0.680 & 0.540--0.714 \\
T1 & (a) $-$ (c) & 0.728 & 0.55 & 0.701--0.758 & 0.700--0.790 \\
T1 & equal windows, B & 0.729 & 2.18 & 0.701--0.800 & 0.680--0.820 \\
\midrule
T2 & (a) $-$ (b) & 0.691 & 0.85 & 0.664--0.740 & 0.660--0.771 \\
T2 & (a) $-$ (c) & 0.804 & 0.49 & 0.770--0.830 & 0.760--0.840 \\
T2 & equal windows, B & 0.898 & 42.46 & 0.868--0.921 & 0.850--0.930 \\
\bottomrule
\end{tabular}
\caption{Cuts selected by each criterion. Difference: share of same-span pairs in one cluster minus the share of the
reference group, or the baseline minus the same-clip clusters per minute. Within 5\% / 10\%: the contiguous range of
cuts whose difference is within 5\% / 10\% of the maximum.}
\label{tab:hlv-cut}
\end{table}

\paragraph{Adopted cut.}
We adopt the cut that maximizes (a) minus (c): $s = $ 0.728 on T1 and 0.804 on T2. This is our
choice. It is the cut at which captions of the same span are most distinguishable from captions of other moments of the
same clip, which is the distinction the cluster colors are meant to show. Contrast (b) changes little among fine
cuts: 0.56\% (T1) and 1.64\% (T2) of different-clip pairs share a cluster at $s = 0.70$, and
0.25\% and 0.08\% at the adopted cuts, so above 0.70 the difference (a) minus (b) mostly follows (a). The
clusters-per-minute criterion selects finer cuts (Tab.~\ref{tab:hlv-cut}); its difference is measured in clusters per
minute, which increase as the cut gets finer.

\paragraph{Shape of caption variation.}
At the adopted cuts, we use the windows of variant B (length $D$; 230 T1 and 423 T2 windows). In
every window, at times $0.5\,\text{s} + k\,\text{s}$ after the window start ($k = 0, 1, \dots$), we take each
annotation's caption whose segment contains that time (start $\le t <$ end; idle and invalid segments have no caption)
and keep the time point if at least 8 of the 10 annotations have one. Per kept time point we record the share of these
captions in the largest cluster, the number of distinct clusters, and whether at least 6 captions share one cluster. The
baseline repeats this with 10 (window, annotation) pairs drawn from 10 distinct clips, at the same offset within their
windows (5 draws per window, windows uniform over all windows). With 95\% clip-bootstrap intervals (2,000
resamples): on T1 (72,862 time points), the largest cluster holds a mean share of 0.84
[0.80, 0.87] (median 0.90), the mean number of clusters is 1.91 [1.73, 2.09], and at least
6 captions share one cluster at 88.8\% [83.7\%, 93.2\%] of time points; the baseline gives 0.12,
9.53 and 0.0\%. On T2 (31,474 time points) the values are 0.72 [0.68, 0.76]
(median 0.75), 2.78 [2.49, 3.06] and 71.2\% [65.2\%, 77.2\%]; the baseline gives
0.11, 9.28 and 0.0\%.

In every window we also count $C_{10}$, the distinct clusters among the captions of the 10 annotations that overlap the
window, divided by $D$ in minutes, and $C_1(i)$, the same for annotation $i$ alone. The ratio
$r = C_{10} / \operatorname{mean}_i C_1(i)$, averaged over windows, is 2.11 [1.94, 2.28] on T1 and
2.68 [2.49, 2.88] on T2: ten annotators of one clip produce that many times as many distinct clusters per minute as
one annotator. For 10 annotations of 10 different clips the same ratio is 9.84 [9.82, 9.85] (T1) and
9.81 [9.80, 9.82] (T2). A window or draw whose 10 annotations have no caption is skipped
(230 of 230 T1 and 422 of 423 T2 windows are used).

\begin{figure}[t]
\centering
\includegraphics[width=\linewidth]{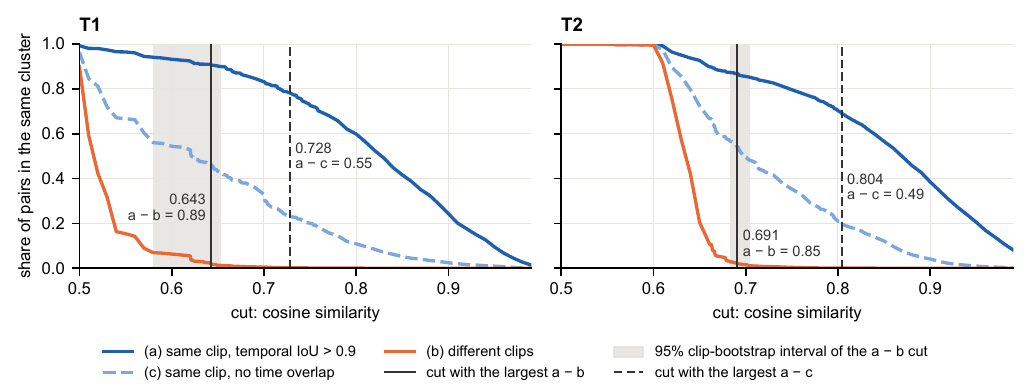}
\caption{Share of caption pairs in the same cluster against the cut, for (a) pairs from the same clip with temporal IoU
above 0.9, (b) pairs from different clips and (c) pairs from the same clip without time overlap. Solid line: cut
maximizing (a) minus (b), with its 95\% clip-bootstrap interval shaded; dashed line: cut maximizing (a) minus (c).}
\label{fig:hlv-coclustering}
\end{figure}

\begin{figure*}[t]
\centering
\includegraphics[width=\linewidth]{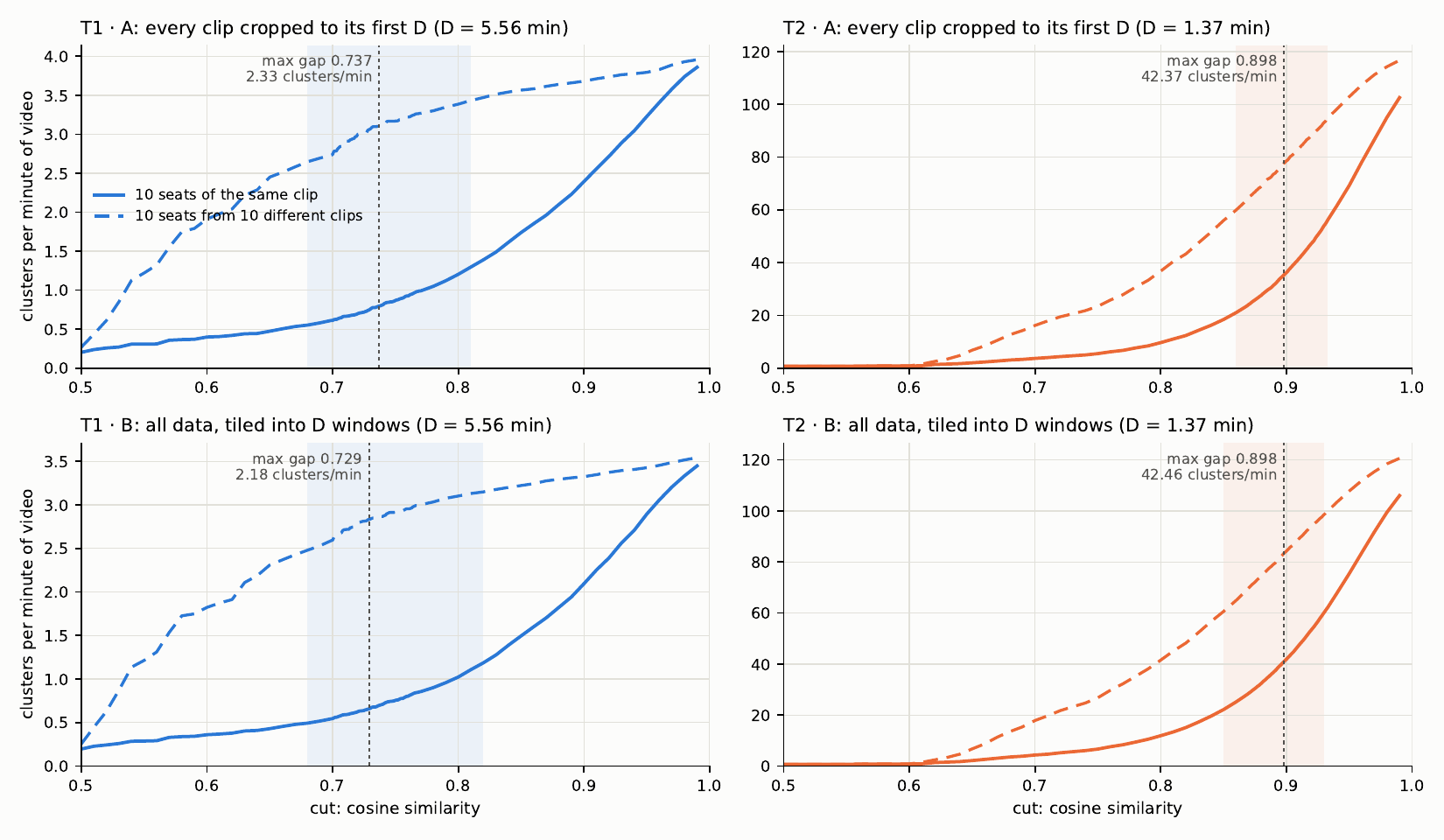}
\caption{Clusters per minute on equal windows for ten annotations of the same clip (solid) and of ten different clips
(dashed), variants A (top) and B (bottom). The dotted line marks the cut with the largest difference and the shaded
band the cuts within 10\% of it.}
\label{fig:hlv-equal-window}
\end{figure*}

\subsection{Human label variance by environment and by action}
\label{app:hlv-env-verb}

\paragraph{Groups.}
Environment labels follow the official 19-L1 taxonomy: L1 is the environment type and L2 the venue type of the clip's recording location. We report every L1 group with at least 3 clips: 13 groups with 79 of the 87 T1 clips (3 to 15 clips each) and 11 groups with 67 of the 79 T2 clips (3 to 14 each), and the L2 groups with at least 3 clips (Tab.~\ref{tab:hlv-env-l2}). The groups are small, so differences between them describe this dataset and do not establish an effect of the environment.

\paragraph{Measures.}
Each measure is defined as in App.~\ref{app:hlv-support}, \ref{app:hlv-granularity} and \ref{app:hlv-event-vs-bge}, computed over the group's clips: the relative segmentation rate and the within-clip spread of rates (granularity); cut support at $\delta = b$ with its circular-shift chance, and the offset of a cut from its latent boundary (placement); the caption metric's pair score and the leave-one-out bge-m3 cosine (coverage and semantics), so that the measures follow the decisions of Sec.~\ref{sec:intro}. The leave-one-out bge-m3 cosine of a caption is, for each other annotator of the clip with at least one caption whose temporal IoU with it is at least $\theta$, the mean cosine to those captions, then the mean over those annotators; captions with no such annotator are left out ($\theta = 0.9$ and $0.5$). Intervals resample the group's clips (2,000 resamples). Over all clips, the support shares and their chance values, the pair-score medians and the offsets equal the values of App.~\ref{app:hlv-support} and \ref{app:hlv-event-vs-bge}.

\begin{figure*}[t]
\centering
\includegraphics[width=\linewidth]{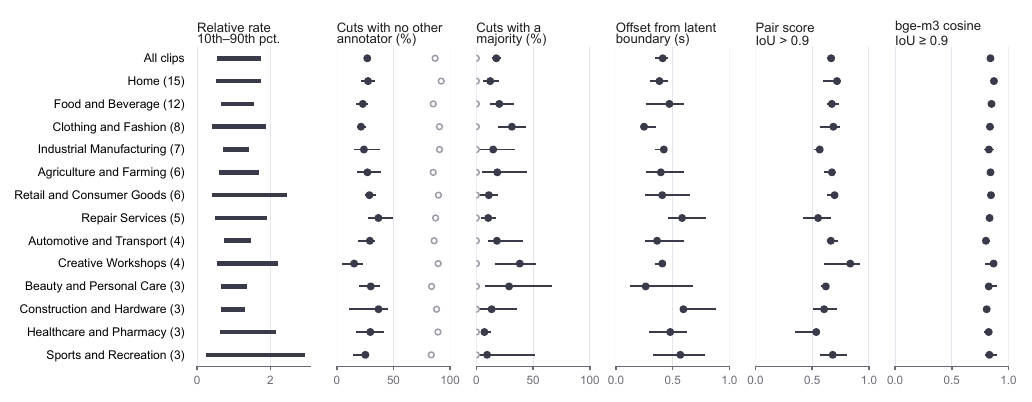}
\caption{T1 measures by environment (L1 groups with at least 3 clips; clips in parentheses); measures as in Tab.~\ref{tab:hlv-env-t1}. First panel: 10th--90th percentile range of the relative segmentation rate; other panels: group values with 95\% clip-bootstrap intervals. Open circles: chance. All axes start at 0.}
\label{fig:hlv-env-t1}
\end{figure*}

\begin{figure*}[t]
\centering
\includegraphics[width=\linewidth]{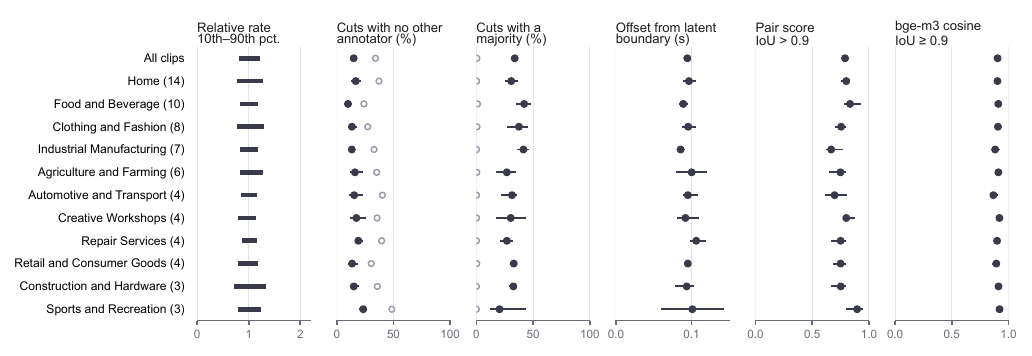}
\caption{T2 measures by environment (official 19-L1 groups with at least 3 clips; clips in parentheses); measures as in Tab.~\ref{tab:hlv-env-t2}. First panel: 10th--90th percentile range of the relative segmentation rate; other panels: group values with 95\% clip-bootstrap intervals. Open circles: chance. All axes start at 0.}
\label{fig:hlv-env-t2}
\end{figure*}

\paragraph{Environments.}
In every L1 and L2 group of both tiers, the share of cuts with no other annotator within $\pm b$ is below its chance value (the upper end of its 95\% interval included for all L1 groups). Across the T1 L1 groups, that share ranges from 15.3\% (Creative Workshops) to 36.8\% (Construction and Hardware), the share with a majority from 7.1\% (Healthcare and Pharmacy) to 38.3\% (Creative Workshops), and the median pair score of same-span pairs from 0.54 (Healthcare and Pharmacy) to 0.84 (Creative Workshops). Across the T2 groups, the share of cuts with no other annotator ranges from 9.9\% (Food and Beverage) to 23.3\% (Sports and Recreation), and the median same-span pair score from 0.67 (Industrial Manufacturing) to 0.90 (Sports and Recreation). The within-clip coefficient of variation of the rates ranges from 0.32 (Automotive and Transport) to 0.59 (Healthcare and Pharmacy, Retail and Consumer Goods) on T1 and from 0.11 (Repair Services) to 0.23 (Construction and Hardware) on T2 (Tab.~\ref{tab:hlv-env-t1}, \ref{tab:hlv-env-t2}; Fig.~\ref{fig:hlv-env-t1}, \ref{fig:hlv-env-t2}).

\paragraph{Environment effect.}
\label{app:hlv-env}
With 3 to 15 clips per group, some difference between groups is expected by chance. To test for an effect of the environment, each measure is computed once per clip: the coefficient of variation of the clip's ten rates (granularity), the clip's shares of cuts with no other annotator and with a majority (placement), and the clip's median same-span pair score and median leave-one-out cosine at $\theta = 0.5$ (coverage and semantics). The clips are grouped by the four categories of Fig.~\ref{fig:dataset}, assigned from the L1 label, and by the 19 environments (the L1 label). The share of the between-clip variance that a grouping explains is $\eta^2$, the between-group over the total sum of squares of the per-clip values; its null distribution comes from permuting the labels over the clips (10,000 permutations, one-sided $p$). For the four agreement measures (placement, coverage and semantics) on both tiers, the 19 environments explain 17.1\% to 35.7\% of the between-clip variance, against 20.8\% to 23.2\% for permuted labels ($p \ge 0.052$), and the four categories explain 0.6\% to 13.0\%, against 3.5\% to 3.8\% for permuted labels ($p \ge 0.015$). Across all 20 tests, the only two with $p < 0.05$ are on T2 across the four categories (coefficient of variation of the rates, $p = 0.039$; same-span $F$, $p = 0.015$), about what 20 tests produce by chance, and no $p$ is below the Bonferroni threshold for 20 tests, 0.0025 (Tab.~\ref{tab:hlv-env-perm}). The placement measures use the 84 of the 87 T1 clips that have a cut; in the other three, all ten annotators marked the clip as one phase.

\begin{figure*}[t]
\centering
\includegraphics[width=\linewidth]{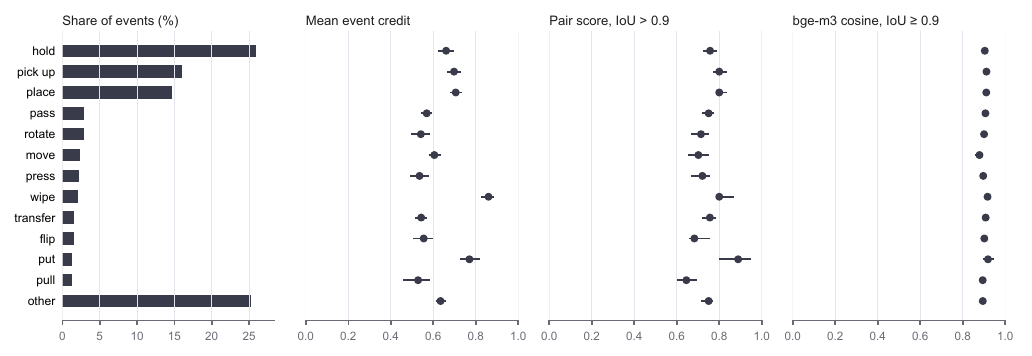}
\caption{T2 by action verb, in order of frequency; measures as in Tab.~\ref{tab:hlv-verbs}. First panel: weighted share of events; other panels: values with 95\% clip-bootstrap intervals. All axes start at 0.}
\label{fig:hlv-verbs}
\end{figure*}

\paragraph{Actions (T2).}
The verb of an event is the action that the caption metric extracted for it, with its first word reduced to the verb's lemma (WordNet), so that, for example, ``holds'' and ``holding'' count as ``hold''. An event's agreement credit is, for each other annotator with a caption aligned to the event's caption, the event's best credit against those captions, averaged over those annotators. Events of both hands and events with no hand, which the metric scores in both hand passes, carry weight 1/2 in each. 557 distinct verbs occur. The 12 verbs with at least 1\% of the events are listed in order of frequency; together the first three account for 56.5\% of the events, and the unlisted verbs for 25.2\%. Over all events the mean agreement credit is 0.66; among the listed verbs it ranges from 0.53 (``pull'') to 0.86 (``wipe'') (Tab.~\ref{tab:hlv-verbs}, Fig.~\ref{fig:hlv-verbs}).

\begin{table*}[t]
\centering\footnotesize
\setlength{\tabcolsep}{3pt}
\begin{tabular}{@{}lrrrrrrrrrrrrr@{}}
\toprule
 & & & \multicolumn{3}{c}{granularity} & \multicolumn{3}{c}{placement} & \multicolumn{5}{c}{coverage and semantics} \\
\cmidrule(lr){4-6}\cmidrule(lr){7-9}\cmidrule(l){10-14}
 & & & & & & & & & \multicolumn{3}{c}{$F$} & \multicolumn{2}{c}{cos, IoU $\ge$} \\
\cmidrule(lr){10-12}\cmidrule(l){13-14}
Environment (L1) & clips & h & rate 10--90\% & CV & max/min & none & majority & offset (s) & same & zero & other & 0.9 & 0.5 \\
\midrule
All clips & 87 & 25.0 & 0.53--1.76 & 0.47 & 4.00 & 26.9\% & 17.6\% & 0.41 & 0.67 & 4.0\% & 0.38 & 0.84 & 0.83 \\
\midrule
Home & 15 & 4.5 & 0.53--1.75 & 0.51 & 4.50 & 27.6\% & 12.2\% & 0.38 & 0.72 & 3.6\% & 0.38 & 0.87 & 0.86 \\
Food and Beverage & 12 & 3.2 & 0.65--1.56 & 0.37 & 2.75 & 23.0\% & 20.3\% & 0.47 & 0.67 & 2.3\% & 0.47 & 0.85 & 0.84 \\
Clothing and Fashion & 8 & 2.3 & 0.41--1.89 & 0.55 & 5.00 & 21.4\% & 31.3\% & 0.25 & 0.69 & 3.6\% & 0.37 & 0.84 & 0.83 \\
Industrial Manufacturing & 7 & 2.4 & 0.71--1.42 & 0.33 & 2.67 & 23.9\% & 14.8\% & 0.42 & 0.57 & 4.1\% & 0.33 & 0.83 & 0.82 \\
Agriculture and Farming & 6 & 1.8 & 0.60--1.69 & 0.40 & 2.58 & 27.0\% & 18.5\% & 0.40 & 0.67 & 5.0\% & 0.51 & 0.84 & 0.84 \\
Retail and Consumer Goods & 6 & 2.0 & 0.39--2.46 & 0.59 & 8.75 & 28.8\% & 11.0\% & 0.41 & 0.70 & 2.3\% & 0.45 & 0.85 & 0.82 \\
Repair Services & 5 & 1.7 & 0.49--1.92 & 0.48 & 4.25 & 36.7\% & 10.5\% & 0.58 & 0.55 & 7.5\% & 0.29 & 0.83 & 0.82 \\
Automotive and Transport & 4 & 1.2 & 0.74--1.48 & 0.32 & 4.00 & 29.2\% & 18.1\% & 0.36 & 0.66 & 5.0\% & 0.30 & 0.80 & 0.77 \\
Creative Workshops & 4 & 1.2 & 0.55--2.21 & 0.52 & 4.88 & 15.3\% & 38.3\% & 0.41 & 0.84 & 1.0\% & 0.18 & 0.87 & 0.86 \\
Beauty and Personal Care & 3 & 0.8 & 0.66--1.35 & 0.40 & 3.50 & 30.0\% & 28.8\% & 0.26 & 0.62 & 4.8\% & 0.37 & 0.83 & 0.81 \\
Construction and Hardware & 3 & 0.7 & 0.66--1.30 & 0.36 & 5.00 & 36.8\% & 13.5\% & 0.59 & 0.60 & 2.3\% & 0.36 & 0.81 & 0.80 \\
Healthcare and Pharmacy & 3 & 1.0 & 0.62--2.16 & 0.59 & 4.20 & 29.6\% & 7.1\% & 0.48 & 0.54 & 14.8\% & 0.39 & 0.82 & 0.82 \\
Sports and Recreation & 3 & 0.9 & 0.24--2.95 & 0.53 & 4.00 & 25.2\% & 9.5\% & 0.57 & 0.68 & 0.9\% & 0.55 & 0.83 & 0.83 \\
\bottomrule
\end{tabular}
\caption{T1 human label variance by environment (official 19-L1 groups with at least 3 clips). Column groups follow the decisions of Sec.~\ref{sec:intro}. h: annotated hours. Granularity (App.~\ref{app:hlv-granularity}): rate 10--90\%: 10th and 90th percentiles of the relative segmentation rate; CV: coefficient of variation of the ten rates of a clip, mean over clips; max/min: highest over lowest rate of a clip, median over clips. Placement (App.~\ref{app:hlv-support}): none / majority: share of cuts with no other annotator / with five to nine others within $\pm b$; offset: median distance of a cut from its latent boundary, over the cuts of boundaries with at least 6 cuts. Coverage and semantics (App.~\ref{app:hlv-event-vs-bge}): same: median caption-metric pair score of same-span pairs (temporal IoU $>0.9$); zero: share of those pairs scoring 0; other: median over the other aligned pairs. cos: median leave-one-out bge-m3 cosine of a caption at IoU $\ge 0.9$ and $\ge 0.5$. 95\% clip-bootstrap intervals are in Fig.~\ref{fig:hlv-env-t1}.}
\label{tab:hlv-env-t1}
\end{table*}

\begin{table*}[t]
\centering\footnotesize
\setlength{\tabcolsep}{3pt}
\begin{tabular}{@{}lrrrrrrrrrrrrr@{}}
\toprule
 & & & \multicolumn{3}{c}{granularity} & \multicolumn{3}{c}{placement} & \multicolumn{5}{c}{coverage and semantics} \\
\cmidrule(lr){4-6}\cmidrule(lr){7-9}\cmidrule(l){10-14}
 & & & & & & & & & \multicolumn{3}{c}{$F$} & \multicolumn{2}{c}{cos, IoU $\ge$} \\
\cmidrule(lr){10-12}\cmidrule(l){13-14}
Environment (L1) & clips & h & rate 10--90\% & CV & max/min & none & majority & offset (s) & same & zero & other & 0.9 & 0.5 \\
\midrule
All clips & 79 & 10.5 & 0.80--1.21 & 0.17 & 1.72 & 14.9\% & 33.8\% & 0.094 & 0.79 & 3.4\% & 0.59 & 0.90 & 0.88 \\
\midrule
Home & 14 & 1.9 & 0.77--1.29 & 0.18 & 1.73 & 16.7\% & 30.7\% & 0.097 & 0.80 & 1.9\% & 0.61 & 0.90 & 0.89 \\
Food and Beverage & 10 & 0.9 & 0.83--1.19 & 0.14 & 1.57 & 9.9\% & 42.1\% & 0.089 & 0.83 & 1.6\% & 0.66 & 0.91 & 0.89 \\
Clothing and Fashion & 8 & 0.8 & 0.77--1.30 & 0.19 & 1.77 & 13.3\% & 37.5\% & 0.095 & 0.75 & 4.7\% & 0.56 & 0.91 & 0.88 \\
Industrial Manufacturing & 7 & 0.7 & 0.83--1.18 & 0.20 & 1.72 & 13.2\% & 41.5\% & 0.085 & 0.67 & 5.9\% & 0.50 & 0.88 & 0.87 \\
Agriculture and Farming & 6 & 1.0 & 0.83--1.27 & 0.19 & 1.95 & 16.0\% & 26.9\% & 0.100 & 0.75 & 5.2\% & 0.50 & 0.91 & 0.89 \\
Automotive and Transport & 4 & 1.0 & 0.84--1.15 & 0.14 & 1.65 & 15.4\% & 31.4\% & 0.095 & 0.70 & 7.8\% & 0.53 & 0.87 & 0.85 \\
Creative Workshops & 4 & 0.6 & 0.80--1.13 & 0.18 & 1.82 & 17.3\% & 30.3\% & 0.092 & 0.80 & 0.9\% & 0.62 & 0.92 & 0.90 \\
Repair Services & 4 & 0.5 & 0.87--1.15 & 0.11 & 1.42 & 19.0\% & 26.9\% & 0.106 & 0.75 & 3.0\% & 0.59 & 0.90 & 0.89 \\
Retail and Consumer Goods & 4 & 0.7 & 0.80--1.18 & 0.16 & 1.66 & 13.5\% & 33.0\% & 0.095 & 0.75 & 4.2\% & 0.57 & 0.89 & 0.87 \\
Construction and Hardware & 3 & 0.4 & 0.71--1.33 & 0.23 & 2.26 & 15.0\% & 32.6\% & 0.094 & 0.75 & 2.2\% & 0.57 & 0.91 & 0.90 \\
Sports and Recreation & 3 & 0.2 & 0.80--1.24 & 0.20 & 2.12 & 23.3\% & 20.4\% & 0.101 & 0.90 & 0.6\% & 0.67 & 0.92 & 0.90 \\
\bottomrule
\end{tabular}
\caption{T2 human label variance by environment (official 19-L1 groups with at least 3 clips); columns as in Tab.~\ref{tab:hlv-env-t1}. 95\% clip-bootstrap intervals are in Fig.~\ref{fig:hlv-env-t2}.}
\label{tab:hlv-env-t2}
\end{table*}

\begin{table*}[t]
\centering\footnotesize
\setlength{\tabcolsep}{3pt}
\begin{tabular}{@{}lrrrrrrrrrrrrr@{}}
\toprule
 & & & \multicolumn{3}{c}{granularity} & \multicolumn{3}{c}{placement} & \multicolumn{5}{c}{coverage and semantics} \\
\cmidrule(lr){4-6}\cmidrule(lr){7-9}\cmidrule(l){10-14}
 & & & & & & & & & \multicolumn{3}{c}{$F$} & \multicolumn{2}{c}{cos, IoU $\ge$} \\
\cmidrule(lr){10-12}\cmidrule(l){13-14}
Environment (L2) & clips & h & rate 10--90\% & CV & max/min & none & majority & offset (s) & same & zero & other & 0.9 & 0.5 \\
\midrule
\multicolumn{14}{@{}l}{\emph{T1}} \\
Food Workshop & 5 & 1.7 & 0.64--1.66 & 0.40 & 3.50 & 23.1\% & 19.9\% & 0.39 & 0.72 & 1.0\% & 0.49 & 0.87 & 0.85 \\
Agriculture Farm & 4 & 1.0 & 0.66--1.32 & 0.28 & 2.42 & 24.7\% & 32.1\% & 0.37 & 0.68 & 5.7\% & 0.59 & 0.84 & 0.85 \\
Home Kitchen & 4 & 1.2 & 0.55--1.75 & 0.44 & 3.92 & 30.4\% & 12.6\% & 0.39 & 0.73 & 2.8\% & 0.39 & 0.89 & 0.87 \\
Manufacturing Factory & 4 & 1.1 & 0.71--1.41 & 0.32 & 3.00 & 26.9\% & 19.2\% & 0.42 & 0.55 & 3.7\% & 0.23 & 0.86 & 0.86 \\
Construction Site & 3 & 0.7 & 0.66--1.30 & 0.36 & 5.00 & 36.8\% & 13.5\% & 0.59 & 0.60 & 2.3\% & 0.36 & 0.81 & 0.80 \\
Home & 3 & 1.0 & 0.78--1.28 & 0.34 & 2.00 & 20.8\% & 11.7\% & 0.44 & 0.75 & 3.7\% & 0.41 & 0.87 & 0.87 \\
Sewing Factory & 3 & 0.5 & 0.60--1.59 & 0.41 & 3.00 & 19.9\% & 26.7\% & 0.47 & 0.75 & 2.0\% & 0.40 & 0.86 & 0.84 \\
\midrule
\multicolumn{14}{@{}l}{\emph{T2}} \\
Agriculture Farm & 4 & 0.5 & 0.83--1.27 & 0.17 & 1.81 & 22.2\% & 18.9\% & 0.116 & 0.73 & 5.8\% & 0.55 & 0.91 & 0.89 \\
Home Kitchen & 4 & 0.7 & 0.77--1.30 & 0.20 & 1.76 & 16.6\% & 27.2\% & 0.099 & 0.80 & 2.5\% & 0.61 & 0.90 & 0.89 \\
Manufacturing Factory & 4 & 0.2 & 0.83--1.18 & 0.24 & 1.89 & 13.5\% & 38.5\% & 0.088 & 0.75 & 7.4\% & 0.60 & 0.92 & 0.90 \\
Construction Site & 3 & 0.4 & 0.71--1.33 & 0.23 & 2.26 & 15.0\% & 32.6\% & 0.094 & 0.75 & 2.2\% & 0.57 & 0.91 & 0.90 \\
Food Workshop & 3 & 0.3 & 0.87--1.19 & 0.13 & 1.66 & 6.1\% & 48.3\% & 0.085 & 0.93 & 0.3\% & 0.67 & 0.92 & 0.90 \\
Home & 3 & 0.5 & 0.84--1.26 & 0.15 & 1.63 & 17.0\% & 33.8\% & 0.091 & 0.72 & 3.6\% & 0.52 & 0.89 & 0.87 \\
Sewing Factory & 3 & 0.3 & 0.77--1.22 & 0.17 & 1.74 & 20.5\% & 20.0\% & 0.116 & 0.71 & 5.0\% & 0.50 & 0.89 & 0.87 \\
\bottomrule
\end{tabular}
\caption{Human label variance by venue (L2 groups with at least 3 clips); columns as in Tab.~\ref{tab:hlv-env-t1}.}
\label{tab:hlv-env-l2}
\end{table*}

\begin{table*}[t]
\centering\footnotesize
\setlength{\tabcolsep}{3pt}
\begin{tabular}{@{}llrrrrrrrrrrrr@{}}
\toprule
 & & \multicolumn{6}{c}{T1} & \multicolumn{6}{c}{T2} \\
\cmidrule(lr){3-8}\cmidrule(l){9-14}
 & & \multicolumn{3}{c}{4 categories} & \multicolumn{3}{c}{19 environments} & \multicolumn{3}{c}{4 categories} & \multicolumn{3}{c}{19 environments} \\
\cmidrule(lr){3-5}\cmidrule(lr){6-8}\cmidrule(lr){9-11}\cmidrule(l){12-14}
Decision & Measure & $\eta^2$ & perm. & $p$ & $\eta^2$ & perm. & $p$ & $\eta^2$ & perm. & $p$ & $\eta^2$ & perm. & $p$ \\
\midrule
granularity & CV of rates & 1.3 & 3.4 & 0.774 & 27.2 & 20.8 & 0.162 & 10.3 & 3.9 & 0.039 & 17.8 & 23.2 & 0.707 \\
placement & no other annotator & 1.2 & 3.6 & 0.799 & 26.1 & 21.8 & 0.243 & 8.3 & 3.8 & 0.084 & 29.0 & 23.2 & 0.183 \\
placement & majority & 0.6 & 3.6 & 0.931 & 17.1 & 21.9 & 0.740 & 5.9 & 3.8 & 0.195 & 35.7 & 23.2 & 0.052 \\
coverage and semantics & same-span $F$ & 1.2 & 3.5 & 0.799 & 19.4 & 21.0 & 0.570 & 13.0 & 3.8 & 0.015 & 31.4 & 23.1 & 0.113 \\
coverage and semantics & cos, IoU $\ge 0.5$ & 5.1 & 3.5 & 0.225 & 24.6 & 20.8 & 0.259 & 5.6 & 3.8 & 0.226 & 22.2 & 23.1 & 0.519 \\
\bottomrule
\end{tabular}
\caption{Share of the between-clip variance of each per-clip measure explained by the clip's environment ($\eta^2$, \%), its mean over label permutations (perm., \%) and the permutation $p$-value, T1 and T2. Measures as in the paragraph ``Environment effect''. Categories, assigned from the L1 label by the key of Fig.~\ref{fig:dataset}: Production \& industry: Industrial Manufacturing, Clothing and Fashion, Agriculture and Farming, Construction and Hardware, Printing and Design, Energy and Utilities, Data Center and Telecom Infrastructure; Retail, food \& hospitality: Retail and Consumer Goods, Food and Beverage, Hospitality; Services \& repair: Repair Services, Healthcare and Pharmacy, Automotive and Transport, Beauty and Personal Care, Administrative and Office Services, Cleaning and Sanitation; Home, learning \& leisure: Home, Sports and Recreation, Creative Workshops.}
\label{tab:hlv-env-perm}
\end{table*}

\begin{table}[t]
\centering\small
\setlength{\tabcolsep}{3.5pt}
\begin{tabular}{@{}lrrrrrr@{}}
\toprule
 & & & \multicolumn{2}{c}{$F$} & \multicolumn{2}{c}{cos, IoU $\ge$} \\
\cmidrule(lr){4-5}\cmidrule(l){6-7}
Verb & events & credit & same & other & 0.9 & 0.5 \\
\midrule
hold & 25.9\% & 0.66 & 0.76 & 0.57 & 0.90 & 0.89 \\
pick up & 16.0\% & 0.70 & 0.80 & 0.57 & 0.91 & 0.89 \\
place & 14.6\% & 0.71 & 0.80 & 0.58 & 0.91 & 0.89 \\
pass & 2.9\% & 0.57 & 0.75 & 0.50 & 0.91 & 0.89 \\
rotate & 2.9\% & 0.54 & 0.71 & 0.52 & 0.90 & 0.88 \\
move & 2.3\% & 0.60 & 0.70 & 0.51 & 0.88 & 0.86 \\
press & 2.2\% & 0.54 & 0.72 & 0.50 & 0.90 & 0.88 \\
wipe & 2.1\% & 0.86 & 0.80 & 0.65 & 0.92 & 0.90 \\
transfer & 1.6\% & 0.54 & 0.76 & 0.50 & 0.91 & 0.89 \\
flip & 1.5\% & 0.55 & 0.68 & 0.50 & 0.90 & 0.88 \\
put & 1.3\% & 0.77 & 0.89 & 0.63 & 0.92 & 0.89 \\
pull & 1.3\% & 0.53 & 0.65 & 0.50 & 0.89 & 0.88 \\
\midrule
other & 25.2\% & 0.63 & 0.75 & 0.55 & 0.89 & 0.88 \\
\bottomrule
\end{tabular}
\caption{T2 by action verb (the action the caption metric extracted, lemmatized), verbs with at least 1\% of the events in order of frequency, then all others. events: weighted share of events; credit: mean event agreement credit; $F$ and cos: as in Tab.~\ref{tab:hlv-env-t1}, over the pairs in which an event of either caption has the verb and over the captions with an event that has it. 95\% clip-bootstrap intervals are in Fig.~\ref{fig:hlv-verbs}.}
\label{tab:hlv-verbs}
\end{table}

\subsection{One clip at both tiers}
\label{app:hlv-zoom}

\begin{figure*}[t]
\centering
\includegraphics[width=\linewidth]{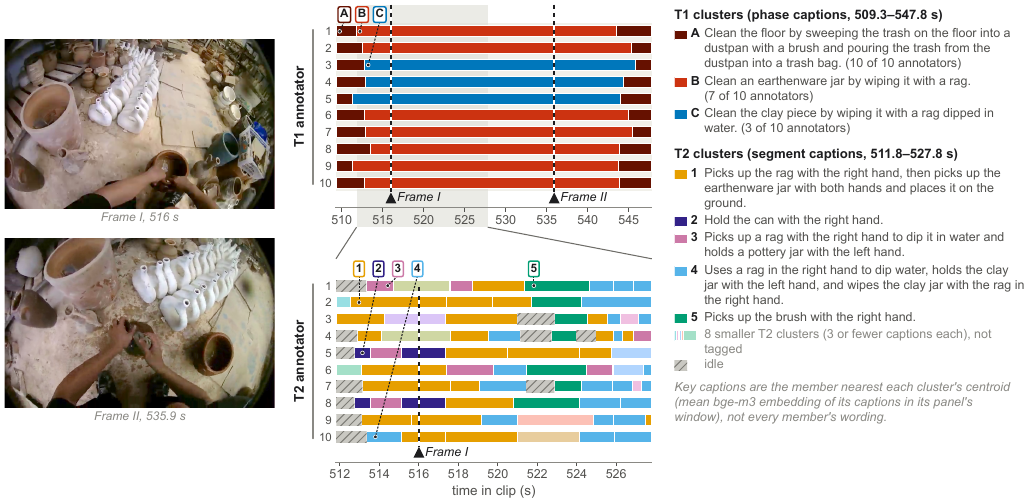}
\caption{All ten annotations per tier on one clip.
\textbf{Middle top, T1 (goal level):} each row is one annotator's phases over 509.3--547.8\,s.
\textbf{Middle bottom, T2 (hand-object level):} each row is one annotator's segments over 511.8--527.8\,s, the window shaded gray on the T1 panel.
Row numbers identify annotators within a tier; T1 row~$k$ and T2 row~$k$ are different annotators.
Colors are caption clusters at the adopted cuts (bge-m3 embeddings, average linkage, cosine similarity 0.728 on T1 and 0.804 on T2; App.~\ref{app:hlv-cut}).
Each T1 cluster, and each T2 cluster with at least four captions in the window, has a tag (letters on T1, numbers on T2) joined by a dotted leader to one of its segments.
The key gives, for each tagged cluster, the caption nearest the mean embedding of its captions in the window, and on T1 how many annotators the cluster's captions come from.
Light colors: the eight untagged T2 clusters, with three or fewer captions each. Hatching: idle segments (T2 only).
\textbf{Left:} the video at 516\,s (Frame~I) and 535.9\,s (Frame~II), brightened for print; dashed lines and triangles mark these times on the panels.
The T2 window is the highest-ranked 12--20\,s window by the mean number of distinct T2 clusters among the annotators' captions at each instant, among the windows that contain a frame time and whose tag leaders and zoom lines can be drawn without crossing or breaking; it was chosen for legibility, not sampled.}
\label{fig:hlv-zoom}
\end{figure*}

Fig.~\ref{fig:hlv-zoom} shows, on one clip, the shape of the variation in Sec.~\ref{sec:dataset_findings}: on a given span, most annotators share one description while a minority name a different goal, object or action. It draws all ten annotations of each tier, colored by caption cluster at the adopted cuts (App.~\ref{app:hlv-cut}). Two segments share a color when their captions are close in bge-m3 embedding, not when their wording is the same. The clip and its 38.5\,s view were chosen for illustration, not sampled.
Over all clips, App.~\ref{app:hlv-cut} (``Shape of caption variation'') measures this shape: at a time point, the
largest cluster holds a mean of 84\% of the annotators' captions on T1 and 72\% on T2, the captions fall into a mean of
1.91 and 2.78 clusters, and at least six captions share one cluster at 88.8\% and 71.2\% of time points (for ten
annotations of ten different clips: 12\% and 11\%, 9.53 and 9.28 clusters, and 0.0\% on both tiers).

\paragraph{T1.}
All ten annotators place a goal-level phase in the middle of the view, between two phases of cleaning the floor (A). They agree on where it lies: it starts between 511.3 and 513.5\,s and ends between 543.5 and 545.8\,s. They disagree on what it is: seven describe it as cleaning an earthenware jar with a rag (B), three as cleaning a clay piece with a rag dipped in water (C).

\paragraph{T2.}
In the 16\,s window under that phase (511.8--527.8\,s), the ten T2 annotators draw 6 to 9 captioned segments each, 75 in all, and 11 idle segments; the captions fall into 13 clusters. Two actions are captioned by nearly every annotator: picking up the rag and the jar and putting the jar on the ground (cluster~1: 23 captions, all ten annotators) and wiping the jar with the wet rag (cluster~4: 22 captions, nine annotators). Annotators differ in which other actions they caption: seven caption picking up the brush (cluster~5), five dipping the rag in water while holding the jar (cluster~3), and two holding a can (cluster~2); eight more clusters hold the remaining 12 captions, each from one or two annotators.

\paragraph{One color, several captions.}
Adjacent segments of one color are separate captions whose meanings differ, but too little to fall in different clusters. In T2 row~2, the annotator captions the second orange segment as the camera wearer picking up the rag and the jar (517.4--519.7\,s), and the third as the camera wearer putting both down (519.7--521.7\,s); the two captions' bge-m3 cosine similarity is 0.93, above the T2 cut of 0.804.

\clearpage
\section{Model annotation pipeline}
\label{app:pipeline}

To make model comparisons as fair as possible, every model (except NVIDIA Flora) produces its annotations through the same pipeline, one per tier. This section describes how these pipelines are run. The prompts for each stage are given verbatim in \cref{app:prompts}. The ablations of the frame rate, the reasoning effort and the merge call are in \cref{app:pipeline_ablations}, and the results at every reasoning effort in \cref{app:extended_results}. Flora is run using its native segment-then-caption pipeline \cite{leng2026flora}.

\subsection{Shared protocol}
\label{app:pipelines:shared}

\paragraph{Input.}
Models receive JPEG frames from the video, at most 640\,px wide, sampled at 2\,Hz for T1 and 3\,Hz for T2, each
preceded by a text label with its time in the clip (\texttt{[t=12.5s]}). No audio is sent. All times a model returns
are in seconds of the clip. Frames are extracted once per clip and reused, so every model receives byte-identical
images. The settings are in \cref{tab:pipeline_settings}.

\paragraph{Instructions.}
Each tier has one prompt for all models: a condensed version of the annotators' instructions for that tier, with
both the segmentation rules and the caption format (\cref{app:prompts}). Models are given no rules beyond those in the
prompt.

\paragraph{Output.}
Every call returns JSON under a strict schema (a list of segments with a start, an end and a caption), using each provider's structured-output mode.

\paragraph{Models and effort.}
Each model is run at up to three reasoning-effort settings: \emph{low}, \emph{high} and \emph{max}, where \emph{max}
is the highest setting the provider offers for that model (\emph{xhigh} for the OpenAI and xAI models). The same model
and effort are used for every call of a run. Unless stated otherwise, results use \emph{high} reasoning effort, one run per configuration (frame-rate, repeat, and merge ablations on GPT-6.1 Sol use \emph{low});
run-to-run variation is measured on repeats of GPT-6.1 Sol (\cref{app:pipeline_ablations:effort}).

\paragraph{Failures.}
Transport errors and rate limits are retried. A call whose answer is unusable gets one retry; what still fails is scored as a model error, not repaired by hand (exceptions at max effort: \cref{app:pipelines:exceptions}).

\subsection{Tier 1: per-window segmentation, then a merge}
\label{app:pipelines:t1}

\begin{figure}[t]
\centering
\includegraphics[width=\linewidth]{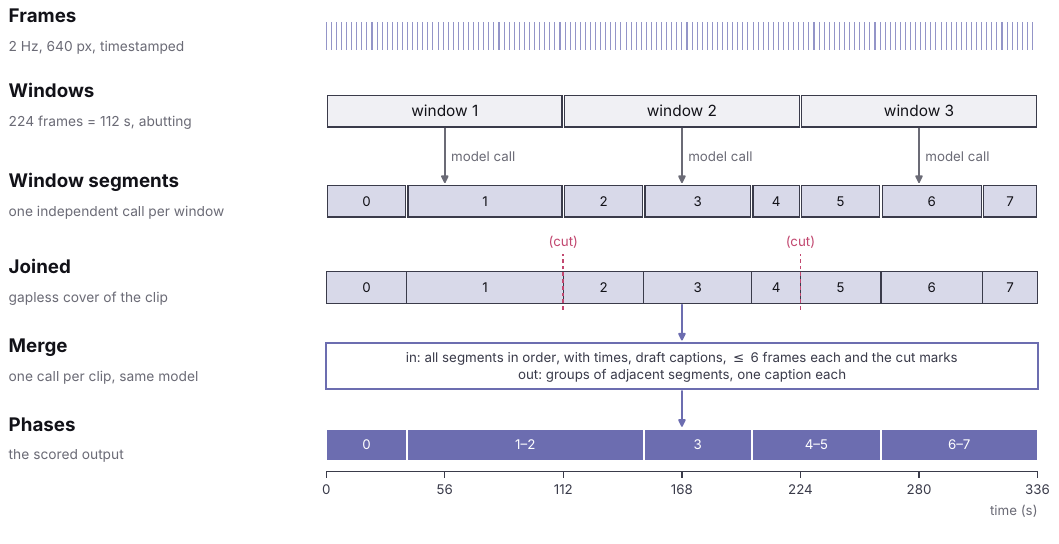}
\caption{The Tier-1 pipeline on a schematic 336\,s clip. Frames at 2\,Hz are cut into abutting 112\,s windows. Each window is segmented and captioned by an independent call. The windows' segments are joined into a gapless cover of the clip. One merge call per clip, by the same model, sees every segment with its draft caption and a few frames, with window edges marked, and returns groups of adjacent segments with one caption each. The merge can remove cuts but cannot add or move one.}
\label{fig:pipeline_t1}
\end{figure}

The pipeline has three stages (\cref{fig:pipeline_t1}).

\paragraph{Per-window calls.}
The clip is sampled at 2\,Hz and cut into abutting windows of 224 frames (112\,s); a final remainder shorter than 8\,s joins the previous window. Each window is one call: the system prompt is the condensed T1 instructions, and the user message names the window's time range and carries its timestamped frames. The call returns the window's segments, each with a caption in the annotators' ``<Goal> by <actions>'' form. Windows are processed independently and in parallel; a call sees no other window. Segments are clipped to their window. A window that returns no valid segment is retried once.

\paragraph{Join.}
The windows' segments are concatenated in time order and snapped to a gapless cover of the clip: each segment starts where the previous one ends, the first at 0 and the last at the clip's end. Because windows are independent, every window edge is a cut at this point.

\paragraph{Merge: one call per clip.}
A single call by the same model receives every joined segment in order: its index, its time range, its draft caption and up to 6 frames spread evenly over it (at most 200 frames in the call). A marker separates segments that come from different windows. The system prompt asks the model to group adjacent segments that belong to the same phase, in particular across a window edge, under the same T1 instructions, and to write one caption per group. The answer is a list of contiguous index ranges that must cover every segment in order. Each output phase takes its start and end from the segments it groups, so the merge can only remove cuts: it cannot add a boundary or move one. An answer that is not a valid partition leaves the joined segments unmerged.

Nothing runs after the merge; in particular no minimum duration is enforced.

\paragraph{Boundaries at window edges.}
\label{app:pipelines:winedge}
Because windows are processed independently, a boundary at a window edge that the merge does not remove is produced by the pipeline and not by the model's reading of the video: 13--28\% of the models' high-effort T1 boundaries lie within 0.5\,s of a window edge, against 0.4\% of the annotators' boundaries. For the segmentation score (Quorum), model boundaries within 0.5\,s (1 frame at 2\,Hz) of a window edge are therefore removed before scoring. The Segm.\ column of \cref{tab:main} and of \cref{tab:all_t1} uses this treatment: model cuts at window edges are removed and annotations are scored as written. The annotator scores, the fitted parameters and the oracle are unchanged by the removal. The caption score uses the segments as produced. On T2, where windows overlap and are joined at the midpoint of the overlap, no boundary is removed (\cref{app:pipelines:t2:seams}).

\paragraph{Control for the window-edge rule.}
\label{app:pipelines:winedge_control}
Because the rule is applied to the models only, \cref{tab:winedge_control} compares it at high effort with two other treatments: the outputs as produced, with no cut removed, and the same removal applied to every system, the annotators included (the references are never changed). For each treatment the table gives the difference between a model and the annotator mean with a paired 95\% interval, computed on the same 2{,}000 clip resamples for both.
The rule raises the models' scores by .02--.14 and preserves the relative ranking of all models. Applying it to the annotators as well lowers their score by .005, since 21 of their 4{,}738 cuts lie at a window edge, so the comparison with the annotators depends on how the models' cuts are treated and not on the annotators' side.

Under all three treatments at high effort, the paired interval includes zero for the same four models (GPT-6.1 Sol, Muse Wonder~1.0, GPT-6 Astra and Gemini~4 Argon), while the other four models (Claude Fable~5.2, Claude Opus~5.5, GPT-6 Luna and Grok~4.7) score significantly below the annotators throughout. For Sol the interval is $[-.110, +.083]$ under the treatment of \cref{tab:main} and $[-.124, +.060]$ on the outputs as produced, and for Astra $[-.123, +.056]$ and $[-.139, +.038]$, against an annotator score of .40.

\begin{table}[t]
\centering
\small
\setlength{\tabcolsep}{4pt}
\begin{tabular}{@{}lclclcl@{}}
\toprule
 & \multicolumn{2}{c}{Model cuts at edges removed} & \multicolumn{2}{c}{As produced} & \multicolumn{2}{c}{Removed for every system} \\
 & \multicolumn{2}{c}{(main table)} & \multicolumn{2}{c}{} & \multicolumn{2}{c}{} \\
\cmidrule(lr){2-3}\cmidrule(lr){4-5}\cmidrule(l){6-7}
 & Segm. & Model $-$ annotators & Segm. & Model $-$ annotators & Segm. & Model $-$ annotators \\
\midrule
Annotators & .40 & -- & .40 & -- & .40 & -- \\
\midrule
Gemini 4 Argon & .34 & $-$.064 [$-$.161, $+$.027] & .32 & $-$.082 [$-$.182, $+$.010] & .34 & $-$.059 [$-$.155, $+$.030] \\
GPT-6 Astra & .37 & $-$.030 [$-$.123, $+$.056] & .35 & $-$.048 [$-$.139, $+$.038] & .37 & $-$.025 [$-$.116, $+$.058] \\
GPT-6.1 Sol & .39 & $-$.009 [$-$.110, $+$.083] & .37 & $-$.029 [$-$.124, $+$.060] & .39 & $-$.004 [$-$.105, $+$.086] \\
Muse Wonder 1.0 & .37 & $-$.029 [$-$.131, $+$.062] & .34 & $-$.058 [$-$.163, $+$.033] & .37 & $-$.024 [$-$.124, $+$.064] \\
Claude Fable 5.2 & .29 & $-$.108 [$-$.204, $-$.022] & .24 & $-$.167 [$-$.271, $-$.075] & .29 & $-$.103 [$-$.200, $-$.019] \\
Claude Opus 5.5 & .19 & $-$.208 [$-$.307, $-$.114] & .10 & $-$.306 [$-$.433, $-$.197] & .19 & $-$.203 [$-$.303, $-$.111] \\
GPT-6 Luna & .18 & $-$.219 [$-$.316, $-$.132] & .09 & $-$.310 [$-$.414, $-$.217] & .18 & $-$.214 [$-$.310, $-$.128] \\
Grok 4.7 & $-$.19 & $-$.594 [$-$.695, $-$.500] & $-$.33 & $-$.732 [$-$.865, $-$.616] & $-$.19 & $-$.588 [$-$.688, $-$.496] \\
\bottomrule
\end{tabular}
\caption{\textbf{T1 segmentation score under three treatments of cuts at window edges (high effort).} Scale of \cref{tab:main}
(0 = no boundaries, 1 = the oracle's expected score), high effort, 84 clips with boundaries. First treatment: the cuts
of a model within 0.5\,s of a window edge are removed and annotations are scored as written (the main table). Second:
no cut is removed. Third: such cuts are removed for the models and for each held-out annotator. Model $-$ annotators:
difference from the annotator mean with a paired 95\% clip-bootstrap interval.}
\label{tab:winedge_control}
\end{table}

\subsection{Tier 2: per-window segmentation inside Tier-1 phases}
\label{app:pipelines:t2}

\begin{figure}[t]
\centering
\includegraphics[width=\linewidth]{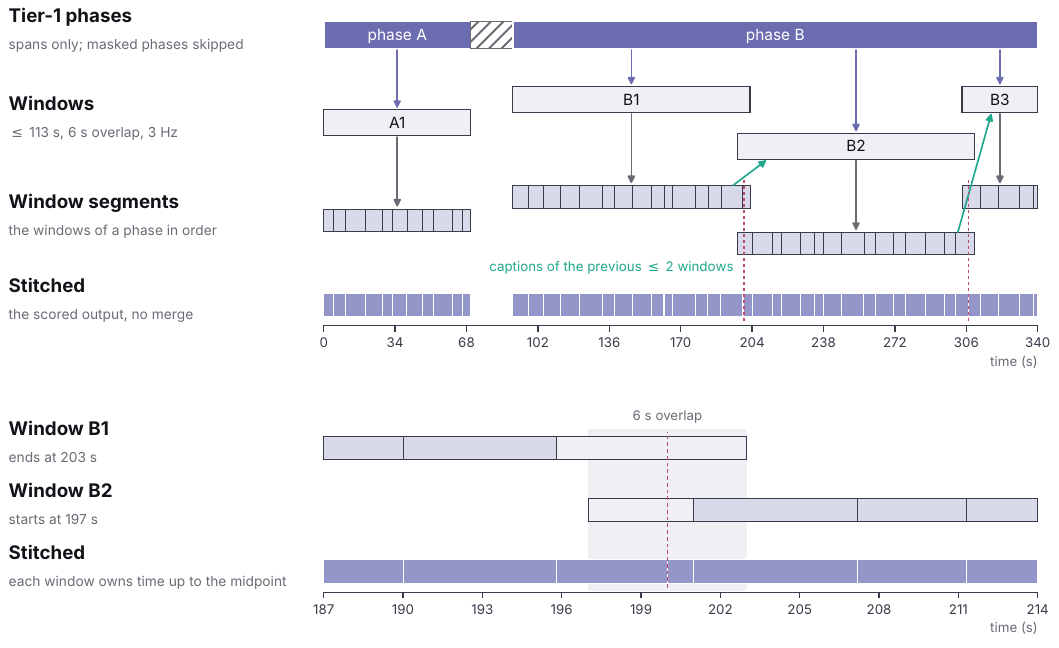}
\caption{The Tier-2 pipeline. \emph{Top:} only the spans of the clip's Tier-1 phases are given, not their captions; masked phases are skipped. A phase longer than 113\,s is cut into 113\,s windows that overlap by 6\,s. Each window is one call, which also receives the captions the model wrote for the previous two windows of the phase, so the windows of a phase run in order. \emph{Bottom:} one overlap, enlarged. Each window owns the time up to the midpoint of its overlap with the next; segments are clipped there and the result is a gapless cover of the phase. There is no merge call.}
\label{fig:pipeline_t2}
\end{figure}

Tier-2 annotators work inside the phases of a fixed Tier-1 annotation of the clip, and models are given the spans of the same phases (\cref{fig:pipeline_t2}). A model receives the span of each phase but not its Tier-1 caption.

\paragraph{Windows.}
Frames are sampled at 3\,Hz on a grid shared by the whole clip. Each valid Tier-1 phase is annotated separately. A phase is valid when it lies in the part of the clip that is annotated at Tier~2 (\cref{app:data_curation}) and the reference annotation does not mark it invalid; the other phases are masked. Masked phases and phases under 1\,s get no output. A phase of at most 113\,s is one window. A longer phase is cut into 113\,s windows (at most 339 frames) that overlap by 6\,s.

\paragraph{Calls.}
Each call is a single user message with, in order: the captions the model returned for the previous two windows of the same phase (at most about 3{,}500 tokens), given only for consistency; the window's position in the phase; the condensed T2 instructions; and the timestamped frames. It returns segments covering the window, each with a per-hand action caption. Windows of a phase therefore run in order, and phases run in parallel. The answer is checked for structure only: missing fields, gaps or overlaps of more than 0.5\,s, and a cover that misses the window's start by more than 0.5\,s or its end by more than 0.75\,s. A broken answer is retried once with the problems listed.

\paragraph{Stitch.}
Within a phase, each window owns the time up to the midpoint of its overlap with the next. Segments are clipped to their window's share, identical captions that meet across a seam are joined, and the result is snapped to a gapless cover of the phase. There is no merge call and no later stage: Tier-2 segments are short (1--10\,s), so a 113\,s window already holds many whole segments, and the overlap handles the ones a window edge would cut.

\paragraph{Window seams.}
\label{app:pipelines:t2:seams}
The windows of a long Tier-2 phase are joined at the midpoint of their 6\,s overlap, so a cut falls exactly on a seam
whenever the two windows caption it differently; such cuts land on annotators' boundaries no more often than random
times do. They are rare, 0.6--2.9\% of a run's cuts. Removing every one of them raises a run's segmentation score by
.003 on average and .009 at most, while removing as many of its other cuts at random lowers it by .003.
These changes are of the size of the .006 spread of three identical runs of GPT-6.1 Sol, and
the ranking of the 26 T2 runs barely moves (Kendall $\tau = 0.994$). We therefore keep the stitch as it is and add no merge
call to Tier~2.

\begin{table}[t]
\centering
\small
\begin{tabular}{@{}lll@{}}
\toprule
 & Tier 1 & Tier 2 \\
\midrule
Frame rate & 2\,Hz & 3\,Hz \\
Frame size & $\le$ 640\,px wide, high detail & same \\
Unit annotated & whole clip & each valid Tier-1 phase \\
Window & 224 frames (112\,s), abutting & $\le$ 339 frames (113\,s), 6\,s overlap \\
Context across windows & none & previous 2 windows' captions \\
Instructions & condensed T1 instructions (system) & condensed T2 instructions (user) \\
After the window calls & join, then one merge call per clip & stitch at overlap midpoints \\
Merge input & $\le$ 6 frames per segment, $\le$ 200 in all & -- \\
Retry on a bad answer & once (no valid segment) & once (structural check, with feedback) \\
Calls per clip & $\lceil T / 112\,\mathrm{s} \rceil + 1$ & one per window \\
\bottomrule
\end{tabular}
\caption{Pipeline settings. $T$ is the clip's duration.}
\label{tab:pipeline_settings}
\end{table}

\subsection{Models that take video}
\label{app:pipelines:video}

NVIDIA Flora, reported on T2, is a system with a segmenter and a captioner of its own and runs with its released protocol (the segmenter reads 16\,s windows at 4\,Hz). Each valid Tier-1 phase is cut to a video file and annotated as one video, and our rules are added as text to the instruction slots of its segmenter and its captioner. Its intervals can overlap, nest or leave gaps, so they are converted to a gapless sequence within the phase: each interval starts where the previous one ends, an interval that is fully covered is dropped, and a piece shorter than 1\,s is merged into its shorter neighbor.

\subsection{Deviations at max effort}
\label{app:pipelines:exceptions}

At max effort, Claude models can spend the whole output budget on reasoning. On T1, 12 merge calls were redone with a
64k-token budget from the stored per-window output. On T2, Claude Opus 5.5 exhausted a 64k-token budget on 17 of the
79 clips and Claude Fable 5.2 on 4; for these clips the max rows of \cref{tab:all_t2} use the \emph{xhigh} output.

\section{Pipeline ablations}
\label{app:pipeline_ablations}

Scores use the scale of \cref{tab:main} (at low effort unless noted); on T1, model cuts within 0.5\,s of a window edge are dropped
(\cref{app:pipelines:winedge}). All caption values in this section, raw $F$ included, come from the scoring run that
produced \cref{tab:main}.

\subsection{Frame rate}
\label{app:pipeline_ablations:hz}

\paragraph{Tier 1.} At 2\,Hz, the benchmark setting, GPT-6.1 Sol's segmentation score is .38; at 3\,Hz it is .39,
close to the three 2\,Hz runs (.36 to .38), and at 1\,Hz it falls to .31 (\cref{tab:abl_hz_t1}). The caption
score is .70, .70 and .68 at 1, 2 and 3\,Hz (.69 for both repeats), so frame rate matters for where the model cuts but
not for what it describes. All runs use 112\,s windows (112, 224 and 336 frames) on the 87 clips.

\begin{table}[t]
\centering
\small
\setlength{\tabcolsep}{4pt}
\begin{tabular}{@{}lcc@{}}
\toprule
System & Segm. & Caption \\
\midrule
Annotators & .40 & .86 \\
\midrule
GPT-6.1 Sol, 1\,Hz & .31 & .70 \\
GPT-6.1 Sol, 2\,Hz (the benchmark setting) & .38 & .70 \\
GPT-6.1 Sol, 3\,Hz & .39 & .68 \\
GPT-6.1 Sol, 2\,Hz, first repeat & .38 & .69 \\
GPT-6.1 Sol, 2\,Hz, second repeat & .36 & .69 \\
\bottomrule
\end{tabular}
\caption{Tier-1 frame rate, 87 clips (low effort): segmentation and caption scores on the scale of \cref{tab:main}.}
\label{tab:abl_hz_t1}
\end{table}

\paragraph{Tier 2.} At 3\,Hz, the benchmark setting, GPT-6.1 Sol's segmentation score is .40 (repeats .40 and .39);
at 2\,Hz it falls to .33, and at 4\,Hz it stays at .40 on the 78 clips where that run is complete (one request exceeded
the provider's size limit). The caption score is .64 at 3\,Hz (.64 and .63 for the repeats) and .62 at 2\,Hz. On the
same 78 clips, the caption score is .64 at both 4\,Hz and 3\,Hz.

\subsection{Reasoning effort and run-to-run variation}
\label{app:pipeline_ablations:effort}

Three runs of GPT-6.1 Sol at low effort give segmentation scores of .36 to .38 on T1 and .39 to .40 on T2, and
caption scores of .69 to .70 and .63 to .64. For this model, differences of up to about .02 in segmentation and
.01 in captions are thus within run-to-run variation, which was measured on GPT-6.1 Sol only. \Cref{tab:all_t1,tab:all_t2} report each model at every reasoning effort (\cref{app:extended_results}).
More effort raises the segmentation score of several models on T1 (Claude Opus 5.5 from .14 to .36, Claude Fable 5.2
from .24 to .38), while the caption score of the three leading models on each tier changes by at most .01.

\subsection{The merge stage}
\label{app:pipeline_ablations:merge}

The consensus phases queried in the main table have a median length of 145\,s, longer than a 112\,s window, so
per-window output cannot be a Tier-1 annotation by itself: a phase that crosses a window edge appears as two or more
segments, each with a caption of its own. The merge call (\cref{app:pipelines:t1}) joins them and writes one caption
per phase.

\paragraph{With and without the merge.}
Every Tier-1 run stores the joined per-window output of the same calls. For GPT-6.1 Sol the merge reduces 1,502
segments to 653 on the 87 clips and raises the segmentation score from .31 to .38: without it the output has 1.4 times
the annotators' cut count after the window-edge cuts are removed, and 2.9 times with them. It raises the raw caption F
by 10.5 points (\cref{tab:merge_control}), all in precision (goals 0.23 to 0.39, actions 0.17 to 0.29), while recall
falls (0.64 to 0.51, 0.66 to 0.53): the unmerged output states a phase's goal and actions once per window it crosses,
and under one-to-one matching a reference event credits only one of these statements.

\begin{table}[t]
\centering
\small
\setlength{\tabcolsep}{4pt}
\begin{tabular}{@{}lccccc@{}}
\toprule
 & Segm. & Caption F & $\Delta$ & Goal P / R & Action P / R \\
\midrule
GPT-6.1 Sol, merged (the benchmark setting) & .38 & .408 & -- & .39 / .51 & .29 / .53 \\
GPT-6.1 Sol, unmerged & .31 & .303 & $-.105$ $[-.124, -.088]$ & .23 / .64 & .17 / .66 \\
\midrule
Annotator, as written & .40 & .500 & -- & .51 / .50 & .51 / .49 \\
Annotator, cut at the window edges & -- & .318 & $-.181$ $[-.206, -.157]$ & .24 / .54 & .21 / .53 \\
\bottomrule
\end{tabular}
\caption{The Tier-1 merge stage, 87 clips (low effort). Segm.: segmentation score on the scale of \cref{tab:main}. Caption F: raw caption F (not
divided by the ceiling); $\Delta$ is its difference from the first row of the block, with a paired 95\% clip-bootstrap
interval. Annotator rows: one annotator per clip, scored against the clip's other nine annotators; the cut annotations
were scored for captions only.}
\label{tab:merge_control}
\end{table}

\paragraph{The unmerged format, applied to annotators.}
To separate the format from the model, we cut one annotator per clip (fixed seed; 87 annotations) at the pipeline's
window edges, give each piece the caption of its phase, and skip a cut that would leave a piece under 8\,s, as the
pipeline does; the 598 phases become 1,280 pieces. Scored against the other nine annotators, the cut annotations obtain
0.318 against 0.500 as written ($-18.1$ points $[-20.6, -15.7]$; 86 of 87 lower), with the model's pattern: recall
does not fall (goals 0.50 to 0.54, actions 0.49 to 0.53) and precision halves (0.51 to 0.24, 0.51 to 0.21). An
annotation in the unmerged format thus scores about as GPT-6.1 Sol's unmerged output does (0.318 and 0.303): the
format, not the model, costs the precision, so the unmerged output is not comparable with an annotation and is not
reported as a system.

\paragraph{Model order without the pipeline.}
The controlled experiment of \cref{app:given} gives each model the span of a consensus phase (Tier~1) or a consensus action (Tier~2) and asks for its caption in one call, with no windows and no merge. The models' order on this task agrees with their order on the benchmark's caption score: Spearman $\rho = .93$ on Tier~1 and $.88$ on Tier~2 (Kendall $\tau = .79$ and $.71$; eight models; exact permutation $p = .001$ and $.004$). With each model's benchmark score taken at its best reasoning effort, $\rho = .95$ on both tiers. On the scale of that experiment, where a model's own benchmark caption of the same span is scored alongside, the
given span raises every model's Tier-1 caption score by 2.4 to 9.1 points of the annotator score; on Tier~2 it
raises the score of the models whose own segmentation scores lowest and lowers it for the three that score highest
(\cref{tab:given_span}). No model reaches the annotators with or without it (best 0.78 given and 0.71 own on Tier~1,
0.65 and 0.68 on Tier~2, against 0.84).

\newpage
\providecommand{\rc}[1]{\textcolor{red}{#1}}

\section{Segmentation score}
\label{app:seg_supp}

Annotators of the same video disagree about where a boundary lies, whether it exists, and how finely to cut. This
section states how a segmentation score should behave under this disagreement, shows where standard metrics fall
short, and describes how the segmentation score meets each requirement with parameters fitted from the annotators.

\subsection{Principles}
\label{app:seg_metric:principles}

\begin{enumerate}[label=P\arabic*, leftmargin=*, itemsep=1pt]
  \item \textbf{Consensus earns more.} A boundary that more annotators draw is worth more.
  \item \textbf{Separability.} A cut earns credit depending on how many annotators drew its boundary and how close it
  lies to that boundary. The same cut earns the same credit whichever system makes it.
  \item \textbf{Granularity is charged only through support.} A finer or coarser segmentation loses only for cuts other annotators would not make.
  \item \textbf{Padding and hedging do not increase the score.} Uninformative extra cuts, duplicates, and cuts on either side of one's
  own lower the score.
  \item \textbf{Omitting does not increase the score.} An annotation from which a random part of the cuts is deleted
  scores lower than the annotation as written, and lower again when a larger part is deleted; drawing no cuts scores
  below every annotator. This is a property of whole annotations and is tested on the annotators
  (\cref{app:seg_metric:w}). It is not a property of every single cut: deleting a cut that few or no other annotators
  make raises the score, as P4 requires.
  \item \textbf{Timing tolerance matches the annotators,} in seconds and at the scale at which they disagree.
  \item \textbf{Zero means abstaining,} so the sign of a score has a fixed meaning.
\end{enumerate}

\subsection{Where standard metrics fall short}
\label{app:seg_metric:precedents}

\begin{figure}[t]
\centering
\includegraphics[width=\linewidth]{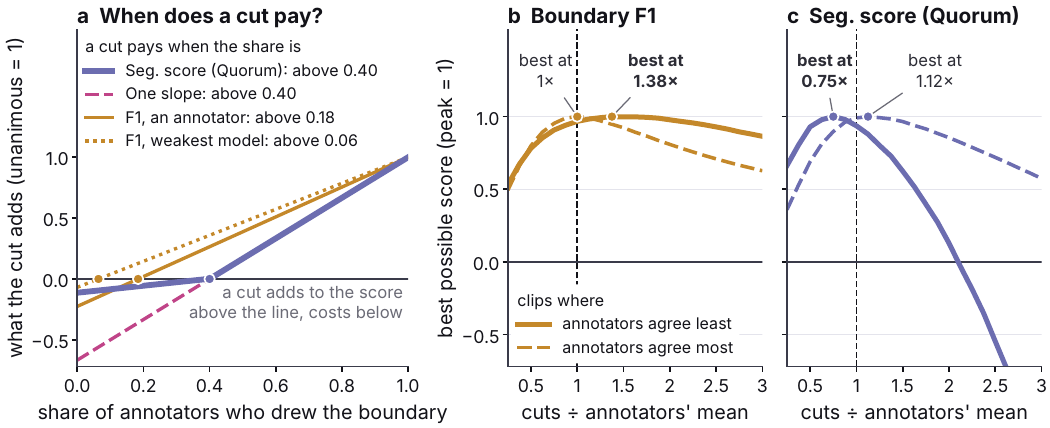}
\caption{Boundary F1 against the segmentation score. (a) What one more cut adds, against the share of annotators who drew
its boundary; for F1 the line depends on the system's own score (shown for the weakest run and for an annotator).
(b, c) The best possible score at each cut count under boundary F1 (b) and the segmentation score (c) (most-drawn
boundaries of 5 annotators against 5 others; 20 splits), on the third of clips whose annotators agree least and the
third that agree most.}
\label{fig:seg_f1}
\end{figure}

\paragraph{Boundary F1 (P2, P4).}
Adding a cut raises F1 exactly when the share of references matching it exceeds $F/2$, half the system's own
score~\cite{jansche2007fmeasure,lipton2014thresholding}. Each system is held to a different bar: on our data a cut pays
above a 6\% share for the weakest run and above 18\% for an annotator (\cref{fig:seg_f1}a). The bar also falls where
annotators agree less. On the least-agreed third of clips, the best F1 is reached at 1.38$\times$ the annotators' cut
count and twice their count keeps 98\% of it (\cref{fig:seg_f1}b).

\paragraph{Best-matching and union references (P1).}
Scoring against the best-matching annotator~\cite{shou2021generic,fujita2020soda} weighs a boundary every annotator
draws the same as one drawn by a single annotator. Precision against the union of references~\cite{martin2004pb}
rewards drawing everyone's boundaries: the union of 5 annotators, with 2.7$\times$ their cuts, scores 1.38 and their
consensus 1.04 (0 = random cuts, 1 = one annotator).

\paragraph{Segment IoU and relative distance (P3, P6).}
A segment and its correct half have IoU 0.5, so a legitimate refinement sits at the usual
threshold\footnote{C.~Lea, M.~D.~Flynn, R.~Vidal, A.~Reiter, and G.~D.~Hager. Temporal convolutional networks for action segmentation and detection. In CVPR, 2017.}: halving every segment of the 5-annotator consensus keeps every consensus boundary,
yet segment F1 at IoU 0.5 falls from 0.58 to 0.32, close to random cuts (0.27). IoU and the relative distance
of~\cite{shou2021generic} scale the tolerance with segment or video length, whereas annotators' offsets barely grow:
a 14-fold longer adjacent segment raises their median offset only from 0.38\,s to 0.68\,s.

\paragraph{Fixed tolerance windows (P6).}
With boundary F1 the conclusion depends on the window. At 0.5\,s, every run of GPT-6 Astra and GPT-6.1 Sol (and no run of another model) matches or beats the annotator mean; from 2\,s none does. Annotators' timing scale is 0.96\,s on T1 phases and 0.21\,s on T2 actions, so no single window fits both tiers.

\subsection{The segmentation score}
\label{app:seg_metric:score}

\paragraph{Latent boundaries (P1, P6).}
The latent boundary model (\cref{sec:seg_method}) gives each boundary $k$ a location $\tau_k$ and a detection
probability $q_k = n_k / A$, with Laplace$(0, b)$ timing noise and idiosyncratic cuts at rate $\beta$. A system cut
joins the boundary that explains it better than an idiosyncratic cut would, one-to-one, in order and within a cap;
$b$ and $\beta$ are fitted by leave-one-annotator-out likelihood. On T1, $b = 0.96$\,s, $\beta = 0.0007$ per second
(one idiosyncratic cut per annotator in about 23 minutes), and the cap is 3.58\,s, the 99th percentile of the offsets
on boundaries that at least three annotators draw. On T2, $b = 0.21$\,s, $\beta = 0.009$ per second, and the cap is 2.0\,s. $\tau_k$ is where annotators place a cut they agree on, not a claim about the video, as in latent-truth models of
annotation~\cite{dawid1979maximum,mathet2015gamma}. On held-out clips the model beats a Poisson process and a
boundary-free intensity built from the other annotators' cuts, and its supports are calibrated (expected calibration
error 0.06).

\begin{figure}[t]
\centering
\includegraphics[width=\linewidth]{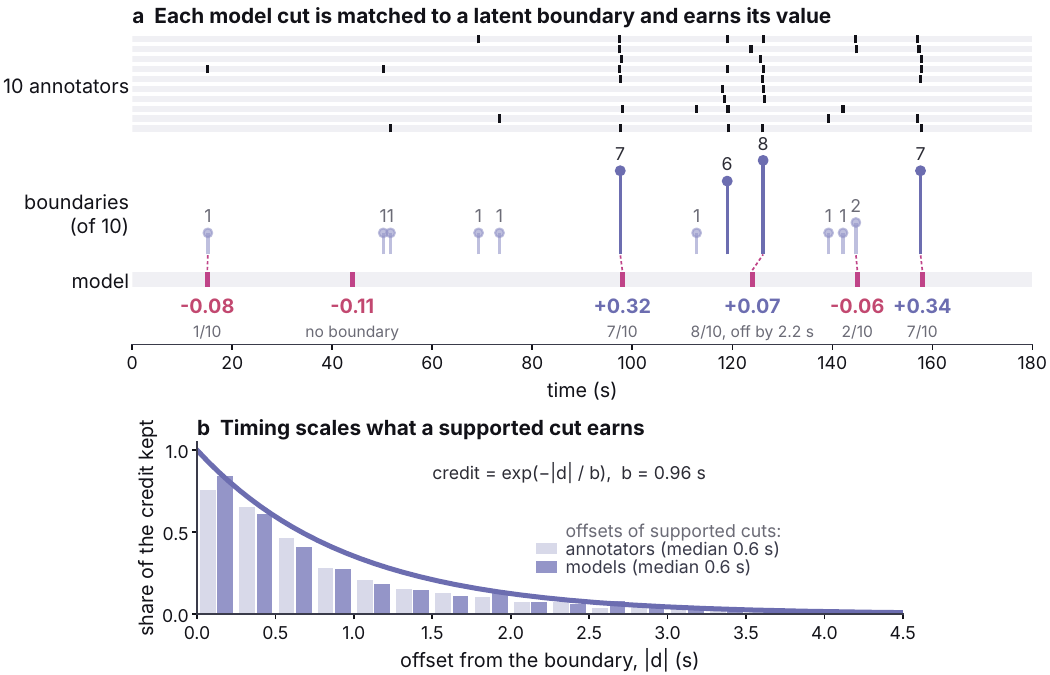}
\caption{How the score works. (a) Three minutes of one clip: the 10 annotators' cuts (top), the latent boundaries
fitted to them with the number of annotators drawing each (middle; dark: at least $p^* = 40\%$), and one model's cuts
with their values at the fitted $w$ (bottom). (b) The timing credit $e^{-\Delta_c/b}$, over the offsets of
annotators' and models' supported cuts. \Cref{fig:seg_f1}a shows the value of a cut by its support.}
\label{fig:seg_how}
\end{figure}

\paragraph{The credit of a cut (P1--P5).}
A system cut $c$ matched to boundary $k$ at offset $\Delta_c$ earns $s(c)$ (\cref{eq:seg_cut}), with $q_k = 0$ for an
unmatched cut. The credit is summed over all clips and divided by the oracle's expected credit $O$ (\cref{app:seg_oracle}). Credit grows with support, as in pyramid scoring~\cite{nenkova2004evaluating} (P1). The zero $p^*$ is the same
for every system (P2). A cut below it costs in proportion to how few annotators drew it, so extra cuts cost only when
others would not make them (P3, P4), and the empty output scores exactly 0 (P7). Timing only scales what a supported cut earns (P6). With the matching of the other cuts unchanged, deleting a cut changes the summed credit by the negative of that cut's value $s(c)$: deleting a cut on a
consensus boundary lowers the score, and deleting a minority or unmatched cut raises it, by $w/O$ for an unmatched
cut. P5 is therefore stated and tested for whole annotations (\cref{app:seg_metric:w}). \Cref{fig:seg_how} shows the
score on one clip. Values are pooled over clips before
dividing, so a clip with two boundaries weighs less than one with twenty. On T1, model cuts within 0.5\,s of a
processing-window edge are dropped first (\cref{app:pipelines:winedge}).

\begin{figure}[t]
\centering
\includegraphics[width=\linewidth]{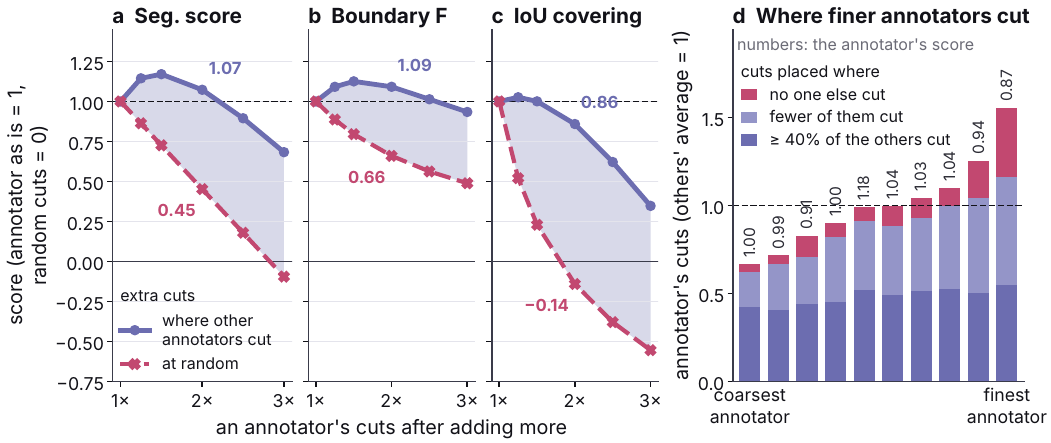}
\caption{Finer segmentations. (a--c) Each annotator is given extra cuts, either boundaries that other annotators drew
or the same number of random cuts, and scored against 5 unseen annotators (1 = the annotator as is, 0 = random cuts);
values labeled at 2$\times$ the annotator's own cuts. (d) The 10 annotators, coarsest to finest: their cuts, split by
how many of the other 9 cut in the same place, with each annotator's segmentation score above (0 = random cuts, 1 = the
annotator mean).}
\label{fig:seg_granular}
\end{figure}

\paragraph{Finer segmentations are charged by support (P3, P4).}
We make each annotator finer, either with boundaries other annotators drew (most-drawn first) or with the same number of
random cuts, and score both against 5 unseen annotators (\cref{fig:seg_granular}a--c). At twice the annotator's cut
count, the segmentation score is 1.07 with others' boundaries and 0.45 with random cuts (1 = the annotator as is, 0 =
random cuts). Boundary F separates the two less: random cuts still keep 0.66. Among the real annotators, the two
finest score 0.94 and 0.87 against the annotator mean, because most of their extra cuts fall where few or no other
annotators cut (\cref{fig:seg_granular}d).

\subsection{Fitting parameters}
\label{app:seg_metric:w}

Every constant is fitted from the annotators. $p^*$ is the value of $q_k$ above which there are as many boundaries as
the median annotator has cuts: 0.4 on T1 and on T2, found independently. $w$, the exchange rate between a supported and
an unsupported cut, is bounded below by P4 and above by P5. We perturb each annotation in the ways the principles name
(dropping cuts, adding random cuts, hedging, near duplicates, halving every segment, adding minority boundaries,
removing all cuts) and score it against the other annotations of its clip. A perturbed annotation's score is
expressed as its \emph{retained margin}: 0 for random cuts at the references' density and 1 for the annotation as
written. Each principle is an inequality on retained margins. For P5, an annotation from which every cut is deleted
independently with probability 25\%, 50\% or 75\% must retain less at each step, and the empty output must score
below every annotator. For P4, adding random cuts (25\%, 50\% and 100\% of the annotation's own number) must retain
less at each step; a duplicate placed $0.7b$ after every cut, and a pair of cuts placed $1.1b$ before and after every
cut, must retain less than the annotation as written, the pair less than half; and halving every segment must retain
less than half. The score is linear in $w$, so each inequality holds on an interval of $w$, and the intersection of
these intervals is the admissible range. Within it we take the $w$ that maximizes the smallest slack, where the slack
of an inequality is the amount of retained margin by which it holds. The slack is measured in retained margin and not
in $w$, so the fitted value need not lie in the middle of the admissible range.

This gives $w = 0.11$ on T1 (95\% clip bootstrap 0.09--0.13; admissible range 0.085--0.22) and $w = 0.34$ on T2
(0.32--0.36; 0.216--0.502); T2 boundaries are better agreed, so an unsupported T2 cut is more clearly an error. On T1
the lower end of the admissible range is the $w$ below which halving every segment retains more than half of the
margin, and the upper end the $w$ above which the empty output scores higher than the lowest-scoring annotator. The
two inequalities with the smallest slack at the fitted $w$ are the deletion steps of P5, whose slack falls as $w$
grows, and the halving bound, whose slack rises. At the fitted $w$, deleting 25\%, 50\% and 75\% of the cuts retains
0.88, 0.75 and 0.63 of the margin on T1, and the empty output 0.49; on T2, deleting 50\% and 75\% retains 0.64 and
0.45, and the empty output 0.26. Fitted on the 29 clips used to develop the metric, the rule
gives a $w$ that satisfies every inequality on the other 55. \Cref{tab:seg_param} shows how model scores move with $w$ and $p^*$.

\subsection{The oracle}
\label{app:seg_oracle}
$O$ is the oracle's expected score, estimated as its mean over simulated reference panels: for each clip, nine synthetic annotators draw each boundary $k$ fitted to all ten annotators with probability $q_k$, at $\tau_k + \mathrm{Laplace}(0, b_{\text{gen}})$, with $b_{\text{gen}}$ set so that a synthetic annotator scores the same as the real annotator mean.
We average over 30 panels on T1 and 20 on T2, where the best thresholds are $t = 0.40$ and $0.45$.
We simulate panels rather than take the best segmentation of the actual references, because that segmentation also fits the noise in those particular references, which no system can match.
The value 1 on the reported scale is therefore the expected score of this oracle, which is what the main text calls the best attainable output. It is not an upper bound on the score against a particular reference panel.

\subsection{Ablations}
\Cref{tab:seg_variants} changes one part of the score at a time. A single slope~\cite{elkan2001cost} prices an
unsupported cut so high that the empty output beats an annotator (P5). Without a cost below $p^*$, adding every
minority boundary keeps 93\% of the margin (P4). Flat credit above $p^*$ moves the best output to 2.38$\times$ the
annotators' cut count (P1, P3). Normalizing per clip instead of pooling lets the empty output beat the weakest
annotator (P5). Outside its admissible range, $w$ fails in both directions: at $w = 0.05$ adding minority boundaries
keeps over half the margin (P4), and at $w = 0.3$ the empty output beats the weakest annotator (P5). Any $p^*$ from
0.3 to 0.5 passes every check at the fitted $w$; $p^* = 0.4$ is set by the count rule. The full score peaks at the
annotators' own cut count. \Cref{tab:seg_variants} and \cref{fig:seg_f1,fig:seg_granular} are computed on T1. On T2,
at the fitted $w$, the retained margins of the same perturbations satisfy every inequality: 0.25 after adding every
boundary that fewer than 40\% of the others drew, 0.25 after halving every segment, 0.20 after adding as many random
cuts as the annotation has, 0.21 with a duplicate after every cut, and $-0.72$ with a pair of cuts around every cut.

\begin{table}[h]
\centering
\small
\begin{tabular}{@{}lccc@{}}
\toprule
Variant & Empty $-$ weakest annotator (P5) & Minority added (P4) & Best cut count \\
\midrule
Segmentation score (fitted $w = 0.11$) & $-0.21$ & 0.14 & 1.00$\times$ \\
One slope & $\mathbf{+0.83}$ & $-0.91$ & 0.50$\times$ \\
No cost below $p^*$ & $-0.27$ & \textbf{0.93} & 1.12$\times$ \\
Flat credit above $p^*$ & $-0.22$ & 0.46 & \textbf{2.38$\times$} \\
Per-clip normalization & $\mathbf{+0.07}$ & $-0.36$ & 0.88$\times$ \\
$w = 0.05$ (below range) & $-0.27$ & \textbf{0.53} & 1.25$\times$ \\
$w = 0.3$ (above range) & $\mathbf{+0.14}$ & $-0.47$ & 0.62$\times$ \\
\bottomrule
\end{tabular}
\caption{Ablations, one part changed at a time. Empty $-$ weakest annotator must be negative. Minority added: an
annotator's score after adding every boundary fewer than 40\% of the others drew (0 = random cuts, 1 = unaltered),
which should lose over half. Best cut count: where the best possible score peaks, relative to the annotators (5
against 5). Bold: the violated principle.}
\label{tab:seg_variants}
\end{table}

\paragraph{Sensitivity to $w$ and $p^*$.}
\Cref{tab:seg_param} gives the score of the annotators and four models on the scale of the main results as $w$ moves
across and beyond its admissible range (at $p^* = 0.4$) and as $p^*$ moves from 0.2 to 0.6 (at the fitted $w$). The
ranking of the eight models barely changes: its rank correlation with the ranking at the fitted values is at least
0.98 at every setting. All scores fall as $w$ or $p^*$ rises, because cuts outside the consensus cost more, and the
annotators fall with the models: across the admissible range of $w$, from 0.43 to 0.28 on T1 and from 0.53 to 0.46 on
T2. A model whose unsupported cuts weigh more against its credit than the annotators' falls faster. On T1, GPT-6 Astra
stays within 0.02 of the annotators at every setting, while Claude Opus 5.5 falls from 0.20 to $-0.07$ across the
admissible range of $w$ and from 0.19 to 0.07 as $p^*$ goes from 0.3 to 0.5. On T2 the admissible range of $w$ moves
every model except Grok~4.7 by at most 0.11. Grok~4.7 scores at or below zero at every setting inside both ranges.

\begin{table*}[t]
\centering
\small
\setlength{\tabcolsep}{4pt}
\begin{tabular}{@{}l*{10}{r}@{}}
\toprule
 & \multicolumn{5}{c}{$w$ (at $p^* = 0.4$)} & \multicolumn{5}{c}{$p^*$ (at the fitted $w$)} \\
\cmidrule(lr){2-6}\cmidrule(l){7-11}
\textit{T2} & \textit{0.1} & \textit{0.216} & \textit{0.34} & \textit{0.502} & \textit{0.7} & \textit{0.2} & \textit{0.3} & \textit{0.4} & \textit{0.5} & \textit{0.6} \\
Annotators & 0.55 & 0.53 & 0.50 & 0.46 & 0.40 & 0.52 & 0.51 & 0.50 & 0.48 & 0.44 \\
GPT-6 Astra & 0.50 & 0.46 & 0.41 & 0.35 & 0.27 & 0.45 & 0.43 & 0.41 & 0.38 & 0.34 \\
Gemini 4 Argon & 0.32 & 0.30 & 0.28 & 0.24 & 0.19 & 0.29 & 0.28 & 0.28 & 0.26 & 0.24 \\
Claude Opus 5.5 & 0.20 & 0.18 & 0.15 & 0.11 & 0.07 & 0.17 & 0.16 & 0.15 & 0.14 & 0.12 \\
Grok 4.7 & 0.07 & 0.00 & $-0.08$ & $-0.18$ & $-0.31$ & 0.00 & $-0.04$ & $-0.08$ & $-0.12$ & $-0.17$ \\
Rank corr.\ (8 models) & 0.98 & 0.98 & 1.00 & 1.00 & 1.00 & 0.98 & 0.98 & 1.00 & 1.00 & 1.00 \\
\addlinespace[2pt]
\textit{T1} & \textit{0.05} & \textit{0.085} & \textit{0.113} & \textit{0.22} & \textit{0.3} & \textit{0.2} & \textit{0.3} & \textit{0.4} & \textit{0.5} & \textit{0.6} \\
Annotators & 0.46 & 0.43 & 0.40 & 0.28 & 0.18 & 0.41 & 0.41 & 0.40 & 0.37 & 0.31 \\
GPT-6 Astra & 0.46 & 0.43 & 0.41 & 0.30 & 0.20 & 0.43 & 0.42 & 0.41 & 0.37 & 0.30 \\
Gemini 4 Argon & 0.39 & 0.36 & 0.33 & 0.21 & 0.11 & 0.36 & 0.35 & 0.33 & 0.29 & 0.22 \\
Claude Opus 5.5 & 0.26 & 0.20 & 0.14 & $-0.07$ & $-0.24$ & 0.23 & 0.19 & 0.14 & 0.07 & $-0.05$ \\
Grok 4.7 & 0.02 & $-0.03$ & $-0.07$ & $-0.24$ & $-0.38$ & $-0.01$ & $-0.04$ & $-0.07$ & $-0.12$ & $-0.19$ \\
Rank corr.\ (8 models) & 1.00 & 1.00 & 1.00 & 1.00 & 1.00 & 0.98 & 1.00 & 1.00 & 1.00 & 1.00 \\
\bottomrule
\end{tabular}
\caption{\textbf{Segmentation score under other values of $w$ and $p^*$.} Score on the scale of the main results
(0 = no boundaries, 1 = the oracle, simulated again at each setting), low-effort runs. The middle $w$ column is the
fitted value (T2 0.34, T1 0.113); the columns beside it are the ends of the admissible range (T2 0.216--0.502, T1
0.085--0.22), and the outer columns lie outside it. Rank corr.: Spearman's $\rho$ between the ranking of the eight
models at that setting and at the fitted values.}
\label{tab:seg_param}
\end{table*}
\subsection{Reading the score}
\label{app:seg_metric:scale}

We report 0 for drawing no boundaries and 1 for the oracle's expected score (\cref{app:seg_oracle}). On this scale
the annotators obtain 0.40 on T1 and 0.50 on T2. The ten T1 annotations of a clip belong to ten annotation sets, each holding one
annotation per clip (\cref{app:hlv-granularity}); wherever this section refers to
individual T1 annotators, it refers to these sets, which score between 0.30 and 0.54. Random cuts are not the zero, because their
score depends on how many are drawn and on $w$; at the annotators' density they score $-0.38$ on T1 and $-0.17$ on T2.
The comparisons across metrics and perturbations above use 0 for random cuts, the only zero every metric shares.

\paragraph{Negative scores.}
A negative score means that a system's unsupported cuts cost more than its supported cuts earn, so drawing nothing
would score higher, as a negative $R^2$ marks a predictor worse than the mean; the sign does not depend on the upper
end of the scale. Only near-random segmenters go negative: among the runs of \cref{tab:all_t1,tab:all_t2}, 3 of 27 on
T1 and 3 of 28 on T2, all of Grok~4.7. As a check that does not depend on $w$, we compute an own-density score $D$. A
matched cut earns the share of annotators who drew its boundary times the timing credit $e^{-\Delta_c/b}$, with no
cost for other cuts, and $D$ is the total a system earns minus the expected total of the same number of random cuts,
divided by the same difference for the best possible cuts at that number. $D$ is 0 for random cuts at any count. It
agrees: the negative runs reach
0.27--0.29 of the annotators' $D$ on T1 and 0.07--0.09 on T2, and every other run at least 0.73 and 0.43.

\subsection{Limitations}
\label{app:seg_metric:limits}
\paragraph{Independence assumptions.}
The latent model assumes that annotators are alike and independent, and that an annotator decides on each boundary
independently of the others. Neither holds exactly. A posterior predictive check shows that annotators keep a fine or
coarse style across clips, differ in precision, and annotations that passed the same reviewer are slightly more alike (\cref{app:human_review}). Boundaries a few seconds apart are often alternative placements of one transition: when the votes for one transition split between two nearby
boundaries, each can fall below $p^*$ although together they reach it, and a cut there is charged rather than
credited; such split pairs are 7\% of the supported boundaries on T1, against 4--5\% in simulated panels, and no
more than simulated on T2. Otherwise the assumptions affect uncertainty, not credit. Our clip-bootstrap intervals keep the panel
fixed; holding the clips fixed and resampling the reference annotators instead gives $\pm$.005 on T1 (\cref{app:extended_results}).

\newpage

\section{Temporal caption score rationale}
\label{app:caption_supp}

The caption score compares two descriptions of the same moment by the logical relation between the events they
state (the same, less, more, or something that excludes it), not by how similar the sentences are. This section
states what the score must do, how it works, why it compares relations, and where it is validated; the following
subsections describe each stage, the ceiling, the limitations and the alternatives we considered. \Cref{app:levels}
gives the specificity levels and the tests.

\paragraph{Requirements.}

\begin{enumerate}[label=R\arabic*, leftmargin=*, itemsep=1pt]
  \item \textbf{Rewording does not change the score.} The ten annotators of a clip describe the same action in
  different words, so a rewording that keeps the meaning keeps the score.
  \item \textbf{Wrong content lowers the score.} Replacing the action or the object of an event often changes a single
  word, and the score falls.
  \item \textbf{Less specific is not wrong.} Annotators also describe the same action at different levels of detail
  (\emph{cleans} / \emph{wipes}). A less specific description conveys less of the reference but states nothing false,
  so it loses recall and keeps precision, whereas a wrong description loses both.
  \item \textbf{Padding does not increase the score.} Repeating content, appending generic actions or writing vaguely
  does not raise the score.
  \item \textbf{Judgments are reproducible and traceable.} The score depends as little as possible on which language
  model makes a judgment and on the order of its inputs, and every credit traces to one pair of events, so that the
  analyses of \cref{sec:analysis} and the audit (\cref{app:audit}) can be run on the same judgments.
\end{enumerate}

\begin{figure}[t]
\centering
\begin{tikzpicture}[
  font=\footnotesize, node distance=5mm and 12mm,
  box/.style={draw, rounded corners=2pt, align=left, inner sep=4pt, text width=#1},
  box/.default=3.6cm,
  lab/.style={font=\scriptsize\itshape, text=black!60},
  >={Stealth[length=2mm]}]
\node[box=3.4cm] (a) {\textbf{A}: \emph{sprays cleaner over the pads and wipes them with a rag}};
\node[box=3.4cm, below=of a] (b) {\textbf{B}: \emph{cleans the pads with a cloth}};
\node[box=4.9cm, right=of a] (ea) {%
  \textsf{A1} spray $\mid$ obj: pads $\mid$ tool: cleaner\\
  \textsf{A2} wipe $\mid$ obj: pads $\mid$ tool: rag};
\node[box=4.9cm, right=of b] (eb) {\textsf{B1} clean $\mid$ obj: pads $\mid$ tool: cloth};
\node[box=4.6cm, right=of ea, yshift=-6mm] (m) {%
  \textbf{Matching}\\
  A1 $\to$ none (Jev $p{=}0.91$)\\
  A2 $\to$ B1 (Jev $p{=}0.62$, so voted:\\
  \quad Sol B1, Sonnet B1)};
\node[box=4.6cm, below=of m] (r) {%
  \textbf{Relations} (A2 vs B1)\\
  action: B \emph{more general} (wipe / clean)\\
  object: \emph{equivalent}\quad tool: \emph{equivalent}\\[3pt]
  \textbf{Credit}\quad $\displaystyle\frac{1\cdot\frac{3}{4} + 1\cdot 1 + \frac12\cdot 1}{2.5} = 0.90$};
\draw[->] (a.east |- ea) -- node[lab, above] {extraction} (ea.west);
\draw[->] (b) -- node[lab, above] {extraction} (eb);
\draw[->] (ea.east) -- (m.west |- ea.east);
\draw[->] (eb.east) -- ++(4mm,0) |- (m.west);
\draw[->] (m) -- node[lab, right] {matched pairs} (r);
\end{tikzpicture}
\caption{The three judging stages on one phase pair (illustrative; the action level ratio $\frac34$ is ``clean'' (broad
activity, level 2) for ``wipe'' (operation, level 3)). Extraction puts the applied substance in the tool role whatever
the word order. Matching pairs each event of A with one of B's or none; the matching model (Jev) decides alone when it
is confident ($p \ge 0.7$), otherwise three judges vote. Relations are judged the same way, and a fixed rule turns
them into a credit.}
\label{fig:judge_pipeline}
\end{figure}
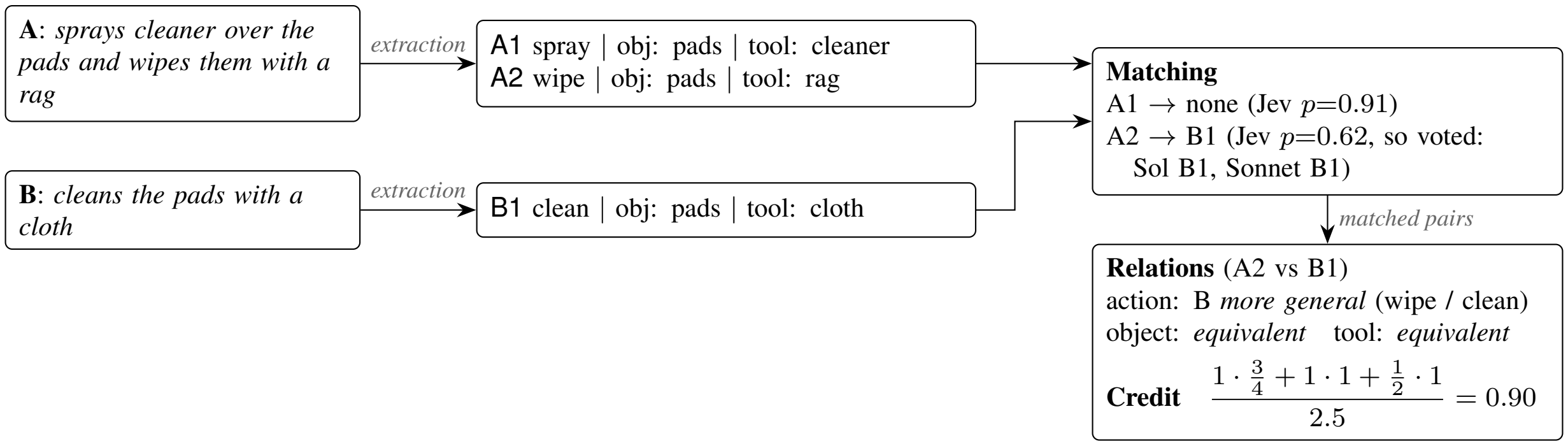

\paragraph{How the score works.}
A system's description of a segment is compared with each reference annotator's description of the overlapping
segment, in three stages (\cref{fig:judge_pipeline}). \emph{Extraction} (\cref{app:judge_extraction}) turns each
description into \emph{events}: one per stated action, with the things involved in \emph{roles} (object, tool, place,
\dots). \emph{Matching} (\cref{app:judge_matching}) decides which reference event, if any, describes the same event as
each system event. \emph{Relations} (\cref{app:judge_relations}) compare the words of each matched pair role by role
(equivalent, more general, exclusive, \dots), and a fixed rule turns the relations into a credit between 0 and 1.
Credits give precision (over the system's events) and recall (over the references' events), and their $F_1$.
Language models make the judgments. Every question is first put to Jev (\texttt{jev-1.14}, TypeSafe), a commercial
model that returns a probability for each answer choice and no generated text; its vendor has no model among the
scored systems. Jev decides alone when the probability of its answer is at least 0.7. Otherwise three models from
three providers vote (GPT-6.1 Sol, Claude Sonnet 5.5 and Gemini 4 Argon), the third being asked only when the first
two disagree. The credit rule, the assignment of events and the aggregation are deterministic.

\paragraph{Why relations rather than similarity.}
Annotators describe one action in different words, and a single changed word can describe a different action.
\Cref{tab:metric_examples} lists T2 captions with one word changed, each scored against the overlapping segments of
the nine other annotators (selected examples; means over all perturbations are in \cref{app:judge_perturb}). A
different action on the same object (tighten and loosen, pour and scoop, remove and install) keeps nearly all words,
and BLEU-4, ROUGE-L, BERTScore and the cosine change by a few percent or not at all. A synonym has the reverse effect:
``Lift'' for ``Pick up'' lowers BLEU-4 more than the unrelated ``Roll up'', and BERTScore gives the two edits the same
value (.977 and .978). Our score keeps the synonym's credit (equivalent actions) and removes nearly all credit from the
different action (opposite, exclusive or compatible actions earn nothing for the action); a caption with the other
hand finds a counterpart in few references.

\begin{table*}[t]
\centering
\small
\setlength{\tabcolsep}{4pt}
\begin{tabular}{@{}p{7.4cm}ccccc@{}}
\toprule
Caption, with the changed word & Quorum & BLEU-4 & ROUGE-L & BERTScore & Cosine \\
\midrule
\textbf{Tightens $\to$ Loosens} the screw with the left hand while supporting the white frame with the right hand. & .54 $\to$ .05 & .55 $\to$ .48 & .54 $\to$ .54 & .956 $\to$ .948 & .774 $\to$ .739 \\
\textbf{Pours $\to$ Scoops} water out of the pot with the left hand and places the steel wool scrubber on the dish rack with the right hand. & .74 $\to$ .28 & .83 $\to$ .81 & .85 $\to$ .81 & .984 $\to$ .975 & .888 $\to$ .868 \\
\textbf{Remove $\to$ Install} the front bumper's air intake grille with both hands. & .34 $\to$ .06 & .68 $\to$ .68 & .39 $\to$ .39 & .922 $\to$ .921 & .672 $\to$ .699 \\
\textbf{Pick up $\to$ Roll up} the protective pad with both hands. & 1.00 $\to$ .00 & 1.00 $\to$ .84 & 1.00 $\to$ .88 & 1.000 $\to$ .978 & .945 $\to$ .893 \\
\textbf{Pick up $\to$ Lift} the protective pad with both hands. (synonym) & 1.00 $\to$ 1.00 & 1.00 $\to$ .70 & 1.00 $\to$ .79 & 1.000 $\to$ .977 & .945 $\to$ .912 \\
Picks up the bicycle handlebar from the ground with the \textbf{right $\to$ left} hand. & .53 $\to$ .04 & 1.00 $\to$ .97 & .83 $\to$ .73 & .965 $\to$ .963 & .787 $\to$ .782 \\
\bottomrule
\end{tabular}
\caption{\textbf{Selected examples of one-word changes to T2 captions.} Each cell gives the score of the annotator's
caption and of the changed caption against the nine other annotators' overlapping segments. Quorum: mean credit of the
caption's events.}
\label{tab:metric_examples}
\end{table*}

Three properties of similarity scores explain these cases. First, opposites and alternatives are similar:
representations learned from co-occurrence merge similarity with association\footnote{F.~Hill, R.~Reichart, and A.~Korhonen. SimLex-999: Evaluating semantic models with (genuine) similarity estimation. \emph{Computational Linguistics}, 2015.} and give nearly
the same vector to antonyms and to alternatives such as \emph{east} and \emph{west}\footnote{N.~Mrk\v{s}i\'c et al. Counter-fitting word vectors to linguistic constraints. In \emph{NAACL}, 2016.}; BERTScore
is less sensitive to an error when the candidate is lexically close to the reference\footnote{M.~Hanna and O.~Bojar. A fine-grained analysis of BERTScore. In \emph{WMT}, 2021.}, and Chen
and Eger\footnote{Y.~Chen and S.~Eger. MENLI: Robust evaluation metrics from natural language inference. \emph{TACL}, 2023.} propose natural language inference in place of similarity for this reason. Second,
specificity has a direction: ``cleans the pads'' is true whenever ``scrubs the pads'' is, not the reverse. A symmetric
similarity cannot say which description states more, so a less specific and a wrong description both appear as a
lower value, whereas hypernymy and entailment form a partial order\footnote{I.~Vendrov, R.~Kiros, S.~Fidler, and R.~Urtasun. Order-embeddings of images and language. In \emph{ICLR}, 2016.}; our score uses the
direction (R3, measured in \cref{app:judge_perturb}). Third, a similarity value needs a threshold to decide whether
two captions describe the same action, and the synonym and the different action above can receive the same value. A
relation from a closed set determines the credit by a fixed rule (\cref{app:judge_relations}). The labels follow
natural logic~\cite{maccartney2009extended}; similarity ratings serve only as an external check
(\cref{app:human_studies}).

\paragraph{Validation of the score.}
The studies that validate the score are in several sections, which the main text cites by number.

\begin{enumerate}[label=V\arabic*, leftmargin=*, itemsep=1pt]
  \item \textbf{Correctness} (\cref{app:audit}). Raters checked 13{,}312 caption events against the video. Across the
  annotators and the audited models, the order by caption score matches the order by the share of events judged wrong
  (Spearman's $\rho = -.88$ on T1 and $-.89$ on T2), and the credit of an event separates the events judged correct
  from those judged wrong with an AUC of .73 on T1 and .72 on T2.
  \item \textbf{Human similarity ratings} (\cref{app:human_studies}). Our score agrees with ratings of caption pairs
  about as closely as the embedding metrics and more closely than SPICE, BLEU-4 and CIDEr. On pairs where our score and another metric disagree strongly, raters
  side with our score on 76--81\% of T2 and 71--76\% of T1 cards against BERTScore and an embedding cosine
  (\cref{app:disagreement_study}).
  \item \textbf{Perturbations} (\cref{app:judge_perturb}). Our score shows the expected reaction to all 20 controlled
  edits on each tier.
  \item \textbf{Dependence on the judge} (\cref{app:judge_dependence}). With a single language model in place of the
  vote, the mean scores differ by at most 4\% of their mean and the rank correlation is .96 on T1 and .97 on T2;
  none of GPT-6.1 Sol, Claude Sonnet 5.5 and (on T1) Gemini 4 Argon alone significantly favors its vendor's
  models.
  \item \textbf{Design choices} (\cref{app:judge_matching,app:judge_limits}). The matching rule judges 98\% of T1 and
  99\% of T2 captions on their content, and alternative credit values change the ranking only for models within .002 of each other (Spearman's
  $\rho \geq .95$).
  \item \textbf{Ranking stability} (\cref{app:ranking_exp}) across panels of references, and the relation of the score
  to an embedding similarity on annotator pairs (\cref{app:hlv-event-vs-bge}).
\end{enumerate}

\subsection{Extraction}
\label{app:judge_extraction}

Extraction turns a free-text description into events that can be compared word by word. An extractor (Claude Sonnet
5.5, low effort, structured output) reads one description at a time, with the phase's goal as context. An event has an \emph{action} (the verb with its particle, \emph{rolls out}) and up
to six roles: the \emph{object} acted on, a \emph{product} that comes into being (a hole, a knot), the \emph{material}
it is made from, the \emph{instrument}, the \emph{source} and the \emph{destination} (where something goes, or the
surface or container the action happens on or in). Object, product and material are core roles; with the action they
identify the event. The others are peripheral. Each event also records the hand (left, right, both or unspecified),
which the T2 score uses to compare each hand's actions separately (\cref{app:cap_worked}). The roles
follow VerbNet's thematic roles~\cite{kipper2008verbnet}, each defined by a property test rather than by syntactic
position, so ``wipes the table with a rag'' and ``uses a rag to wipe the table'' give the same event. An earlier split
of the object into patient and theme carried most of the disagreement between extractors and was merged.

\paragraph{Rules for hard cases.} Each of the following rules removes a disagreement found in audits of the
extraction. A light verb gives way to the verb it introduces (``uses a
brush to sweep'' is \emph{sweep}); idioms stay whole (\emph{puts in order}). Pronouns and omitted objects are filled
from the description or its goal when unambiguous. One action on several things gives one event per thing. A purpose
clause is not an event, except in a goal, where the purpose is the goal (``takes grass fodder to feed the goat'' is
\emph{feed}). A substance or covering applied to a surface is the instrument and the surface the object, in either
word order (``sprays cleaner over the pads'', ``sticks tape on the paper''), a construction on which two extractors
split. A product next to an object joins the action (``cuts the paper into strips'' $\to$ \emph{cuts into strips},
object \emph{paper}); as a separate role it cost a description that names the product a quarter of the event against
one whose verb implies it (\emph{bores a hole in the cap} against \emph{punctures the cap}).

\subsection{Matching}
\label{app:judge_matching}
Matching decides which events of two descriptions describe the same event, first by segments and then by events.

\begin{figure}
    \centering
    \includegraphics[width=0.55\linewidth]{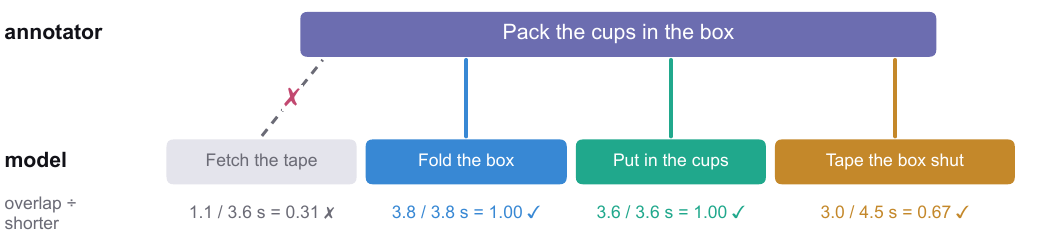}
    \caption{Comparing segments across granularity. Two segments are eligible to be matched only when their overlap is more than half the length of the shorter one.}
    \label{fig:matching}
\end{figure}

\begin{figure*}[t]
  \centering
  \includegraphics[width=0.8\textwidth]{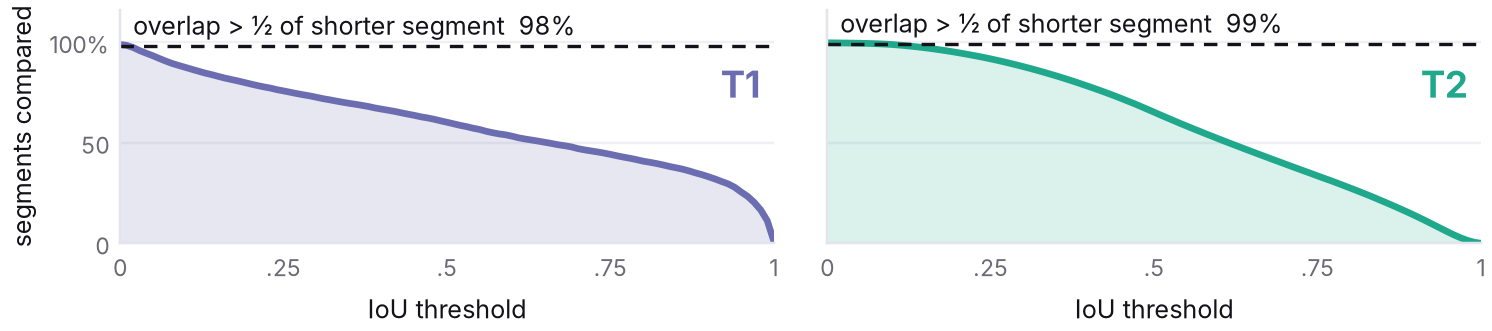}
  \caption{\textbf{A temporal-IoU gate leaves many captions unjudged.}
  Share of an annotator's segments that a segment of one other annotator, taken as the single reference, matches at IoU $\geq t$, for T1 phases (left) and T2 segments (right); pooled over all pairs of annotators of a clip.
  At WGO-Bench's threshold of 0.75~\cite{macrodata2026wgo}, only 44\% of T1 and 33\% of T2 captions would be judged on their content.
  Matching when two segments overlap by more than half of the shorter one (dashed) judges 98\% and 99\%.}
  \label{fig:tiou_compared}
\end{figure*}

\paragraph{Which segments are compared.} Two segments are compared when they overlap by more than half of the shorter
one (\cref{fig:matching}). Coarse and fine segmentations of the same stretch can then be compared, and 98--99\% of
segments find a counterpart, where a temporal-IoU gate leaves many without one (\cref{fig:tiou_compared}).

\paragraph{Which events are the same.} For each compared pair, the judges are asked, for every event of A, which
of B's events describes the same action at the same moment in the video (in any wording, more or less
specific) or none; they are explicitly not asked whether B is right. The question is asked in both directions, so the
order of A and B does not matter, and three different votes give no match. On 2{,}000 sampled T1 decisions, Jev's lone
decision equals the full vote on 93.1\% of events. Behind the eight models' low-effort scores
(0.42 million events on T1, 3.1 million on T2), Jev decided 87\% and 86\% of events alone, the first two voting
judges disagreed on 22\% and 26\% of the rest, and 0.16\% and 0.12\% of all events found no match.

\begin{figure}
    \centering
    \includegraphics[width=0.7\linewidth]{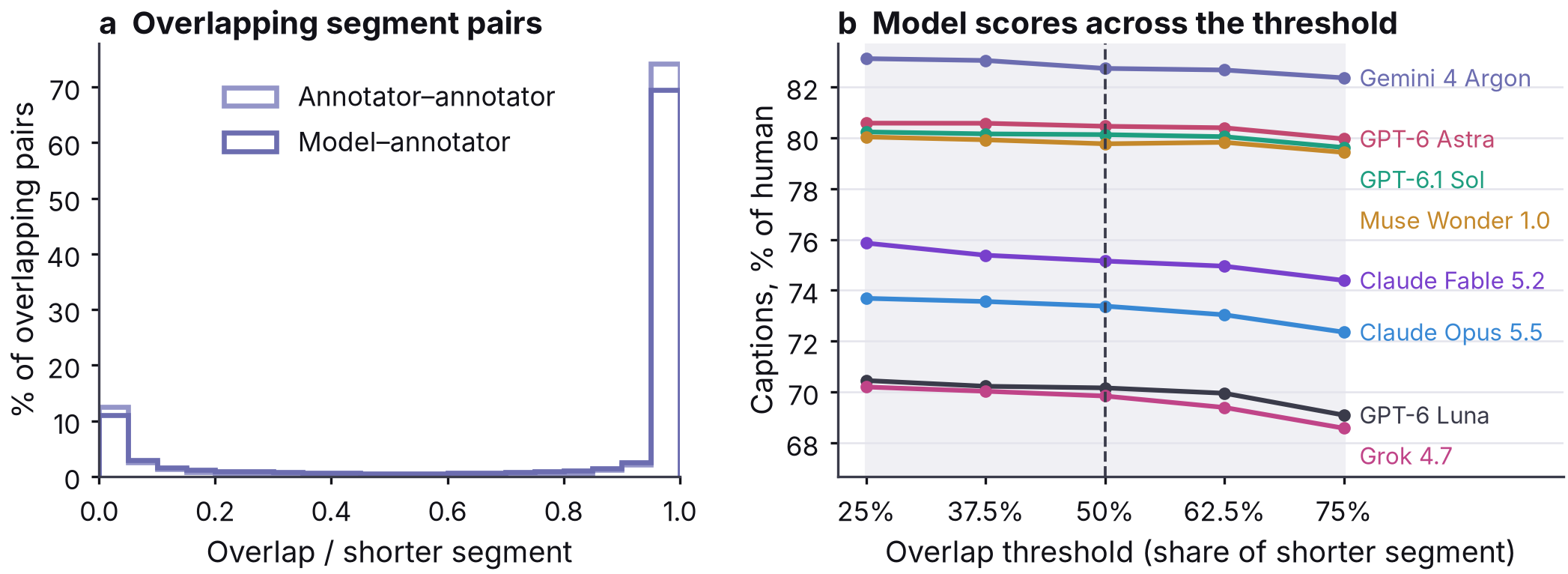}
    \caption{(a) Overlap divided by the shorter segment is bimodal: few segments straddle a boundary. (b) The
    overlap threshold barely changes models' scores relative to the annotators.}
    \label{fig:caption_overlap_threshold}
\end{figure}

\paragraph{Comparison with a temporal-IoU gate.}
\label{app:tiou_unmatched}
Dense-captioning metrics compare captions only above a temporal IoU $t \in \{0.3, 0.5, 0.7, 0.9\}$~\cite{krishna2017dense}.
Against each other annotator as a single reference, such a gate leaves 37\% of an annotation's T1 segments and 48\% of
its T2 segments unmatched on average over $t$ (47\% and 49\% pooled over segments; \cref{fig:tiou_compared}), against
2\% and 1\% under our rule.
\paragraph{Sensitivity to the overlap threshold.}
\label{app:overlap_guard}
With the threshold anywhere from 25\% to 75\% (87 T1 clips), only 6.8\% of overlapping model--annotator pairs fall in
between, no model moves by more than 1.3 points of the annotator score (95\% intervals are 7--8 points wide), and no
two models trade places (\cref{fig:caption_overlap_threshold}).

\paragraph{One-to-one assignment.}
Credits are assigned within each comparison of an annotation $X$ with an annotation $Y$, separately in each
direction: for precision $X$ is the system and $Y$ a reference, and for recall $X$ is the reference and $Y$ the
system. A candidate for an event of $X$ is an event of $Y$ that the matching stage paired with it, in either direction
of the question, in a segment that overlaps its own (on T2, of the same hand; \cref{app:cap_worked}). Each event of $X$ receives the credit
of at most one of its candidates, and an event with no candidate receives 0. The Hungarian algorithm finds the
assignment with the largest total credit under the constraint that an event of $Y$ gives its credit to at most one
event of $X$. Two system events that are paired with the same reference event therefore cannot both earn its credit.
The one that is not assigned earns the credit of another candidate if it has one and 0 otherwise, so writing an event
twice does not raise precision (in \cref{app:judge_perturb}, writing every caption twice lowers precision by 44\% on
T2).

The constraint has one exception. When the judges label the action of the $Y$ event \emph{more general} than the
action of the $X$ event (``cleans'' in $Y$ for ``wipes'' in $X$), the pair does not use up the $Y$ event, and any
number of $X$ events may take their credit from it, since one general action can stand for several specific ones. The
exception applies in both directions and to no other relation. The credit of such a pair is already reduced by the
level ratio of the action (\cref{app:judge_relations}), but it is not reduced again when the pair repeats: a system
that writes the same specific event several times against a reference that states only the more general action is
credited each time. This is the one rule that departs from R4. At high effort on T1 (the eight models and the annotators), 3.8\% of the
events in the precision direction and 1.7\% in the recall direction are credited only through this exception. Scored
strictly one to one, the raw $F$ of the models falls by .015--.035 and that of the annotators by .010, mostly in
precision (models $-.018$ to $-.037$, annotators $-.008$). The top four models keep their order (Spearman's
$\rho = .98$ over the eight), with Claude Fable~5.2 and GPT-6 Luna exchanging fifth and sixth place. On T2 (the eight models at high effort, NVIDIA Flora and the annotators) the exception matters less: 0.7\% of
the events in the precision direction and 1.1\% in the recall direction are credited only through it. Scored strictly
one to one, the raw $F$ of the models falls by .003--.012 and that of the annotators by .003, mostly in recall, and the
order of the nine systems does not change ($\rho = 1.00$).

\subsection{Relations and credit}
\label{app:judge_relations}

Relations say how the words of two matched events relate, and the credit rule turns them into a number. For each
matched pair, the judges compare the two actions and, role by role, the participants, in the context of both
descriptions. The labels follow natural logic~\cite{maccartney2009extended}: \emph{equivalent}, \emph{more
specific} or \emph{more general} (the same thing at a finer or coarser level: \emph{ceramic bowl} / \emph{bowl},
\emph{scrubs} / \emph{cleans}), \emph{exclusive} (something else in its place: \emph{towel} / \emph{blanket},
\emph{cuts} / \emph{folds}), \emph{compatible} (another participant of the same action, such as a container and its
contents, or an accompanying action, \emph{holds} / \emph{wipes}), and for actions \emph{opposite}. On 2{,}000
sampled decisions, 94.7\% of the decisions with Jev answering first equal the full vote's. Over the 3.8 million relation
decisions behind the published T1 scores, Jev decided 56\% and 2.5\% had three
different answers, which take the most contradictory label among them (opposite, exclusive, compatible), otherwise
\emph{equivalent}. Each word's specificity level is assigned by a fixed rule (\cref{app:levels_rule}).

\paragraph{Credit.} The rule is fixed in advance. No match, or an exclusive or opposite action, gives the event 0; a compatible action earns
0 for the action field only. Each field keeps 1 when B's words are equivalent or more specific, the level ratio
$(\min(\ell_B, \ell_A{-}1)+1)/(\ell_A+1)$ when they are more general, and 0 for a generic word or any other relation.
The event's credit is
\begin{equation}
  c = \frac{k_{\text{action}} + \overline{k}_{\text{core}} + \tfrac12\,\overline{k}_{\text{peripheral}}}
           {1 + [\text{core}] + \tfrac12\,[\text{peripheral}]},
  \label{eq:judge_credit}
\end{equation}
where $\overline{k}$ is the mean over A's filled roles of each group and the brackets are 1 when A fills a role of the
group. Core roles are object, product and material; the others are peripheral. Four rules refine the fields:
\begin{itemize}[leftmargin=*, itemsep=0pt, topsep=2pt]
  \item \emph{Substitutes.} An exclusive core participant keeps 0 for its role without voiding the event; two things
  that trade roles (``puts the cup on the plate'' / ``puts the plate on the cup'') void it.
  \item \emph{Alternations.} When B leaves A's role empty, A's thing may match B's thing in another role (``waters it
  onto the plant'' / ``waters the plant'').
  \item \emph{Cross-role matching.} Likewise when B fills the role with a merely compatible participant (``cleans the
  basin'' / ``removes grime from the basin''); Jev rules such a candidate out alone at 0.7 probability on non-matching
  labels, which lost 3 of 735 matches in a check.
  \item \emph{Identification.} B must say enough to identify A's event. We add the level of B's action, counted only
  when the action relation is equivalent, more specific or more general, and the highest level among B's things that
  match one of A's roles (\cref{tab:levels}). If the sum is below 2, A earns 0 from B. When the same sum for A's own
  action and core things is below 2, that sum replaces the threshold. ``Picks up the items'' (a ubiquitous motion,
  level 1, and a generic thing, level 0) thus gives no credit to ``picks up the scraper'', whereas two equally generic
  events credit each other.
\end{itemize}
The goal and the actions of a T1 phase are scored separately (two \emph{slots}). In each slot, precision and recall
are computed per clip and averaged over clips, $F_1$ is taken of the two averages, and the combined score weighs the
two slots' $F_1$ equally. \Cref{app:cap_ceiling} follows one system through this computation.

\subsection{Caption ceiling}
\label{app:cap_ceiling}

The references disagree, so no output reaches $F = 1$. The caption score expresses a system's $F$ relative to the $F$
of an annotation constructed to agree with the references as closely as possible. We describe the construction and
then follow one row of \cref{tab:main} from the per-clip precision and recall to the reported value.

\paragraph{Construction.}
For each clip and held-out annotator $h$, a local search assembles segments of the other nine annotators, verbatim with
their spans and captions, to maximize the expected $F$ against those nine; a segment's credit against its own author is
replaced by the mean credit the others give it. On T2 the search runs within each T1 phase. The assembled annotation
contains sentences of all nine annotators, so it cannot be scored against them. It is scored against $h$ alone, with
the judges and gates (Jev deciding alone at $p \ge 0.7$), the matching, the credit rule and the assignment that are used for a system. It consists of sentences annotators wrote, so a system could have produced it, and it needs no judgment beyond the annotator-to-annotator comparisons.

\paragraph{Values.}
On T1 the ceiling's combined $F$ is .618 (goals .631, actions .606; precision .66, recall .58), and the annotators
obtain 0.86 of it; on T2 it is .678 (precision .72, recall .64), and the annotators obtain 0.87. For given spans, a
ceiling is built the same way on those spans (\cref{app:given}).

\paragraph{Computation of a table row.}
\label{app:cap_worked}
All caption values of \cref{tab:main} come from one scoring run per tier, with the extractor, the judges and the rules
of this section. Held-out annotators score against the other nine, models against all subsets of nine annotators, and precision and recall are averaged over clips before $F$ is computed. We follow GPT-6.1 Sol on T1.

\emph{Reference panel.} For each clip and slot, the model's events are compared with each of the annotations
separately (\cref{app:judge_matching}). The precision of the clip is the mean over the model's events of each event's
credit averaged over the references. A reference with no matching event contributes 0. The recall of the clip is the summed credit of
all references' events divided by their number. Each annotator is scored in the same way against the other nine. 

\emph{Averaging order.} Precision and recall are each averaged over the 87 clips, and $F$ is the harmonic mean of the
two averages; it is not an average of per-clip $F$ values. For Sol (high effort) the goal slot has $P = .406$, $R = .467$ and
$F = .435$, and the actions slot $P = .306$, $R = .508$ and $F = .382$. The combined value is
$F = \tfrac12(.435 + .382) = .408$. The ten annotators obtain between .486 and .514, with a mean of .502.

\emph{Ceiling.} The ceiling is scored against one held-out annotator, whereas a system is scored against a panel with
recall pooled over the panel's events, and $F$ is not the same quantity in the two settings. Scored one against one
as the ceiling is, the annotators obtain .534; scored as systems they obtain .502. We therefore express the system
and the ceiling each relative to the annotators measured in its own setting:
\[
\text{caption score} \;=\; \frac{F_{\text{system}} \,/\, F_{\text{annotators}}}{F_{\text{ceiling}} \,/\, F'_{\text{annotators}}}
\;=\; \frac{.408 \,/\, .502}{.618 \,/\, .534} \;=\; \frac{.813}{1.158} \;=\; .70 ,
\]
where $F'_{\text{annotators}}$ is the annotators' $F$ in the setting of the ceiling. The annotators' row is
$F'_{\text{annotators}} / F_{\text{ceiling}} = .534 / .618 = .86$. A system thus keeps its ratio to the annotators,
$.408 / .502$, on the reported scale.

\emph{Precision and recall columns.} The P and R columns divide the system's precision and recall, averaged over
clips and, on T1, over the two slots, by the ceiling's (.663 and .579 on T1): for Sol, $\tfrac12(.406 + .306) / .663 = .54$
and $\tfrac12(.467 + .508) / .579 = .84$. The ceiling maximizes $F$, so its precision and recall are not bounds. Because P and R omit T1's two-setting factor ($.534/.502 = 1.06$), T1's Caption column is not their harmonic mean.

\emph{T2.} A T2 caption states what each hand does, and the score compares each hand's actions with the same hand's
actions in the references. Claude Sonnet~5.5 labels every extracted event as an event of the left hand, of the right
hand, of both hands, or of no stated hand. The score is computed in two passes, one per hand. The pass of a hand
contains the events of that hand, of both hands and of no stated hand. Within a pass, a both-hands event counts as an
event of the pass's hand, an event can be credited only against an event of the same hand, and an event of no stated
hand can be credited against either. An event of the pass's hand has weight 1, and a both-hands event or an event of
no stated hand has weight $\tfrac12$ in each pass, so that every event has total weight one. For each clip, the
weighted credits of the two passes are summed and divided by the summed weights, for precision and for recall, before
the clips are averaged; the ceiling is pooled in the same way. The score is
the system's $F$ divided by the ceiling's $F$. For Sol (high effort), $P = .484$, $R = .388$ and $F = .431$, giving
$P / .719 = .67$, $R / .642 = .60$, and $.431 / .678 = .64$. The annotators' mean $F$ is .592, and $.592 / .678 = .87$. The annotators were not scored in the
setting of the ceiling on T2, so the two-setting correction of T1, which multiplies every T1 model score by
$.534 / .502 = 1.06$, is not applied. The ratio between any two rows of a tier does not depend on this correction; it
affects only where the value 1 lies on the T2 scale.

\emph{Intervals.} The $\pm$ of \cref{tab:main} is a 95\% percentile interval over 2{,}000 resamples of the clips (on
T2 both hands of a clip are resampled together). In each resample the per-clip precision and recall of the system, of
the annotators and of the ceiling are averaged again and the whole ratio is recomputed. The annotators of a clip are
not resampled.

\paragraph{Limits.}
The search is a heuristic restricted to annotators' sentences, so the ceiling is the best score we could construct,
not a proven maximum, and a score above 1 is possible. The single annotator who agrees most with the others obtains less (.599 against .618 on T1, .643
against .678 on T2).

\subsection{Limitations}
\label{app:judge_limits}

\Cref{tab:judge_limits} lists the judge's design choices with their measured effect, from rescoring the cached judgments or
from the judges' decision records. Most move all systems together and leave the ranking unchanged.

\begin{table}[t]
\centering
\small
\setlength{\tabcolsep}{4pt}
\begin{tabular}{@{}p{0.27\linewidth}p{0.40\linewidth}p{0.27\linewidth}@{}}
\toprule
Design choice & What happens & Measured effect \\
\midrule
Extra detail is penalized in precision &
A system word more specific than the reference's (\emph{dices} / \emph{cuts}) keeps only the level ratio in the
precision direction, as if it were vague &
Removing the penalty: $+0.017$ to $+0.032$ per model, $+0.011$ for annotators; two pairs of models within .002 swap
(Spearman 0.95) \\
Role alternations with both roles filled &
The same thing in different roles on the two sides (``shovels mortar into the mold'' / ``fills the mold with
mortar'') is not matched when the same-role relation is not ``compatible'' &
0.9\% of judged event pairs; mean credit 0.73 vs.\ 0.66 for the others; at most 0.3 points of mean credit \\
Gated decisions &
Jev decides alone when confident instead of the vote &
Pairing: 93.1\% of events equal the full vote; relations: 94.7\%; cross-role rule-out: 3 of 735 matches lost \\
Judge disagreement &
The first two judges disagree on a share of decisions; the third decides, or the split rule &
Relations: Jev alone 56\%; of the rest, the first two disagree on 46\% (third judge 17.7\% of all decisions,
split rule 2.5\%). Pairing (T1): Jev alone 87\% of events; the first two disagree on 22\% of voted events (2.9\% of
all; 0.16\% split, so no match) \\
Identification floor &
A generic event gives no credit to the event it is compared with, unless that event is equally generic &
Controls: generic captions score 0.008 (0.069 without the floor); models $-0.004$ to $-0.007$, annotators $-0.006$ \\
Substitutes void only their role &
An exclusive core participant (\emph{cake} / \emph{pastry}) keeps 0 for that role, not for the event &
$+0.011$ to $+0.018$ per model, $+0.018$ for annotators vs.\ voiding the event; ranks unchanged \\
Levels by rule &
Specificity levels come from a fixed rule (\cref{app:levels_rule}), not from the judges' reading of each word in context &
The judges' median level instead of the rule changes each score by at most 0.001 \\
Text only &
The judge compares text with text; a correct system event missing from every reference earns nothing &
Bounded by reference agreement: annotators score 0.502 against each other \\
\bottomrule
\end{tabular}
\caption{Design choices of the caption judge and their measured effect on the combined score (scale 0--1).
Effects from rescoring the eight models' low-effort T1 runs and the annotators (87 clips) from the cached
judgments with one rule changed at a time; all other rows also use the published scorer. Extraction errors are not
included and are not measured separately; making every model call again, the extraction included, changes the score of
a T1 annotation by .01 on average (\cref{app:judge_dependence}).}
\label{tab:judge_limits}
\end{table}

The precision penalty for extra detail is the largest effect: the level ratio is applied in both directions,
although in the precision direction a more general \emph{reference} does not contradict the system's detail. Removing
it raises the models by .017--.032 and the annotators by .011 (Gemini 4 Argon from 84\% to 86\% of the annotator
score), and only two pairs of models within .002 of each other change order; we keep the symmetric rule and report the effect. The judges also come from
providers of scored models; every non-gated decision is a majority across providers, and with one model alone in place
of the vote no judge model significantly favors its vendor's models (\cref{app:self_preference}).

The score also depends on commercial models that their providers can update or withdraw: Jev, which decides 87\% of
the pairings and 56\% of the relations alone, the three voting models and the extractor. Once one of them changes,
new calls no longer reproduce the reported scores, and a system scored with a replacement is comparable with the
reported systems only if these are scored again with the same replacement. Replacing the vote by a single model
changes the mean score by at most .015 and the ranking little ($\rho \geq .96$, \cref{app:judge_dependence}).

\subsection{Comparison with alternatives}
\label{app:judge_rationale}

We compare simpler alternatives against R1--R5: $n$-gram and embedding metrics, event-based metrics with a binary
match, and LLM judges. The measurements are in \cref{app:judge_perturb,app:judge_dependence}.

\textbf{$N$-gram and embedding metrics.}
BLEU~\cite{papineni2002bleu}, METEOR, ROUGE-L and CIDEr~\cite{vedantam2015cider} do not meet R1: a paraphrase
lowers them by 24--63\% (\cref{fig:perturb_metrics}). Embedding metrics tolerate rewording but barely react to errors:
for a wrong object or action, BERTScore~\cite{zhang2020bertscore} falls by 1--2\% and the cosine by 8\% and 4\%,
against 39\% and 61\% for our score. Neither group reacts to captions moved by 30\,s.

\textbf{Event-based metrics with a binary match.}
Our method decomposes a description into units verified against the references, like the Pyramid
method~\cite{nenkova2004evaluating}, SPICE~\cite{anderson2016spice}, FActScore~\cite{min2023factscore},
AutoDQ~\cite{wang2024tarsier} and WGO-Bench~\cite{macrodata2026wgo}, which decide each unit by a binary match and leave
R3 and R4 open. A WGO-Bench style score lowers precision and recall together for broad objects ($-35\%$, $-34\%$),
rises when generic or repeated actions are added ($+7\%$, $+3\%$), and its IoU gate leaves over half of the captions
unjudged (\cref{fig:tiou_compared}). AutoDQ separates precision from recall but ignores timing and repeats. We keep the
decomposition and replace the binary decision by a relation and a credit that depends on it and on specificity.

\textbf{A holistic LLM judge.}
The strongest alternative is one language-model call that reads all references and the candidate and rates their
agreement. We compare with three such judges (GPT-6.1 Sol, Claude Sonnet 5.5 and Gemini 4 Argon; prompt in
\cref{app:prompts}). We did not adopt it because a reference metric has to give the same result whichever model runs
it and has to show which events it credited. The holistic judge meets neither requirement, and its advantage in
agreement with human ratings is small compared with how little people agree with each other.

\emph{Dependence on the judge model.} On the same annotations two holistic judges rank the annotations at
$\rho = .63$ and their mean scores span .69 to .75, as documented for such
judges~\cite{zheng2023judging,wang2024fair,yang2026omnicapbench}. With a single model in place of the vote of our
score, $\rho \geq .96$ and the mean changes by at most .015 (\cref{app:judge_dependence}).

\emph{Own-vendor preference.} Three of the scored vendors also provide the judges. On T1, Claude Sonnet 5.5 and
Gemini 4 Argon as holistic judges favor their vendor's models by 3.6\% of the annotator
score~\cite{panickssery2024llm}; on T2 only Gemini 4 Argon appears to (+2.4\%), and not once each judge's level is taken into account. Under our score no judge model
significantly favors its vendor on either tier (\cref{app:self_preference}).

\emph{Specificity and error.} A broad object costs the holistic judge more than a wrong one ($-32\%$ against
$-22\%$; our score $-17\%$ against $-39\%$), although the annotation guidelines allow a general term and not a wrong
one, and its precision- and recall-like ratings fall together where our precision is kept. It also reacts less to a
wrong action ($-35\%$ against $-61\%$; \cref{app:judge_perturb}).

\emph{Output.} It returns one score per caption, without the alignment or the per-event verdicts that the analyses of
\cref{sec:analysis} and the audit require.

\emph{Agreement with people.} Human similarity ratings (\cref{app:human_studies}) separate
the two weakly: raters agree with each other at Krippendorff's $\alpha$ of .53 (T2) and .47 (T1) on whole captions,
and an overall rating does not separate a less specific description from a wrong one (R3). The score is not fitted to
these ratings, which serve as a check. On the perturbation tests the judge meets 18 of the 20 expectations and our
score all 20.

\textbf{A pairwise LLM judge.}
A middle option keeps our matching, precision and recall and replaces events, relations and the credit rule by one
model rating per caption pair (how much of A's content B states, 0--1). It barely reacts to a reversed goal ($-3$ to
$-6\%$, against $-20\%$ for our score), its judges agree less (mean $\rho$ of .89 against .96), and the mean of its
three judges meets 16 of the 20 T1 tests and 18 of the 20 T2 tests: it rises when phases are joined and barely lowers
recall for a generic goal or broad verbs.

\textbf{Precedent.}
The design follows established practice: content units weighted by the number of references that state them (the
Pyramid method~\cite{nenkova2004evaluating}), atomic units in place of holistic
ratings~\cite{liu2023revisiting}, a fixed rule from categories of difference to a score
(MQM~\cite{lommel2014mqm,freitag2021experts}), and perturbation tests with expected
outcomes~\cite{ribeiro2020checklist,sai2021perturbation}.

\textbf{Credit values.} The numbers in the credit rule are design choices; the alternatives in \cref{tab:judge_limits} change a system's score by at most .032 and swap only
models within .002 of each other (Spearman $\rho \geq .95$). With the goal weight at $\tfrac13$ or $\tfrac23$ instead of $\tfrac12$, each model's
score relative to the annotators changes by at most 2.9 points, and only models within about .001 swap (GPT-6 Astra
and GPT-6.1 Sol; GPT-6 Luna and Grok~4.7).
Other peripheral weights (0 to 1) change a model by at most 1.7 points, and a flat credit of $\tfrac12$ or
$\tfrac34$ for a more general word by at most 2.9 and 0.6, with Luna and Grok the only pair that swaps.

\section{Caption score tests and ablations}
\label{app:levels}

This section gives the rule that assigns specificity levels (\cref{app:levels_rule}) and tests the caption score with
perturbations of known effect (\cref{app:judge_perturb}) and against the choice of judge model
(\cref{app:judge_dependence}); human verdicts are in \cref{app:disagreement_study}.

\subsection{Levels and their assignment}
\label{app:levels_rule}

Partial credit for a more general word depends on how specific each of the two words is. This subsection gives the
levels and the rule that assigns them.

\paragraph{Role of the levels.}
When the judges decide that $B$'s phrase is \emph{more general} than $A$'s (``moves'' for ``places'',
``container'' for ``jar''), the field earns partial credit set by the two phrases' specificity levels: 0--4 for actions
and 0--3 for things (\cref{tab:levels}). With levels $\ell_a$ for $A$ and $\ell_b$ for $B$, it keeps
\begin{equation}
  k(\ell_a, \ell_b) =
  \begin{cases}
    0 & \ell_b = 0, \\[2pt]
    \dfrac{\min(\ell_b,\ \ell_a - 1) + 1}{\ell_a + 1} & \text{otherwise,}
  \end{cases}
  \label{eq:levels_kept}
\end{equation}
of the field's credit (an equivalent or more specific word keeps 1): ``cuts'' (3) for ``dices'' (4) keeps $0.8$, and
``prepares'' (2) keeps $0.6$. Levels also define the \emph{identification floor} (\cref{app:judge_relations}): an event
that matches none of the other event's things with a non-generic thing of its own, and whose action is no more than a
ubiquitous motion, gives no credit to the event it is compared with, unless that event is no more specific. The judges decide whether partial credit applies; the levels only set its amount, by a deterministic rule from
closed word lists, the phrase's syntax and WordNet~3.0~\cite{miller1995wordnet} via NLTK~3.10.4~\cite{bird2009nltk}.

\begin{table}[h]
\centering
\small
\setlength{\tabcolsep}{4pt}
\begin{tabular}{@{}clp{0.6\linewidth}@{}}
\toprule
Level & Name & Examples \\
\midrule
\multicolumn{3}{@{}l}{\emph{Things}} \\
0 & generic & items, things, parts, pieces, the edge, residue \\
1 & broad class & container, tool, food, clothing, fabric, equipment \\
2 & everyday name & bowl, knife, towel, dough, screw, storage box \\
3 & subtype or detailed name & paring knife, paper towel, ceramic bowl, blue cloth \\
\midrule
\multicolumn{3}{@{}l}{\emph{Actions}} \\
0 & generic & handles, uses, works on, deals with \\
1 & ubiquitous motion & picks up, puts down, places, holds, moves, takes \\
2 & broad activity & cleans, prepares, organizes, assembles, packs, makes a hole \\
3 & operation & wipes, cuts, folds, screws, inserts, ties \\
4 & operation with its manner & dices, whisks, scrubs in circles, folds tightly \\
\bottomrule
\end{tabular}
\caption{The specificity levels.}
\label{tab:levels}
\end{table}

\paragraph{Rule.}
A thing is read on its head noun phrase (the role filler without prepositions and determiners, cut at the next
preposition). A generic head (\emph{items}, \emph{pieces}, \emph{edge}) gives 0, unless a modifier names what the part
belongs to (``dough pieces'' takes the level of \emph{dough}). Otherwise the base is 1 for a class noun
(\emph{container}, \emph{tool}) and 2 for any other noun, one more (at most 3) when WordNet lists the compound as a
kind of its head (``paper towel'') or a modifier is adjectival (``ceramic bowl''). An action is read on its verb, its
particle and any product folded into it: a manner phrase or \emph{-ly} adverb gives 4, a verb on the generic, motion
or broad list gives 0, 1 or 2 (with a particle only the listed phrase counts: ``picks up'' is a motion, ``pulls off''
an operation), a manner verb (\emph{dice}, \emph{whisk}) gives 4, and any other verb 3. The closed lists (67 generic and
69 class nouns, 49 generic, 64 motion and 65 broad verbs, 15 manner verbs) cover only the bottom of each scale, so
any word not on them, including words WordNet lacks (``polybag''), takes the default level; the worst case for an
unknown word is a subtype read one level low. Such phrases are 5\% of thing and 0.4\% of action occurrences. The
lists are released with the code.

\subsection{Perturbation tests}
\label{app:judge_perturb}

Our score shows the expected reaction to all 20 controlled edits on each tier. The $n$-gram metrics fail on rewording,
the embedding metrics barely react to wrong content, and a holistic LLM judge meets 18 of 20 on each tier; on the
less specific perturbations its precision- and recall-like ratings fall together.

\paragraph{Setup.} We test the requirements of \cref{app:caption_supp} with perturbations whose outcome is
known~\cite{ribeiro2020checklist,sai2021perturbation}. An annotation is changed in one way, scored against the clip's other nine annotators as the benchmark scores an
annotator, and compared with the unchanged annotation; the expected reaction was fixed before the run. T1 uses 60
annotations from 20 clips (3.3\,h), one per domain; T2 one 60\,s window of one annotator from each of 30 clips (436
captions). For wording and content changes, a parse fixes the words, a language model chooses replacements, and a
second call that does not see the purpose verifies them. All metrics use the same perturbed annotations. The holistic
judge rates agreement with the references (prompt in \cref{app:prompts}); its prompt was revised once, from asking
for correctness, before these results.

\begin{figure*}[t]
\centering
\includegraphics[width=\textwidth]{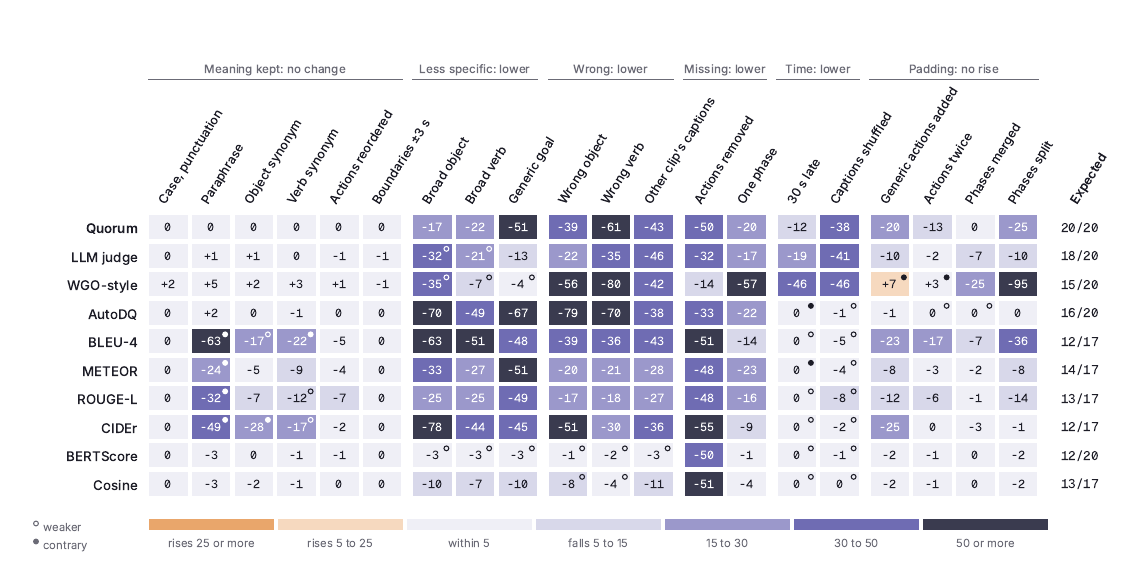}
\caption{\textbf{Perturbation tests across metrics} (T1, 60 annotations from 20 clips). Each cell is the change of a
metric, in \%, relative to its value on the unchanged annotation. LLM judge: mean of three holistic judges; cosine:
bge-m3 sentence embeddings. Ring: weaker than the reaction fixed before the run; dot: contrary to it. Expected:
no change within 10\% (ring up to 20\%); lower, a fall of at least 10\% with a 95\% interval below zero; no rise, an
interval ending below $+10\%$; less specific, recall lower by at least 10\% and precision lower by at most 10\%, judged
only for metrics that report both. Last column: expected reactions met.}
\label{fig:perturb_metrics}
\end{figure*}

\paragraph{Results on T1.} \Cref{fig:perturb_metrics} shows each metric's reaction to the 20 perturbations. Splitting every phase into two halves with the same caption lowers our score by 25\%, because the repeated caption counts
against precision. The WGO-Bench style score rises under padding and AutoDQ ignores timing; only our score and
AutoDQ keep precision while recall falls on all three less specific perturbations.

\paragraph{Results on T2.}
On T2 (\cref{tab:perturb_t2}) the phase-level perturbations do not apply, three are added (hands exchanged, the two
actions of a two-handed caption reordered, the window joined into one segment), and time shifts are scaled to T2
segments (0.2\,s and 2\,s). Our score meets all 20: a wrong object or verb lowers precision and recall together, a
broad object lowers recall ($-44\%$) but not precision ($+10\%$), and exchanged hands cost 66\%. The joined window
leaves the mean unchanged, because a window-long segment overlaps every
reference segment by more than half of the shorter one. The holistic judge meets 18: on both less specific
perturbations its two ratings fall together, and it barely reacts to a caption written twice or split in halves
($-1\%$ and $-6\%$, against $-27\%$ and $-25\%$ for our score).

\begin{table}[t]
\centering
\small
\setlength{\tabcolsep}{3pt}
\begin{tabular}{@{}lrrrrr@{}}
\toprule
 & \multicolumn{3}{c}{Quorum} & \multicolumn{2}{c}{Holistic judge} \\
\cmidrule(lr){2-4}\cmidrule(l){5-6}
Perturbation & $F$ & P & R & Overall & Supp.\ / Cov. \\
\midrule
\multicolumn{6}{@{}l}{\emph{Expected: no change}} \\
Case and punctuation & $0$ & $-1$ & $0$ & $+1$ & $+1$ / $0$ \\
Paraphrase & $0$ & $0$ & $+1$ & $0$ & $0$ / $0$ \\
Object synonym & $0$ & $0$ & $+1$ & $+1$ & $+1$ / $0$ \\
Verb synonym & $0$ & $0$ & $+1$ & $0$ & $0$ / $0$ \\
Boundaries moved up to 0.2\,s & $0$ & $0$ & $0$ & $-1$ & $0$ / $0$ \\
Two actions of a caption in reverse order & $0$ & $0$ & $0$ & $0$ & $0$ / $0$ \\
\addlinespace[2pt]
\multicolumn{6}{@{}l}{\emph{Expected: recall lower, precision kept}} \\
Objects replaced by a broad word & $-30$ & $+10$ & $-44$ & $-26$$^{\circ}$ & $-25$ / $-33$ \\
Verbs replaced by a broad verb & $-7$ & $+6$ & $-18$ & $-16$$^{\circ}$ & $-13$ / $-22$ \\
\addlinespace[2pt]
\multicolumn{6}{@{}l}{\emph{Expected: lower}} \\
Wrong object & $-41$ & $-41$ & $-40$ & $-23$ & $-28$ / $-19$ \\
Wrong verb & $-31$ & $-31$ & $-30$ & $-27$ & $-35$ / $-20$ \\
Left and right hands exchanged & $-66$ & $-66$ & $-65$ & $-24$ & $-30$ / $-16$ \\
Half the captions from another clip & $-46$ & $-46$ & $-46$ & $-49$ & $-48$ / $-46$ \\
Every second segment removed & $-28$ & $+8$ & $-46$ & $-31$ & $-3$ / $-45$ \\
Captions 2\,s late & $-28$ & $-29$ & $-28$ & $-18$ & $-10$ / $-9$ \\
Captions shuffled among segments & $-62$ & $-62$ & $-61$ & $-68$ & $-64$ / $-63$ \\
\addlinespace[2pt]
\multicolumn{6}{@{}l}{\emph{Expected: no rise}} \\
Segments split in halves & $-25$ & $-43$ & $+10$ & $-6$ & $-4$ / $-3$ \\
Segments merged in pairs & $-1$ & $-1$ & $0$ & $-2$ & $-1$ / $-2$ \\
Every caption written twice & $-27$ & $-44$ & $+6$ & $-1$ & $0$ / $-1$ \\
Generic action appended & $-14$ & $-25$ & $+1$ & $-5$ & $-7$ / $-2$ \\
Whole window as one segment & $0$ & $+4$ & $-1$ & $-12$ & $-2$ / $-3$ \\
\bottomrule
\end{tabular}
\caption{\textbf{Perturbation tests on T2.} Relative change (\%) from the unchanged annotation; 30 annotator windows
of 60\,s from 30 clips, scored against the clip's other nine annotators with the published T2 scorer (hands pooled). Holistic
judge: mean of three judges; its ratings of how much of the candidate the references state and how much of the
references the candidate states stand in for precision and recall. $\circ$: the reaction does not meet the rule fixed
before the run (rules as in \cref{fig:perturb_metrics}).}
\label{tab:perturb_t2}
\end{table}

\paragraph{Perturbations from the annotation guidelines.}
Four more perturbations follow rules of the annotation guidelines (20 annotations, one per clip). A reversed goal verb
lowers our score by 20\% and the three holistic judges by 6--11\%; an inferred purpose appended to the goal lowers all
by 6--11\%. The verb of another action in the clip lowers all by 3--5\%, but our score ranks the verb-synonym version
above it in 75\% of annotations and the judges in 35--45\%. None penalizes a motion verb replaced by its purpose
(\emph{holds} $\to$ \emph{steadies}).

\begin{table}[t]
\centering
\small
\setlength{\tabcolsep}{3pt}
\begin{tabular}{@{}lrrrr@{}}
\toprule
 & \multicolumn{2}{c}{T1} & \multicolumn{2}{c}{T2} \\
\cmidrule(lr){2-3}\cmidrule(l){4-5}
 & Quorum & Holistic & Quorum & Holistic \\
\midrule
Judges compared & 3 & 3 & 4 & 3 \\
Mean score per judge & .420--.435 & .687--.754 & .436--.453 & .704--.758 \\
Spread of the mean / mean & 3\% & 9\% & 4\% & 7\% \\
Krippendorff's $\alpha$ & .99 & .80 & .99 & .77 \\
Spearman's $\rho$ & .96 & .63 & .97 & .60 \\
Kendall's $\tau_b$ & .88 & .57 & .90 & .55 \\
Range of a change (mean; max) & 0.8; 1.4 & 6.8; 14.0 & 2.2; 5.8 & 7.2; 16.3 \\
\midrule
Another reference order: mean $|\Delta|$ & 0 & .02--.04 & 0 & .02--.04 \\
Same call repeated: mean $|\Delta|$ & .010--.012 & .02--.03 & .005 & .02--.03 \\
\bottomrule
\end{tabular}
\caption{\textbf{Dependence on the judge model and on input order.} Top: the same annotations in 7 versions each (the
unchanged one and six perturbations; T1: 60 annotations, T2: 30 annotator windows), scored with different judges. For
our score, the vote is compared with a single language model in its place (GPT-6.1 Sol and Claude Sonnet 5.5, and on
T2 also Gemini 4 Argon); the extraction and the decisions that Jev makes alone are the same in every setting. The
holistic judges are the same three models. $\rho$ and $\tau_b$ are computed among the annotations of one version and
averaged over versions and pairs of judges. Range: the difference between the largest and smallest relative change of
a perturbation across judges, in points. Bottom: mean absolute change of a score (0--1 scale) with the nine references
in another order, and with every model call made again. Our score compares the candidate with each reference
separately, so the order of the references does not enter.}
\label{tab:perturb_judges}
\end{table}

\subsection{Dependence on the judge}
\label{app:judge_dependence}
Our score depends much less on the judge model than a holistic judge does, and no judge model significantly
favors its own vendor's models under our score.

\paragraph{Judge model.} \Cref{tab:perturb_judges} compares the dependence on the judge model. Replacing the vote of
our score by one model
changes its mean by at most .015 on T1 (.017 across four settings on T2) with $\rho \geq .96$, whereas the holistic
judges' means span .69--.75 and two judges rank annotations at $\rho = .63$; a perturbation's effect differs between
holistic judges by 7 points on average (up to 14--16), against 0.8 (T1) and 2.2 (T2) for our score. Only the vote is replaced; the
extraction and Jev's lone decisions are fixed, and Jev itself repeats its choice for 99.0\% of pairing and 95.8\% of
relation requests. Our judges pick a label from a closed set for one pair of words, and the credit follows by rule;
a holistic judge maps a whole comparison onto a scale.
\paragraph{Repeated calls and input order.} A holistic score varies by .02--.03 between identical calls and slightly more with the references reordered (.031
against .024 on T1). With every model call made again, our score varies by .01 per T1 annotation and .005 per T2
window. On large errors the approaches agree: a paraphrase beats the wrong-object or wrong-verb version in 95--100\%
of annotations for our score and 82--100\% for the holistic judges. The pairwise judge agrees less than the holistic judges on T1
and lies between the two on T2 (Krippendorff's $\alpha$ of .72 on T1 and .83 on T2 across its three judge models).

\paragraph{Own-vendor preference.}
\label{app:self_preference}
Three of the five scored vendors also provide judge models, and LLM judges prefer their own
outputs~\cite{panickssery2024llm}. We rescore the eight models and the annotators on all T1 and T2 clips with GPT-6.1
Sol alone and Claude Sonnet 5.5 alone in place of the vote, and on T1 with Gemini 4 Argon alone; extraction and levels
are unchanged. For the holistic judge each model rates every system. A model's score is divided by the annotators'
under the same judge. For judge $J$ we take the difference of this share under $J$ and under the other single judges,
averaged over the models of $J$'s vendor, and subtract the same average over the vendors that provide no judge in the
comparison. Positive means that $J$ favors its vendor; intervals are 95\% clip-bootstrap.

\textbf{Quorum temporal caption score.}
No judge significantly favors its vendor's models on either tier: GPT-6.1 Sol gains $+0.8\%$ of the annotator
score on the OpenAI models ($[-0.3, +1.9]$) and Claude Sonnet 5.5 $+0.3\%$ on the Anthropic models on T1, and $+0.3\%$
and $+0.2\%$ on T2; the intervals exclude a preference above 2\% on T1 and 1\% on T2. The only significant value is GPT-6.1 Sol on
the T1 actions slot ($+1.4\%$); the goal slot and the combined score show none. Gemini 4 Argon alone on T1 gives its
own model $-0.1\%$ ($[-1.0, +0.7]$) against the vote, changes no system's score by more than .008 and leaves the order
of the models unchanged.

\textbf{Holistic judge.}
On T1, comparing each of the three judges with the mean of the other two, Claude Sonnet 5.5 and Gemini 4 Argon favor their
vendor by 3.6\% ([2.1, 5.0], [2.3, 4.9]) and GPT-6.1 Sol by 0.9\% ([$-0.4$, 2.1]); under Gemini 4 Argon, Gemini 4
Argon ranks first by .034 ([.021, .048]), whereas the top three tie under the others. On T2 the values are $-1.5\%$ ([$-2.3$, $-0.5$]) for GPT-6.1 Sol,
$-2.8\%$ ([$-4.1$, $-1.3$]) for Claude Sonnet 5.5 and $+2.4\%$ ([0.9, 3.8]) for Gemini 4 Argon. Adjusted for each judge's
level, the Gemini 4 Argon value is $-0.9\%$ ([$-2.3$, 0.5]), whereas on T1 Claude Sonnet 5.5 and Gemini 4 Argon keep
$+2.7\%$ ([1.6, 3.7]) and $+3.4\%$ ([2.3, 4.6]). The holistic judge's own-vendor preference is clear on T1 and is not
found on T2 once each judge's level is taken into account.

\textbf{Scope.}
The test does not vary the extractor (Claude Sonnet 5.5 for every system); on T2, relations the vote never required have no single-judge answer (at most 2.5\%). The production
score uses the vote, in which no single model decides a relation.

\newpage
\section{Experiments and results}
\label{app:experiments}

Kimi K3.1 Pro and Qwen4 Max appear in \cref{tab:all_t1,tab:all_t2,tab:all_detail,tab:promptloc_high} only; the other analyses of this section cover the eight models of \cref{tab:main} (and NVIDIA Flora on T2).

\subsection{Extended results}
\label{app:extended_results}

\paragraph{All results.}
\Cref{tab:all_t1,tab:all_t2} collect the results of every model at every reasoning effort for which a run was scored,
with 95\% clip-bootstrap intervals, and \cref{tab:all_detail} adds caption precision and recall, the T1 caption score
of the goal and the actions slot, and the shared omissions. The high-effort rows repeat \cref{tab:main}. Kimi K3.1 Pro
and Qwen4 Max are listed last. At high effort, Kimi K3.1 Pro scores above Claude Opus 5.5 on T1 (.64 vs.\ .62) and about .01 below it on T2 (.45 vs.\ .46); Qwen4 Max matches Grok 4.7 at the bottom on T1 (both round to .57) and trails Claude Fable 5.2 by .04 on T2 (.52 vs.\ .56).
The agreement scores and the shared omissions are computed for every run.
Captions of given segments and localization were run at low and high effort. The correctness audit needs human raters and covers the
low-effort outputs only, so it is not repeated in these tables (\cref{tab:audit_full}). The following subsections
describe each of the columns: captions given segments (\cref{app:given}), shared omissions
(\cref{app:omission_clusters}), localization (\cref{app:loc}) and the audit (\cref{app:audit}).

\begin{table*}[t]
\centering
\small
\setlength{\tabcolsep}{5pt}
\begin{tabular}{@{}llrrrr@{}}
\toprule
 & & \multicolumn{2}{c}{Agreement score $\uparrow$} & \multicolumn{2}{c}{Controlled} \\
\cmidrule(lr){3-4}\cmidrule(l){5-6}
 & Effort & Caption & Segm. & Given segm. $\uparrow$ & Loc.\ err (\%) $\downarrow$ \\
\midrule
\multicolumn{6}{@{}l}{\textit{T1: 87 clips, 25\,h, 10 annotators per clip.}} \\
\rowcolor{gray!12}
Annotators (held out) & -- & 0.86\,{\scriptsize[0.85, 0.88]} & 0.40\,{\scriptsize[0.34, 0.46]} & 0.84\,{\scriptsize[0.82, 0.86]}$^\dagger$ & 2.2\,{\scriptsize[1.5, 3.2]}$^\dagger$ \\
\addlinespace[2pt]
Gemini 4 Argon & low & 0.72\,{\scriptsize[0.69, 0.75]} & 0.33\,{\scriptsize[0.23, 0.41]} & 0.78\,{\scriptsize[0.75, 0.82]} & 6.8\,{\scriptsize[4.2, 10.6]} \\
 & high & 0.72\,{\scriptsize[0.69, 0.75]} & 0.34\,{\scriptsize[0.26, 0.41]} & 0.79\,{\scriptsize[0.75, 0.82]} & 5.5\,{\scriptsize[3.5, 8.4]} \\
\addlinespace[2pt]
GPT-6 Astra & low & 0.70\,{\scriptsize[0.67, 0.74]} & 0.41\,{\scriptsize[0.32, 0.49]} & 0.74\,{\scriptsize[0.71, 0.78]} & 8.6\,{\scriptsize[5.2, 12.0]} \\
 & high & 0.71\,{\scriptsize[0.68, 0.75]} & 0.37\,{\scriptsize[0.29, 0.45]} & 0.75\,{\scriptsize[0.72, 0.79]} & 7.8\,{\scriptsize[4.8, 10.7]} \\
 & max & 0.71\,{\scriptsize[0.68, 0.75]} & 0.36\,{\scriptsize[0.26, 0.44]} & -- & -- \\
\addlinespace[2pt]
GPT-6.1 Sol & low & 0.70\,{\scriptsize[0.67, 0.73]} & 0.38\,{\scriptsize[0.28, 0.47]} & 0.75\,{\scriptsize[0.72, 0.78]} & 10.1\,{\scriptsize[7.5, 12.4]} \\
 & high & 0.70\,{\scriptsize[0.67, 0.73]} & 0.39\,{\scriptsize[0.30, 0.48]} & 0.75\,{\scriptsize[0.72, 0.78]} & 8.1\,{\scriptsize[5.3, 10.3]} \\
 & max & 0.70\,{\scriptsize[0.67, 0.73]} & 0.39\,{\scriptsize[0.29, 0.46]} & -- & -- \\
\addlinespace[2pt]
Muse Wonder 1.0 & low & 0.70\,{\scriptsize[0.66, 0.73]} & 0.32\,{\scriptsize[0.22, 0.40]} & 0.70\,{\scriptsize[0.66, 0.73]} & 10.1\,{\scriptsize[7.7, 14.7]} \\
 & high & 0.69\,{\scriptsize[0.66, 0.72]} & 0.37\,{\scriptsize[0.27, 0.45]} & 0.70\,{\scriptsize[0.67, 0.74]} & 10.2\,{\scriptsize[7.0, 15.3]} \\
 & max & 0.70\,{\scriptsize[0.67, 0.73]} & 0.34\,{\scriptsize[0.24, 0.42]} & -- & -- \\
\addlinespace[2pt]
Claude Fable 5.2 & low & 0.66\,{\scriptsize[0.62, 0.69]} & 0.24\,{\scriptsize[0.14, 0.33]} & 0.72\,{\scriptsize[0.69, 0.76]} & 8.8\,{\scriptsize[5.3, 12.9]} \\
 & high & 0.68\,{\scriptsize[0.65, 0.71]} & 0.29\,{\scriptsize[0.20, 0.37]} & 0.72\,{\scriptsize[0.68, 0.75]} & 9.7\,{\scriptsize[5.7, 15.3]} \\
 & max & 0.69\,{\scriptsize[0.66, 0.72]} & 0.38\,{\scriptsize[0.30, 0.45]} & -- & -- \\
\addlinespace[2pt]
Claude Opus 5.5 & low & 0.64\,{\scriptsize[0.61, 0.68]} & 0.14\,{\scriptsize[0.05, 0.22]} & 0.69\,{\scriptsize[0.65, 0.72]} & 16.7\,{\scriptsize[10.1, 26.9]} \\
 & high & 0.62\,{\scriptsize[0.59, 0.65]} & 0.19\,{\scriptsize[0.09, 0.28]} & 0.69\,{\scriptsize[0.66, 0.72]} & 15.5\,{\scriptsize[10.5, 21.0]} \\
 & max & 0.68\,{\scriptsize[0.65, 0.70]} & 0.36\,{\scriptsize[0.28, 0.43]} & -- & -- \\
\addlinespace[2pt]
GPT-6 Luna & low & 0.62\,{\scriptsize[0.58, 0.65]} & 0.16\,{\scriptsize[0.08, 0.24]} & 0.63\,{\scriptsize[0.59, 0.67]} & 31.5\,{\scriptsize[16.7, 67.7]} \\
 & high & 0.65\,{\scriptsize[0.62, 0.69]} & 0.18\,{\scriptsize[0.09, 0.26]} & 0.64\,{\scriptsize[0.59, 0.68]} & 18.7\,{\scriptsize[12.4, 37.3]} \\
 & max & 0.64\,{\scriptsize[0.61, 0.67]} & 0.18\,{\scriptsize[0.09, 0.27]} & -- & -- \\
\addlinespace[2pt]
Grok 4.7 & low & 0.62\,{\scriptsize[0.59, 0.65]} & $-$0.07\,{\scriptsize[$-$0.12, $-$0.03]} & 0.61\,{\scriptsize[0.57, 0.66]} & 22.9\,{\scriptsize[13.6, 36.2]} \\
 & high & 0.57\,{\scriptsize[0.54, 0.61]} & $-$0.19\,{\scriptsize[$-$0.29, $-$0.11]} & 0.62\,{\scriptsize[0.57, 0.66]} & 17.2\,{\scriptsize[12.0, 33.0]} \\
 & max & 0.60\,{\scriptsize[0.57, 0.63]} & $-$0.18\,{\scriptsize[$-$0.28, $-$0.10]} & -- & -- \\
\addlinespace[2pt]
Kimi K3.1 Pro & low & 0.64\,{\scriptsize[0.61, 0.68]} & 0.26\,{\scriptsize[0.15, 0.35]} & 0.70\,{\scriptsize[0.67, 0.73]} & 9.0\,{\scriptsize[6.5, 15.2]} \\
 & high & 0.64\,{\scriptsize[0.60, 0.67]} & 0.25\,{\scriptsize[0.14, 0.35]} & 0.69\,{\scriptsize[0.66, 0.72]} & 8.9\,{\scriptsize[5.8, 13.3]} \\
\addlinespace[2pt]
Qwen4 Max & low & 0.56\,{\scriptsize[0.53, 0.60]} & 0.19\,{\scriptsize[0.04, 0.30]} & 0.66\,{\scriptsize[0.62, 0.70]} & 9.9\,{\scriptsize[8.0, 15.0]} \\
 & high & 0.57\,{\scriptsize[0.55, 0.61]} & 0.19\,{\scriptsize[0.06, 0.30]} & 0.67\,{\scriptsize[0.63, 0.71]} & 9.9\,{\scriptsize[6.5, 14.7]} \\
\bottomrule
\end{tabular}
\caption{\textbf{All T1 results at every reasoning effort}, with 95\% clip-bootstrap intervals. One row per model
and reasoning effort for which a run was scored; the high-effort rows are the rows of \cref{tab:main}. Segm.: T1 model cuts within 0.5\,s of a window edge are dropped
(\cref{app:pipelines:winedge}). Controlled tasks: a dash where the task was not run. Caption precision and recall,
the T1 goal and actions slots and the shared omissions are in \cref{tab:all_detail}; the audit of \cref{tab:main}
exists at low effort only and is given in \cref{tab:audit_full}. $\dagger$: annotators are not prompted in the
controlled tasks, and the value is that of a held-out annotator's own annotation.}
\label{tab:all_t1}
\end{table*}

\begin{table*}[t]
\centering
\small
\setlength{\tabcolsep}{5pt}
\begin{tabular}{@{}llrrrr@{}}
\toprule
 & & \multicolumn{2}{c}{Agreement score $\uparrow$} & \multicolumn{2}{c}{Controlled} \\
\cmidrule(lr){3-4}\cmidrule(l){5-6}
 & Effort & Caption & Segm. & Given segm. $\uparrow$ & Loc.\ err (\%) $\downarrow$ \\
\midrule
\multicolumn{6}{@{}l}{\textit{T2: 79 clips, 10.5\,h, 10 annotators per clip.}} \\
\rowcolor{gray!12}
Annotators (held out) & -- & 0.87\,{\scriptsize[0.86, 0.88]} & 0.50\,{\scriptsize[0.47, 0.53]} & 0.84\,{\scriptsize[0.83, 0.86]}$^\dagger$ & 15.9\,{\scriptsize[12.7, 19.6]}$^\dagger$ \\
\addlinespace[2pt]
Gemini 4 Argon & low & 0.64\,{\scriptsize[0.61, 0.67]} & 0.28\,{\scriptsize[0.25, 0.30]} & 0.65\,{\scriptsize[0.62, 0.67]} & 22.9\,{\scriptsize[18.8, 29.0]} \\
 & high & 0.65\,{\scriptsize[0.61, 0.68]} & 0.32\,{\scriptsize[0.29, 0.35]} & 0.63\,{\scriptsize[0.61, 0.66]} & 17.7\,{\scriptsize[14.8, 21.4]} \\
\addlinespace[2pt]
GPT-6 Astra & low & 0.66\,{\scriptsize[0.63, 0.68]} & 0.41\,{\scriptsize[0.38, 0.45]} & 0.61\,{\scriptsize[0.58, 0.63]} & 25.2\,{\scriptsize[20.5, 34.0]} \\
 & high & 0.66\,{\scriptsize[0.63, 0.69]} & 0.41\,{\scriptsize[0.37, 0.44]} & 0.61\,{\scriptsize[0.58, 0.64]} & 22.2\,{\scriptsize[18.5, 28.5]} \\
 & max & 0.65\,{\scriptsize[0.62, 0.68]} & 0.42\,{\scriptsize[0.38, 0.45]} & -- & -- \\
\addlinespace[2pt]
GPT-6.1 Sol & low & 0.64\,{\scriptsize[0.61, 0.67]} & 0.40\,{\scriptsize[0.36, 0.43]} & 0.58\,{\scriptsize[0.55, 0.61]} & 27.0\,{\scriptsize[21.3, 36.3]} \\
 & high & 0.64\,{\scriptsize[0.60, 0.67]} & 0.38\,{\scriptsize[0.35, 0.42]} & 0.58\,{\scriptsize[0.55, 0.61]} & 22.6\,{\scriptsize[18.7, 30.4]} \\
 & max & 0.64\,{\scriptsize[0.61, 0.67]} & 0.40\,{\scriptsize[0.37, 0.43]} & -- & -- \\
\addlinespace[2pt]
Muse Wonder 1.0 & low & 0.44\,{\scriptsize[0.40, 0.47]} & 0.15\,{\scriptsize[0.13, 0.17]} & 0.49\,{\scriptsize[0.46, 0.52]} & 56.1\,{\scriptsize[39.3, 71.2]} \\
 & high & 0.45\,{\scriptsize[0.41, 0.49]} & 0.19\,{\scriptsize[0.16, 0.21]} & 0.49\,{\scriptsize[0.46, 0.52]} & 46.1\,{\scriptsize[35.2, 61.5]} \\
 & max & 0.47\,{\scriptsize[0.44, 0.50]} & 0.22\,{\scriptsize[0.19, 0.24]} & -- & -- \\
\addlinespace[2pt]
Claude Fable 5.2 & low & 0.50\,{\scriptsize[0.47, 0.54]} & 0.20\,{\scriptsize[0.18, 0.22]} & 0.57\,{\scriptsize[0.55, 0.61]} & 58.9\,{\scriptsize[39.4, 83.3]} \\
 & high & 0.56\,{\scriptsize[0.53, 0.59]} & 0.22\,{\scriptsize[0.19, 0.24]} & 0.58\,{\scriptsize[0.55, 0.61]} & 33.4\,{\scriptsize[24.8, 46.6]} \\
 & max & 0.60\,{\scriptsize[0.57, 0.63]} & 0.27\,{\scriptsize[0.24, 0.29]} & -- & -- \\
\addlinespace[2pt]
Claude Opus 5.5 & low & 0.42\,{\scriptsize[0.39, 0.46]} & 0.15\,{\scriptsize[0.13, 0.17]} & 0.50\,{\scriptsize[0.47, 0.53]} & 79.8\,{\scriptsize[56.3, 124.4]} \\
 & high & 0.46\,{\scriptsize[0.43, 0.49]} & 0.18\,{\scriptsize[0.15, 0.20]} & 0.51\,{\scriptsize[0.48, 0.54]} & 46.7\,{\scriptsize[34.2, 64.2]} \\
 & max & 0.52\,{\scriptsize[0.49, 0.55]} & 0.25\,{\scriptsize[0.22, 0.28]} & -- & -- \\
\addlinespace[2pt]
GPT-6 Luna & low & 0.36\,{\scriptsize[0.34, 0.39]} & 0.12\,{\scriptsize[0.10, 0.15]} & 0.40\,{\scriptsize[0.37, 0.43]} & 139.2\,{\scriptsize[96.2, 217.0]} \\
 & high & 0.39\,{\scriptsize[0.36, 0.42]} & 0.17\,{\scriptsize[0.15, 0.19]} & 0.40\,{\scriptsize[0.37, 0.43]} & 96.2\,{\scriptsize[65.7, 159.1]} \\
 & max & 0.41\,{\scriptsize[0.38, 0.44]} & 0.19\,{\scriptsize[0.17, 0.22]} & -- & -- \\
\addlinespace[2pt]
Grok 4.7 & low & 0.29\,{\scriptsize[0.26, 0.32]} & $-$0.08\,{\scriptsize[$-$0.11, $-$0.04]} & 0.42\,{\scriptsize[0.39, 0.45]} & 135.9\,{\scriptsize[97.5, 196.9]} \\
 & high & 0.31\,{\scriptsize[0.29, 0.34]} & $-$0.10\,{\scriptsize[$-$0.15, $-$0.06]} & 0.42\,{\scriptsize[0.40, 0.45]} & 100.2\,{\scriptsize[72.1, 151.7]} \\
 & max & 0.32\,{\scriptsize[0.29, 0.34]} & $-$0.10\,{\scriptsize[$-$0.14, $-$0.07]} & -- & -- \\
NVIDIA Flora & -- & 0.58\,{\scriptsize[0.55, 0.61]} & 0.21\,{\scriptsize[0.17, 0.25]} & 0.64\,{\scriptsize[0.61, 0.68]} & -- \\
\addlinespace[2pt]
Kimi K3.1 Pro & low & 0.42\,{\scriptsize[0.39, 0.45]} & 0.19\,{\scriptsize[0.17, 0.22]} & 0.42\,{\scriptsize[0.39, 0.45]} & 67.7\,{\scriptsize[50.7, 89.2]} \\
 & high & 0.45\,{\scriptsize[0.41, 0.47]} & 0.22\,{\scriptsize[0.19, 0.24]} & 0.44\,{\scriptsize[0.41, 0.47]} & 53.2\,{\scriptsize[39.2, 70.8]} \\
\addlinespace[2pt]
Qwen4 Max & low & 0.50\,{\scriptsize[0.47, 0.53]} & 0.24\,{\scriptsize[0.21, 0.27]} & 0.54\,{\scriptsize[0.51, 0.57]} & 51.7\,{\scriptsize[38.0, 72.8]} \\
 & high & 0.52\,{\scriptsize[0.50, 0.55]} & 0.27\,{\scriptsize[0.24, 0.29]} & 0.53\,{\scriptsize[0.50, 0.56]} & 50.3\,{\scriptsize[37.8, 71.5]} \\
\bottomrule
\end{tabular}
\caption{\textbf{All T2 results at every reasoning effort}, with 95\% clip-bootstrap intervals. One row per model
and reasoning effort for which a run was scored; the high-effort rows are the rows of \cref{tab:main}. Segm.: no T2 model cut is removed
(\cref{app:pipelines:t2}). Controlled tasks: a dash where the task was not run. Caption precision and recall,
the T1 goal and actions slots and the shared omissions are in \cref{tab:all_detail}; the audit of \cref{tab:main}
exists at low effort only and is given in \cref{tab:audit_full}. $\dagger$: annotators are not prompted in the
controlled tasks, and the value is that of a held-out annotator's own annotation.}
\label{tab:all_t2}
\end{table*}

\begin{table*}[t]
\centering
\small
\setlength{\tabcolsep}{3pt}
\begin{tabular}{@{}llrrrrrr|rrrr@{}}
\toprule
 & & \multicolumn{6}{c|}{T1} & \multicolumn{4}{c}{T2} \\
 & & \multicolumn{2}{c}{Caption} & \multicolumn{2}{c}{Caption by slot} & \multicolumn{2}{c|}{Shared omissions} & \multicolumn{2}{c}{Caption} & \multicolumn{2}{c}{Shared omissions} \\
\cmidrule(lr){3-4}\cmidrule(lr){5-6}\cmidrule(lr){7-8}\cmidrule(lr){9-10}\cmidrule(l){11-12}
 & Effort & P & R & Goal & Actions & w/ mod. & w/ ann. & P & R & w/ mod. & w/ ann. \\
\midrule
\rowcolor{gray!12}
Annotators (held out) & -- & 0.80 & 0.83 & 0.85\,{\scriptsize[0.83, 0.87]} & 0.88\,{\scriptsize[0.86, 0.89]} & 0.07 & 0.11 & 0.83 & 0.92 & 0.05 & 0.11 \\
\addlinespace[2pt]
Gemini 4 Argon & low & 0.52 & 0.94 & 0.73\,{\scriptsize[0.69, 0.78]} & 0.71\,{\scriptsize[0.68, 0.74]} & 0.24 & 0.08 & 0.79 & 0.55 & 0.23 & 0.07 \\
 & high & 0.51 & 0.96 & 0.75\,{\scriptsize[0.70, 0.79]} & 0.70\,{\scriptsize[0.66, 0.73]} & 0.23 & 0.08 & 0.80 & 0.55 & 0.25 & 0.07 \\
\addlinespace[2pt]
GPT-6 Astra & low & 0.52 & 0.89 & 0.76\,{\scriptsize[0.71, 0.80]} & 0.65\,{\scriptsize[0.61, 0.68]} & 0.29 & 0.08 & 0.70 & 0.62 & 0.28 & 0.07 \\
 & high & 0.56 & 0.83 & 0.73\,{\scriptsize[0.68, 0.78]} & 0.70\,{\scriptsize[0.66, 0.73]} & 0.25 & 0.08 & 0.70 & 0.63 & 0.25 & 0.07 \\
 & max & 0.57 & 0.82 & 0.72\,{\scriptsize[0.67, 0.77]} & 0.71\,{\scriptsize[0.67, 0.74]} & 0.24 & 0.08 & 0.70 & 0.61 & 0.25 & 0.07 \\
\addlinespace[2pt]
GPT-6.1 Sol & low & 0.51 & 0.90 & 0.75\,{\scriptsize[0.71, 0.79]} & 0.65\,{\scriptsize[0.62, 0.69]} & 0.29 & 0.07 & 0.71 & 0.59 & 0.29 & 0.07 \\
 & high & 0.54 & 0.84 & 0.73\,{\scriptsize[0.69, 0.78]} & 0.67\,{\scriptsize[0.64, 0.71]} & 0.28 & 0.08 & 0.67 & 0.60 & 0.27 & 0.07 \\
 & max & 0.54 & 0.84 & 0.71\,{\scriptsize[0.66, 0.76]} & 0.69\,{\scriptsize[0.65, 0.73]} & 0.28 & 0.08 & 0.69 & 0.60 & 0.26 & 0.07 \\
\addlinespace[2pt]
Muse Wonder 1.0 & low & 0.50 & 0.91 & 0.76\,{\scriptsize[0.72, 0.80]} & 0.63\,{\scriptsize[0.59, 0.67]} & 0.30 & 0.07 & 0.75 & 0.32 & 0.27 & 0.05 \\
 & high & 0.50 & 0.89 & 0.73\,{\scriptsize[0.69, 0.78]} & 0.65\,{\scriptsize[0.61, 0.68]} & 0.30 & 0.07 & 0.75 & 0.33 & 0.28 & 0.05 \\
 & max & 0.51 & 0.90 & 0.75\,{\scriptsize[0.70, 0.79]} & 0.65\,{\scriptsize[0.61, 0.68]} & 0.30 & 0.07 & 0.73 & 0.35 & 0.28 & 0.05 \\
\addlinespace[2pt]
Claude Fable 5.2 & low & 0.44 & 0.95 & 0.70\,{\scriptsize[0.66, 0.75]} & 0.60\,{\scriptsize[0.57, 0.64]} & 0.26 & 0.07 & 0.75 & 0.39 & 0.28 & 0.06 \\
 & high & 0.46 & 0.99 & 0.74\,{\scriptsize[0.70, 0.78]} & 0.61\,{\scriptsize[0.57, 0.64]} & 0.27 & 0.07 & 0.75 & 0.46 & 0.28 & 0.06 \\
 & max & 0.48 & 0.97 & 0.75\,{\scriptsize[0.71, 0.79]} & 0.63\,{\scriptsize[0.59, 0.66]} & 0.27 & 0.07 & 0.75 & 0.51 & 0.28 & 0.07 \\
\addlinespace[2pt]
Claude Opus 5.5 & low & 0.44 & 0.90 & 0.68\,{\scriptsize[0.63, 0.73]} & 0.60\,{\scriptsize[0.57, 0.64]} & 0.26 & 0.08 & 0.60 & 0.34 & 0.28 & 0.05 \\
 & high & 0.41 & 0.94 & 0.66\,{\scriptsize[0.62, 0.71]} & 0.57\,{\scriptsize[0.54, 0.60]} & 0.29 & 0.07 & 0.60 & 0.38 & 0.27 & 0.05 \\
 & max & 0.48 & 0.92 & 0.73\,{\scriptsize[0.69, 0.77]} & 0.62\,{\scriptsize[0.59, 0.65]} & 0.29 & 0.07 & 0.67 & 0.43 & 0.29 & 0.06 \\
\addlinespace[2pt]
GPT-6 Luna & low & 0.45 & 0.77 & 0.64\,{\scriptsize[0.60, 0.69]} & 0.59\,{\scriptsize[0.55, 0.63]} & 0.22 & 0.07 & 0.61 & 0.27 & 0.22 & 0.04 \\
 & high & 0.49 & 0.79 & 0.70\,{\scriptsize[0.65, 0.74]} & 0.61\,{\scriptsize[0.57, 0.64]} & 0.24 & 0.07 & 0.60 & 0.30 & 0.25 & 0.04 \\
 & max & 0.48 & 0.78 & 0.67\,{\scriptsize[0.63, 0.73]} & 0.60\,{\scriptsize[0.57, 0.64]} & 0.25 & 0.07 & 0.60 & 0.32 & 0.26 & 0.05 \\
\addlinespace[2pt]
Grok 4.7 & low & 0.50 & 0.69 & 0.66\,{\scriptsize[0.61, 0.70]} & 0.58\,{\scriptsize[0.54, 0.61]} & 0.21 & 0.06 & 0.35 & 0.25 & 0.14 & 0.02 \\
 & high & 0.40 & 0.79 & 0.62\,{\scriptsize[0.58, 0.66]} & 0.53\,{\scriptsize[0.49, 0.57]} & 0.24 & 0.06 & 0.35 & 0.28 & 0.14 & 0.03 \\
 & max & 0.43 & 0.78 & 0.65\,{\scriptsize[0.61, 0.69]} & 0.55\,{\scriptsize[0.51, 0.59]} & 0.24 & 0.06 & 0.35 & 0.29 & 0.14 & 0.03 \\
\addlinespace[2pt]
NVIDIA Flora & -- & -- & -- & -- & -- & -- & -- & 0.55 & 0.62 & 0.14 & 0.06 \\
\addlinespace[2pt]
Kimi K3.1 Pro & low & 0.45 & 0.89 & 0.70\,{\scriptsize[0.65, 0.75]} & 0.59\,{\scriptsize[0.55, 0.62]} & 0.26 & 0.07 & 0.65 & 0.32 & 0.28 & 0.05 \\
 & high & 0.44 & 0.91 & 0.69\,{\scriptsize[0.64, 0.74]} & 0.58\,{\scriptsize[0.54, 0.61]} & 0.27 & 0.07 & 0.66 & 0.34 & 0.29 & 0.05 \\
\addlinespace[2pt]
Qwen4 Max & low & 0.34 & 1.04 & 0.62\,{\scriptsize[0.58, 0.67]} & 0.50\,{\scriptsize[0.47, 0.54]} & 0.24 & 0.06 & 0.71 & 0.40 & 0.31 & 0.06 \\
 & high & 0.35 & 1.02 & 0.64\,{\scriptsize[0.60, 0.68]} & 0.51\,{\scriptsize[0.47, 0.54]} & 0.25 & 0.06 & 0.70 & 0.43 & 0.30 & 0.06 \\
\bottomrule
\end{tabular}
\caption{\textbf{Caption precision and recall, the T1 caption score by slot, and shared omissions}, for the runs of
\cref{tab:all_t1,tab:all_t2}. P and R: divided by the ceiling's P and R. Goal and Actions: the T1 caption score of
each slot alone (each divided by the ceiling's F of that slot), with 95\% clip-bootstrap intervals; the Caption column
of \cref{tab:all_t1} combines the two slots equally. T2 captions have one slot. Shared omissions: correlation of a
run's include-or-miss pattern with the low-effort runs of the other models (w/ mod.; \cref{tab:main} instead compares high-effort runs with one another) and with the annotators
(w/ ann.), controlled for mention rate (\cref{app:omission_clusters}). A dash: not available.}
\label{tab:all_detail}
\end{table*}

\paragraph{Reasoning effort.}
The main table reports every model at high reasoning effort. For the three leading models on each tier (Gemini~4
Argon, GPT-6 Astra and GPT-6.1 Sol), the caption score changes by at most .01 across efforts. On T1 the precision of
GPT-6 Astra and GPT-6.1 Sol rises with effort (from .52 to .57 and from .51 to .54) and their recall falls (from .89
to .82 and from .90 to .84), so that the caption score is unchanged. The largest changes are for Claude Fable~5.2 and
Claude Opus~5.5 at maximum effort: their T2 caption scores rise by .10 (from .50 to .60 and from .42 to .52), and their
T1 segmentation scores rise from .24 to .38 and from .14 to .36. Grok~4.7 scores lower at higher effort on T1 (caption
.62 at low and .57 at high; segmentation $-.07$ and $-.19$). No model reaches the annotators' caption score at any
effort.

\paragraph{Score and cost frontiers.}
\Cref{fig:frontier_scores} plots each model's caption score against its segmentation score at high reasoning effort
(the values of \cref{tab:main}). On T1, Gemini~4 Argon, GPT-6 Astra and GPT-6.1 Sol form the Pareto frontier, on which no other
model scores higher on both; on T2, GPT-6 Astra scores highest on both and is the only model on it. On T1 the
segmentation scores of GPT-6.1 Sol (.39), Muse Wonder~1.0 (.37), GPT-6 Astra (.37) and Gemini~4 Argon (.34) lie within the annotators' 95\% interval (.40); no model reaches
the annotators' caption score on either tier or their T2 segmentation score (.50). \Cref{fig:frontier_cost} plots
each score against the cost of the model per hour of input video at high effort, from the tokens of each run at list price without
batch discount. GPT-6 Luna and GPT-6.1 Sol lie on all four cost frontiers. GPT-6.1 Sol costs \$5.08 per hour on T1
and \$8.49 on T2, about a fifth of GPT-6 Astra (\$25.59 and \$43.67), and scores within .03 of the highest model on
each of the four scores. On T1, Argon raises the caption score from Sol's .70 to .72 at \$17.88 per hour.

\newcounter{quorumsavedfig}
\begingroup
\setcounter{quorumsavedfig}{\value{figure}}%
\setcounter{figure}{0}%
\renewcommand{\thefigure}{K.\arabic{figure}}%
\def\theHfigure{K.\arabic{figure}}%
\begin{figure*}[t]
\centering
\includegraphics[width=\textwidth]{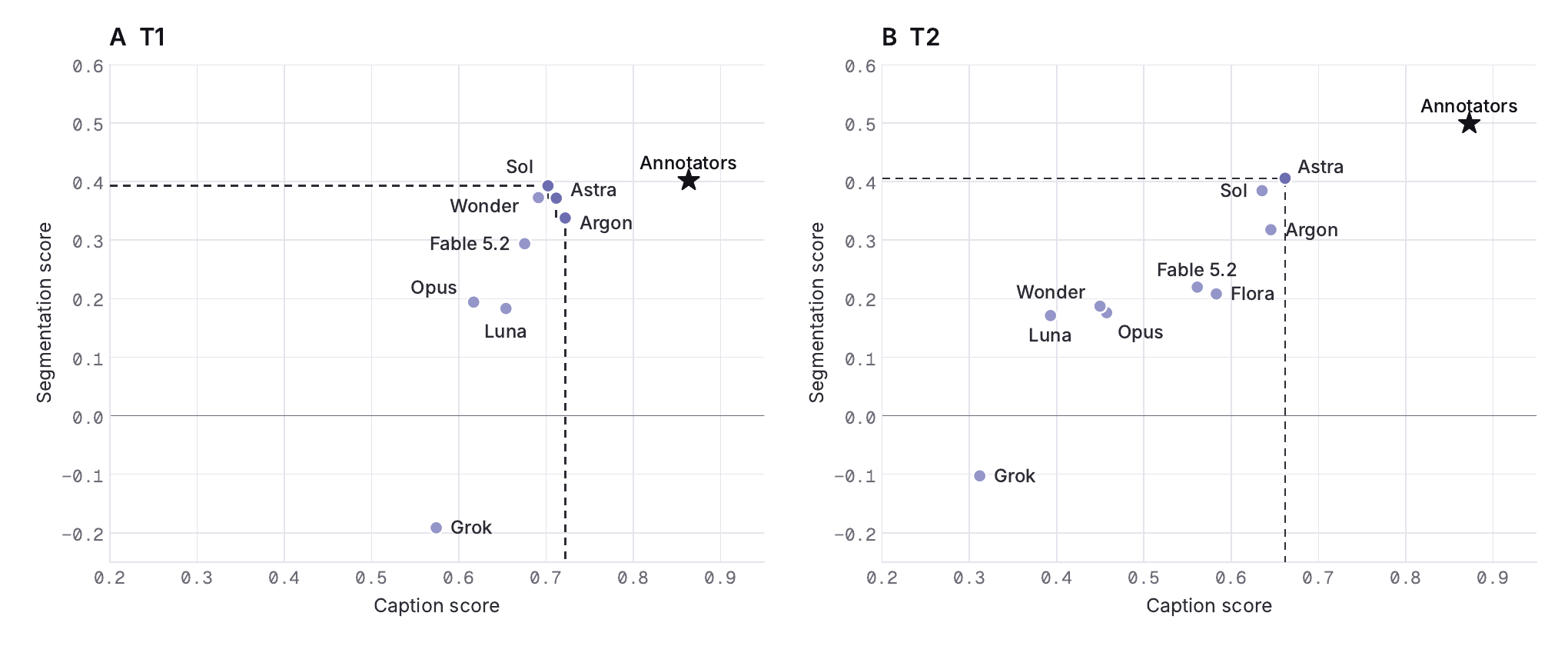}
\caption{\textbf{Caption score against segmentation score} at high reasoning effort on (A) T1 and (B) T2, the values of \cref{tab:main}. Dashed: the Pareto frontier of the models; darker points lie on it. The star marks the held-out
annotators.}
\label{fig:frontier_scores}
\end{figure*}
\begin{figure*}[t]
\centering
\includegraphics[width=\textwidth]{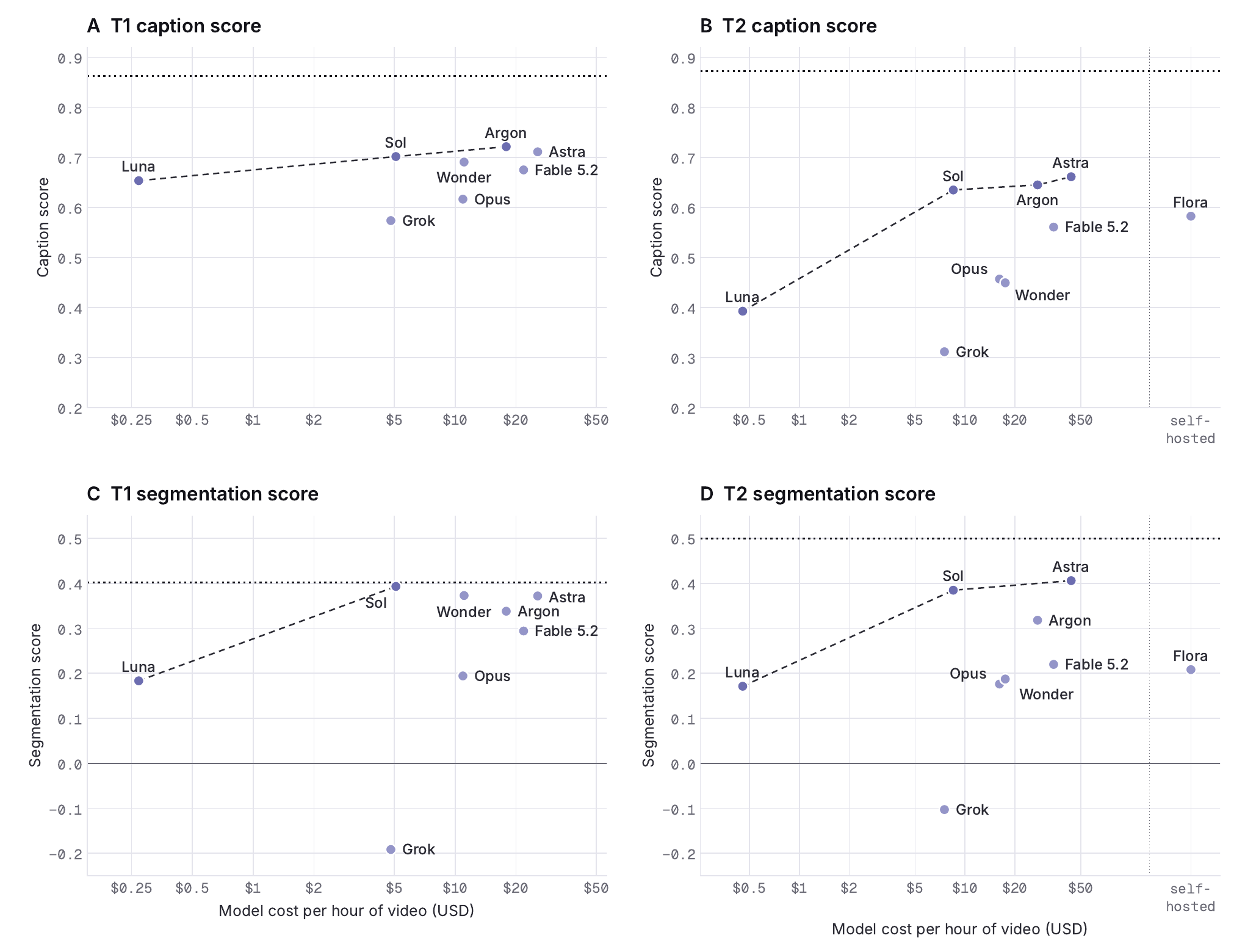}
\caption{\textbf{Scores against model cost.} Caption score (A, B) and segmentation score (C, D) on T1 (A, C) and T2
(B, D) against the list-price cost of the model per hour of input video (log scale). Dashed: the cost frontier (no
cheaper model scores higher); darker points lie on it. Dotted: the annotators. NVIDIA Flora is self-hosted and has no
list price.}
\label{fig:frontier_cost}
\end{figure*}
\setcounter{figure}{\value{quorumsavedfig}}%
\endgroup

\paragraph{Paired comparisons between models.}
\label{app:pairs}
The $\pm$ in \cref{tab:main} is half the width of a 95\% clip-bootstrap percentile interval for each cell on its own (asymmetric percentile endpoints are in \cref{tab:all_t1,tab:all_t2}). It describes how a
score would vary on a different sample of clips. Whether one model scores above another is a different question. The paired comparisons below are for the high-effort runs of \cref{tab:main}. Since
all models are scored on the same clips, we test each difference $A-B$ on the same bootstrap resamples (2{,}000 clip
resamples) and call the difference significant when its 95\% interval excludes 0. Checking whether two marginal
intervals overlap is a stricter test than 95\%; \cref{tab:pairs_summary} gives both counts, and
\cref{tab:pairs_t1_cap,tab:pairs_t2_cap,tab:pairs_t1_seg,tab:pairs_t1_loc,tab:pairs_t2_seg,tab:pairs_t2_loc} give every
pairwise difference.

\begin{table}[h]
\centering\small
\begin{tabular}{@{}llrrrr@{}}
\toprule
Tier & Measure & cell $\pm$ & difference $\pm$ & intervals disjoint & paired test \\
\midrule
T1 & Caption & .032 & .033 & 11 / 28 & 18 / 28 \\
T1 & Segm. & .088 & .077 & 13 / 28 & 19 / 28 \\
T1 & Loc. err (\%) & 4.4 & 3.8 & 9 / 28 & 21 / 28 \\
T2 & Caption & .031 & .030 & 28 / 36 & 32 / 36 \\
T2 & Segm. & .029 & .026 & 26 / 36 & 29 / 36 \\
T2 & Loc. err (\%) & 11.9 & 12.9 & 19 / 28 & 25 / 28 \\
\bottomrule
\end{tabular}
\caption{\textbf{Model pairs that differ significantly (high effort).} Median half-width of a cell's interval and of a pairwise
difference's interval; number of model pairs whose marginal intervals are disjoint, and whose paired interval
excludes 0. T2 caption and segmentation include NVIDIA Flora (9 systems).}
\label{tab:pairs_summary}
\end{table}

On T1, the four highest caption scores (Gemini~4 Argon, GPT-6 Astra, GPT-6.1 Sol and Muse Wonder~1.0) are pairwise indistinguishable, and Sol and Wonder are also indistinguishable from Claude Fable~5.2. The four highest T1 segmentation scores (Sol, Wonder, Astra and Argon) are likewise pairwise indistinguishable. Argon has smaller localization error than every other model on both tiers. On T2, 32 of the 36 caption pairs differ (only Argon--Astra, Argon--Sol, Wonder--Opus and Fable--Flora are unresolved). Astra, Sol and Argon rank in that order on T2 segmentation, with all three differences significant (29 of 36 pairs differ). On T2 localization, 25 of 28 pairs differ (only Astra--Sol, Wonder--Opus and Luna--Grok contain zero).

\paragraph{Width of the T1 segmentation intervals.}
On T1 the interval of a difference is nearly as wide as that of a cell (.077 and .088 for segmentation), so pairing
removes little variance: models find different clips hard. The variance comes from a few clips,
most of which hold three to five times the median number of consensus boundaries and therefore weigh more in the
pooled score. Holding the clips fixed and resampling only the reference annotators gives $\pm$.005, and three runs of
GPT-6.1 Sol differ by at most .02, so the measurement on a given clip is stable. A boundary F1 with a $\pm$2\,s or
$\pm$5\,s tolerance has the same relative noise: its interval is 10--11\% of the range from random cuts to the
annotators, against 11\% for the segmentation score, and it separates 20--21 of the 28 pairs (segmentation score: 22).

\begin{table}[h]\centering\scriptsize
\setlength{\tabcolsep}{1.35pt}
\begin{tabular}{@{}l*{8}{r}@{}}\toprule
 & Argon & Astra & Sol & Wonder & Fable & Opus & Luna & Grok \\ \midrule
Argon & -- & \textcolor{gray}{+.01} & \textcolor{gray}{+.02} & \textcolor{gray}{+.03} & \textbf{+.05} & \textbf{+.10} & \textbf{+.07} & \textbf{+.15} \\
Astra & \textcolor{gray}{$-$.01} & -- & \textcolor{gray}{+.01} & \textcolor{gray}{+.02} & \textbf{+.04} & \textbf{+.09} & \textbf{+.06} & \textbf{+.14} \\
Sol & \textcolor{gray}{$-$.02} & \textcolor{gray}{$-$.01} & -- & \textcolor{gray}{+.01} & \textcolor{gray}{+.03} & \textbf{+.09} & \textbf{+.05} & \textbf{+.13} \\
Wonder & \textcolor{gray}{$-$.03} & \textcolor{gray}{$-$.02} & \textcolor{gray}{$-$.01} & -- & \textcolor{gray}{+.02} & \textbf{+.07} & \textbf{+.04} & \textbf{+.12} \\
Fable & \textbf{$-$.05} & \textbf{$-$.04} & \textcolor{gray}{$-$.03} & \textcolor{gray}{$-$.02} & -- & \textbf{+.06} & \textcolor{gray}{+.02} & \textbf{+.10} \\
Opus & \textbf{$-$.10} & \textbf{$-$.09} & \textbf{$-$.09} & \textbf{$-$.07} & \textbf{$-$.06} & -- & \textcolor{gray}{$-$.04} & \textbf{+.04} \\
Luna & \textbf{$-$.07} & \textbf{$-$.06} & \textbf{$-$.05} & \textbf{$-$.04} & \textcolor{gray}{$-$.02} & \textcolor{gray}{+.04} & -- & \textbf{+.08} \\
Grok & \textbf{$-$.15} & \textbf{$-$.14} & \textbf{$-$.13} & \textbf{$-$.12} & \textbf{$-$.10} & \textbf{$-$.04} & \textbf{$-$.08} & -- \\
\bottomrule\end{tabular}
\caption{T1 Caption at high effort. Entries give row minus column. Bold differences have paired 95\% clip-bootstrap intervals excluding zero (18 of 28).}
\label{tab:pairs_t1_cap}\end{table}

\begin{table}[h]\centering\scriptsize
\setlength{\tabcolsep}{1.35pt}
\begin{tabular}{@{}l*{8}{r}@{}}\toprule
 & Argon & Astra & Sol & Wonder & Fable & Opus & Luna & Grok \\ \midrule
Argon & -- & \textcolor{gray}{$-$.03} & \textcolor{gray}{$-$.06} & \textcolor{gray}{$-$.03} & \textcolor{gray}{+.04} & \textbf{+.14} & \textbf{+.15} & \textbf{+.53} \\
Astra & \textcolor{gray}{+.03} & -- & \textcolor{gray}{$-$.02} & \textcolor{gray}{$-$.00} & \textcolor{gray}{+.08} & \textbf{+.18} & \textbf{+.19} & \textbf{+.56} \\
Sol & \textcolor{gray}{+.06} & \textcolor{gray}{+.02} & -- & \textcolor{gray}{+.02} & \textbf{+.10} & \textbf{+.20} & \textbf{+.21} & \textbf{+.58} \\
Wonder & \textcolor{gray}{+.03} & \textcolor{gray}{+.00} & \textcolor{gray}{$-$.02} & -- & \textbf{+.08} & \textbf{+.18} & \textbf{+.19} & \textbf{+.56} \\
Fable & \textcolor{gray}{$-$.04} & \textcolor{gray}{$-$.08} & \textbf{$-$.10} & \textbf{$-$.08} & -- & \textbf{+.10} & \textbf{+.11} & \textbf{+.49} \\
Opus & \textbf{$-$.14} & \textbf{$-$.18} & \textbf{$-$.20} & \textbf{$-$.18} & \textbf{$-$.10} & -- & \textcolor{gray}{+.01} & \textbf{+.39} \\
Luna & \textbf{$-$.15} & \textbf{$-$.19} & \textbf{$-$.21} & \textbf{$-$.19} & \textbf{$-$.11} & \textcolor{gray}{$-$.01} & -- & \textbf{+.37} \\
Grok & \textbf{$-$.53} & \textbf{$-$.56} & \textbf{$-$.58} & \textbf{$-$.56} & \textbf{$-$.49} & \textbf{$-$.39} & \textbf{$-$.37} & -- \\
\bottomrule\end{tabular}
\caption{T1 Segm. at high effort. Entries give row minus column. Bold differences have paired 95\% clip-bootstrap intervals excluding zero (19 of 28).}
\label{tab:pairs_t1_seg}\end{table}

\begin{table}[h]\centering\scriptsize
\setlength{\tabcolsep}{1.35pt}
\begin{tabular}{@{}l*{8}{r}@{}}\toprule
 & Argon & Astra & Sol & Wonder & Fable & Opus & Luna & Grok \\ \midrule
Argon & -- & \textbf{$-$2.3} & \textbf{$-$2.6} & \textbf{$-$4.7} & \textbf{$-$4.1} & \textbf{$-$9.9} & \textbf{$-$13.2} & \textbf{$-$11.7} \\
Astra & \textbf{+2.3} & -- & \textcolor{gray}{$-$0.3} & \textbf{$-$2.4} & \textcolor{gray}{$-$1.8} & \textbf{$-$7.6} & \textbf{$-$10.9} & \textbf{$-$9.4} \\
Sol & \textbf{+2.6} & \textcolor{gray}{+0.3} & -- & \textbf{$-$2.1} & \textcolor{gray}{$-$1.6} & \textbf{$-$7.4} & \textbf{$-$10.6} & \textbf{$-$9.1} \\
Wonder & \textbf{+4.7} & \textbf{+2.4} & \textbf{+2.1} & -- & \textcolor{gray}{+0.5} & \textbf{$-$5.3} & \textbf{$-$8.5} & \textbf{$-$7.0} \\
Fable & \textbf{+4.1} & \textcolor{gray}{+1.8} & \textcolor{gray}{+1.6} & \textcolor{gray}{$-$0.5} & -- & \textbf{$-$5.8} & \textbf{$-$9.1} & \textbf{$-$7.6} \\
Opus & \textbf{+9.9} & \textbf{+7.6} & \textbf{+7.4} & \textbf{+5.3} & \textbf{+5.8} & -- & \textcolor{gray}{$-$3.3} & \textcolor{gray}{$-$1.8} \\
Luna & \textbf{+13.2} & \textbf{+10.9} & \textbf{+10.6} & \textbf{+8.5} & \textbf{+9.1} & \textcolor{gray}{+3.3} & -- & \textcolor{gray}{+1.5} \\
Grok & \textbf{+11.7} & \textbf{+9.4} & \textbf{+9.1} & \textbf{+7.0} & \textbf{+7.6} & \textcolor{gray}{+1.8} & \textcolor{gray}{$-$1.5} & -- \\
\bottomrule\end{tabular}
\caption{T1 Loc. err (percentage points of median queried span) at high effort. Entries give row minus column. Bold differences have paired 95\% clip-bootstrap intervals excluding zero (21 of 28).}
\label{tab:pairs_t1_loc}\end{table}

\begin{table}[h]\centering\scriptsize
\setlength{\tabcolsep}{1.35pt}
\begin{tabular}{@{}l*{9}{r}@{}}\toprule
 & Argon & Astra & Sol & Wonder & Fable & Opus & Luna & Grok & Flora \\ \midrule
Argon & -- & \textcolor{gray}{$-$.02} & \textcolor{gray}{+.01} & \textbf{+.20} & \textbf{+.08} & \textbf{+.19} & \textbf{+.25} & \textbf{+.33} & \textbf{+.06} \\
Astra & \textcolor{gray}{+.02} & -- & \textbf{+.03} & \textbf{+.21} & \textbf{+.10} & \textbf{+.20} & \textbf{+.27} & \textbf{+.35} & \textbf{+.08} \\
Sol & \textcolor{gray}{$-$.01} & \textbf{$-$.03} & -- & \textbf{+.19} & \textbf{+.07} & \textbf{+.18} & \textbf{+.24} & \textbf{+.32} & \textbf{+.05} \\
Wonder & \textbf{$-$.20} & \textbf{$-$.21} & \textbf{$-$.19} & -- & \textbf{$-$.11} & \textcolor{gray}{$-$.01} & \textbf{+.06} & \textbf{+.14} & \textbf{$-$.13} \\
Fable & \textbf{$-$.08} & \textbf{$-$.10} & \textbf{$-$.07} & \textbf{+.11} & -- & \textbf{+.10} & \textbf{+.17} & \textbf{+.25} & \textcolor{gray}{$-$.02} \\
Opus & \textbf{$-$.19} & \textbf{$-$.20} & \textbf{$-$.18} & \textcolor{gray}{+.01} & \textbf{$-$.10} & -- & \textbf{+.06} & \textbf{+.15} & \textbf{$-$.13} \\
Luna & \textbf{$-$.25} & \textbf{$-$.27} & \textbf{$-$.24} & \textbf{$-$.06} & \textbf{$-$.17} & \textbf{$-$.06} & -- & \textbf{+.08} & \textbf{$-$.19} \\
Grok & \textbf{$-$.33} & \textbf{$-$.35} & \textbf{$-$.32} & \textbf{$-$.14} & \textbf{$-$.25} & \textbf{$-$.15} & \textbf{$-$.08} & -- & \textbf{$-$.27} \\
Flora & \textbf{$-$.06} & \textbf{$-$.08} & \textbf{$-$.05} & \textbf{+.13} & \textcolor{gray}{+.02} & \textbf{+.13} & \textbf{+.19} & \textbf{+.27} & -- \\
\bottomrule\end{tabular}
\caption{T2 Caption at high effort. Entries give row minus column. Bold differences have paired 95\% clip-bootstrap intervals excluding zero (32 of 36).}
\label{tab:pairs_t2_cap}\end{table}

\begin{table}[h]\centering\scriptsize
\setlength{\tabcolsep}{1.35pt}
\begin{tabular}{@{}l*{9}{r}@{}}\toprule
 & Argon & Astra & Sol & Wonder & Fable & Opus & Luna & Grok & Flora \\ \midrule
Argon & -- & \textbf{$-$.09} & \textbf{$-$.07} & \textbf{+.13} & \textbf{+.10} & \textbf{+.14} & \textbf{+.15} & \textbf{+.42} & \textbf{+.11} \\
Astra & \textbf{+.09} & -- & \textbf{+.02} & \textbf{+.22} & \textbf{+.19} & \textbf{+.23} & \textbf{+.23} & \textbf{+.51} & \textbf{+.20} \\
Sol & \textbf{+.07} & \textbf{$-$.02} & -- & \textbf{+.20} & \textbf{+.16} & \textbf{+.21} & \textbf{+.21} & \textbf{+.49} & \textbf{+.18} \\
Wonder & \textbf{$-$.13} & \textbf{$-$.22} & \textbf{$-$.20} & -- & \textbf{$-$.03} & \textcolor{gray}{+.01} & \textcolor{gray}{+.02} & \textbf{+.29} & \textcolor{gray}{$-$.02} \\
Fable & \textbf{$-$.10} & \textbf{$-$.19} & \textbf{$-$.16} & \textbf{+.03} & -- & \textbf{+.04} & \textbf{+.05} & \textbf{+.32} & \textcolor{gray}{+.01} \\
Opus & \textbf{$-$.14} & \textbf{$-$.23} & \textbf{$-$.21} & \textcolor{gray}{$-$.01} & \textbf{$-$.04} & -- & \textcolor{gray}{+.00} & \textbf{+.28} & \textcolor{gray}{$-$.03} \\
Luna & \textbf{$-$.15} & \textbf{$-$.23} & \textbf{$-$.21} & \textcolor{gray}{$-$.02} & \textbf{$-$.05} & \textcolor{gray}{$-$.00} & -- & \textbf{+.27} & \textcolor{gray}{$-$.04} \\
Grok & \textbf{$-$.42} & \textbf{$-$.51} & \textbf{$-$.49} & \textbf{$-$.29} & \textbf{$-$.32} & \textbf{$-$.28} & \textbf{$-$.27} & -- & \textbf{$-$.31} \\
Flora & \textbf{$-$.11} & \textbf{$-$.20} & \textbf{$-$.18} & \textcolor{gray}{+.02} & \textcolor{gray}{$-$.01} & \textcolor{gray}{+.03} & \textcolor{gray}{+.04} & \textbf{+.31} & -- \\
\bottomrule\end{tabular}
\caption{T2 Segm. at high effort. Entries give row minus column. Bold differences have paired 95\% clip-bootstrap intervals excluding zero (29 of 36).}
\label{tab:pairs_t2_seg}\end{table}

\begin{table}[h]\centering\scriptsize
\setlength{\tabcolsep}{1.35pt}
\begin{tabular}{@{}l*{8}{r}@{}}\toprule
 & Argon & Astra & Sol & Wonder & Fable & Opus & Luna & Grok \\ \midrule
Argon & -- & \textbf{$-$4.5} & \textbf{$-$4.9} & \textbf{$-$28.4} & \textbf{$-$15.7} & \textbf{$-$29.0} & \textbf{$-$78.5} & \textbf{$-$82.5} \\
Astra & \textbf{+4.5} & -- & \textcolor{gray}{$-$0.3} & \textbf{$-$23.9} & \textbf{$-$11.2} & \textbf{$-$24.5} & \textbf{$-$73.9} & \textbf{$-$77.9} \\
Sol & \textbf{+4.9} & \textcolor{gray}{+0.3} & -- & \textbf{$-$23.6} & \textbf{$-$10.8} & \textbf{$-$24.1} & \textbf{$-$73.6} & \textbf{$-$77.6} \\
Wonder & \textbf{+28.4} & \textbf{+23.9} & \textbf{+23.6} & -- & \textbf{+12.7} & \textcolor{gray}{$-$0.6} & \textbf{$-$50.0} & \textbf{$-$54.1} \\
Fable & \textbf{+15.7} & \textbf{+11.2} & \textbf{+10.8} & \textbf{$-$12.7} & -- & \textbf{$-$13.3} & \textbf{$-$62.8} & \textbf{$-$66.8} \\
Opus & \textbf{+29.0} & \textbf{+24.5} & \textbf{+24.1} & \textcolor{gray}{+0.6} & \textbf{+13.3} & -- & \textbf{$-$49.5} & \textbf{$-$53.5} \\
Luna & \textbf{+78.5} & \textbf{+73.9} & \textbf{+73.6} & \textbf{+50.0} & \textbf{+62.8} & \textbf{+49.5} & -- & \textcolor{gray}{$-$4.0} \\
Grok & \textbf{+82.5} & \textbf{+77.9} & \textbf{+77.6} & \textbf{+54.1} & \textbf{+66.8} & \textbf{+53.5} & \textcolor{gray}{+4.0} & -- \\
\bottomrule\end{tabular}
\caption{T2 Loc. err (percentage points of median queried span) at high effort. Entries give row minus column. Bold differences have paired 95\% clip-bootstrap intervals excluding zero (25 of 28).}
\label{tab:pairs_t2_loc}\end{table}

\subsection{Captions given segments}
\label{app:given}

This subsection describes the Given segm.\ column of \cref{tab:main} and of \cref{tab:all_t1,tab:all_t2}.

\paragraph{Protocol.}
To separate what a model describes from where it cuts, we give the model a span and ask only for its caption. The
spans are consensus units built from all ten annotators of a clip. On T2, segments of different annotators that agree
at temporal IoU of at least 0.5 are grouped. On T1, annotators give the same goal different extents, so phases are
grouped by content: a language model (Claude Opus 5.5) writes a list of the clip's goals from the annotators'
captions and tags every phase with the goals it describes, and an annotator's consecutive phases with the same tag
form one span. On both tiers a group is kept when at least six of the ten annotators contribute, and its span is the
median start and end of their spans. This gives 495 consensus phases on the 87 T1 clips and, on T2, a sample of
1{,}000 consensus actions on the 79 clips.

Each span is one call at low reasoning effort with the frames of that span only, 640\,px wide and each labeled with
its time. On T1 the frames are sampled at 2\,Hz up to 64 frames, and on T2 at 3\,Hz up to 30 frames; a longer span
receives the same number of frames spread evenly. This applies to 455 of the 495 T1 spans (those longer than 32\,s)
and to 34 of the 1{,}000 T2 spans (longer than 10\,s). The prompt is a short form of the tier's instructions. It
states that the frames show one phase (T1) or one action (T2) on which several annotators agree and that its
boundaries are given, repeats the tier's definition of the unit and its caption rules, and asks for the caption only.

\paragraph{Scoring.}
Each span is scored as a clip with a single segment. The references are each annotator's segment with the largest
overlap with the span, written over the span, so that every system is compared with every reference and only the
captions differ. The model's caption of the span is scored with the caption score of \cref{sec:methodology}, and
divided by a ceiling built in the same way on these spans (\cref{app:cap_ceiling}). Annotators were not given the
spans: their row scores each annotator's own largest-overlap segment against the other nine. We also score, in the
same frame, the model's own segment from the benchmark run that overlaps the span most (\emph{own}). These values
are on a different scale from the Caption column of \cref{tab:main}, since the unit is a consensus span and the
ceiling is built on the spans; the Own column puts the model's benchmark captions on the same scale, so Given $-$ Own
is the effect of the given boundaries.

\begin{table*}[t]
\centering
\small
\setlength{\tabcolsep}{5pt}
\begin{tabular}{@{}lcccccc@{}}
\toprule
 & \multicolumn{3}{c}{T1 (495 spans)} & \multicolumn{3}{c}{T2 (1{,}000 spans)} \\
\cmidrule(lr){2-4}\cmidrule(l){5-7}
 & Given & Own & Given $-$ Own & Given & Own & Given $-$ Own \\
\midrule
Annotators (not given the span) & -- & 0.84 & -- & -- & 0.84 & -- \\
Gemini 4 Argon   & 0.78 & 0.71 & $+9.1$ [$+6.1$, $+12.1$] & 0.65 & 0.68 & $-3.6$ [$-6.8$, $-0.3$] \\
GPT-6 Astra      & 0.74 & 0.67 & $+8.6$ [$+5.1$, $+12.1$] & 0.61 & 0.65 & $-5.1$ [$-8.6$, $-1.5$] \\
GPT-6.1 Sol      & 0.75 & 0.68 & $+8.5$ [$+5.1$, $+12.2$] & 0.58 & 0.63 & $-6.6$ [$-9.7$, $-3.4$] \\
Muse Wonder 1.0  & 0.70 & 0.67 & $+3.8$ [$+0.7$, $+7.0$]  & 0.49 & 0.49 & $+0.5$ [$-2.1$, $+3.1$] \\
Claude Fable 5.2 & 0.72 & 0.66 & $+7.7$ [$+4.3$, $+11.2$] & 0.57 & 0.54 & $+4.4$ [$+1.5$, $+7.3$] \\
Claude Opus 5.5  & 0.69 & 0.65 & $+4.7$ [$+1.1$, $+8.2$]  & 0.50 & 0.44 & $+6.6$ [$+3.9$, $+9.1$] \\
GPT-6 Luna       & 0.63 & 0.61 & $+2.4$ [$-1.4$, $+6.1$]  & 0.40 & 0.38 & $+2.3$ [$-0.4$, $+5.0$] \\
Grok 4.7         & 0.61 & 0.56 & $+6.1$ [$+1.7$, $+10.4$] & 0.42 & 0.28 & $+16.4$ [$+12.3$, $+19.9$] \\
NVIDIA Flora     & --   & --   & --                       & 0.64 & -- & -- \\
\bottomrule
\end{tabular}
\caption{\textbf{Captions given consensus spans (low effort).} Caption score of the captions written for given spans (Given) and
of the model's own largest-overlap segment from the benchmark run (Own), both divided by the ceiling built on the same
spans. Given $-$ own: difference in points of the annotator score (\% of annotators), with a paired 95\%
clip-bootstrap interval. NVIDIA Flora: Own is not computed.}

\label{tab:given_span}
\end{table*}

\paragraph{Results.}
Giving the span raised all eight T1 scores, significantly for seven models, but lowered the T2 scores of Argon, Astra and Sol by 3.6, 5.1 and 6.6 points of the annotator score, respectively (\cref{tab:given_span}). No model reaches the annotators with either span:
the best model obtains 0.78 against 0.84 on T1 and 0.68 against 0.84 on T2. The comparison favors the models, since the
annotators' captions were written for their own segments and not for the given span.
On T2 the effect of the span depends on how well the model segments. The given span raises the score of Grok 4.7
(16.4 points), Claude Opus 5.5 (6.6) and Claude Fable 5.2 (4.4), changes it without a significant difference for Muse
Wonder 1.0 and GPT-6 Luna, and lowers it by 3.6 to 6.6 points for Gemini 4 Argon, GPT-6 Astra and GPT-6.1 Sol, the
three models with the highest T2 segmentation scores. Across the eight models, the change falls as the T2
segmentation score rises (Spearman $\rho = -0.86$; on T1, $\rho = 0.64$).

\paragraph{Reasoning effort.}
We repeated the experiment with the calls at high reasoning effort, with the same spans, frames, prompts and
references (\cref{tab:all_t1,tab:all_t2}). The scores do not change with effort. For every model, the difference
between high and low effort lies between $-0.01$ and $+0.01$ on T1 and between $-0.015$ and $+0.015$ on T2, which is
below the half-width of the 95\% interval of a single score (0.025 to 0.045). On the full T2 task, the caption score
of Claude Fable 5.2 rises from 0.50 to 0.56 between the same two efforts and that of Claude Opus 5.5 from 0.42 to
0.46, with unchanged precision and higher recall (\cref{tab:all_detail}). For these two models, the gain from higher
effort is a gain in the actions that are reported; the description of a given action does not improve.

\subsection{Unsupported content}
\label{app:unsupported}

We call an event \emph{unsupported} when no reference annotator gives it credit. \Cref{app:zero_reference_credit}
defines the measure and reports its rate per system. An unsupported event is not necessarily wrong. In the
correctness audit (\cref{app:audit}), which oversamples segments with an unsupported event, raters judged 8.5\% of the
annotators' unsupported T1 events wrong, against 4.1\% of their supported events, and for models 24.1\% and 7.8\%. On T2 the rates are 20.5\% and 7.8\% for annotators and 56.0\% and 17.3\% for
models. Most unsupported events of annotators are therefore correct content that the other annotators did not
mention, whereas more than half of the models' unsupported events on T2 are wrong (36\% to 74\% for individual
models). These rates count an event as wrong for any reason, including the tool, the place and, on T2, the hand.

\subsection{Omission analysis}
\label{app:omission_clusters}

This subsection describes the Shared omissions columns of \cref{tab:main} and of \cref{tab:all_detail}.

\paragraph{Shared omissions.}
\label{app:agree}
For each event in an annotator's captions, we record whether another system includes it, i.e., whether the caption
judge gives the event nonzero credit from that system's captions. Cohen's $\kappa$ on these include-or-miss patterns
corrects only for each system's overall rate. Any two systems tend to omit the events that few annotators mention,
and $\kappa$ counts this as shared omission even when the omissions of the two systems are otherwise unrelated.

We therefore control for the mention rate. For an event and a pair of systems $(u, v)$, the mention rate is the share
of the other annotators (neither $u$, $v$ nor the event's author) who include the event. Within each clip (on T2,
each clip and hand), we group events into quintiles of mention rate, center each system's include-or-miss indicator
on its mean within the group, and correlate the two residuals, pooling the sums over all pairs of a type. A value of
0 means that two systems share no omissions beyond what the mention rate predicts. Intervals are 95\% clip-bootstrap
intervals (2{,}000 resamples).

The control lowers every pair type, but unequally. At high effort on T1, model pairs obtain .27, annotator pairs .11, and model--annotator pairs .07. On T2, model pairs share more than twice as many omissions as annotator pairs (.25 and .11) and over four times as many as model--annotator pairs (.06). Every model shares far more omissions with the other models than with the annotators (T1: .23--.31 against .06--.08; T2: .13--.29 against .03--.07). At low effort, the pattern is identical (T1: .26, .11, .07; T2: .24, .11, .05; same-vendor pairs .33 on T1, .37 on T2; two runs of the same model .61 and .67).

\paragraph{Reasoning effort.}
The pattern is the same at every reasoning effort (\cref{tab:all_detail}). In these tables every run is compared
with the annotators and with the low-effort runs of the other models, so that all rows have the same comparison set.
Over all runs, a model shares .06--.08 of its omissions with the annotators on T1 and .02--.07 on T2, against
.21--.30 and .14--.31 with the other models. A higher effort does not bring a model's omissions closer to those of the
annotators: from low to the highest effort the value changes by at most .01 on either tier. Comparing each run with
the other models at the same effort gives the same result: the low-effort runs obtain .21--.30 on T1 and .15--.31 on
T2 and the high-effort runs .23--.31 and .14--.33, and no model changes by more than
.04. The low- and high-effort runs of one model obtain .32--.50 on T1 and .23--.59 on T2.

\paragraph{Events that all models omit.}
The correlation above is a pairwise measure. As a direct count, we split the nine other annotators of each event at
random into five who set the event's mention rate and four test annotators, and count the events that every system
of a group omits. On T2, among the events that at least three of the five state, all nine models (at high effort, plus NVIDIA Flora) omit 12.0\% [10.4,
13.9], which is 4.5 times the rate expected if each model omitted events independently within clip and mention-rate band. Four test
annotators all omit 1.8\% of the same events.

\paragraph{Is the shared pipeline the cause?}
Every model produces its annotations through the same pipeline (\cref{app:pipeline}), whereas the annotators watch
the whole video. On T1, the models therefore have in common the 112\,s windows in which a clip is processed, the
2\,Hz frames, and the call that merges the windows' segments. In addition, all systems are scored by the same judge.
Each of these could make two models omit the same events for a reason unrelated to the models themselves. We test
them one at a time on T1 with the statistic of the paragraph above, the correlation of two systems' include-or-miss
patterns controlled for the mention rate of each event. \Cref{tab:omission_pipeline} reports the results.

\begin{table}[t]
\centering
\small
\setlength{\tabcolsep}{4pt}
\begin{tabular}{@{}llcc@{}}
\toprule
Test & Condition & Model--model & Model--annotator \\
\midrule
        & All events                         & .26 [.24, .27] & .07 [.07, .08] \\
Windows & Events away from window boundaries & .27 [.25, .30] & .08 [.07, .09] \\
\addlinespace[2pt]
Merge   & Before the merge call              & .33 [.31, .35] & .07 [.06, .07] \\
        & After the merge call               & .29 [.27, .30] & .08 [.07, .08] \\
\addlinespace[2pt]
Judge   & GPT-6.1 Sol alone                  & .27 [.25, .28] & .07 [.07, .08] \\
        & Claude Sonnet 5.5 alone            & .26 [.25, .28] & .07 [.07, .08] \\
\addlinespace[2pt]
Frames  & GPT-6.1 Sol at 2\,Hz, three runs   & .29--.31 & .07 \\
        & GPT-6.1 Sol at 1\,Hz               & .32 [.30, .34] & .07 [.07, .08] \\
        & GPT-6.1 Sol at 3\,Hz               & .31 [.29, .33] & .07 [.07, .08] \\
\bottomrule
\end{tabular}
\caption{\textbf{Shared omissions under changes to the pipeline (T1, low effort).} Correlation of include-or-miss patterns,
controlled for mention rate, with 95\% clip-bootstrap intervals. Two annotators obtain .11 on all events. Merge: the
six models for which the output before the merge call was scored. Frames: GPT-6.1 Sol against the other seven models,
which are all run at 2\,Hz, and against the annotators.}
\label{tab:omission_pipeline}
\end{table}

\textbf{Windows.}
A model sees a clip in 112\,s windows and may describe an activity that spans a window boundary differently from an
annotator who sees the whole clip. We remove every annotator event whose phase lies within 5\,s of a window boundary,
which leaves 3{,}849 of the 15{,}530 events. On these events, two models obtain .27 and a model and an annotator .08,
compared to .26 and .07 on all events. The result is therefore not produced by events near window boundaries.

\textbf{Frames.}
All models receive the same frames, so they could omit the same events because these are not visible at 2\,Hz. We
run GPT-6.1 Sol at 1\,Hz and at 3\,Hz, i.e., on frames that the other models did not receive. Its correlation with
the other seven models is .32 and .31, compared to .29--.31 for its three runs at 2\,Hz, and its correlation with the
annotators is .07 in all cases. Sharing the same frames thus does not explain the omissions that models share.

\textbf{Merge.}
The windows' segments of every model are joined by one further call, which could remove the same content for all
models. For the six models whose output before this call was scored, two models obtain .33 before the merge and .29
after it, and a model and an annotator .07 and .08. The merge call lowers the correlation between models, so it is
not its source.

\textbf{Judge.}
The include-or-miss decisions come from the caption judge, whose relations are decided by a vote of three language
models. To test whether the result depends on the judge, we repeat the analysis with GPT-6.1 Sol alone and with
Claude Sonnet 5.5 alone in place of the vote. The three values change by at most .01: two models obtain .27 and .26, two annotators .11, and a model and an annotator .07.

\textbf{A system outside the pipeline.}
NVIDIA Flora, built on a Qwen model, is the only system not run through our pipeline (T2 only). Its correlation with
the other models is .14, against .22--.29 for seven of the eight pipeline models, and .06 with the annotators. Flora
differs from the other models in its model family as well as in its pipeline, so its lower value cannot be attributed
to the pipeline; Grok~4.7, which runs through the pipeline, obtains the same .14. Like every model, Flora shares more
than twice as many omissions with the other models as with the annotators.

\textbf{Summary.}
Changing the windows, the frame rate, the merge call or the judge leaves the correlation between models at .26--.33,
far above the .07--.08 between a model and an annotator, which points to the models, not the pipeline, as the source of
the shared omissions.

\subsection{Localization}
\label{app:loc}

This subsection describes the Loc.\ column of \cref{tab:main} and of \cref{tab:all_t1,tab:all_t2}.

\paragraph{Protocol.}
The Loc.\ column of \cref{tab:main} measures whether a model that is told which activity to look for can say when it
occurs. The units are the consensus units of \cref{app:given}, built from all ten annotators. The query for a unit is
one annotator's own caption of it, without rewriting: the caption of the member whose events the other members'
captions credit most under the caption judge. A caption that names an order or a count (\emph{then}, \emph{again},
\emph{second}) is skipped for the next member. A unit is queried only if its activity occurs once in the search scope,
since a repeated activity cannot be queried without revealing which occurrence is meant. On T1 the scope is the whole
clip and a unit is dropped if another unit or another segment of the query's author contains all of the query's
action and object pairs; on T2 the scope is the unit's T1 phase and a unit is dropped if another unit or segment in
the phase shares an action and object pair with the query. This leaves 217 queries on 80 clips for T1 (median span
145\,s) and 810 queries for T2 (median span 3.4\,s).

\paragraph{Grounding.}
Each query is answered in two passes at high reasoning effort (with low effort also evaluated in \cref{tab:promptloc_high}). A coarse pass receives at most 96 frames spread evenly
over the scope, 384\,px wide, and returns one span or reports that the activity is not found. The start and the end
are then each refined on a dense window around the coarse estimate, at 2\,Hz on T1 and 4\,Hz on T2 and 640\,px. NVIDIA
Flora has no interface for this task and is not run.

\paragraph{Scoring.}
Scoring follows the leave-one-out protocol of the main table. For each held-out annotator, consensus units are
rebuilt from the other nine (at least five of nine), and each is paired with the query unit of highest temporal IoU
(at least 0.5). The model's span is compared with the nine-annotator unit. The reported error is the median, over the
start and end boundaries of all queried units, of the absolute distance between the model's boundary and the
consensus boundary; a unit that the model does not find counts as an infinite error. \Cref{tab:main} gives this error
as a percentage of the median length of the queried spans. Annotators were not queried: their row scores the held-out
annotator's own segment for the queried unit in the same way. As a reference, a span of the correct length placed at
a random position in the scope has an error of 131\% on T1 and 670\% on T2.

\begin{table}[h]
\centering
\small
\setlength{\tabcolsep}{4pt}
\begin{tabular}{@{}lcccccccc@{}}
\toprule
 & \multicolumn{4}{c}{T1 (217 queries)} & \multicolumn{4}{c}{T2 (810 queries)} \\
\cmidrule(lr){2-5}\cmidrule(l){6-9}
 & Err.\ (s) & Err.\ (\%) & R@0.5 & R@0.75 & Err.\ (s) & Err.\ (\%) & R@0.5 & R@0.75 \\
\midrule
Annotators (not queried) & 3.1 & 2.2 & 82.9 & 65.5 & 0.5 & 15.9 & 71.4 & 38.3 \\
Gemini 4 Argon   &  8.0 &  5.5 & 73.7 & 52.7 & 0.6 &  17.7 & 60.4 & 34.4 \\
GPT-6 Astra      & 11.4 &  7.8 & 74.1 & 55.2 & 0.7 &  22.2 & 55.8 & 30.3 \\
GPT-6.1 Sol      & 11.8 &  8.1 & 72.3 & 51.1 & 0.8 &  22.6 & 54.7 & 30.0 \\
Muse Wonder 1.0  & 14.8 & 10.2 & 61.7 & 42.3 & 1.6 &  46.1 & 40.9 & 19.5 \\
Claude Fable 5.2 & 14.0 &  9.7 & 61.6 & 44.3 & 1.1 &  33.4 & 50.2 & 27.3 \\
Claude Opus 5.5  & 22.5 & 15.5 & 50.5 & 33.2 & 1.6 &  46.7 & 40.3 & 20.1 \\
GPT-6 Luna       & 27.2 & 18.7 & 53.6 & 37.2 & 3.2 &  96.2 & 33.0 & 14.7 \\
Grok 4.7         & 25.1 & 17.2 & 52.7 & 33.1 & 3.4 & 100.2 & 34.4 & 15.2 \\
\bottomrule
\end{tabular}
\caption{\textbf{Localization from a caption (high effort).} Err.: median absolute boundary error in seconds and as a percentage of
the median queried span (the Loc.\ column of \cref{tab:main}). R@$t$: share of queried units whose located span has
temporal IoU of at least $t$ with the consensus span (\%).}
\label{tab:promptloc}
\end{table}

\paragraph{Results.}
\Cref{tab:promptloc} adds the error in seconds and the recall at two IoU thresholds. Every model finds nearly all
queried units (99--100\%), so the differences are in placement. On T1 the best model's median error is 8.0\,s against
3.1\,s for annotators, and on T2 0.6\,s against 0.5\,s. Restricted to the units that a system places at IoU of at
least 0.5, the median error is 3.8--9.5\,s for models and 1.8\,s for annotators on T1, and 0.2--0.4\,s against
0.3\,s on T2: when a model places a T2 action approximately, its boundaries are as precise as an annotator's, and the
difference on T2 lies in how often an action is placed approximately at all. The stricter query rule on T1 (no
shared action and object pair; 113 queries) preserves the same three leading models.

\paragraph{Higher reasoning effort.}
We repeated the task at high reasoning effort on all queries (\cref{tab:promptloc_high}). R@0.5 rises for six of the
eight models on T1, by up to 7.6 points, and falls for Claude Fable 5.2 (3.7 points) and Muse Wonder 1.0 (0.4
points); on T2 it rises for all eight models, by 2.0 to 7.6 points. The median boundary error falls on T2 for every
model, by 0.1 to 1.4\,s, and on T1 for six models, most for GPT-6 Luna (45.9 to 27.2\,s) and Grok 4.7 (33.3 to
25.1\,s). The same three models have the highest R@0.5 at both efforts on each tier, and no model reaches the
held-out annotators at either effort.

\begin{table}[h]
\centering
\small
\setlength{\tabcolsep}{4pt}
\begin{tabular}{@{}lrrrrrrrr@{}}
\toprule
 & \multicolumn{4}{c}{T1 (217 queries)} & \multicolumn{4}{c}{T2 (810 queries)} \\
\cmidrule(lr){2-5}\cmidrule(l){6-9}
 & \multicolumn{2}{c}{R@0.5} & \multicolumn{2}{c}{Err.\ (s)} & \multicolumn{2}{c}{R@0.5} & \multicolumn{2}{c}{Err.\ (s)} \\
 & low & high & low & high & low & high & low & high \\
\midrule
Annotators (not queried) & 82.9 & -- & 3.1 & -- & 71.4 & -- & 0.5 & -- \\
Gemini 4 Argon   & 66.1 & 73.7 &  9.8 &  8.0 & 56.2 & 60.4 & 0.8 & 0.6 \\
GPT-6 Astra      & 71.5 & 74.1 & 12.5 & 11.4 & 53.8 & 55.8 & 0.8 & 0.7 \\
GPT-6.1 Sol      & 69.2 & 72.3 & 14.6 & 11.8 & 52.6 & 54.7 & 0.9 & 0.8 \\
Muse Wonder 1.0  & 62.0 & 61.7 & 14.6 & 14.8 & 38.3 & 40.9 & 1.9 & 1.6 \\
Claude Fable 5.2 & 65.3 & 61.6 & 12.9 & 14.0 & 42.6 & 50.2 & 2.0 & 1.1 \\
Claude Opus 5.5  & 48.7 & 50.5 & 24.3 & 22.5 & 33.6 & 40.3 & 2.7 & 1.6 \\
GPT-6 Luna       & 50.0 & 53.6 & 45.9 & 27.2 & 28.8 & 33.0 & 4.7 & 3.2 \\
Grok 4.7         & 46.8 & 52.7 & 33.3 & 25.1 & 28.8 & 34.4 & 4.6 & 3.4 \\
Kimi K3.1 Pro    & 64.2 & 66.3 & 13.1 & 12.9 & 36.7 & 41.2 & 2.3 & 1.8 \\
Qwen4 Max        & 58.8 & 59.8 & 14.4 & 14.4 & 41.5 & 43.1 & 1.7 & 1.7 \\
\bottomrule
\end{tabular}
\caption{\textbf{Prompted localization at low and high reasoning effort} on the queries of \cref{tab:promptloc}.
R@0.5: share of queried units whose located span has temporal IoU of at least 0.5 with the consensus span (\%). Err.:
median absolute boundary error, as in \cref{tab:promptloc}. Annotators were not queried; their row is the same at
both efforts.}

\label{tab:promptloc_high}
\end{table}

\paragraph{Boundaries of the models' own segments.}
\label{app:genloc}
As a complement, we measure where the models' own segments from the low-effort benchmark run lie, without a query. For each
held-out annotator we build consensus units from the other nine, as above (3.9 consensus phases per clip on T1; 104
consensus actions per clip and hand on T2). A system's segment is matched to a consensus unit only if it overlaps the
unit's span ($\pm 1$\,s) and the caption judge pairs an event of one of the unit's member segments with an event of
the system's segment with nonzero credit, so that a boundary placed near an activity that the system describes
differently is not counted. We count every interior boundary of every consensus unit, whether or not the system has a
matching segment, and report the share that the system places within a distance $\tau$; an unmatched unit never
counts. We use two thresholds per tier. The tight threshold is at least one frame interval of the model input
($\tau_1 = 1$\,s on T1 and $0.35$\,s on T2), and the loose threshold is close to the annotators' median boundary error
($\tau_2 = 5$\,s and $1$\,s).

On T1, GPT-6.1 Sol (31.5\% within $\tau_1$, 52.6\% within $\tau_2$) and GPT-6 Astra (30.1\%, 50.1\%) match the
annotators (29.4\%, 52.0\%); five models reach 21--27\% and 42--47\%, and Grok~4.7 5.2\% and 18.5\%. Few consensus
phases are missed entirely (0.8--2.7\% for models other than Grok, 3.6\% for annotators), so the T1 differences are
in placement. On T2, Astra (37.0\%, 51.8\%) and Sol (34.7\%, 49.3\%) again match the annotators (36.0\%, 50.0\%), and
NVIDIA Flora follows (26.0\%, 42.4\%). The other models reach 8--24\% and 20--37\%. Here omission explains much of the
difference: consensus actions without a matching segment are 0.6\% for annotators, 2--3\% for Astra, Sol and
Gemini~4 Argon, and 4.5--28\% for the other models.

\subsection{Correctness audit}
\label{app:audit}

This subsection describes the Audit\ columns of \cref{tab:main}.

\paragraph{Protocol.}
The agreement scores do not use the video. To measure correctness directly, trained raters, separate from the
annotators, checked individual caption events against the video. An item is one segment written by one system: a T1
phase, or on T2 a window of about 30\,s of one system's consecutive segments, in which each segment's events are
judged against that segment only. The caption is shown as the events that the caption judge extracts from it, with
verbs in their base form so that the wording does not reveal the kind of writer, and annotator and model items are
mixed. For each event the rater marks \emph{Correct}, \emph{Wrong} or \emph{Don't know}; a Wrong event takes one or
more reasons (action, object, tool or place, other, and on T2 the hand). The clips are those not used to develop the
metric and its prompts.

\paragraph{Sampling and weighting.}
Items with at least one unsupported event (\cref{app:unsupported}) are oversampled to about 60\% of each system's
draw. All rates are weighted back to the system's full pool of phases or windows, and intervals are 95\% bootstrap
intervals over items. Raters checked 5{,}805 events in 1{,}129 T1 phases and 7{,}507 events in 1{,}384 T2 windows. All 5{,}805 T1 events enter \cref{tab:main}.

\paragraph{Quality control and labels.}
About a third of the T1 items and a quarter of the T2 items are rated by two raters, and about 5\% of the items carry
a decoy event taken from another clip. Raters marked 80 of the 83 decoys Wrong on T1 and 85 of 87 on T2. Two raters
gave the same verdict on 92\% of the 1{,}953 double-rated T1 events and on 85\% of the 1{,}969 on T2 (Cohen's
$\kappa = 0.50$ and $0.57$, Gwet's AC1 $= 0.90$ and $0.77$). Krippendorff's $\alpha$ for Correct against Wrong on
these 3{,}922 events is 0.57 [0.53, 0.61]: 0.51 [0.41, 0.60] on T1 and 0.57 [0.52, 0.62] on T2.

Disagreements were adjudicated by an independent third reviewer who saw all captions; otherwise an event is Wrong when most of its votes
other than Don't know are Wrong, and an even split counts as Wrong.

\paragraph{Results.}
\Cref{tab:audit_full} gives the rates for every audited system. An event counts toward the Audit columns of
\cref{tab:main} when raters name its action or its object as wrong. On T1, 2.6\% of annotator events are wrong in this
sense, against 7.5--19.7\% of model events. On T2 the rates are 7.1\% for annotators, 12.4--17.5\% for six models,
25.7\% and 29.8\% for NVIDIA Flora and GPT-6 Luna, and 48.5\% for Grok~4.7. On T1 most of the additional model errors
concern the action (8.5\% of model events against 1.5\% of annotator events); wrong objects are less frequent (3.4\%
against 1.1\%), and errors on tools and places occur at similar rates (2.2\% and 2.1\%). On T2, models are worse on
every part of the event: the action (15.9\% against 6.2\%), the object (10.2\% against 3.0\%), the hand (7.8\% against
2.2\%), and tools and places (5.1\% against 2.1\%).

\begin{table}[h]
\centering
\small
\setlength{\tabcolsep}{4pt}
\begin{tabular}{@{}lrrcccccc@{}}
\toprule
 & & & \multicolumn{6}{c}{Events judged wrong (\%)} \\
\cmidrule(l){4-9}
System & Events & Items & Action & Object & Action or object & Tool or place & Hand & Any reason \\
\midrule
\multicolumn{9}{@{}l}{\textit{T1}} \\
Annotators       &   903 & 222 &  1.5 & 1.1 &  2.6 [1.4, 4.1]   & 2.1 & -- &  4.5 [2.6, 6.7] \\
GPT-6.1 Sol      &   629 & 112 &  6.3 & 1.9 &  7.5 [4.7, 10.7]  & 1.1 & -- &  8.0 [5.2, 11.2] \\
Gemini 4 Argon   &   634 & 112 &  4.7 & 3.3 &  7.6 [4.4, 11.5]  & 2.3 & -- &  9.9 [6.3, 14.0] \\
GPT-6 Astra      &   680 & 115 &  6.6 & 1.9 &  8.0 [5.3, 11.2]  & 1.1 & -- &  9.1 [5.9, 12.2] \\
Claude Fable 5.2 &   643 & 116 &  6.6 & 3.8 &  9.1 [6.0, 12.5]  & 2.1 & -- & 11.0 [7.8, 14.0] \\
Muse Wonder 1.0  &   651 & 112 &  8.5 & 3.0 &  9.9 [6.5, 13.9]  & 2.1 & -- & 10.9 [7.5, 15.1] \\
GPT-6 Luna       &   486 & 116 &  9.0 & 4.4 & 12.8 [8.4, 17.4]  & 4.3 & -- & 15.6 [10.7, 20.5] \\
Claude Opus 5.5  &   582 & 112 & 11.7 & 3.7 & 14.5 [10.5, 18.3] & 2.6 & -- & 15.9 [11.7, 19.9] \\
Grok 4.7         &   597 & 112 & 16.0 & 5.4 & 19.7 [14.6, 25.9] & 1.7 & -- & 22.2 [16.8, 28.7] \\
All models       & 4{,}902 & 907 & 8.5 & 3.4 & 10.9 [9.5, 12.3] & 2.2 & -- & 12.6 [11.2, 14.0] \\
\addlinespace[3pt]
\multicolumn{9}{@{}l}{\textit{T2}} \\
Annotators       & 1{,}247 & 220 &  6.2 &  3.0 &  7.1 [5.2, 9.2]   &  2.1 &  2.2 &  8.8 [6.7, 11.1] \\
Gemini 4 Argon   &   684 & 123 &  8.7 &  6.2 & 12.4 [9.0, 16.4]  &  1.7 &  4.2 & 15.7 [12.0, 20.0] \\
GPT-6 Astra      &   777 & 142 & 10.4 &  4.7 & 12.6 [9.5, 16.1]  &  3.6 &  4.8 & 16.3 [12.7, 20.0] \\
GPT-6.1 Sol      &   627 & 115 & 12.0 &  6.7 & 14.5 [10.5, 18.8] &  4.3 &  6.4 & 19.3 [14.7, 24.0] \\
Claude Fable 5.2 &   779 & 142 & 11.3 &  6.2 & 14.6 [11.4, 17.8] &  5.1 &  8.1 & 24.3 [20.0, 28.5] \\
Muse Wonder 1.0  &   596 & 117 & 12.7 &  6.9 & 15.5 [11.7, 19.1] &  5.2 & 11.0 & 25.0 [20.2, 30.2] \\
Claude Opus 5.5  &   627 & 123 & 14.9 &  5.7 & 17.5 [13.3, 21.8] &  6.9 & 15.0 & 32.9 [27.5, 38.3] \\
NVIDIA Flora     &   800 & 142 & 15.2 & 14.1 & 25.7 [21.0, 30.5] &  3.1 &  4.1 & 29.5 [24.7, 34.5] \\
GPT-6 Luna       &   731 & 142 & 22.1 & 14.5 & 29.8 [24.7, 34.7] &  7.2 & 15.0 & 42.0 [36.5, 47.6] \\
Grok 4.7         &   639 & 118 & 39.2 & 23.5 & 48.5 [41.9, 55.2] & 13.5 & 14.6 & 57.8 [51.3, 64.3] \\
All models       & 6{,}260 & 1{,}164 & 15.9 & 10.2 & 21.5 [19.7, 23.4] & 5.1 & 7.8 & 28.0 [26.1, 30.0] \\
\bottomrule
\end{tabular}
\caption{\textbf{Correctness audit.} Share of events that raters judged wrong, by the part of the event named as the
error (an event can count in several columns), weighted to each system's pool of phases (T1) or windows (T2), with
95\% bootstrap intervals over items. The Audit columns of \cref{tab:main} are the Action and Object columns.}
\label{tab:audit_full}
\end{table}

\paragraph{Environments.}
About 50 clips per tier were audited, with one to ten clips per environment. The models' rate of wrong actions or
objects shows no dependence on the environment (permutation of the environment labels: $p = .83$ on T1 and $.23$ on
T2). The annotators' rates per environment mostly rest on a single clip and are not reported.

\paragraph{Relation to the caption score.}
Across the annotators and all audited models, the order by caption score largely matches the order by wrong rate
(Spearman $\rho = -.88$ on T1 and $-.89$ on T2). The largest exception is NVIDIA Flora on T2, which is fourth among
the models by caption score and seventh by wrong rate. For individual events, the credit that an event receives from
the references separates the events that raters mark Correct from those marked Wrong with an AUC of .73 on T1 [.71,
.76] and .72 on T2 [.70, .74]. For captions, the mean credit of a caption's events separates the captions that
contain a wrong event from those that do not with an AUC of .63 [.60, .67] and .68 [.65, .71]. The credits are those
stored when the audit items were drawn.

\paragraph{Rater error.}
\label{app:rater_error}
Agreement between two raters is moderate ($\alpha = 0.51$ on T1 and $0.57$ on T2), so we ask how far a single
rater's verdict can be trusted. On the double-rated events whose disagreements were adjudicated, with the adjudicated
label as the reference, a rater's Wrong is confirmed in 78\% of cases on T1 (250 of 322) and 82\% on T2 (350 of 429),
and a rater flags 80\% (250 of 314) and 83\% (350 of 420) of the events labeled Wrong. False alarms and misses are of
similar size, so a rate that rests on single raters is not biased far in either direction; an error that both raters
miss is not visible in this analysis.

\paragraph{Errors in the references.}
\label{app:reference_error}
A score computed against references that contain errors could penalize a model that is right where the annotators
are wrong. Whether this happens depends on whether annotators make the same mistakes. For each audited annotator
event, we count how many of the other nine annotators write a compatible event (the judge pairs it with the same, a
narrower or a broader action and object); 2.6\% (T1) and 6.8\% (T2) of these events name a wrong action or object.
Errors are concentrated in events that few annotators write.
An event that no other annotator writes is wrong in 5.9\% of cases on T1 and 12.1\% on
T2, against 1.5\% and 4.7\% for events that five or more others write. A residual remains that more annotators do not
remove: among the events that a majority of a $k$-annotator panel writes, the wrong rate falls from 2.6\% to 1.8\%
(T1) and from 6.8\% to 5.6\% (T2) between $k = 1$ and $k = 3$, and is 1.8\% and 4.9\% at $k = 9$.
On T2, 18 of the 28 majority-held events judged wrong rest on a single rater's
verdict, and part of this residual may be rater error.

The residual has little effect on the ranking. Audited-wrong reference events account for 0.6--1.2\% of each model's
recall credit on T1 and 2.2--5.2\% on T2, with overlapping intervals. Models match wrong
reference events less often than correct ones (mean credit 0.07--0.22 against 0.32--0.52 on T1). Since 105 of the
1{,}247 audited T2 annotator events could not be matched to the judge's pairings, the T2 estimates rest on the
remaining 1{,}142.
\subsection{Ranking stability}
\label{app:ranking_exp}

\begingroup
\setcounter{quorumsavedfig}{\value{figure}}%
\setcounter{figure}{2}%
\renewcommand{\thefigure}{K.\arabic{figure}}%
\def\theHfigure{K.\arabic{figure}}%
\begin{figure}
    \centering
    \includegraphics[width=0.9\linewidth]{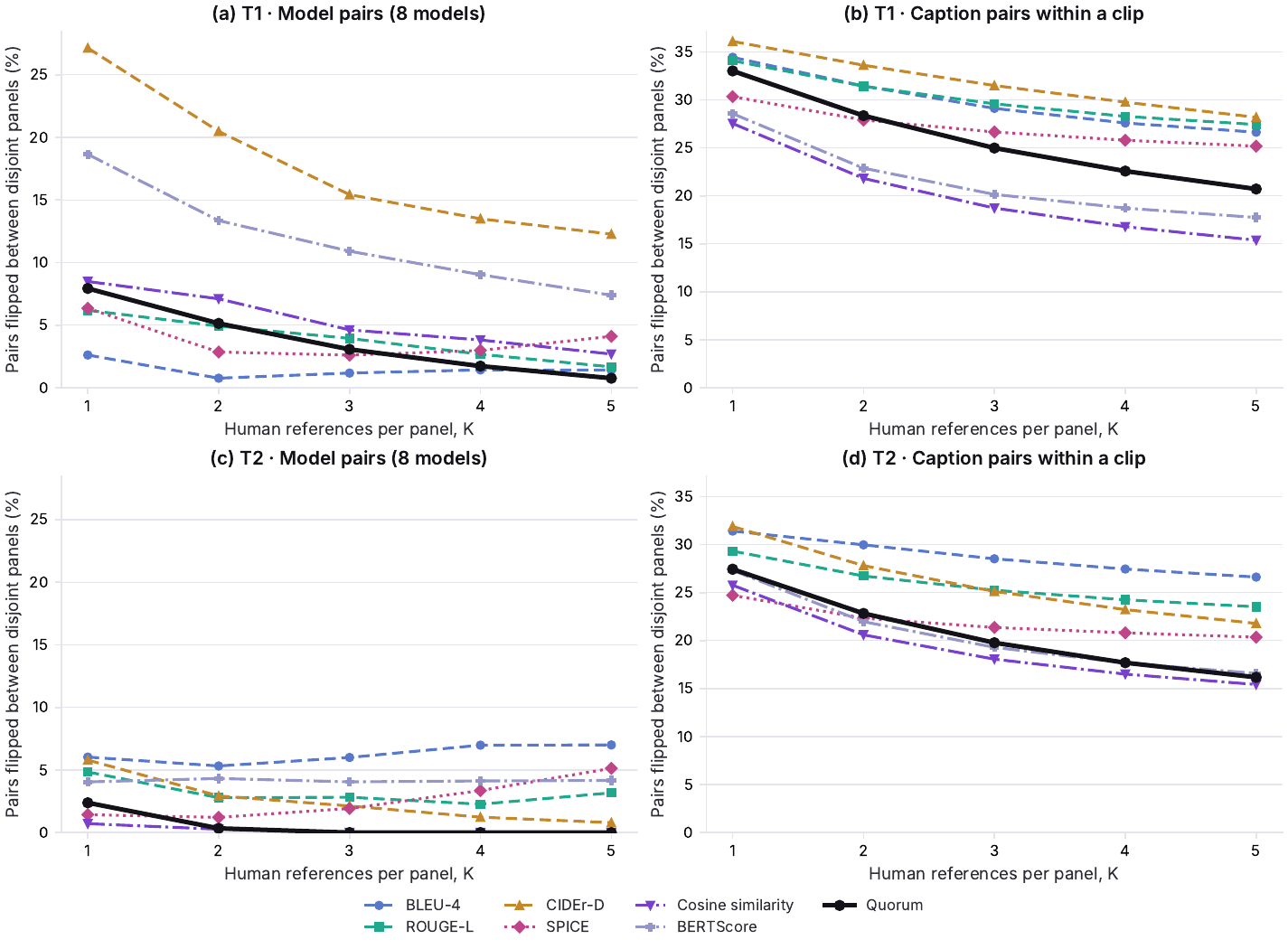}
    \caption{\textbf{Ranking stability.} Share of pairs whose order differs between two disjoint panels of $K$ references, for each metric: (a, c) pairs of the eight models on T1 and T2; (b, d) pairs of captions of one model within a clip. Lower is more stable.}
    \label{fig:ranking_all}
\end{figure}
\setcounter{figure}{\value{quorumsavedfig}}%
\endgroup

How many human references does a stable ranking need? Collecting ten references per clip is expensive, and a metric scored against few references inherits the choices of
the particular annotators who wrote them. If two different groups of $K$ annotators lead to different conclusions
about which generator, or which caption, is better, then $K$ references are not enough for that metric. We measure
how quickly each metric's rankings stop depending on which annotators supplied the references.

\textbf{Common setup.} This experiment and the top-k study (\cref{app:topk}) evaluate the eight models as caption
generators: Claude Fable 5.2, Claude Opus 5.5, Gemini 4 Argon, GPT-6 Astra, GPT-6 Luna, GPT-6.1 Sol, Grok 4.7 and
Muse Wonder 1.0, each run once at high reasoning effort (as in \cref{tab:main}) on all T1 and T2
clips. All models use the prompts for T1 and T2 segmentation and captioning (\cref{app:prompts}). Caption scores pool the n-grams of all aligned references for BLEU-4, use each metric's multi-reference definition for ROUGE-L, CIDEr-D and SPICE, and average the best match within each
annotator over annotators for cosine, BERTScore and Quorum. Caption-level results are averaged over clips, then over generators. Every metric (BLEU-4, ROUGE-L, CIDEr-D, SPICE, cosine similarity, BERTScore and Quorum) is computed once for every caption against each of the $2^{10}-1$ non-empty
panels. For cosine similarity we use bge-m3 as the embedder, and for BERTScore we use roberta-large layer 17.

\paragraph{Model-level setup.}
For $K = 1,\dots,5$ we split the ten annotators into two disjoint panels of $K$: all distinct splits when there are at
most 200 (45 at $K=1$, 126 at $K=5$), otherwise 200 distinct splits drawn without replacement, with the same split
applied to every clip. Each panel ranks the eight generators. For each of the 28 generator pairs we compute the share
of splits in which the two panels order the pair differently (a tie counts half), and report this flip
rate averaged over pairs.

\paragraph{Caption-level setup.}
We use the same splits. Within each clip, each panel ranks the captions of a generator. For every pair of captions
from the same generator and clip that is not tied with all ten references, we compute the share of splits in which
the two panels order the pair differently (a tie counts half). We report this flip rate averaged over pairs,
then over generators.

\paragraph{Findings.}
\emph{Model level} (\cref{fig:ranking_all}a, c). On T1, with one reference per panel, 3--9\% of generator pairs change order between
two disjoint panels for most metrics (BLEU-4 2.6\%, ROUGE-L 6.2\%, SPICE 6.3\%, Quorum 7.9\%, cosine 8.5\%), and far
more for BERTScore (18.7\%) and CIDEr-D (27.1\%). Flips fall as $K$ grows; at $K=5$ Quorum has the fewest (0.8\%),
followed by BLEU-4 (1.4\%), ROUGE-L (1.7\%) and cosine (2.7\%), while BERTScore (7.4\%) and CIDEr-D (12.3\%) still
reorder a noticeable share of pairs. On T2, Quorum flips 2.4\% of pairs at $K=1$ and none from $K=3$, and cosine
likewise reaches zero. Other metrics except CIDEr do not converge: BLEU-4 stays at 6--7\% and BERTScore at about 4\% for every $K$,
and SPICE rises from 1.4\% to 5.1\%. A flat or rising curve means the metric scores some generators almost
identically, so their order stays close to a coin flip however many references are added.

\emph{Caption level} (\cref{fig:ranking_all}b, d). Caption rankings are much less stable than model rankings. With one reference,
28--36\% of caption pairs change order on T1 and 25--32\% on T2. At $K=5$, cosine (15\% on both tiers), Quorum (21\%
on T1, 16\% on T2) and BERTScore (18\%, 17\%) flip least, while the n-gram metrics still flip 22--28\%. Every curve is
still falling at $K=5$: judging which of a model's captions is better needs several references, and more than five would help further.

\subsection{Human studies}
\label{app:human_studies}
Besides the correctness audit of \cref{app:audit}, which checks captions against the video, two studies compare the
metrics with people's judgments of what captions say. The first shows raters pairs of events on which our score and
another metric disagree strongly and asks whether the two describe the same event (\cref{app:disagreement_study}).
The second has raters score, on a 0--3 scale, the similarity of caption pairs drawn stratified by Quorum, for
whole captions, for single events (a goal or an action; how much of one the other conveys, rated in both directions),
and for the action word and the object phrase of an event (\cref{app:similarity}).

\subsubsection{Human verdicts where the metrics disagree}
\label{app:disagreement_study}
When our score and another metric disagree strongly about the same pair of events, which do people side with?
Raters label how the actions and objects of the two events relate without seeing any score, and the verdicts these
labels give under a rule fixed before rating, which follows the principles of our score, agree with our score on
71--81\% of cards against BERTScore and the embedding cosine and on 58--62\% against the holistic LLM judge
(\cref{tab:disagree_sides}).

\textbf{Cards.}
Each card shows one event from each of two captions of overlapping segments: a single action on T2, a single goal on
T1, drawn from 16{,}477 T2 and 10{,}274 T1 pairs of two annotators or an annotator and one of the eight models. Each
metric's score is converted to a percentile within the pool and pair kind; a pair is ``Quorum high'' against a
comparator when Quorum's percentile exceeds the comparator's by at least 40 points, and ``Quorum low'' when it is 40 lower.
The comparators are BERTScore F, the cosine similarity of bge-m3 sentence embeddings, and the holistic LLM judge of
\cref{app:judge_rationale}, whose percentiles are taken within 1{,}500 judged pairs per tier. Each tier has 225 cards from 49 (T2) and 58 (T1) clips, about half of
them annotator--model pairs, including 15 control cards on which all metrics agree that the pair is similar (8) or
dissimilar (7).

\textbf{Raters and questions.}
Ten raters, three per card, see the captions in English and Chinese, without video or writers, and answer how the
actions relate (same, one vaguer, not the same but no conflict, cannot both be true), how the objects relate (same,
one vaguer, different, not stated) and, on 138 T2 and 70 T1 cards, how stated tools, sources or destinations relate.
The guide asks for the words only and a strict test: ``vaguer'' only when doing one action is always doing the other;
an action that leads to another, or a part against its whole, is not the same.

\textbf{Rules.}
Fixed before rating: by majority of the three raters, a card shows the same event when the action is the same or one
vaguer and the object is the same, one vaguer, or not stated; a ``Quorum high'' card sides with our score when the
verdict is the same event, a ``Quorum low'' card when it is not. Also fixed before rating: a strict verdict (details
must not differ) and a graded one (each rater's lowest answer level, 0--3, averaged).

\begin{table*}[t]
\centering\small
\setlength{\tabcolsep}{5pt}
\begin{tabular}{@{}llrcrc@{}}
\toprule
 & & \multicolumn{2}{c}{T2 (single action)} & \multicolumn{2}{c}{T1 (single goal)} \\
\cmidrule(lr){3-4}\cmidrule(l){5-6}
Comparator & Quorum & Cards & Sides with Quorum & Cards & Sides with Quorum \\
\midrule
BERTScore F & high & 71 & 84 [76, 92] & 76 & 86 [78, 93] \\
            & low  & 65 & 68 [55, 78] & 64 & 66 [55, 77] \\
            & both & 136 & 76 [69, 84] & 140 & 76 [69, 84] \\
\addlinespace[2pt]
Cosine (bge-m3) & high & 57 & 84 [74, 93] & 56 & 84 [73, 93] \\
            & low  & 46 & 76 [63, 89] & 59 & 59 [48, 71] \\
            & both & 103 & 81 [73, 88] & 115 & 71 [63, 79] \\
\addlinespace[2pt]
LLM judge   & high & 30 & 90 [77, 100] & 40 & 72 [58, 85] \\
            & low  & 34 & 38 [24, 53] & 33 & 39 [24, 58] \\
            & both & 64 & 62 [50, 75] & 73 & 58 [47, 68] \\
\bottomrule
\end{tabular}
\caption{\textbf{Human verdicts where our score and another metric disagree.} Percentage of cards whose verdict
(majority of three raters, primary rule) sides with our score, with 95\% bootstrap intervals over cards. High and
low: our percentile is at least 40 points above or below the comparator's. A card can count against more than one
comparator.}
\label{tab:disagree_sides}
\end{table*}

\textbf{Results.}
Against BERTScore and the embedding cosine, raters side with our score on 76\% and 81\% of T2 and 76\% and 71\% of
T1 cards (\cref{tab:disagree_sides}); against the holistic LLM judge on 62\% and 58\%, with intervals that include one
half. Where our score is high, raters agree with it on 84--90\% (T2) and 72--86\% (T1) of cards; where it is low, on
68--76\% and 59--66\% against the embedding metrics and 38\% and 39\% against the LLM judge. Graded verdicts agree:
high cards outscore low cards by 0.70 and 0.74 points against BERTScore and the cosine on T2 and 0.67 and 0.50 on T1
(intervals above zero), and by 0.20 against the LLM judge on each tier (not different from zero). Over all 225 cards of
a tier, the card grade correlates with our score at $\rho = .60$ (T2) and .45 (T1) (.53 and .44 with the published
identification floor), the LLM judge .57 and .34, BERTScore .35 and $-.08$, and the cosine .38 and .06; the cards
were drawn where metrics disagree, so these compare metrics on hard cases. Controls behave as expected (7 of 8 similar
pairs the same event, 6 of 7 dissimilar not, on each tier). Under the primary rule a vaguer description is the same
event, as in our score, where a less specific word earns partial credit; the strict rule changes results by at most
four points (\cref{tab:disagree_rules}). Raters agree more on T2 than T1 (Krippendorff's $\alpha$:
event .67 and .48, action .71 and .48, object .64 and .53).

\begin{table}[t]
\centering\small
\setlength{\tabcolsep}{3.5pt}
\begin{tabular}{@{}lcccccc@{}}
\toprule
 & \multicolumn{3}{c}{T2} & \multicolumn{3}{c}{T1} \\
\cmidrule(lr){2-4}\cmidrule(l){5-7}
Rule & BERT & Cos & Judge & BERT & Cos & Judge \\
\midrule
Primary              & 76 & 81 & 62 & 76 & 71 & 58 \\
Strict               & 77 & 80 & 58 & 76 & 70 & 56 \\
Action only          & 71 & 80 & 53 & 63 & 59 & 51 \\
Object only          & 60 & 59 & 55 & 68 & 60 & 62 \\
\bottomrule
\end{tabular}
\caption{\textbf{What counts as the same event.} Percentage of cards siding with our score, both directions pooled,
under each rule for a verdict.}
\label{tab:disagree_rules}
\end{table}

\textbf{Limitations.}
The shares describe pairs where metrics disagree, not caption pairs in general. Raters see text only; two named parts
may be one event in the video. The instructions contained one inconsistent goal example
(hanging a banner as a narrower form of decorating a classroom) that the rubric itself counts as not the same, which
may have encouraged ``vaguer'' on T1 pairs of a task and one of its subtasks.

\subsubsection{Similarity ratings of caption pairs}
\label{app:similarity}
\Cref{tab:similarity_study} reports the rank correlation of each metric with the mean rating. We treat this study as
a sanity check of the score and not as its target. The score is not fitted to similarity ratings, the raters agree
only moderately on them (Krippendorff's $\alpha$ of 0.47 and 0.53 for whole captions, below), and an overall
similarity rating does not separate a less specific description from a wrong one, which is the distinction the score
is designed to make (R3, \cref{app:caption_supp}). The study checks only that the score orders caption pairs roughly
as people do. On whole captions, the holistic LLM judge agrees with the ratings as closely as our score on T1 (.49 and
.47) and more closely on T2 (.56 and .42).

\paragraph{Pairs, instructions and agreement on T2.}
The 200 T2 pairs are pairs of overlapping segments by two different writers, from 50 clips that were not used to
develop the metric, with at most five pairs per clip. Half are pairs of two annotators and half pairs of an annotator
and a model, 20 from each of Gemini 4 Argon, GPT-6.1 Sol, Claude Opus 5.5, Muse Wonder 1.0 and Grok~4.7 at low effort.
So that every level of agreement is represented, each half is drawn in equal numbers from five ranges of our score
for the pair (0, and four equal ranges up to 1). Six raters took part, three for each pair. They see the two captions
in random order, without the video and without the writers. For a whole pair, 0 means a different meaning, 1 a small
overlap with major differences, 2 substantially similar with one important difference, and 3 the same meaning,
including paraphrases. For an event, its action word and its object, the rater marks how much of A's is conveyed by
B: none (0), a small part (1), most of it with an important part missing or different (2), or all of it (3).
Krippendorff's $\alpha$ (interval) among the raters is 0.53 for captions, 0.60 for action events, 0.80 for the
action word and 0.68 for the object. The T1 study uses the same page and scales.
\paragraph{Pairs and agreement on T1.}
The T1 pairs are pairs of time-aligned phases (overlapping by more than half of the shorter) by two different
writers, from 57 clips that were not used to develop the metric, with at most two pairs per clip and kind. Of the
200 pairs, 100 are of two annotators and 100 of an annotator and a model. About half of each kind are drawn at random
and the rest in equal numbers from four kinds of difficult pairs: the lowest third by BLEU-4, the lowest third by
embedding cosine, pairs with an action that our judge labels opposite or exclusive, and pairs whose goals it labels
more general or more specific. Three raters scored every pair on the same page and scales as on T2. Krippendorff's
$\alpha$ (interval) is 0.47 for captions, 0.46 for goal events, 0.48 for action events, 0.59 for the action word and 0.58 for the object.

\begin{table}[h]
\centering\small
\setlength{\tabcolsep}{4pt}
\begin{tabular}{lccccc|cccc}
          & \multicolumn{5}{c|}{T1}                                    & \multicolumn{4}{c}{T2}                       \\
Metric    & Caption       & Goal claim    & Action claim  & Verb          & Object        & Caption       & Action claim  & Verb          & Object        \\ \hline
Quorum    & 0.47          & \textbf{0.47} & 0.46          & \textbf{0.60} & 0.50          & 0.42          & 0.50          & \textbf{0.70} & 0.60          \\
LLM judge & \textbf{0.49} & --            & --            & --            & --            & \textbf{0.56} & --            & --            & --            \\
Cosine    & 0.44          & 0.42          & \textbf{0.52} & 0.57          & \textbf{0.52} & 0.47          & \textbf{0.52} & 0.55          & \textbf{0.62} \\
BERTScore & 0.41          & 0.35          & 0.45          & 0.45          & 0.37          & 0.47          & 0.49          & 0.50          & 0.49          \\
SPICE     & 0.28          & 0.14          & 0.44          & --            & --            & 0.34          & 0.42          & --            & --            \\
ROUGE-L   & 0.36          & 0.31          & 0.44          & 0.56          & 0.35          & 0.41          & 0.45          & 0.54          & 0.55          \\
BLEU-4    & 0.33          & 0.26          & 0.37          & 0.55          & 0.31          & 0.36          & 0.40          & 0.51          & 0.51          \\
CIDEr-D   & 0.32          & 0.31          & 0.45          & 0.55          & 0.38          & 0.37          & 0.43          & 0.51          & 0.53
\end{tabular}
\caption{Kendall's $\tau_b$ between each metric and the mean of three reviewers' 0--3 ratings, human--human and
human--model pairs pooled. Caption: similarity of a caption pair (200 T1 and 200 T2 pairs). Claim: how much of one claim
the other conveys, rated in both directions; ratings and scores are averaged over the two directions (T1: 156 goal and
363 action claim pairs; T2: 283 action claim pairs). Verb and object: the action word and the object phrase of the claim
(T1: 435 and 375 pairs; T2: 283 and 281). T2 Quorum: the published scorer, which pairs 198 of the 200 caption
pairs (282 action claims, 280 verbs; objects: the 260 pairs whose objects it compares). T2 captions have no goal claims. LLM judge: the holistic judge of
\cref{app:judge_rationale}, mean of its three judges, with each caption of a pair judged once as the candidate against
the other as the single reference; it rates whole captions only. --: not computed (the LLM judge rates whole
captions only; SPICE parses one- or two-word phrases into almost no tuples).}

\label{tab:similarity_study}
\end{table}

\subsection{Top-k studies}
\label{app:topk}

\begingroup
\setcounter{quorumsavedfig}{\value{figure}}%
\setcounter{figure}{3}%
\renewcommand{\thefigure}{K.\arabic{figure}}%
\def\theHfigure{K.\arabic{figure}}%
\begin{figure}
    \centering
    \includegraphics[width=0.9\linewidth]{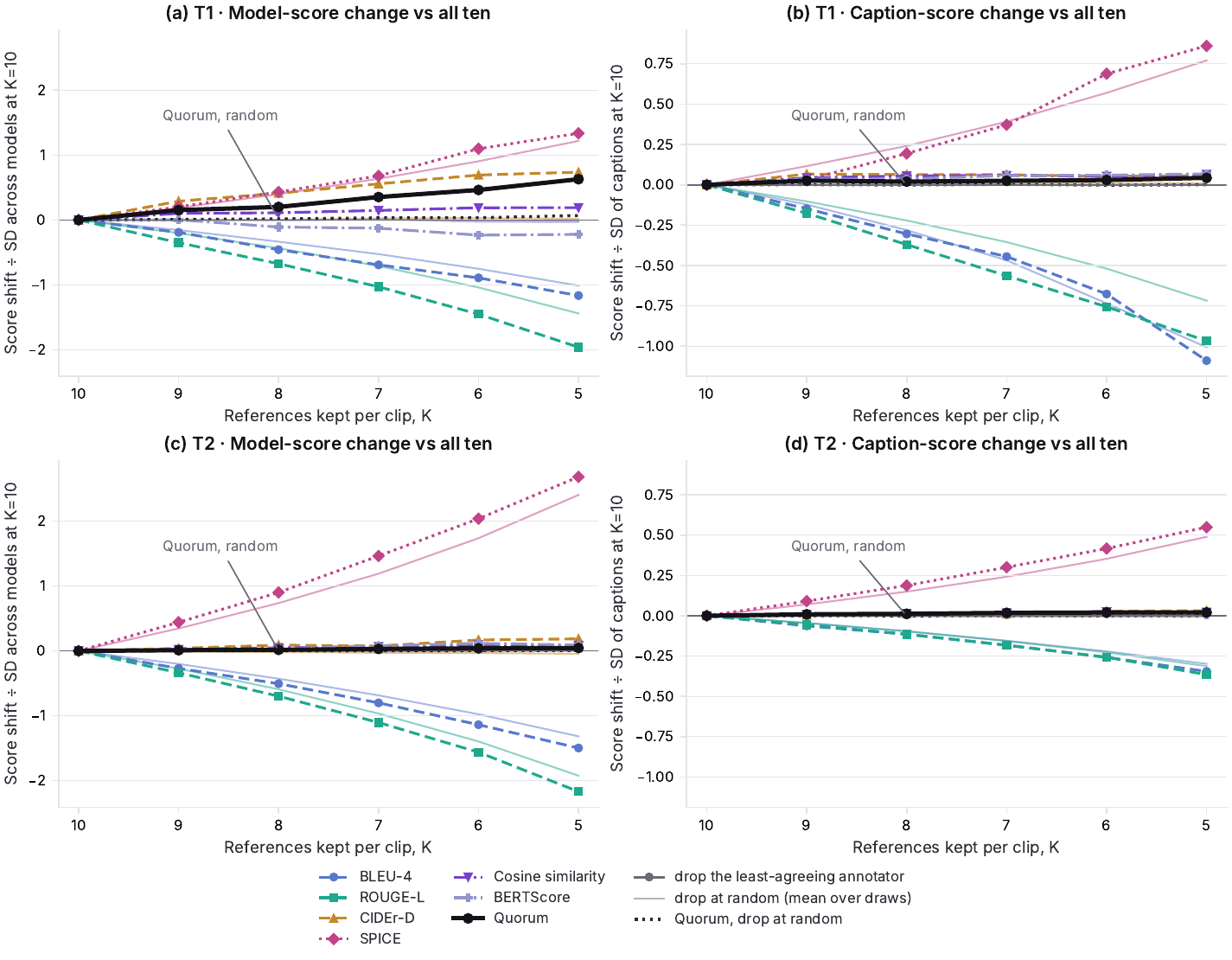}
    \caption{\textbf{Score change when annotators are removed.} Mean change in each metric's score relative to all ten references as references are removed down to $K = 5$, in units of the standard deviation between the eight models (a, c) or between a model's captions within a clip (b, d). Lines with markers: removing the least-agreeing annotator first; thin lines: random removal (mean over 200 draws); dotted black: Quorum under random removal.}
    \label{fig:top_k_all}
\end{figure}
\setcounter{figure}{\value{quorumsavedfig}}%
\endgroup

Does removing the least-agreeing annotators change the results? A common way to clean a reference set is to drop annotators who disagree with the others, on the assumption that
disagreement signals low quality. Disagreement can also reflect a valid alternative description, so removing it may
narrow the references toward one wording and shift scores. We test whether agreement-based removal changes rankings
or scores more than removing the same number of annotators at random.

\paragraph{Agreement and removal.}
Annotator agreement is a caption-pair agreement rating (0--5, divided by 5) from an LLM judge outside the eight
evaluated models, averaged over the temporally aligned caption pairs of two annotators. On T2 we judge
the aligned pairs whose overlap falls in 5 of 20 equal time windows per clip, chosen at random; all ten annotators
remain. Within each clip we greedily remove the annotator with the lowest mean agreement with those still kept, from
$K = 10$ down to $K = 5$; the removal order is fixed per clip and shared by all metrics. The baseline removes annotators
at random: 200 draws, each choosing one uniform $K$-subset per clip independently.

\paragraph{Model-level setup.}
For each $K$, we score the generators using each clip's kept panel and report the mean change in generator
score relative to $K = 10$, divided by the standard deviation of the eight generators' scores at $K = 10$, so a shift
of 1 equals the typical gap between generators. For random removal we report the mean over the 200 draws.

\paragraph{Caption-level setup.}
For each $K$, within each clip we score the captions of a generator under the kept panel and report the
mean change in caption score relative to $K = 10$, divided by the standard deviation of that clip's caption scores at
$K = 10$, averaged over clips, then generators. Random removal uses the same 200 draws as at the model level.

\paragraph{Findings.}
\emph{Model level} (\cref{fig:top_k_all}a, c). Two effects separate. First, some metrics drift with the number of references
whichever annotators are removed: at $K=5$ on T1, BLEU-4 falls by about one between-generator SD ($-1.16$ targeted vs.\
$-1.01$ random), ROUGE-L by 1.4--2.0 SD and SPICE rises by 1.2--1.3 SD; on T2 the drift is larger (ROUGE-L $-2.2$ vs.\
$-1.9$, SPICE $+2.7$ vs.\ $+2.4$). Their absolute scores therefore depend on how many references a benchmark has.
Quorum, cosine and BERTScore stay within 0.1 SD under random removal on both tiers. Second, removing the
least-agreeing annotators adds a shift beyond random. On T1 this is largest for CIDEr-D ($+0.74$ vs.\ $+0.02$),
Quorum ($+0.63$ vs.\ $+0.07$) and ROUGE-L ($-1.96$ vs.\ $-1.44$): keeping only mutually agreeing references makes it
easier for a model caption to match one of them. On T2 the targeted shift is small for every metric (Quorum $+0.04$
vs.\ $+0.01$; cosine and BERTScore $+0.09$ vs.\ 0.00).

\emph{Caption level} (\cref{fig:top_k_all}b, d). The same pattern holds within clips. BLEU-4, ROUGE-L and SPICE drift by 0.7--1.1
caption SD on T1 and 0.3--0.55 SD on T2 under either removal, with targeted removal slightly further from $K=10$
(e.g.\ ROUGE-L $-0.97$ vs.\ $-0.72$ on T1). Quorum, cosine, BERTScore and CIDEr-D move by at most 0.07 SD.

\clearpage
\section{Caption agreement, reference support, and environment variation}
\label{app:reference_support}

\Cref{tab:main} reports one caption score per model. This section breaks that score down at high reasoning effort: its raw values before the
ceiling normalization (\cref{app:reference_support_scope}), the share of a system's events that no reference credits
(\cref{app:zero_reference_credit}), paired differences between models and reasoning efforts
(\cref{app:caption_configuration}), and its variation across recording environments (\cref{app:caption_environments}).

\subsection{Raw caption scores}
\label{app:reference_support_scope}
\begin{figure*}[t]
\centering
\includegraphics[width=\textwidth]{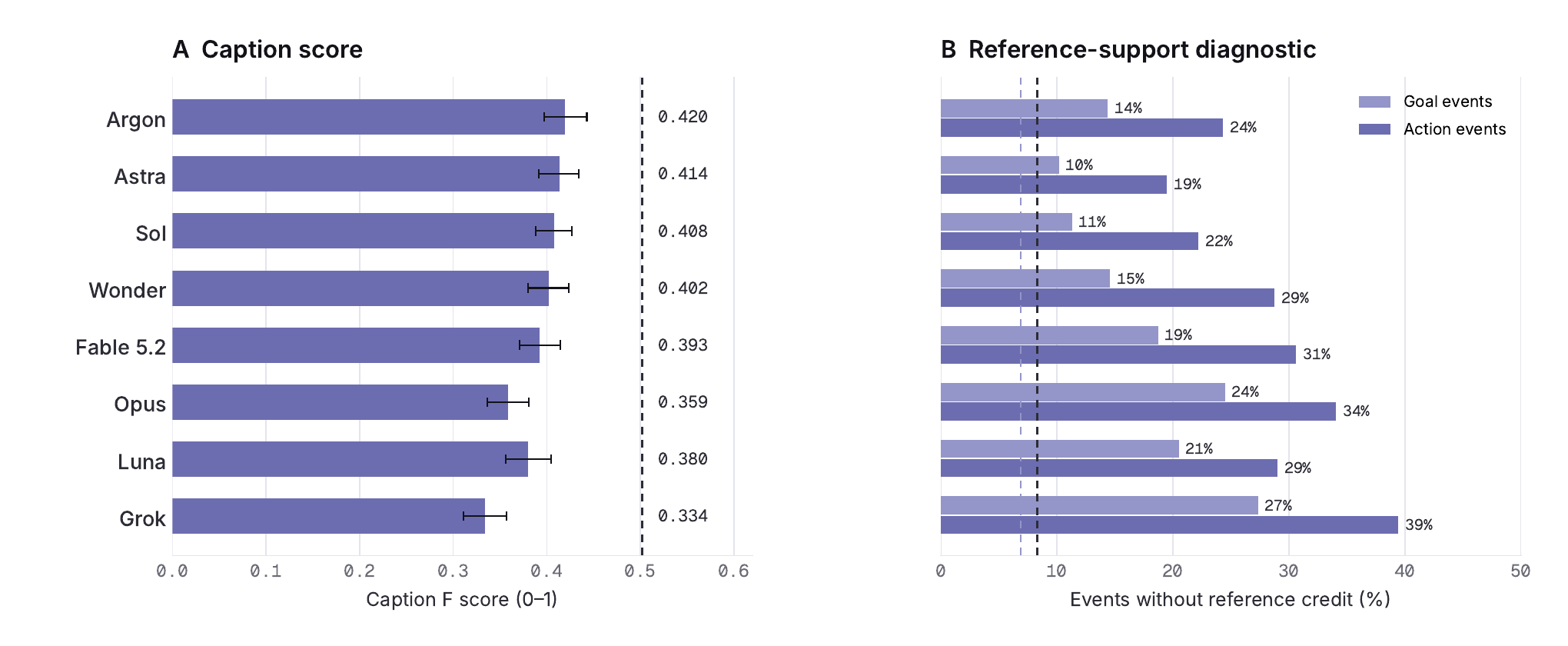}
\caption{\textbf{T1 caption agreement and reference support.} The eight models of \cref{tab:main} at high effort on the 87 clips; dashed lines mark the annotators' mean (raw $F$ .502; 7\% of goal and 8\% of action events without credit). Error bars are 95\% clip-bootstrap intervals for raw $F$, with equal goal and action weighting. The share of events without credit is the fraction of extracted events with zero credit from every reference after event assignment (\cref{app:judge_matching}).}
\label{fig:t1_caption_diagnostics}
\end{figure*}

\begin{figure*}[t]
\centering
\includegraphics[width=\textwidth]{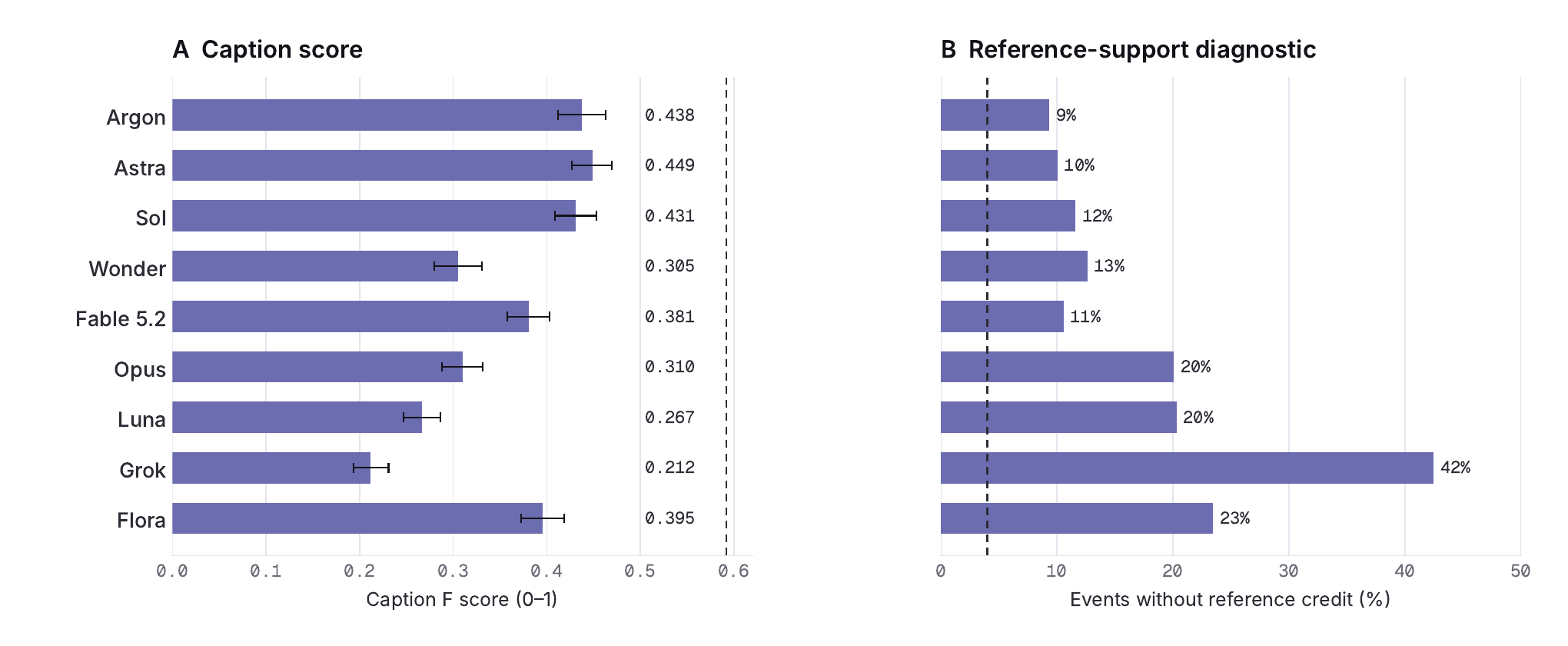}
\caption{\textbf{T2 caption agreement and reference support.} The eight models at high effort and NVIDIA Flora on the 79 clips; dashed lines mark the annotators' mean (raw $F$ .592; 4\% without credit). Raw $F$ pools weighted hand-specific precision and recall within clips before averaging across clips; error bars are 95\% clip-bootstrap intervals. The share of events without credit is the share of weighted hand events with zero credit from every reference after event assignment (\cref{app:judge_matching}); it does not measure correctness against the video.}
\label{fig:t2_caption_diagnostics}
\end{figure*}

\Cref{fig:t1_caption_diagnostics,fig:t2_caption_diagnostics} show the raw caption $F$, on its 0--1 scale before the
ceiling normalization of \cref{app:cap_ceiling}, for the eight models of \cref{tab:main} at high effort, NVIDIA Flora on
T2 and the annotators, together with the share of each system's events that no reference credits
(\cref{app:zero_reference_credit}). On T1 the raw $F$ is the mean of the goal and action slots, and on T2 the two hands
are pooled within each clip as in \cref{app:cap_worked}.

\subsection{What zero reference credit measures}
\label{app:zero_reference_credit}
For an extracted model event $e$, let $b(e,r)$ be the credit it receives from reference annotator $r$ after event assignment (\cref{app:judge_matching}). We define
\begin{equation}
 u_e=\mathbf{1}\!\left[\max_{r\in\mathcal R_e}b(e,r)=0\right],
 \label{eq:zero_support_indicator}
\end{equation}
where $\mathcal R_e$ follows the matcher's reference eligibility rules. T1 uses the count of extracted events as the denominator in each slot. On T2, we sum $u_e$ times the event's hand weight over both hand passes and divide by the total weight (\cref{app:cap_worked}); a both-hands event or an event of no stated hand has half weight in each pass and can receive different credits in the two.

Zero credit can reflect reference omissions, granularity differences, incompatible participants, and extraction or matching errors. \Cref{app:audit} uses video review to measure factual correctness directly.

We compute the rate for the eight models of \cref{tab:main} at high effort, for NVIDIA Flora on T2 and for the annotators. On T1, 10--27\% of a model's goal events and 19--39\% of its action events receive no credit from any of the ten references, against 7\% and 8\% for an annotator scored against the other nine (mean over annotators). On T2 the weighted share is 9--42\% for the eight models, 23\% for NVIDIA Flora and 4\% for an annotator.

\subsection{Model and configuration differences}
\label{app:caption_configuration}
At high effort, the highest raw T1 values are those of Argon (.420), Astra (.414) and Sol (.408), followed by Wonder (.402). Argon exceeds Astra by 0.60 points (paired 95\% interval $[-1.34, 2.48]$) and exceeds Sol by 1.15 points ($[-0.52, 2.87]$; \cref{fig:t1_caption_diagnostics}). On T2, Astra scores .449, Argon .438, and Sol .431. Astra exceeds Argon by 1.11 points ($[-0.50, 2.93]$) and exceeds Sol by 1.79 points ($[0.87, 2.83]$), while Argon exceeds Sol by 0.69 points ($[-1.01, 2.20]$) on this set of clips (\cref{fig:t2_caption_diagnostics}).

\Cref{tab:caption_configuration} reports reasoning-effort contrasts. We resample clips in 2,000 paired draws, using the same clips in both conditions, and recompute $F$ on each draw. The intervals are exploratory and use no multiplicity adjustment. Max effort increases T2 $F$ for Fable~5.2 and Opus by about six to seven points relative to low effort. The Sol intervals span zero. Some T2 max-effort clips use xhigh output after budget exhaustion (\cref{app:pipelines:exceptions}). \Cref{app:pipeline_ablations:merge} reports the paired T1 merge comparison.

\begin{table}[t]
\centering
\small
\setlength{\tabcolsep}{3pt}
\begin{tabular}{@{}llrr@{}}
\toprule
Tier & Contrast & $\Delta$ F (pp) & 95\% interval \\
\midrule
T1 & Sol max $-$ low & $-$0.07 & [$-$1.72, 1.38] \\
T2 & Fable 5.2 max $-$ low & +6.89 & [5.62, 8.23] \\
T2 & Opus max $-$ low & +6.46 & [4.39, 8.34] \\
T2 & Sol max $-$ low & $-$0.20 & [$-$1.36, 0.88] \\
\bottomrule
\end{tabular}
\caption{\textbf{Selected paired configuration contrasts.} Differences are percentage points of raw $F$, with paired 95\% clip-bootstrap intervals. T1 uses 87 clips and T2 uses 79.}
\label{tab:caption_configuration}
\end{table}

\subsection{Environment breakdowns and limitations}
\label{app:caption_environments}
\begin{figure*}[t]
\centering
\includegraphics[width=\textwidth]{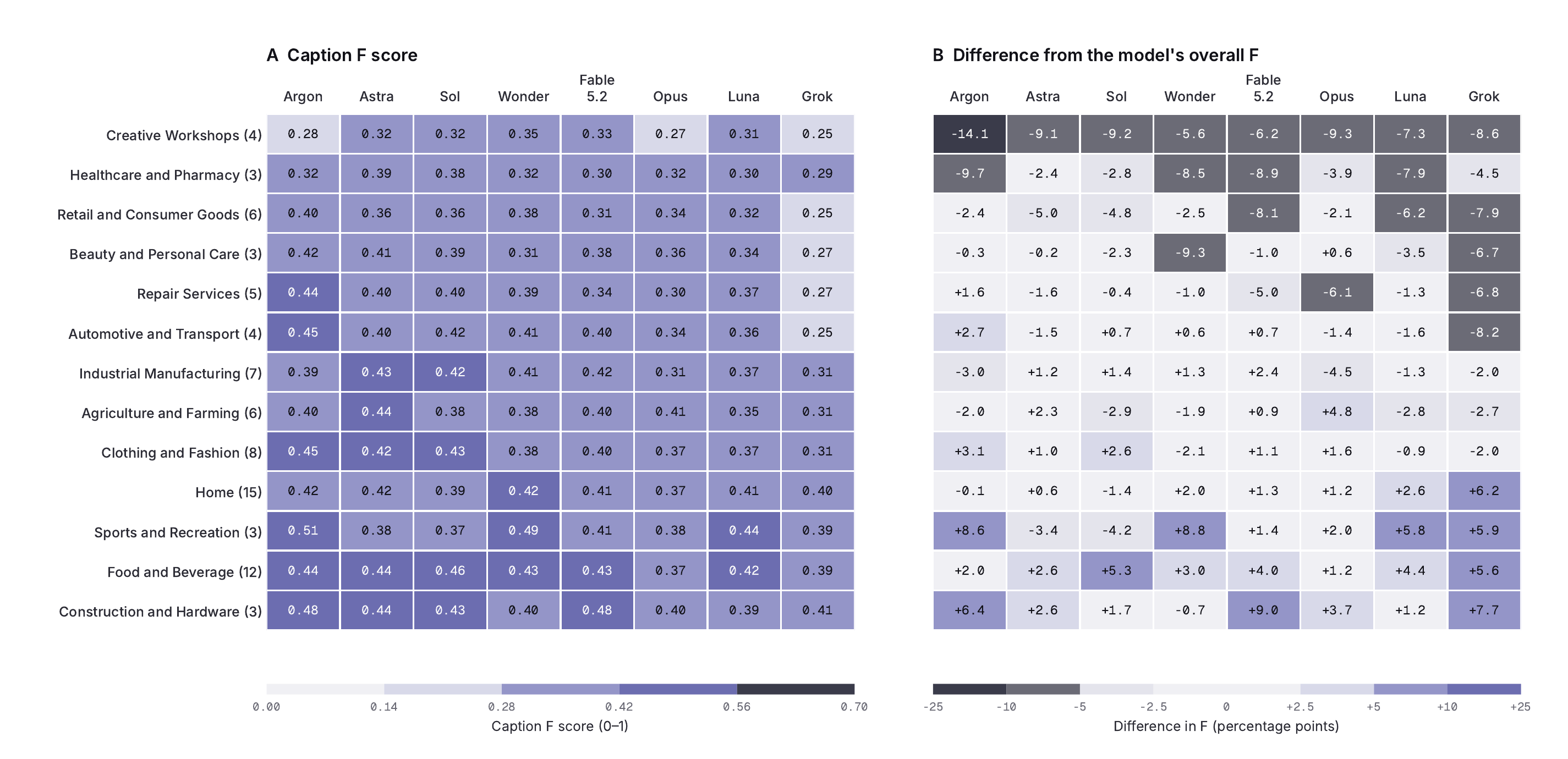}
\caption{\textbf{T1 caption agreement by environment.} (A) Raw equal-slot $F$ for the eight models of \cref{tab:main} at high effort; (B) difference from each model's own overall $F$, in percentage points. L1 groups contain at least three clips (clips in parentheses); rows are ordered by the mean difference across models. Each group recomputes mean precision and recall before taking $F$. Model rows share clips and references.}
\label{fig:t1_caption_environments}
\end{figure*}

\begin{figure*}[t]
\centering
\includegraphics[width=\textwidth]{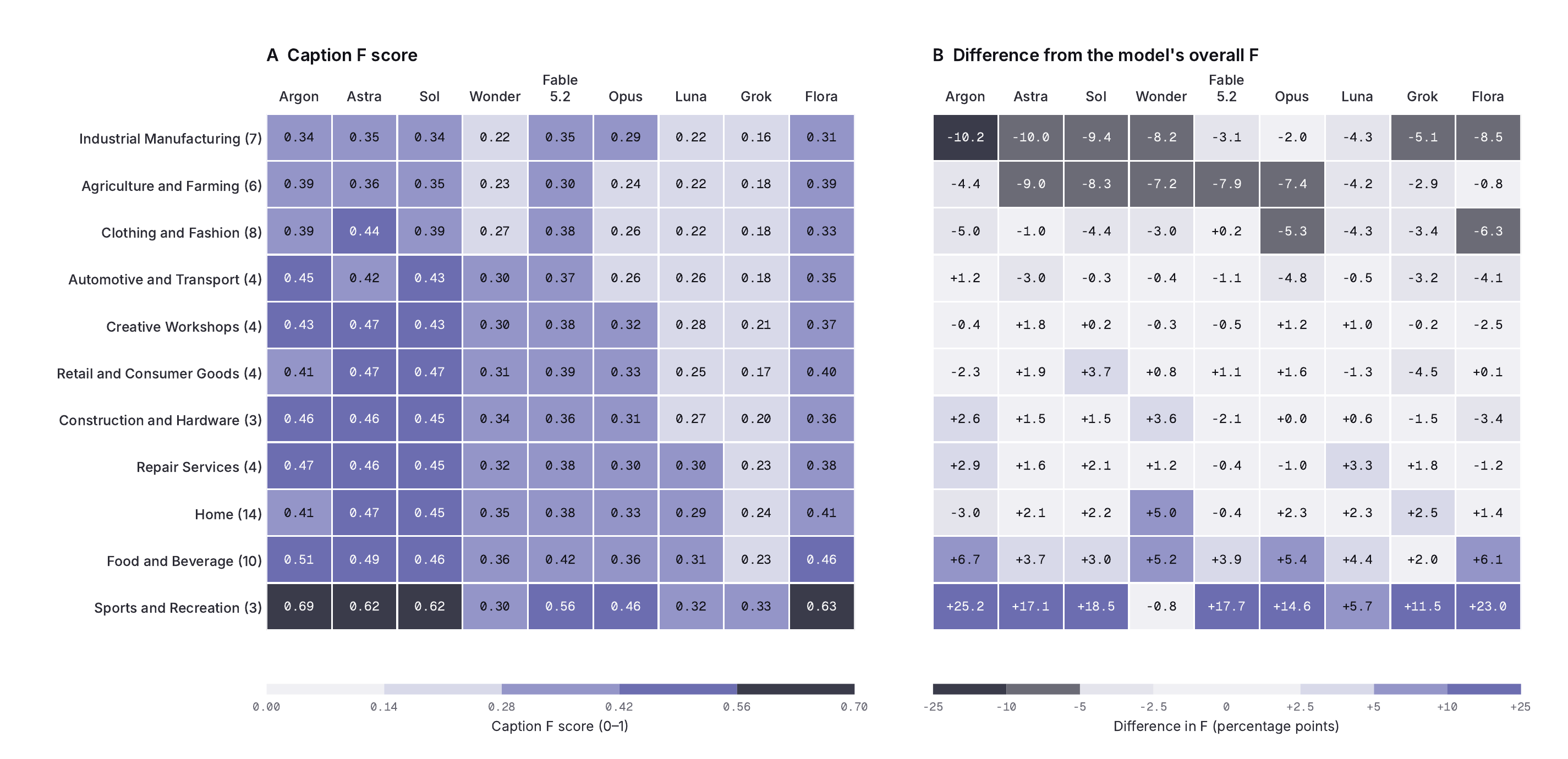}
\caption{\textbf{T2 caption agreement by environment.} (A) Raw pooled caption $F$ for the eight models at high effort and NVIDIA Flora; (B) difference from each model's own overall $F$, in percentage points. L1 groups contain at least three clips (clips in parentheses); rows are ordered by the mean difference across models. Each group pools weighted hand counts within clips and recomputes clip-mean precision and recall before taking $F$. Model rows share clips and references.}
\label{fig:t2_caption_environments}
\end{figure*}

\Cref{fig:t1_caption_environments,fig:t2_caption_environments} show L1 environment groups with at least three clips (13 groups covering 79 clips on T1; 11 groups covering 67 clips on T2). We recompute raw $F$ from the precision and recall of clips in each group and subtract the model's overall $F$ under the same scoring rule.

For all eight general-purpose models, Food and Beverage is above the model's overall $F$ in both tiers; Construction and Hardware (3 clips) is above for seven of eight on T1 and six of eight on T2, Home for six of eight on both tiers, and Sports and Recreation (3 clips) for six and seven. Creative Workshops, Retail and Consumer Goods, and Healthcare and Pharmacy (3 clips) are below for all eight on T1, while Industrial Manufacturing and Agriculture and Farming are below for all eight on T2. The models share clips and references, so their directions are descriptive and may reflect the mix of tasks, reference captions and activities within each small group.

\paragraph{Test of the environment effect.}
We test on the clips whether the environment affects the models beyond its effect on the annotators. Among the clips of the environments with at least four clips (67 T1 clips in nine environments; 61 T2 clips in nine environments), we regress the mean raw $F$ of the eight models of \cref{tab:main} at high effort on a clip on the annotators' mean $F$ on the same clip and on the environment, and compare the $F$ statistic of the environment term with its distribution under 10{,}000 permutations of the environment labels. On T1 the environment accounts for 22.5\% of the variance that the annotators' $F$ leaves unexplained ($p = .056$; $p = .060$ with capture device added; $p = .13$ for the ratio of model to annotator $F$; $p = .83$ when the four Creative Workshops clips are excluded). On T2 the same test gives 14.6\% ($p = .39$; $p = .36$ with capture device added; $p = .74$ for the ratio). The annotators' $F$ shows no environment effect beyond that of the consensus ceiling on the clip ($p = .81$ on T1 and $.079$ on T2). Among the eight general-purpose VLMs, Argon, Astra and Sol had the three highest T2 scores in eight of the nine tested environments (with Fable~5.2 replacing Argon in Industrial Manufacturing), and neither tier's model-by-environment interaction is significant ($p = .17$ on T1 and $.70$ on T2). None of the six tests in this paragraph (the models, the annotators and the interaction, on each tier) reaches $p < 0.05$. The question differs from that of \cref{app:hlv-env}, which asks whether annotators agree more in some environments; here the outcome is the models' score adjusted for the annotators' score on the same clip.

The tiers differ in caption task, retained windows, and score aggregation, so the cross-tier comparison describes within-tier patterns.

\clearpage
\newpage
\section{Human subjects and data ethics}
\label{app:ethics}

\paragraph{Ethics review and compliance.}
Data collection, storage, transfer, and release follow applicable personal-information and data-protection regulations in the relevant jurisdictions. No institutional review board (IRB) review was conducted, as the authors' organization does not maintain an IRB.

\paragraph{Participants.}
Video recording, caption annotation and review, and human evaluation ratings were performed by paid contributors compensated fairly relative to local wage standards and task expertise.

\paragraph{Consent.}
All contributors provided written informed consent covering the use of their recordings, annotations, and judgments for research, including public release in de-identified form, and could discontinue participation at any time.

\paragraph{De-identification.}
All released data is de-identified. In videos, faces of wearers and bystanders are blurred; audio is removed; and file metadata, including location, is stripped. Captions were checked for names and other personal details, and annotators are identified only by pseudonymous IDs that cannot be linked to their identities. De-identification protects any incidental bystanders.

\paragraph{Potential negative impacts.}
Egocentric video can carry identifying context that blurring does not remove, such as home interiors or distinctive hands and objects. The release terms prohibit attempts to re-identify any person, and we will remove a clip on request from anyone who appears in it.

\newpage
\section{Dataset release}
\label{app:data_release}

We hold the rights to release the benchmark videos and annotations. We release 26 (5 hr T1, 2 hr T2) of the 87 clips (25 hr T1, 10 hr T2) with their videos, all ten reference annotations per clip, and the scoring code. The remaining clips are held out to detect training-set contamination. Their videos and references are not released, and models are scored on them by submission. The held-out portion was drawn by stratified random sampling over environment group, clip duration, and edit score, before any model was scored. All results in this paper are reported on the full set of clips (87 on T1, 79 on T2).

The dataset will be released free of charge for non-commercial research use under the CC BY-NC 4.0 license. The evaluation code will be released under the MIT license.

\section{Contributors}
\label{app:contributors}

This work was carried out by the following contributors:

Daniel Zhao$^{1,\dagger}$, Jennifer Chen$^{1}$, Ziyu Li$^{1}$, Karim El-Refai$^{1}$,
Sunho Kevin Chung$^{1}$, Maggie Tan$^{1}$, Bai Yang$^{1}$, William Elloway$^{1}$,
Qianzhong Chen$^{1,2}$, Kangxin Yuan$^{1}$, Philipp Wu$^{1}$, and Daniel Li$^{1,\ddagger}$

\vspace{4pt}
$^{1}$XDOF.AI \quad $^{2}$Stanford University

\vspace{4pt}
{\small $^{\dagger}$First Author \quad $^{\ddagger}$Project Lead}
\newpage
\section{Model Prompts}
\label{app:prompts}
We provide the prompts given to models to segment and caption the data, and those used in the temporal captioning score.

\promptfile{T1 Segmentation and captioning prompt}{data/prompts/t1_guidelines.txt}
\promptfile{T2 Segmentation and captioning prompt}{data/prompts/t2_guidelines.txt}
\promptfile{T1 Window merging prompt}{data/prompts/merge.txt}

\promptfile{Event extraction prompt}{data/prompts/extraction.txt}
\promptfile{Event pairing prompt}{data/prompts/pairing.txt}
\promptfile{Judge relations prompt}{data/prompts/relations.txt}

\promptfile{T1 Holistic judge prompt}{data/prompts/t1_holistic_judge.txt}
\promptfile{T2 Holistic judge prompt}{data/prompts/t2_holistic_judge.txt}

\promptfile{T1 Captioning given boundaries prompt}{data/prompts/t1_captioning_given_boundaries.txt}
\promptfile{T2 Captioning given boundaries prompt}{data/prompts/t2_captioning_given_boundaries.txt}
\promptfile{Localization coarse (stage 1) prompt}{data/prompts/coarse_system.txt}
\promptfile{Localization fine (stage 2) prompt}{data/prompts/refine_system.txt}

\clearpage

\end{document}